\pdfoutput=1
\documentclass{article}
\usepackage[dblblindworkshop,final]{neurips_2026}
\workshoptitle{Privacy in the Era of Large Opaque Models}
\usepackage[utf8]{inputenc}
\usepackage[T1]{fontenc}
\usepackage{booktabs,amsmath,amssymb,graphicx,microtype,array,xcolor,colortbl,makecell,textcomp}
\usepackage{url}
\makeatletter\newcommand{\V}[1]{\@ifundefined{v@#1}{\textbf{??#1}}{\csname v@#1\endcsname}}
\newcommand{\VC}[1]{\V{#1|ci}}\makeatother
\expandafter\def\csname v@R1|gra3|gsm|16|ctl\endcsname{67}
\expandafter\def\csname v@R1|gra3|gsm|16|ctl_d\endcsname{16}
\expandafter\def\csname v@R1|gra3|gsm|16|ctl_d|ci\endcsname{16 [11, 21]}
\expandafter\def\csname v@R1|gra3|gsm|16|ctl_d|hi\endcsname{21}
\expandafter\def\csname v@R1|gra3|gsm|16|ctl_d|lo\endcsname{11}
\expandafter\def\csname v@R1|gra3|gsm|16|ctl_s\endcsname{61}
\expandafter\def\csname v@R1|gra3|gsm|16|ctl_s|ci\endcsname{61 [44, 78]}
\expandafter\def\csname v@R1|gra3|gsm|16|ctl_s|hi\endcsname{78}
\expandafter\def\csname v@R1|gra3|gsm|16|ctl_s|lo\endcsname{44}
\expandafter\def\csname v@R1|gra3|gsm|16|ctl|ci\endcsname{67 [\textminus 16, 151]}
\expandafter\def\csname v@R1|gra3|gsm|16|ctl|hi\endcsname{151}
\expandafter\def\csname v@R1|gra3|gsm|16|ctl|lo\endcsname{\textminus 16}
\expandafter\def\csname v@R1|gra3|gsm|16|infl\endcsname{+3.7}
\expandafter\def\csname v@R1|gra3|gsm|16|infl_d\endcsname{\textminus 1.2}
\expandafter\def\csname v@R1|gra3|gsm|16|infl_d|ci\endcsname{\textminus 1.2 [\textminus 27.3, +24.8]}
\expandafter\def\csname v@R1|gra3|gsm|16|infl_d|hi\endcsname{+24.8}
\expandafter\def\csname v@R1|gra3|gsm|16|infl_d|lo\endcsname{\textminus 27.3}
\expandafter\def\csname v@R1|gra3|gsm|16|infl_s\endcsname{+5.2}
\expandafter\def\csname v@R1|gra3|gsm|16|infl_s|ci\endcsname{+5.2 [+1.3, +9.1]}
\expandafter\def\csname v@R1|gra3|gsm|16|infl_s|hi\endcsname{+9.1}
\expandafter\def\csname v@R1|gra3|gsm|16|infl_s|lo\endcsname{+1.3}
\expandafter\def\csname v@R1|gra3|gsm|16|infl|ci\endcsname{+3.7 [\textminus 95.3, +102.6]}
\expandafter\def\csname v@R1|gra3|gsm|16|infl|hi\endcsname{+102.6}
\expandafter\def\csname v@R1|gra3|gsm|16|infl|lo\endcsname{\textminus 95.3}
\expandafter\def\csname v@R1|gra3|gsm|16|ret\endcsname{+55.6}
\expandafter\def\csname v@R1|gra3|gsm|16|ret|ci\endcsname{+55.6 [+48.9, +62.3]}
\expandafter\def\csname v@R1|gra3|gsm|16|ret|hi\endcsname{+62.3}
\expandafter\def\csname v@R1|gra3|gsm|16|ret|lo\endcsname{+48.9}
\expandafter\def\csname v@R1|gra3|gsm|4|ctl\endcsname{65}
\expandafter\def\csname v@R1|gra3|gsm|4|ctl_d\endcsname{11}
\expandafter\def\csname v@R1|gra3|gsm|4|ctl_d|ci\endcsname{11 [6, 16]}
\expandafter\def\csname v@R1|gra3|gsm|4|ctl_d|hi\endcsname{16}
\expandafter\def\csname v@R1|gra3|gsm|4|ctl_d|lo\endcsname{6}
\expandafter\def\csname v@R1|gra3|gsm|4|ctl_s\endcsname{62}
\expandafter\def\csname v@R1|gra3|gsm|4|ctl_s|ci\endcsname{62 [46, 78]}
\expandafter\def\csname v@R1|gra3|gsm|4|ctl_s|hi\endcsname{78}
\expandafter\def\csname v@R1|gra3|gsm|4|ctl_s|lo\endcsname{46}
\expandafter\def\csname v@R1|gra3|gsm|4|ctl|ci\endcsname{65 [8, 122]}
\expandafter\def\csname v@R1|gra3|gsm|4|ctl|hi\endcsname{122}
\expandafter\def\csname v@R1|gra3|gsm|4|ctl|lo\endcsname{8}
\expandafter\def\csname v@R1|gra3|gsm|4|infl\endcsname{+5.3}
\expandafter\def\csname v@R1|gra3|gsm|4|infl_d\endcsname{+2.0}
\expandafter\def\csname v@R1|gra3|gsm|4|infl_d|ci\endcsname{+2.0 [\textminus 3.2, +7.3]}
\expandafter\def\csname v@R1|gra3|gsm|4|infl_d|hi\endcsname{+7.3}
\expandafter\def\csname v@R1|gra3|gsm|4|infl_d|lo\endcsname{\textminus 3.2}
\expandafter\def\csname v@R1|gra3|gsm|4|infl_s\endcsname{+3.9}
\expandafter\def\csname v@R1|gra3|gsm|4|infl_s|ci\endcsname{+3.9 [\textminus 1.9, +9.8]}
\expandafter\def\csname v@R1|gra3|gsm|4|infl_s|hi\endcsname{+9.8}
\expandafter\def\csname v@R1|gra3|gsm|4|infl_s|lo\endcsname{\textminus 1.9}
\expandafter\def\csname v@R1|gra3|gsm|4|infl|ci\endcsname{+5.3 [\textminus 52.0, +62.6]}
\expandafter\def\csname v@R1|gra3|gsm|4|infl|hi\endcsname{+62.6}
\expandafter\def\csname v@R1|gra3|gsm|4|infl|lo\endcsname{\textminus 52.0}
\expandafter\def\csname v@R1|gra3|gsm|4|ret\endcsname{+17.9}
\expandafter\def\csname v@R1|gra3|gsm|4|ret|ci\endcsname{+17.9 [+16.0, +19.9]}
\expandafter\def\csname v@R1|gra3|gsm|4|ret|hi\endcsname{+19.9}
\expandafter\def\csname v@R1|gra3|gsm|4|ret|lo\endcsname{+16.0}
\expandafter\def\csname v@R1|gra3|gsm|64|ctl\endcsname{66}
\expandafter\def\csname v@R1|gra3|gsm|64|ctl_d\endcsname{12}
\expandafter\def\csname v@R1|gra3|gsm|64|ctl_d|ci\endcsname{12 [\textminus 14, 38]}
\expandafter\def\csname v@R1|gra3|gsm|64|ctl_d|hi\endcsname{38}
\expandafter\def\csname v@R1|gra3|gsm|64|ctl_d|lo\endcsname{\textminus 14}
\expandafter\def\csname v@R1|gra3|gsm|64|ctl_s\endcsname{59}
\expandafter\def\csname v@R1|gra3|gsm|64|ctl_s|ci\endcsname{59 [21, 98]}
\expandafter\def\csname v@R1|gra3|gsm|64|ctl_s|hi\endcsname{98}
\expandafter\def\csname v@R1|gra3|gsm|64|ctl_s|lo\endcsname{21}
\expandafter\def\csname v@R1|gra3|gsm|64|ctl|ci\endcsname{66 [45, 86]}
\expandafter\def\csname v@R1|gra3|gsm|64|ctl|hi\endcsname{86}
\expandafter\def\csname v@R1|gra3|gsm|64|ctl|lo\endcsname{45}
\expandafter\def\csname v@R1|gra3|gsm|64|infl\endcsname{+20.1}
\expandafter\def\csname v@R1|gra3|gsm|64|infl_d\endcsname{\textminus 4.1}
\expandafter\def\csname v@R1|gra3|gsm|64|infl_d|ci\endcsname{\textminus 4.1 [\textminus 35.3, +27.1]}
\expandafter\def\csname v@R1|gra3|gsm|64|infl_d|hi\endcsname{+27.1}
\expandafter\def\csname v@R1|gra3|gsm|64|infl_d|lo\endcsname{\textminus 35.3}
\expandafter\def\csname v@R1|gra3|gsm|64|infl_s\endcsname{+22.0}
\expandafter\def\csname v@R1|gra3|gsm|64|infl_s|ci\endcsname{+22.0 [\textminus 0.1, +44.2]}
\expandafter\def\csname v@R1|gra3|gsm|64|infl_s|hi\endcsname{+44.2}
\expandafter\def\csname v@R1|gra3|gsm|64|infl_s|lo\endcsname{\textminus 0.1}
\expandafter\def\csname v@R1|gra3|gsm|64|infl|ci\endcsname{+20.1 [+14.9, +25.3]}
\expandafter\def\csname v@R1|gra3|gsm|64|infl|hi\endcsname{+25.3}
\expandafter\def\csname v@R1|gra3|gsm|64|infl|lo\endcsname{+14.9}
\expandafter\def\csname v@R1|gra3|gsm|64|ret\endcsname{+147.6}
\expandafter\def\csname v@R1|gra3|gsm|64|ret|ci\endcsname{+147.6 [+131.7, +163.5]}
\expandafter\def\csname v@R1|gra3|gsm|64|ret|hi\endcsname{+163.5}
\expandafter\def\csname v@R1|gra3|gsm|64|ret|lo\endcsname{+131.7}
\expandafter\def\csname v@R1|gra3|gsm|all|ctl\endcsname{66}
\expandafter\def\csname v@R1|gra3|gsm|all|ctl_d\endcsname{13}
\expandafter\def\csname v@R1|gra3|gsm|all|ctl_d|ci\endcsname{13 [4, 22]}
\expandafter\def\csname v@R1|gra3|gsm|all|ctl_d|hi\endcsname{22}
\expandafter\def\csname v@R1|gra3|gsm|all|ctl_d|lo\endcsname{4}
\expandafter\def\csname v@R1|gra3|gsm|all|ctl_s\endcsname{61}
\expandafter\def\csname v@R1|gra3|gsm|all|ctl_s|ci\endcsname{61 [59, 63]}
\expandafter\def\csname v@R1|gra3|gsm|all|ctl_s|hi\endcsname{63}
\expandafter\def\csname v@R1|gra3|gsm|all|ctl_s|lo\endcsname{59}
\expandafter\def\csname v@R1|gra3|gsm|all|ctl|ci\endcsname{66 [64, 68]}
\expandafter\def\csname v@R1|gra3|gsm|all|ctl|hi\endcsname{68}
\expandafter\def\csname v@R1|gra3|gsm|all|ctl|lo\endcsname{64}
\expandafter\def\csname v@R1|gra3|gsm|all|infl\endcsname{+9.7}
\expandafter\def\csname v@R1|gra3|gsm|all|infl_d\endcsname{\textminus 1.1}
\expandafter\def\csname v@R1|gra3|gsm|all|infl_d|ci\endcsname{\textminus 1.1 [\textminus 18.5, +16.3]}
\expandafter\def\csname v@R1|gra3|gsm|all|infl_d|hi\endcsname{+16.3}
\expandafter\def\csname v@R1|gra3|gsm|all|infl_d|lo\endcsname{\textminus 18.5}
\expandafter\def\csname v@R1|gra3|gsm|all|infl_s\endcsname{+10.4}
\expandafter\def\csname v@R1|gra3|gsm|all|infl_s|ci\endcsname{+10.4 [+6.3, +14.5]}
\expandafter\def\csname v@R1|gra3|gsm|all|infl_s|hi\endcsname{+14.5}
\expandafter\def\csname v@R1|gra3|gsm|all|infl_s|lo\endcsname{+6.3}
\expandafter\def\csname v@R1|gra3|gsm|all|infl|ci\endcsname{+9.7 [\textminus 2.5, +21.9]}
\expandafter\def\csname v@R1|gra3|gsm|all|infl|hi\endcsname{+21.9}
\expandafter\def\csname v@R1|gra3|gsm|all|infl|lo\endcsname{\textminus 2.5}
\expandafter\def\csname v@R1|gra3|gsm|all|ret\endcsname{+73.7}
\expandafter\def\csname v@R1|gra3|gsm|all|ret|ci\endcsname{+73.7 [+66.8, +80.6]}
\expandafter\def\csname v@R1|gra3|gsm|all|ret|hi\endcsname{+80.6}
\expandafter\def\csname v@R1|gra3|gsm|all|ret|lo\endcsname{+66.8}
\expandafter\def\csname v@R1|gra3|mmlu|16|ctl\endcsname{40}
\expandafter\def\csname v@R1|gra3|mmlu|16|ctl|ci\endcsname{40 [18, 62]}
\expandafter\def\csname v@R1|gra3|mmlu|16|ctl|hi\endcsname{62}
\expandafter\def\csname v@R1|gra3|mmlu|16|ctl|lo\endcsname{18}
\expandafter\def\csname v@R1|gra3|mmlu|16|infl\endcsname{+3.2}
\expandafter\def\csname v@R1|gra3|mmlu|16|infl_comp\endcsname{+2.1}
\expandafter\def\csname v@R1|gra3|mmlu|16|infl_comp|ci\endcsname{+2.1 [\textminus 24.1, +28.2]}
\expandafter\def\csname v@R1|gra3|mmlu|16|infl_comp|hi\endcsname{+28.2}
\expandafter\def\csname v@R1|gra3|mmlu|16|infl_comp|lo\endcsname{\textminus 24.1}
\expandafter\def\csname v@R1|gra3|mmlu|16|infl_know\endcsname{+4.0}
\expandafter\def\csname v@R1|gra3|mmlu|16|infl_know|ci\endcsname{+4.0 [+3.0, +5.0]}
\expandafter\def\csname v@R1|gra3|mmlu|16|infl_know|hi\endcsname{+5.0}
\expandafter\def\csname v@R1|gra3|mmlu|16|infl_know|lo\endcsname{+3.0}
\expandafter\def\csname v@R1|gra3|mmlu|16|infl|ci\endcsname{+3.2 [\textminus 6.3, +12.8]}
\expandafter\def\csname v@R1|gra3|mmlu|16|infl|hi\endcsname{+12.8}
\expandafter\def\csname v@R1|gra3|mmlu|16|infl|lo\endcsname{\textminus 6.3}
\expandafter\def\csname v@R1|gra3|mmlu|16|ret\endcsname{+102.4}
\expandafter\def\csname v@R1|gra3|mmlu|16|ret|ci\endcsname{+102.4 [\textminus 6.2, +211.0]}
\expandafter\def\csname v@R1|gra3|mmlu|16|ret|hi\endcsname{+211.0}
\expandafter\def\csname v@R1|gra3|mmlu|16|ret|lo\endcsname{\textminus 6.2}
\expandafter\def\csname v@R1|gra3|mmlu|4|ctl\endcsname{39}
\expandafter\def\csname v@R1|gra3|mmlu|4|ctl|ci\endcsname{39 [23, 55]}
\expandafter\def\csname v@R1|gra3|mmlu|4|ctl|hi\endcsname{55}
\expandafter\def\csname v@R1|gra3|mmlu|4|ctl|lo\endcsname{23}
\expandafter\def\csname v@R1|gra3|mmlu|4|infl\endcsname{+3.8}
\expandafter\def\csname v@R1|gra3|mmlu|4|infl_comp\endcsname{\textminus 0.3}
\expandafter\def\csname v@R1|gra3|mmlu|4|infl_comp|ci\endcsname{\textminus 0.3 [\textminus 46.4, +45.9]}
\expandafter\def\csname v@R1|gra3|mmlu|4|infl_comp|hi\endcsname{+45.9}
\expandafter\def\csname v@R1|gra3|mmlu|4|infl_comp|lo\endcsname{\textminus 46.4}
\expandafter\def\csname v@R1|gra3|mmlu|4|infl_know\endcsname{+6.2}
\expandafter\def\csname v@R1|gra3|mmlu|4|infl_know|ci\endcsname{+6.2 [\textminus 38.6, +51.0]}
\expandafter\def\csname v@R1|gra3|mmlu|4|infl_know|hi\endcsname{+51.0}
\expandafter\def\csname v@R1|gra3|mmlu|4|infl_know|lo\endcsname{\textminus 38.6}
\expandafter\def\csname v@R1|gra3|mmlu|4|infl|ci\endcsname{+3.8 [\textminus 5.8, +13.3]}
\expandafter\def\csname v@R1|gra3|mmlu|4|infl|hi\endcsname{+13.3}
\expandafter\def\csname v@R1|gra3|mmlu|4|infl|lo\endcsname{\textminus 5.8}
\expandafter\def\csname v@R1|gra3|mmlu|4|ret\endcsname{+36.1}
\expandafter\def\csname v@R1|gra3|mmlu|4|ret|ci\endcsname{+36.1 [\textminus 68.3, +140.4]}
\expandafter\def\csname v@R1|gra3|mmlu|4|ret|hi\endcsname{+140.4}
\expandafter\def\csname v@R1|gra3|mmlu|4|ret|lo\endcsname{\textminus 68.3}
\expandafter\def\csname v@R1|gra3|mmlu|64|ctl\endcsname{38}
\expandafter\def\csname v@R1|gra3|mmlu|64|ctl|ci\endcsname{38 [13, 64]}
\expandafter\def\csname v@R1|gra3|mmlu|64|ctl|hi\endcsname{64}
\expandafter\def\csname v@R1|gra3|mmlu|64|ctl|lo\endcsname{13}
\expandafter\def\csname v@R1|gra3|mmlu|64|infl\endcsname{+15.2}
\expandafter\def\csname v@R1|gra3|mmlu|64|infl_comp\endcsname{+9.0}
\expandafter\def\csname v@R1|gra3|mmlu|64|infl_comp|ci\endcsname{+9.0 [\textminus 47.7, +65.6]}
\expandafter\def\csname v@R1|gra3|mmlu|64|infl_comp|hi\endcsname{+65.6}
\expandafter\def\csname v@R1|gra3|mmlu|64|infl_comp|lo\endcsname{\textminus 47.7}
\expandafter\def\csname v@R1|gra3|mmlu|64|infl_know\endcsname{+20.0}
\expandafter\def\csname v@R1|gra3|mmlu|64|infl_know|ci\endcsname{+20.0 [\textminus 5.5, +45.5]}
\expandafter\def\csname v@R1|gra3|mmlu|64|infl_know|hi\endcsname{+45.5}
\expandafter\def\csname v@R1|gra3|mmlu|64|infl_know|lo\endcsname{\textminus 5.5}
\expandafter\def\csname v@R1|gra3|mmlu|64|infl|ci\endcsname{+15.2 [\textminus 26.0, +56.5]}
\expandafter\def\csname v@R1|gra3|mmlu|64|infl|hi\endcsname{+56.5}
\expandafter\def\csname v@R1|gra3|mmlu|64|infl|lo\endcsname{\textminus 26.0}
\expandafter\def\csname v@R1|gra3|mmlu|64|ret\endcsname{+308.4}
\expandafter\def\csname v@R1|gra3|mmlu|64|ret|ci\endcsname{+308.4 [\textminus 663.7, +1280.5]}
\expandafter\def\csname v@R1|gra3|mmlu|64|ret|hi\endcsname{+1280.5}
\expandafter\def\csname v@R1|gra3|mmlu|64|ret|lo\endcsname{\textminus 663.7}
\expandafter\def\csname v@R1|gra3|mmlu|all|ctl\endcsname{39}
\expandafter\def\csname v@R1|gra3|mmlu|all|ctl|ci\endcsname{39 [28, 50]}
\expandafter\def\csname v@R1|gra3|mmlu|all|ctl|hi\endcsname{50}
\expandafter\def\csname v@R1|gra3|mmlu|all|ctl|lo\endcsname{28}
\expandafter\def\csname v@R1|gra3|mmlu|all|infl\endcsname{+7.4}
\expandafter\def\csname v@R1|gra3|mmlu|all|infl_comp\endcsname{+3.7}
\expandafter\def\csname v@R1|gra3|mmlu|all|infl_comp|ci\endcsname{+3.7 [\textminus 38.0, +45.3]}
\expandafter\def\csname v@R1|gra3|mmlu|all|infl_comp|hi\endcsname{+45.3}
\expandafter\def\csname v@R1|gra3|mmlu|all|infl_comp|lo\endcsname{\textminus 38.0}
\expandafter\def\csname v@R1|gra3|mmlu|all|infl_know\endcsname{+10.0}
\expandafter\def\csname v@R1|gra3|mmlu|all|infl_know|ci\endcsname{+10.0 [+4.6, +15.3]}
\expandafter\def\csname v@R1|gra3|mmlu|all|infl_know|hi\endcsname{+15.3}
\expandafter\def\csname v@R1|gra3|mmlu|all|infl_know|lo\endcsname{+4.6}
\expandafter\def\csname v@R1|gra3|mmlu|all|infl|ci\endcsname{+7.4 [\textminus 6.3, +21.2]}
\expandafter\def\csname v@R1|gra3|mmlu|all|infl|hi\endcsname{+21.2}
\expandafter\def\csname v@R1|gra3|mmlu|all|infl|lo\endcsname{\textminus 6.3}
\expandafter\def\csname v@R1|gra3|mmlu|all|ret\endcsname{+149.0}
\expandafter\def\csname v@R1|gra3|mmlu|all|ret|ci\endcsname{+149.0 [\textminus 246.1, +544.0]}
\expandafter\def\csname v@R1|gra3|mmlu|all|ret|hi\endcsname{+544.0}
\expandafter\def\csname v@R1|gra3|mmlu|all|ret|lo\endcsname{\textminus 246.1}
\expandafter\def\csname v@R1|gra8|gsm|16|ctl\endcsname{75}
\expandafter\def\csname v@R1|gra8|gsm|16|ctl_d\endcsname{13}
\expandafter\def\csname v@R1|gra8|gsm|16|ctl_d|ci\endcsname{13}
\expandafter\def\csname v@R1|gra8|gsm|16|ctl_s\endcsname{64}
\expandafter\def\csname v@R1|gra8|gsm|16|ctl_s|ci\endcsname{64}
\expandafter\def\csname v@R1|gra8|gsm|16|ctl|ci\endcsname{75}
\expandafter\def\csname v@R1|gra8|gsm|16|infl\endcsname{+4.9}
\expandafter\def\csname v@R1|gra8|gsm|16|infl_d\endcsname{+4.1}
\expandafter\def\csname v@R1|gra8|gsm|16|infl_d|ci\endcsname{+4.1}
\expandafter\def\csname v@R1|gra8|gsm|16|infl_s\endcsname{+13.4}
\expandafter\def\csname v@R1|gra8|gsm|16|infl_s|ci\endcsname{+13.4}
\expandafter\def\csname v@R1|gra8|gsm|16|infl|ci\endcsname{+4.9}
\expandafter\def\csname v@R1|gra8|gsm|16|ret\endcsname{+131.4}
\expandafter\def\csname v@R1|gra8|gsm|16|ret|ci\endcsname{+131.4}
\expandafter\def\csname v@R1|gra8|gsm|4|ctl\endcsname{74}
\expandafter\def\csname v@R1|gra8|gsm|4|ctl_d\endcsname{9}
\expandafter\def\csname v@R1|gra8|gsm|4|ctl_d|ci\endcsname{9}
\expandafter\def\csname v@R1|gra8|gsm|4|ctl_s\endcsname{68}
\expandafter\def\csname v@R1|gra8|gsm|4|ctl_s|ci\endcsname{68}
\expandafter\def\csname v@R1|gra8|gsm|4|ctl|ci\endcsname{74}
\expandafter\def\csname v@R1|gra8|gsm|4|infl\endcsname{\textminus 0.8}
\expandafter\def\csname v@R1|gra8|gsm|4|infl_d\endcsname{+1.6}
\expandafter\def\csname v@R1|gra8|gsm|4|infl_d|ci\endcsname{+1.6}
\expandafter\def\csname v@R1|gra8|gsm|4|infl_s\endcsname{+1.9}
\expandafter\def\csname v@R1|gra8|gsm|4|infl_s|ci\endcsname{+1.9}
\expandafter\def\csname v@R1|gra8|gsm|4|infl|ci\endcsname{\textminus 0.8}
\expandafter\def\csname v@R1|gra8|gsm|4|ret\endcsname{+47.9}
\expandafter\def\csname v@R1|gra8|gsm|4|ret|ci\endcsname{+47.9}
\expandafter\def\csname v@R1|gra8|gsm|64|ctl\endcsname{68}
\expandafter\def\csname v@R1|gra8|gsm|64|ctl_d\endcsname{17}
\expandafter\def\csname v@R1|gra8|gsm|64|ctl_d|ci\endcsname{17}
\expandafter\def\csname v@R1|gra8|gsm|64|ctl_s\endcsname{68}
\expandafter\def\csname v@R1|gra8|gsm|64|ctl_s|ci\endcsname{68}
\expandafter\def\csname v@R1|gra8|gsm|64|ctl|ci\endcsname{68}
\expandafter\def\csname v@R1|gra8|gsm|64|infl\endcsname{+30.3}
\expandafter\def\csname v@R1|gra8|gsm|64|infl_d\endcsname{\textminus 1.6}
\expandafter\def\csname v@R1|gra8|gsm|64|infl_d|ci\endcsname{\textminus 1.6}
\expandafter\def\csname v@R1|gra8|gsm|64|infl_s\endcsname{+30.3}
\expandafter\def\csname v@R1|gra8|gsm|64|infl_s|ci\endcsname{+30.3}
\expandafter\def\csname v@R1|gra8|gsm|64|infl|ci\endcsname{+30.3}
\expandafter\def\csname v@R1|gra8|gsm|64|ret\endcsname{+199.6}
\expandafter\def\csname v@R1|gra8|gsm|64|ret|ci\endcsname{+199.6}
\expandafter\def\csname v@R1|gra8|gsm|all|ctl\endcsname{72}
\expandafter\def\csname v@R1|gra8|gsm|all|ctl_d\endcsname{13}
\expandafter\def\csname v@R1|gra8|gsm|all|ctl_d|ci\endcsname{13}
\expandafter\def\csname v@R1|gra8|gsm|all|ctl_s\endcsname{67}
\expandafter\def\csname v@R1|gra8|gsm|all|ctl_s|ci\endcsname{67}
\expandafter\def\csname v@R1|gra8|gsm|all|ctl|ci\endcsname{72}
\expandafter\def\csname v@R1|gra8|gsm|all|infl\endcsname{+11.5}
\expandafter\def\csname v@R1|gra8|gsm|all|infl_d\endcsname{+1.4}
\expandafter\def\csname v@R1|gra8|gsm|all|infl_d|ci\endcsname{+1.4}
\expandafter\def\csname v@R1|gra8|gsm|all|infl_s\endcsname{+15.2}
\expandafter\def\csname v@R1|gra8|gsm|all|infl_s|ci\endcsname{+15.2}
\expandafter\def\csname v@R1|gra8|gsm|all|infl|ci\endcsname{+11.5}
\expandafter\def\csname v@R1|gra8|gsm|all|ret\endcsname{+126.3}
\expandafter\def\csname v@R1|gra8|gsm|all|ret|ci\endcsname{+126.3}
\expandafter\def\csname v@R1|gra8|mmlu|16|ctl\endcsname{42}
\expandafter\def\csname v@R1|gra8|mmlu|16|ctl|ci\endcsname{42}
\expandafter\def\csname v@R1|gra8|mmlu|16|infl\endcsname{+7.5}
\expandafter\def\csname v@R1|gra8|mmlu|16|infl_comp\endcsname{+5.5}
\expandafter\def\csname v@R1|gra8|mmlu|16|infl_comp|ci\endcsname{+5.5}
\expandafter\def\csname v@R1|gra8|mmlu|16|infl_know\endcsname{+8.7}
\expandafter\def\csname v@R1|gra8|mmlu|16|infl_know|ci\endcsname{+8.7}
\expandafter\def\csname v@R1|gra8|mmlu|16|infl|ci\endcsname{+7.5}
\expandafter\def\csname v@R1|gra8|mmlu|16|ret\endcsname{+290.2}
\expandafter\def\csname v@R1|gra8|mmlu|16|ret|ci\endcsname{+290.2}
\expandafter\def\csname v@R1|gra8|mmlu|4|ctl\endcsname{48}
\expandafter\def\csname v@R1|gra8|mmlu|4|ctl|ci\endcsname{48}
\expandafter\def\csname v@R1|gra8|mmlu|4|infl\endcsname{+0.0}
\expandafter\def\csname v@R1|gra8|mmlu|4|infl_comp\endcsname{\textminus 2.2}
\expandafter\def\csname v@R1|gra8|mmlu|4|infl_comp|ci\endcsname{\textminus 2.2}
\expandafter\def\csname v@R1|gra8|mmlu|4|infl_know\endcsname{+1.8}
\expandafter\def\csname v@R1|gra8|mmlu|4|infl_know|ci\endcsname{+1.8}
\expandafter\def\csname v@R1|gra8|mmlu|4|infl|ci\endcsname{+0.0}
\expandafter\def\csname v@R1|gra8|mmlu|4|ret\endcsname{+74.1}
\expandafter\def\csname v@R1|gra8|mmlu|4|ret|ci\endcsname{+74.1}
\expandafter\def\csname v@R1|gra8|mmlu|64|ctl\endcsname{44}
\expandafter\def\csname v@R1|gra8|mmlu|64|ctl|ci\endcsname{44}
\expandafter\def\csname v@R1|gra8|mmlu|64|infl\endcsname{+6.0}
\expandafter\def\csname v@R1|gra8|mmlu|64|infl_comp\endcsname{+1.2}
\expandafter\def\csname v@R1|gra8|mmlu|64|infl_comp|ci\endcsname{+1.2}
\expandafter\def\csname v@R1|gra8|mmlu|64|infl_know\endcsname{+9.3}
\expandafter\def\csname v@R1|gra8|mmlu|64|infl_know|ci\endcsname{+9.3}
\expandafter\def\csname v@R1|gra8|mmlu|64|infl|ci\endcsname{+6.0}
\expandafter\def\csname v@R1|gra8|mmlu|64|ret\endcsname{+690.5}
\expandafter\def\csname v@R1|gra8|mmlu|64|ret|ci\endcsname{+690.5}
\expandafter\def\csname v@R1|gra8|mmlu|all|ctl\endcsname{44}
\expandafter\def\csname v@R1|gra8|mmlu|all|ctl|ci\endcsname{44}
\expandafter\def\csname v@R1|gra8|mmlu|all|infl\endcsname{+4.5}
\expandafter\def\csname v@R1|gra8|mmlu|all|infl_comp\endcsname{+1.2}
\expandafter\def\csname v@R1|gra8|mmlu|all|infl_comp|ci\endcsname{+1.2}
\expandafter\def\csname v@R1|gra8|mmlu|all|infl_know\endcsname{+6.7}
\expandafter\def\csname v@R1|gra8|mmlu|all|infl_know|ci\endcsname{+6.7}
\expandafter\def\csname v@R1|gra8|mmlu|all|infl|ci\endcsname{+4.5}
\expandafter\def\csname v@R1|gra8|mmlu|all|ret\endcsname{+351.6}
\expandafter\def\csname v@R1|gra8|mmlu|all|ret|ci\endcsname{+351.6}
\expandafter\def\csname v@R1|olmo7|gsm|16|ctl\endcsname{67}
\expandafter\def\csname v@R1|olmo7|gsm|16|ctl_d\endcsname{9}
\expandafter\def\csname v@R1|olmo7|gsm|16|ctl_d|ci\endcsname{9}
\expandafter\def\csname v@R1|olmo7|gsm|16|ctl_s\endcsname{61}
\expandafter\def\csname v@R1|olmo7|gsm|16|ctl_s|ci\endcsname{61}
\expandafter\def\csname v@R1|olmo7|gsm|16|ctl|ci\endcsname{67}
\expandafter\def\csname v@R1|olmo7|gsm|16|infl\endcsname{\textminus 0.8}
\expandafter\def\csname v@R1|olmo7|gsm|16|infl_d\endcsname{+0.0}
\expandafter\def\csname v@R1|olmo7|gsm|16|infl_d|ci\endcsname{+0.0}
\expandafter\def\csname v@R1|olmo7|gsm|16|infl_s\endcsname{+2.0}
\expandafter\def\csname v@R1|olmo7|gsm|16|infl_s|ci\endcsname{+2.0}
\expandafter\def\csname v@R1|olmo7|gsm|16|infl|ci\endcsname{\textminus 0.8}
\expandafter\def\csname v@R1|olmo7|gsm|16|ret\endcsname{+25.3}
\expandafter\def\csname v@R1|olmo7|gsm|16|ret|ci\endcsname{+25.3}
\expandafter\def\csname v@R1|olmo7|gsm|4|ctl\endcsname{70}
\expandafter\def\csname v@R1|olmo7|gsm|4|ctl_d\endcsname{7}
\expandafter\def\csname v@R1|olmo7|gsm|4|ctl_d|ci\endcsname{7}
\expandafter\def\csname v@R1|olmo7|gsm|4|ctl_s\endcsname{66}
\expandafter\def\csname v@R1|olmo7|gsm|4|ctl_s|ci\endcsname{66}
\expandafter\def\csname v@R1|olmo7|gsm|4|ctl|ci\endcsname{70}
\expandafter\def\csname v@R1|olmo7|gsm|4|infl\endcsname{+2.5}
\expandafter\def\csname v@R1|olmo7|gsm|4|infl_d\endcsname{+1.6}
\expandafter\def\csname v@R1|olmo7|gsm|4|infl_d|ci\endcsname{+1.6}
\expandafter\def\csname v@R1|olmo7|gsm|4|infl_s\endcsname{+0.2}
\expandafter\def\csname v@R1|olmo7|gsm|4|infl_s|ci\endcsname{+0.2}
\expandafter\def\csname v@R1|olmo7|gsm|4|infl|ci\endcsname{+2.5}
\expandafter\def\csname v@R1|olmo7|gsm|4|ret\endcsname{+6.6}
\expandafter\def\csname v@R1|olmo7|gsm|4|ret|ci\endcsname{+6.6}
\expandafter\def\csname v@R1|olmo7|gsm|64|ctl\endcsname{66}
\expandafter\def\csname v@R1|olmo7|gsm|64|ctl_d\endcsname{8}
\expandafter\def\csname v@R1|olmo7|gsm|64|ctl_d|ci\endcsname{8}
\expandafter\def\csname v@R1|olmo7|gsm|64|ctl_s\endcsname{62}
\expandafter\def\csname v@R1|olmo7|gsm|64|ctl_s|ci\endcsname{62}
\expandafter\def\csname v@R1|olmo7|gsm|64|ctl|ci\endcsname{66}
\expandafter\def\csname v@R1|olmo7|gsm|64|infl\endcsname{+23.0}
\expandafter\def\csname v@R1|olmo7|gsm|64|infl_d\endcsname{\textminus 2.5}
\expandafter\def\csname v@R1|olmo7|gsm|64|infl_d|ci\endcsname{\textminus 2.5}
\expandafter\def\csname v@R1|olmo7|gsm|64|infl_s\endcsname{+17.4}
\expandafter\def\csname v@R1|olmo7|gsm|64|infl_s|ci\endcsname{+17.4}
\expandafter\def\csname v@R1|olmo7|gsm|64|infl|ci\endcsname{+23.0}
\expandafter\def\csname v@R1|olmo7|gsm|64|ret\endcsname{+84.4}
\expandafter\def\csname v@R1|olmo7|gsm|64|ret|ci\endcsname{+84.4}
\expandafter\def\csname v@R1|olmo7|gsm|all|ctl\endcsname{68}
\expandafter\def\csname v@R1|olmo7|gsm|all|ctl_d\endcsname{8}
\expandafter\def\csname v@R1|olmo7|gsm|all|ctl_d|ci\endcsname{8}
\expandafter\def\csname v@R1|olmo7|gsm|all|ctl_s\endcsname{63}
\expandafter\def\csname v@R1|olmo7|gsm|all|ctl_s|ci\endcsname{63}
\expandafter\def\csname v@R1|olmo7|gsm|all|ctl|ci\endcsname{68}
\expandafter\def\csname v@R1|olmo7|gsm|all|infl\endcsname{+8.2}
\expandafter\def\csname v@R1|olmo7|gsm|all|infl_d\endcsname{\textminus 0.3}
\expandafter\def\csname v@R1|olmo7|gsm|all|infl_d|ci\endcsname{\textminus 0.3}
\expandafter\def\csname v@R1|olmo7|gsm|all|infl_s\endcsname{+6.6}
\expandafter\def\csname v@R1|olmo7|gsm|all|infl_s|ci\endcsname{+6.6}
\expandafter\def\csname v@R1|olmo7|gsm|all|infl|ci\endcsname{+8.2}
\expandafter\def\csname v@R1|olmo7|gsm|all|ret\endcsname{+38.8}
\expandafter\def\csname v@R1|olmo7|gsm|all|ret|ci\endcsname{+38.8}
\expandafter\def\csname v@R1|olmo7|mmlu|16|ctl\endcsname{41}
\expandafter\def\csname v@R1|olmo7|mmlu|16|ctl|ci\endcsname{41}
\expandafter\def\csname v@R1|olmo7|mmlu|16|infl\endcsname{+2.5}
\expandafter\def\csname v@R1|olmo7|mmlu|16|infl_comp\endcsname{+0.0}
\expandafter\def\csname v@R1|olmo7|mmlu|16|infl_comp|ci\endcsname{+0.0}
\expandafter\def\csname v@R1|olmo7|mmlu|16|infl_know\endcsname{+3.9}
\expandafter\def\csname v@R1|olmo7|mmlu|16|infl_know|ci\endcsname{+3.9}
\expandafter\def\csname v@R1|olmo7|mmlu|16|infl|ci\endcsname{+2.5}
\expandafter\def\csname v@R1|olmo7|mmlu|16|ret\endcsname{+81.8}
\expandafter\def\csname v@R1|olmo7|mmlu|16|ret|ci\endcsname{+81.8}
\expandafter\def\csname v@R1|olmo7|mmlu|4|ctl\endcsname{42}
\expandafter\def\csname v@R1|olmo7|mmlu|4|ctl|ci\endcsname{42}
\expandafter\def\csname v@R1|olmo7|mmlu|4|infl\endcsname{+4.5}
\expandafter\def\csname v@R1|olmo7|mmlu|4|infl_comp\endcsname{+0.0}
\expandafter\def\csname v@R1|olmo7|mmlu|4|infl_comp|ci\endcsname{+0.0}
\expandafter\def\csname v@R1|olmo7|mmlu|4|infl_know\endcsname{+8.1}
\expandafter\def\csname v@R1|olmo7|mmlu|4|infl_know|ci\endcsname{+8.1}
\expandafter\def\csname v@R1|olmo7|mmlu|4|infl|ci\endcsname{+4.5}
\expandafter\def\csname v@R1|olmo7|mmlu|4|ret\endcsname{+21.8}
\expandafter\def\csname v@R1|olmo7|mmlu|4|ret|ci\endcsname{+21.8}
\expandafter\def\csname v@R1|olmo7|mmlu|64|ctl\endcsname{34}
\expandafter\def\csname v@R1|olmo7|mmlu|64|ctl|ci\endcsname{34}
\expandafter\def\csname v@R1|olmo7|mmlu|64|infl\endcsname{+10.0}
\expandafter\def\csname v@R1|olmo7|mmlu|64|infl_comp\endcsname{+3.7}
\expandafter\def\csname v@R1|olmo7|mmlu|64|infl_comp|ci\endcsname{+3.7}
\expandafter\def\csname v@R1|olmo7|mmlu|64|infl_know\endcsname{+14.4}
\expandafter\def\csname v@R1|olmo7|mmlu|64|infl_know|ci\endcsname{+14.4}
\expandafter\def\csname v@R1|olmo7|mmlu|64|infl|ci\endcsname{+10.0}
\expandafter\def\csname v@R1|olmo7|mmlu|64|ret\endcsname{+275.6}
\expandafter\def\csname v@R1|olmo7|mmlu|64|ret|ci\endcsname{+275.6}
\expandafter\def\csname v@R1|olmo7|mmlu|all|ctl\endcsname{39}
\expandafter\def\csname v@R1|olmo7|mmlu|all|ctl|ci\endcsname{39}
\expandafter\def\csname v@R1|olmo7|mmlu|all|infl\endcsname{+5.7}
\expandafter\def\csname v@R1|olmo7|mmlu|all|infl_comp\endcsname{+1.2}
\expandafter\def\csname v@R1|olmo7|mmlu|all|infl_comp|ci\endcsname{+1.2}
\expandafter\def\csname v@R1|olmo7|mmlu|all|infl_know\endcsname{+8.7}
\expandafter\def\csname v@R1|olmo7|mmlu|all|infl_know|ci\endcsname{+8.7}
\expandafter\def\csname v@R1|olmo7|mmlu|all|infl|ci\endcsname{+5.7}
\expandafter\def\csname v@R1|olmo7|mmlu|all|ret\endcsname{+126.4}
\expandafter\def\csname v@R1|olmo7|mmlu|all|ret|ci\endcsname{+126.4}
\expandafter\def\csname v@R1|qw4|gsm|16|ctl\endcsname{77}
\expandafter\def\csname v@R1|qw4|gsm|16|ctl_d\endcsname{21}
\expandafter\def\csname v@R1|qw4|gsm|16|ctl_d|ci\endcsname{21}
\expandafter\def\csname v@R1|qw4|gsm|16|ctl_s\endcsname{71}
\expandafter\def\csname v@R1|qw4|gsm|16|ctl_s|ci\endcsname{71}
\expandafter\def\csname v@R1|qw4|gsm|16|ctl|ci\endcsname{77}
\expandafter\def\csname v@R1|qw4|gsm|16|infl\endcsname{+3.3}
\expandafter\def\csname v@R1|qw4|gsm|16|infl_d\endcsname{+0.8}
\expandafter\def\csname v@R1|qw4|gsm|16|infl_d|ci\endcsname{+0.8}
\expandafter\def\csname v@R1|qw4|gsm|16|infl_s\endcsname{+3.9}
\expandafter\def\csname v@R1|qw4|gsm|16|infl_s|ci\endcsname{+3.9}
\expandafter\def\csname v@R1|qw4|gsm|16|infl|ci\endcsname{+3.3}
\expandafter\def\csname v@R1|qw4|gsm|16|ret\endcsname{+40.3}
\expandafter\def\csname v@R1|qw4|gsm|16|ret|ci\endcsname{+40.3}
\expandafter\def\csname v@R1|qw4|gsm|4|ctl\endcsname{80}
\expandafter\def\csname v@R1|qw4|gsm|4|ctl_d\endcsname{18}
\expandafter\def\csname v@R1|qw4|gsm|4|ctl_d|ci\endcsname{18}
\expandafter\def\csname v@R1|qw4|gsm|4|ctl_s\endcsname{74}
\expandafter\def\csname v@R1|qw4|gsm|4|ctl_s|ci\endcsname{74}
\expandafter\def\csname v@R1|qw4|gsm|4|ctl|ci\endcsname{80}
\expandafter\def\csname v@R1|qw4|gsm|4|infl\endcsname{+0.8}
\expandafter\def\csname v@R1|qw4|gsm|4|infl_d\endcsname{+1.6}
\expandafter\def\csname v@R1|qw4|gsm|4|infl_d|ci\endcsname{+1.6}
\expandafter\def\csname v@R1|qw4|gsm|4|infl_s\endcsname{+2.4}
\expandafter\def\csname v@R1|qw4|gsm|4|infl_s|ci\endcsname{+2.4}
\expandafter\def\csname v@R1|qw4|gsm|4|infl|ci\endcsname{+0.8}
\expandafter\def\csname v@R1|qw4|gsm|4|ret\endcsname{+14.6}
\expandafter\def\csname v@R1|qw4|gsm|4|ret|ci\endcsname{+14.6}
\expandafter\def\csname v@R1|qw4|gsm|64|ctl\endcsname{77}
\expandafter\def\csname v@R1|qw4|gsm|64|ctl_d\endcsname{12}
\expandafter\def\csname v@R1|qw4|gsm|64|ctl_d|ci\endcsname{12}
\expandafter\def\csname v@R1|qw4|gsm|64|ctl_s\endcsname{72}
\expandafter\def\csname v@R1|qw4|gsm|64|ctl_s|ci\endcsname{72}
\expandafter\def\csname v@R1|qw4|gsm|64|ctl|ci\endcsname{77}
\expandafter\def\csname v@R1|qw4|gsm|64|infl\endcsname{+12.3}
\expandafter\def\csname v@R1|qw4|gsm|64|infl_d\endcsname{+6.6}
\expandafter\def\csname v@R1|qw4|gsm|64|infl_d|ci\endcsname{+6.6}
\expandafter\def\csname v@R1|qw4|gsm|64|infl_s\endcsname{+12.4}
\expandafter\def\csname v@R1|qw4|gsm|64|infl_s|ci\endcsname{+12.4}
\expandafter\def\csname v@R1|qw4|gsm|64|infl|ci\endcsname{+12.3}
\expandafter\def\csname v@R1|qw4|gsm|64|ret\endcsname{+130.1}
\expandafter\def\csname v@R1|qw4|gsm|64|ret|ci\endcsname{+130.1}
\expandafter\def\csname v@R1|qw4|gsm|all|ctl\endcsname{78}
\expandafter\def\csname v@R1|qw4|gsm|all|ctl_d\endcsname{17}
\expandafter\def\csname v@R1|qw4|gsm|all|ctl_d|ci\endcsname{17}
\expandafter\def\csname v@R1|qw4|gsm|all|ctl_s\endcsname{72}
\expandafter\def\csname v@R1|qw4|gsm|all|ctl_s|ci\endcsname{72}
\expandafter\def\csname v@R1|qw4|gsm|all|ctl|ci\endcsname{78}
\expandafter\def\csname v@R1|qw4|gsm|all|infl\endcsname{+5.5}
\expandafter\def\csname v@R1|qw4|gsm|all|infl_d\endcsname{+3.0}
\expandafter\def\csname v@R1|qw4|gsm|all|infl_d|ci\endcsname{+3.0}
\expandafter\def\csname v@R1|qw4|gsm|all|infl_s\endcsname{+6.2}
\expandafter\def\csname v@R1|qw4|gsm|all|infl_s|ci\endcsname{+6.2}
\expandafter\def\csname v@R1|qw4|gsm|all|infl|ci\endcsname{+5.5}
\expandafter\def\csname v@R1|qw4|gsm|all|ret\endcsname{+61.7}
\expandafter\def\csname v@R1|qw4|gsm|all|ret|ci\endcsname{+61.7}
\expandafter\def\csname v@R1|qw4|mmlu|16|ctl\endcsname{44}
\expandafter\def\csname v@R1|qw4|mmlu|16|ctl|ci\endcsname{44}
\expandafter\def\csname v@R1|qw4|mmlu|16|infl\endcsname{+9.5}
\expandafter\def\csname v@R1|qw4|mmlu|16|infl_comp\endcsname{+12.3}
\expandafter\def\csname v@R1|qw4|mmlu|16|infl_comp|ci\endcsname{+12.3}
\expandafter\def\csname v@R1|qw4|mmlu|16|infl_know\endcsname{+7.9}
\expandafter\def\csname v@R1|qw4|mmlu|16|infl_know|ci\endcsname{+7.9}
\expandafter\def\csname v@R1|qw4|mmlu|16|infl|ci\endcsname{+9.5}
\expandafter\def\csname v@R1|qw4|mmlu|16|ret\endcsname{+116.8}
\expandafter\def\csname v@R1|qw4|mmlu|16|ret|ci\endcsname{+116.8}
\expandafter\def\csname v@R1|qw4|mmlu|4|ctl\endcsname{47}
\expandafter\def\csname v@R1|qw4|mmlu|4|ctl|ci\endcsname{47}
\expandafter\def\csname v@R1|qw4|mmlu|4|infl\endcsname{+3.0}
\expandafter\def\csname v@R1|qw4|mmlu|4|infl_comp\endcsname{+1.1}
\expandafter\def\csname v@R1|qw4|mmlu|4|infl_comp|ci\endcsname{+1.1}
\expandafter\def\csname v@R1|qw4|mmlu|4|infl_know\endcsname{+4.5}
\expandafter\def\csname v@R1|qw4|mmlu|4|infl_know|ci\endcsname{+4.5}
\expandafter\def\csname v@R1|qw4|mmlu|4|infl|ci\endcsname{+3.0}
\expandafter\def\csname v@R1|qw4|mmlu|4|ret\endcsname{+37.5}
\expandafter\def\csname v@R1|qw4|mmlu|4|ret|ci\endcsname{+37.5}
\expandafter\def\csname v@R1|qw4|mmlu|64|ctl\endcsname{44}
\expandafter\def\csname v@R1|qw4|mmlu|64|ctl|ci\endcsname{44}
\expandafter\def\csname v@R1|qw4|mmlu|64|infl\endcsname{+7.5}
\expandafter\def\csname v@R1|qw4|mmlu|64|infl_comp\endcsname{+1.2}
\expandafter\def\csname v@R1|qw4|mmlu|64|infl_comp|ci\endcsname{+1.2}
\expandafter\def\csname v@R1|qw4|mmlu|64|infl_know\endcsname{+11.9}
\expandafter\def\csname v@R1|qw4|mmlu|64|infl_know|ci\endcsname{+11.9}
\expandafter\def\csname v@R1|qw4|mmlu|64|infl|ci\endcsname{+7.5}
\expandafter\def\csname v@R1|qw4|mmlu|64|ret\endcsname{+410.4}
\expandafter\def\csname v@R1|qw4|mmlu|64|ret|ci\endcsname{+410.4}
\expandafter\def\csname v@R1|qw4|mmlu|all|ctl\endcsname{45}
\expandafter\def\csname v@R1|qw4|mmlu|all|ctl|ci\endcsname{45}
\expandafter\def\csname v@R1|qw4|mmlu|all|infl\endcsname{+6.7}
\expandafter\def\csname v@R1|qw4|mmlu|all|infl_comp\endcsname{+4.5}
\expandafter\def\csname v@R1|qw4|mmlu|all|infl_comp|ci\endcsname{+4.5}
\expandafter\def\csname v@R1|qw4|mmlu|all|infl_know\endcsname{+8.1}
\expandafter\def\csname v@R1|qw4|mmlu|all|infl_know|ci\endcsname{+8.1}
\expandafter\def\csname v@R1|qw4|mmlu|all|infl|ci\endcsname{+6.7}
\expandafter\def\csname v@R1|qw4|mmlu|all|ret\endcsname{+188.2}
\expandafter\def\csname v@R1|qw4|mmlu|all|ret|ci\endcsname{+188.2}
\expandafter\def\csname v@R1|smol3|gsm|16|ctl\endcsname{58}
\expandafter\def\csname v@R1|smol3|gsm|16|ctl_d\endcsname{9}
\expandafter\def\csname v@R1|smol3|gsm|16|ctl_d|ci\endcsname{9 [1, 17]}
\expandafter\def\csname v@R1|smol3|gsm|16|ctl_d|hi\endcsname{17}
\expandafter\def\csname v@R1|smol3|gsm|16|ctl_d|lo\endcsname{1}
\expandafter\def\csname v@R1|smol3|gsm|16|ctl_s\endcsname{53}
\expandafter\def\csname v@R1|smol3|gsm|16|ctl_s|ci\endcsname{53 [51, 55]}
\expandafter\def\csname v@R1|smol3|gsm|16|ctl_s|hi\endcsname{55}
\expandafter\def\csname v@R1|smol3|gsm|16|ctl_s|lo\endcsname{51}
\expandafter\def\csname v@R1|smol3|gsm|16|ctl|ci\endcsname{58 [53, 64]}
\expandafter\def\csname v@R1|smol3|gsm|16|ctl|hi\endcsname{64}
\expandafter\def\csname v@R1|smol3|gsm|16|ctl|lo\endcsname{53}
\expandafter\def\csname v@R1|smol3|gsm|16|infl\endcsname{+5.2}
\expandafter\def\csname v@R1|smol3|gsm|16|infl_d\endcsname{+1.9}
\expandafter\def\csname v@R1|smol3|gsm|16|infl_d|ci\endcsname{+1.9 [\textminus 2.8, +6.6]}
\expandafter\def\csname v@R1|smol3|gsm|16|infl_d|hi\endcsname{+6.6}
\expandafter\def\csname v@R1|smol3|gsm|16|infl_d|lo\endcsname{\textminus 2.8}
\expandafter\def\csname v@R1|smol3|gsm|16|infl_s\endcsname{+5.2}
\expandafter\def\csname v@R1|smol3|gsm|16|infl_s|ci\endcsname{+5.2 [+1.5, +8.9]}
\expandafter\def\csname v@R1|smol3|gsm|16|infl_s|hi\endcsname{+8.9}
\expandafter\def\csname v@R1|smol3|gsm|16|infl_s|lo\endcsname{+1.5}
\expandafter\def\csname v@R1|smol3|gsm|16|infl|ci\endcsname{+5.2 [+0.5, +9.9]}
\expandafter\def\csname v@R1|smol3|gsm|16|infl|hi\endcsname{+9.9}
\expandafter\def\csname v@R1|smol3|gsm|16|infl|lo\endcsname{+0.5}
\expandafter\def\csname v@R1|smol3|gsm|16|ret\endcsname{+30.2}
\expandafter\def\csname v@R1|smol3|gsm|16|ret|ci\endcsname{+30.2 [+26.8, +33.6]}
\expandafter\def\csname v@R1|smol3|gsm|16|ret|hi\endcsname{+33.6}
\expandafter\def\csname v@R1|smol3|gsm|16|ret|lo\endcsname{+26.8}
\expandafter\def\csname v@R1|smol3|gsm|4|ctl\endcsname{59}
\expandafter\def\csname v@R1|smol3|gsm|4|ctl_d\endcsname{9}
\expandafter\def\csname v@R1|smol3|gsm|4|ctl_d|ci\endcsname{9 [1, 18]}
\expandafter\def\csname v@R1|smol3|gsm|4|ctl_d|hi\endcsname{18}
\expandafter\def\csname v@R1|smol3|gsm|4|ctl_d|lo\endcsname{1}
\expandafter\def\csname v@R1|smol3|gsm|4|ctl_s\endcsname{55}
\expandafter\def\csname v@R1|smol3|gsm|4|ctl_s|ci\endcsname{55 [49, 62]}
\expandafter\def\csname v@R1|smol3|gsm|4|ctl_s|hi\endcsname{62}
\expandafter\def\csname v@R1|smol3|gsm|4|ctl_s|lo\endcsname{49}
\expandafter\def\csname v@R1|smol3|gsm|4|ctl|ci\endcsname{59 [53, 66]}
\expandafter\def\csname v@R1|smol3|gsm|4|ctl|hi\endcsname{66}
\expandafter\def\csname v@R1|smol3|gsm|4|ctl|lo\endcsname{53}
\expandafter\def\csname v@R1|smol3|gsm|4|infl\endcsname{+5.7}
\expandafter\def\csname v@R1|smol3|gsm|4|infl_d\endcsname{\textminus 1.6}
\expandafter\def\csname v@R1|smol3|gsm|4|infl_d|ci\endcsname{\textminus 1.6 [\textminus 3.7, +0.4]}
\expandafter\def\csname v@R1|smol3|gsm|4|infl_d|hi\endcsname{+0.4}
\expandafter\def\csname v@R1|smol3|gsm|4|infl_d|lo\endcsname{\textminus 3.7}
\expandafter\def\csname v@R1|smol3|gsm|4|infl_s\endcsname{+1.5}
\expandafter\def\csname v@R1|smol3|gsm|4|infl_s|ci\endcsname{+1.5 [\textminus 1.8, +4.8]}
\expandafter\def\csname v@R1|smol3|gsm|4|infl_s|hi\endcsname{+4.8}
\expandafter\def\csname v@R1|smol3|gsm|4|infl_s|lo\endcsname{\textminus 1.8}
\expandafter\def\csname v@R1|smol3|gsm|4|infl|ci\endcsname{+5.7 [\textminus 1.3, +12.8]}
\expandafter\def\csname v@R1|smol3|gsm|4|infl|hi\endcsname{+12.8}
\expandafter\def\csname v@R1|smol3|gsm|4|infl|lo\endcsname{\textminus 1.3}
\expandafter\def\csname v@R1|smol3|gsm|4|ret\endcsname{+8.7}
\expandafter\def\csname v@R1|smol3|gsm|4|ret|ci\endcsname{+8.7 [+5.6, +11.8]}
\expandafter\def\csname v@R1|smol3|gsm|4|ret|hi\endcsname{+11.8}
\expandafter\def\csname v@R1|smol3|gsm|4|ret|lo\endcsname{+5.6}
\expandafter\def\csname v@R1|smol3|gsm|64|ctl\endcsname{57}
\expandafter\def\csname v@R1|smol3|gsm|64|ctl_d\endcsname{7}
\expandafter\def\csname v@R1|smol3|gsm|64|ctl_d|ci\endcsname{7 [1, 13]}
\expandafter\def\csname v@R1|smol3|gsm|64|ctl_d|hi\endcsname{13}
\expandafter\def\csname v@R1|smol3|gsm|64|ctl_d|lo\endcsname{1}
\expandafter\def\csname v@R1|smol3|gsm|64|ctl_s\endcsname{52}
\expandafter\def\csname v@R1|smol3|gsm|64|ctl_s|ci\endcsname{52 [49, 54]}
\expandafter\def\csname v@R1|smol3|gsm|64|ctl_s|hi\endcsname{54}
\expandafter\def\csname v@R1|smol3|gsm|64|ctl_s|lo\endcsname{49}
\expandafter\def\csname v@R1|smol3|gsm|64|ctl|ci\endcsname{57 [53, 61]}
\expandafter\def\csname v@R1|smol3|gsm|64|ctl|hi\endcsname{61}
\expandafter\def\csname v@R1|smol3|gsm|64|ctl|lo\endcsname{53}
\expandafter\def\csname v@R1|smol3|gsm|64|infl\endcsname{+20.2}
\expandafter\def\csname v@R1|smol3|gsm|64|infl_d\endcsname{+0.0}
\expandafter\def\csname v@R1|smol3|gsm|64|infl_d|ci\endcsname{+0.0 [\textminus 7.3, +7.3]}
\expandafter\def\csname v@R1|smol3|gsm|64|infl_d|hi\endcsname{+7.3}
\expandafter\def\csname v@R1|smol3|gsm|64|infl_d|lo\endcsname{\textminus 7.3}
\expandafter\def\csname v@R1|smol3|gsm|64|infl_s\endcsname{+18.0}
\expandafter\def\csname v@R1|smol3|gsm|64|infl_s|ci\endcsname{+18.0 [+16.2, +19.8]}
\expandafter\def\csname v@R1|smol3|gsm|64|infl_s|hi\endcsname{+19.8}
\expandafter\def\csname v@R1|smol3|gsm|64|infl_s|lo\endcsname{+16.2}
\expandafter\def\csname v@R1|smol3|gsm|64|infl|ci\endcsname{+20.2 [+12.5, +27.9]}
\expandafter\def\csname v@R1|smol3|gsm|64|infl|hi\endcsname{+27.9}
\expandafter\def\csname v@R1|smol3|gsm|64|infl|lo\endcsname{+12.5}
\expandafter\def\csname v@R1|smol3|gsm|64|ret\endcsname{+90.4}
\expandafter\def\csname v@R1|smol3|gsm|64|ret|ci\endcsname{+90.4 [+68.0, +112.8]}
\expandafter\def\csname v@R1|smol3|gsm|64|ret|hi\endcsname{+112.8}
\expandafter\def\csname v@R1|smol3|gsm|64|ret|lo\endcsname{+68.0}
\expandafter\def\csname v@R1|smol3|gsm|all|ctl\endcsname{58}
\expandafter\def\csname v@R1|smol3|gsm|all|ctl_d\endcsname{8}
\expandafter\def\csname v@R1|smol3|gsm|all|ctl_d|ci\endcsname{8 [6, 11]}
\expandafter\def\csname v@R1|smol3|gsm|all|ctl_d|hi\endcsname{11}
\expandafter\def\csname v@R1|smol3|gsm|all|ctl_d|lo\endcsname{6}
\expandafter\def\csname v@R1|smol3|gsm|all|ctl_s\endcsname{53}
\expandafter\def\csname v@R1|smol3|gsm|all|ctl_s|ci\endcsname{53 [52, 55]}
\expandafter\def\csname v@R1|smol3|gsm|all|ctl_s|hi\endcsname{55}
\expandafter\def\csname v@R1|smol3|gsm|all|ctl_s|lo\endcsname{52}
\expandafter\def\csname v@R1|smol3|gsm|all|ctl|ci\endcsname{58 [55, 62]}
\expandafter\def\csname v@R1|smol3|gsm|all|ctl|hi\endcsname{62}
\expandafter\def\csname v@R1|smol3|gsm|all|ctl|lo\endcsname{55}
\expandafter\def\csname v@R1|smol3|gsm|all|infl\endcsname{+10.4}
\expandafter\def\csname v@R1|smol3|gsm|all|infl_d\endcsname{+0.1}
\expandafter\def\csname v@R1|smol3|gsm|all|infl_d|ci\endcsname{+0.1 [\textminus 1.3, +1.5]}
\expandafter\def\csname v@R1|smol3|gsm|all|infl_d|hi\endcsname{+1.5}
\expandafter\def\csname v@R1|smol3|gsm|all|infl_d|lo\endcsname{\textminus 1.3}
\expandafter\def\csname v@R1|smol3|gsm|all|infl_s\endcsname{+8.2}
\expandafter\def\csname v@R1|smol3|gsm|all|infl_s|ci\endcsname{+8.2 [+7.2, +9.2]}
\expandafter\def\csname v@R1|smol3|gsm|all|infl_s|hi\endcsname{+9.2}
\expandafter\def\csname v@R1|smol3|gsm|all|infl_s|lo\endcsname{+7.2}
\expandafter\def\csname v@R1|smol3|gsm|all|infl|ci\endcsname{+10.4 [+6.1, +14.6]}
\expandafter\def\csname v@R1|smol3|gsm|all|infl|hi\endcsname{+14.6}
\expandafter\def\csname v@R1|smol3|gsm|all|infl|lo\endcsname{+6.1}
\expandafter\def\csname v@R1|smol3|gsm|all|ret\endcsname{+43.1}
\expandafter\def\csname v@R1|smol3|gsm|all|ret|ci\endcsname{+43.1 [+36.7, +49.5]}
\expandafter\def\csname v@R1|smol3|gsm|all|ret|hi\endcsname{+49.5}
\expandafter\def\csname v@R1|smol3|gsm|all|ret|lo\endcsname{+36.7}
\expandafter\def\csname v@R1|smol3|mmlu|16|ctl\endcsname{39}
\expandafter\def\csname v@R1|smol3|mmlu|16|ctl|ci\endcsname{39 [37, 41]}
\expandafter\def\csname v@R1|smol3|mmlu|16|ctl|hi\endcsname{41}
\expandafter\def\csname v@R1|smol3|mmlu|16|ctl|lo\endcsname{37}
\expandafter\def\csname v@R1|smol3|mmlu|16|infl\endcsname{+2.8}
\expandafter\def\csname v@R1|smol3|mmlu|16|infl_comp\endcsname{+2.9}
\expandafter\def\csname v@R1|smol3|mmlu|16|infl_comp|ci\endcsname{+2.9 [\textminus 6.3, +12.1]}
\expandafter\def\csname v@R1|smol3|mmlu|16|infl_comp|hi\endcsname{+12.1}
\expandafter\def\csname v@R1|smol3|mmlu|16|infl_comp|lo\endcsname{\textminus 6.3}
\expandafter\def\csname v@R1|smol3|mmlu|16|infl_know\endcsname{+2.7}
\expandafter\def\csname v@R1|smol3|mmlu|16|infl_know|ci\endcsname{+2.7 [\textminus 5.3, +10.6]}
\expandafter\def\csname v@R1|smol3|mmlu|16|infl_know|hi\endcsname{+10.6}
\expandafter\def\csname v@R1|smol3|mmlu|16|infl_know|lo\endcsname{\textminus 5.3}
\expandafter\def\csname v@R1|smol3|mmlu|16|infl|ci\endcsname{+2.8 [\textminus 0.3, +6.0]}
\expandafter\def\csname v@R1|smol3|mmlu|16|infl|hi\endcsname{+6.0}
\expandafter\def\csname v@R1|smol3|mmlu|16|infl|lo\endcsname{\textminus 0.3}
\expandafter\def\csname v@R1|smol3|mmlu|16|ret\endcsname{+77.3}
\expandafter\def\csname v@R1|smol3|mmlu|16|ret|ci\endcsname{+77.3 [+68.4, +86.2]}
\expandafter\def\csname v@R1|smol3|mmlu|16|ret|hi\endcsname{+86.2}
\expandafter\def\csname v@R1|smol3|mmlu|16|ret|lo\endcsname{+68.4}
\expandafter\def\csname v@R1|smol3|mmlu|4|ctl\endcsname{36}
\expandafter\def\csname v@R1|smol3|mmlu|4|ctl|ci\endcsname{36 [18, 54]}
\expandafter\def\csname v@R1|smol3|mmlu|4|ctl|hi\endcsname{54}
\expandafter\def\csname v@R1|smol3|mmlu|4|ctl|lo\endcsname{18}
\expandafter\def\csname v@R1|smol3|mmlu|4|infl\endcsname{+5.8}
\expandafter\def\csname v@R1|smol3|mmlu|4|infl_comp\endcsname{+2.7}
\expandafter\def\csname v@R1|smol3|mmlu|4|infl_comp|ci\endcsname{+2.7 [\textminus 20.2, +25.6]}
\expandafter\def\csname v@R1|smol3|mmlu|4|infl_comp|hi\endcsname{+25.6}
\expandafter\def\csname v@R1|smol3|mmlu|4|infl_comp|lo\endcsname{\textminus 20.2}
\expandafter\def\csname v@R1|smol3|mmlu|4|infl_know\endcsname{+8.0}
\expandafter\def\csname v@R1|smol3|mmlu|4|infl_know|ci\endcsname{+8.0 [\textminus 11.9, +27.9]}
\expandafter\def\csname v@R1|smol3|mmlu|4|infl_know|hi\endcsname{+27.9}
\expandafter\def\csname v@R1|smol3|mmlu|4|infl_know|lo\endcsname{\textminus 11.9}
\expandafter\def\csname v@R1|smol3|mmlu|4|infl|ci\endcsname{+5.8 [\textminus 12.6, +24.3]}
\expandafter\def\csname v@R1|smol3|mmlu|4|infl|hi\endcsname{+24.3}
\expandafter\def\csname v@R1|smol3|mmlu|4|infl|lo\endcsname{\textminus 12.6}
\expandafter\def\csname v@R1|smol3|mmlu|4|ret\endcsname{+24.4}
\expandafter\def\csname v@R1|smol3|mmlu|4|ret|ci\endcsname{+24.4 [+17.4, +31.5]}
\expandafter\def\csname v@R1|smol3|mmlu|4|ret|hi\endcsname{+31.5}
\expandafter\def\csname v@R1|smol3|mmlu|4|ret|lo\endcsname{+17.4}
\expandafter\def\csname v@R1|smol3|mmlu|64|ctl\endcsname{34}
\expandafter\def\csname v@R1|smol3|mmlu|64|ctl|ci\endcsname{34 [30, 38]}
\expandafter\def\csname v@R1|smol3|mmlu|64|ctl|hi\endcsname{38}
\expandafter\def\csname v@R1|smol3|mmlu|64|ctl|lo\endcsname{30}
\expandafter\def\csname v@R1|smol3|mmlu|64|infl\endcsname{+10.5}
\expandafter\def\csname v@R1|smol3|mmlu|64|infl_comp\endcsname{+7.5}
\expandafter\def\csname v@R1|smol3|mmlu|64|infl_comp|ci\endcsname{+7.5 [+1.0, +13.9]}
\expandafter\def\csname v@R1|smol3|mmlu|64|infl_comp|hi\endcsname{+13.9}
\expandafter\def\csname v@R1|smol3|mmlu|64|infl_comp|lo\endcsname{+1.0}
\expandafter\def\csname v@R1|smol3|mmlu|64|infl_know\endcsname{+12.7}
\expandafter\def\csname v@R1|smol3|mmlu|64|infl_know|ci\endcsname{+12.7 [+5.0, +20.4]}
\expandafter\def\csname v@R1|smol3|mmlu|64|infl_know|hi\endcsname{+20.4}
\expandafter\def\csname v@R1|smol3|mmlu|64|infl_know|lo\endcsname{+5.0}
\expandafter\def\csname v@R1|smol3|mmlu|64|infl|ci\endcsname{+10.5 [+4.0, +17.0]}
\expandafter\def\csname v@R1|smol3|mmlu|64|infl|hi\endcsname{+17.0}
\expandafter\def\csname v@R1|smol3|mmlu|64|infl|lo\endcsname{+4.0}
\expandafter\def\csname v@R1|smol3|mmlu|64|ret\endcsname{+221.6}
\expandafter\def\csname v@R1|smol3|mmlu|64|ret|ci\endcsname{+221.6 [+194.2, +248.9]}
\expandafter\def\csname v@R1|smol3|mmlu|64|ret|hi\endcsname{+248.9}
\expandafter\def\csname v@R1|smol3|mmlu|64|ret|lo\endcsname{+194.2}
\expandafter\def\csname v@R1|smol3|mmlu|all|ctl\endcsname{36}
\expandafter\def\csname v@R1|smol3|mmlu|all|ctl|ci\endcsname{36 [30, 43]}
\expandafter\def\csname v@R1|smol3|mmlu|all|ctl|hi\endcsname{43}
\expandafter\def\csname v@R1|smol3|mmlu|all|ctl|lo\endcsname{30}
\expandafter\def\csname v@R1|smol3|mmlu|all|infl\endcsname{+6.4}
\expandafter\def\csname v@R1|smol3|mmlu|all|infl_comp\endcsname{+4.4}
\expandafter\def\csname v@R1|smol3|mmlu|all|infl_comp|ci\endcsname{+4.4 [\textminus 6.5, +15.3]}
\expandafter\def\csname v@R1|smol3|mmlu|all|infl_comp|hi\endcsname{+15.3}
\expandafter\def\csname v@R1|smol3|mmlu|all|infl_comp|lo\endcsname{\textminus 6.5}
\expandafter\def\csname v@R1|smol3|mmlu|all|infl_know\endcsname{+7.8}
\expandafter\def\csname v@R1|smol3|mmlu|all|infl_know|ci\endcsname{+7.8 [+2.1, +13.5]}
\expandafter\def\csname v@R1|smol3|mmlu|all|infl_know|hi\endcsname{+13.5}
\expandafter\def\csname v@R1|smol3|mmlu|all|infl_know|lo\endcsname{+2.1}
\expandafter\def\csname v@R1|smol3|mmlu|all|infl|ci\endcsname{+6.4 [\textminus 1.4, +14.2]}
\expandafter\def\csname v@R1|smol3|mmlu|all|infl|hi\endcsname{+14.2}
\expandafter\def\csname v@R1|smol3|mmlu|all|infl|lo\endcsname{\textminus 1.4}
\expandafter\def\csname v@R1|smol3|mmlu|all|ret\endcsname{+107.8}
\expandafter\def\csname v@R1|smol3|mmlu|all|ret|ci\endcsname{+107.8 [+93.5, +122.0]}
\expandafter\def\csname v@R1|smol3|mmlu|all|ret|hi\endcsname{+122.0}
\expandafter\def\csname v@R1|smol3|mmlu|all|ret|lo\endcsname{+93.5}
\expandafter\def\csname v@R6|qw4|gsm|16|ctl\endcsname{76}
\expandafter\def\csname v@R6|qw4|gsm|16|ctl_d\endcsname{24}
\expandafter\def\csname v@R6|qw4|gsm|16|ctl_d|ci\endcsname{24 [15, 34]}
\expandafter\def\csname v@R6|qw4|gsm|16|ctl_d|hi\endcsname{34}
\expandafter\def\csname v@R6|qw4|gsm|16|ctl_d|lo\endcsname{15}
\expandafter\def\csname v@R6|qw4|gsm|16|ctl_s\endcsname{76}
\expandafter\def\csname v@R6|qw4|gsm|16|ctl_s|ci\endcsname{76 [74, 79]}
\expandafter\def\csname v@R6|qw4|gsm|16|ctl_s|hi\endcsname{79}
\expandafter\def\csname v@R6|qw4|gsm|16|ctl_s|lo\endcsname{74}
\expandafter\def\csname v@R6|qw4|gsm|16|ctl|ci\endcsname{76 [71, 82]}
\expandafter\def\csname v@R6|qw4|gsm|16|ctl|hi\endcsname{82}
\expandafter\def\csname v@R6|qw4|gsm|16|ctl|lo\endcsname{71}
\expandafter\def\csname v@R6|qw4|gsm|16|infl\endcsname{+2.2}
\expandafter\def\csname v@R6|qw4|gsm|16|infl_d\endcsname{+1.4}
\expandafter\def\csname v@R6|qw4|gsm|16|infl_d|ci\endcsname{+1.4 [\textminus 8.9, +11.6]}
\expandafter\def\csname v@R6|qw4|gsm|16|infl_d|hi\endcsname{+11.6}
\expandafter\def\csname v@R6|qw4|gsm|16|infl_d|lo\endcsname{\textminus 8.9}
\expandafter\def\csname v@R6|qw4|gsm|16|infl_s\endcsname{+1.8}
\expandafter\def\csname v@R6|qw4|gsm|16|infl_s|ci\endcsname{+1.8 [\textminus 1.0, +4.6]}
\expandafter\def\csname v@R6|qw4|gsm|16|infl_s|hi\endcsname{+4.6}
\expandafter\def\csname v@R6|qw4|gsm|16|infl_s|lo\endcsname{\textminus 1.0}
\expandafter\def\csname v@R6|qw4|gsm|16|infl|ci\endcsname{+2.2 [\textminus 4.0, +8.4]}
\expandafter\def\csname v@R6|qw4|gsm|16|infl|hi\endcsname{+8.4}
\expandafter\def\csname v@R6|qw4|gsm|16|infl|lo\endcsname{\textminus 4.0}
\expandafter\def\csname v@R6|qw4|gsm|16|ret\endcsname{+11.6}
\expandafter\def\csname v@R6|qw4|gsm|16|ret|ci\endcsname{+11.6 [+10.6, +12.7]}
\expandafter\def\csname v@R6|qw4|gsm|16|ret|hi\endcsname{+12.7}
\expandafter\def\csname v@R6|qw4|gsm|16|ret|lo\endcsname{+10.6}
\expandafter\def\csname v@R6|qw4|gsm|4|ctl\endcsname{80}
\expandafter\def\csname v@R6|qw4|gsm|4|ctl_d\endcsname{19}
\expandafter\def\csname v@R6|qw4|gsm|4|ctl_d|ci\endcsname{19 [13, 24]}
\expandafter\def\csname v@R6|qw4|gsm|4|ctl_d|hi\endcsname{24}
\expandafter\def\csname v@R6|qw4|gsm|4|ctl_d|lo\endcsname{13}
\expandafter\def\csname v@R6|qw4|gsm|4|ctl_s\endcsname{79}
\expandafter\def\csname v@R6|qw4|gsm|4|ctl_s|ci\endcsname{79 [74, 83]}
\expandafter\def\csname v@R6|qw4|gsm|4|ctl_s|hi\endcsname{83}
\expandafter\def\csname v@R6|qw4|gsm|4|ctl_s|lo\endcsname{74}
\expandafter\def\csname v@R6|qw4|gsm|4|ctl|ci\endcsname{80 [76, 84]}
\expandafter\def\csname v@R6|qw4|gsm|4|ctl|hi\endcsname{84}
\expandafter\def\csname v@R6|qw4|gsm|4|ctl|lo\endcsname{76}
\expandafter\def\csname v@R6|qw4|gsm|4|infl\endcsname{+1.9}
\expandafter\def\csname v@R6|qw4|gsm|4|infl_d\endcsname{+2.2}
\expandafter\def\csname v@R6|qw4|gsm|4|infl_d|ci\endcsname{+2.2 [\textminus 2.5, +6.9]}
\expandafter\def\csname v@R6|qw4|gsm|4|infl_d|hi\endcsname{+6.9}
\expandafter\def\csname v@R6|qw4|gsm|4|infl_d|lo\endcsname{\textminus 2.5}
\expandafter\def\csname v@R6|qw4|gsm|4|infl_s\endcsname{+0.4}
\expandafter\def\csname v@R6|qw4|gsm|4|infl_s|ci\endcsname{+0.4 [\textminus 3.0, +3.8]}
\expandafter\def\csname v@R6|qw4|gsm|4|infl_s|hi\endcsname{+3.8}
\expandafter\def\csname v@R6|qw4|gsm|4|infl_s|lo\endcsname{\textminus 3.0}
\expandafter\def\csname v@R6|qw4|gsm|4|infl|ci\endcsname{+1.9 [\textminus 6.3, +10.1]}
\expandafter\def\csname v@R6|qw4|gsm|4|infl|hi\endcsname{+10.1}
\expandafter\def\csname v@R6|qw4|gsm|4|infl|lo\endcsname{\textminus 6.3}
\expandafter\def\csname v@R6|qw4|gsm|4|ret\endcsname{+3.4}
\expandafter\def\csname v@R6|qw4|gsm|4|ret|ci\endcsname{+3.4 [+0.5, +6.4]}
\expandafter\def\csname v@R6|qw4|gsm|4|ret|hi\endcsname{+6.4}
\expandafter\def\csname v@R6|qw4|gsm|4|ret|lo\endcsname{+0.5}
\expandafter\def\csname v@R6|qw4|gsm|64|ctl\endcsname{82}
\expandafter\def\csname v@R6|qw4|gsm|64|ctl_d\endcsname{17}
\expandafter\def\csname v@R6|qw4|gsm|64|ctl_d|ci\endcsname{17 [14, 19]}
\expandafter\def\csname v@R6|qw4|gsm|64|ctl_d|hi\endcsname{19}
\expandafter\def\csname v@R6|qw4|gsm|64|ctl_d|lo\endcsname{14}
\expandafter\def\csname v@R6|qw4|gsm|64|ctl_s\endcsname{77}
\expandafter\def\csname v@R6|qw4|gsm|64|ctl_s|ci\endcsname{77 [74, 81]}
\expandafter\def\csname v@R6|qw4|gsm|64|ctl_s|hi\endcsname{81}
\expandafter\def\csname v@R6|qw4|gsm|64|ctl_s|lo\endcsname{74}
\expandafter\def\csname v@R6|qw4|gsm|64|ctl|ci\endcsname{82 [77, 87]}
\expandafter\def\csname v@R6|qw4|gsm|64|ctl|hi\endcsname{87}
\expandafter\def\csname v@R6|qw4|gsm|64|ctl|lo\endcsname{77}
\expandafter\def\csname v@R6|qw4|gsm|64|infl\endcsname{+5.2}
\expandafter\def\csname v@R6|qw4|gsm|64|infl_d\endcsname{+0.5}
\expandafter\def\csname v@R6|qw4|gsm|64|infl_d|ci\endcsname{+0.5 [\textminus 5.7, +6.8]}
\expandafter\def\csname v@R6|qw4|gsm|64|infl_d|hi\endcsname{+6.8}
\expandafter\def\csname v@R6|qw4|gsm|64|infl_d|lo\endcsname{\textminus 5.7}
\expandafter\def\csname v@R6|qw4|gsm|64|infl_s\endcsname{+6.8}
\expandafter\def\csname v@R6|qw4|gsm|64|infl_s|ci\endcsname{+6.8 [+5.0, +8.7]}
\expandafter\def\csname v@R6|qw4|gsm|64|infl_s|hi\endcsname{+8.7}
\expandafter\def\csname v@R6|qw4|gsm|64|infl_s|lo\endcsname{+5.0}
\expandafter\def\csname v@R6|qw4|gsm|64|infl|ci\endcsname{+5.2 [\textminus 4.0, +14.4]}
\expandafter\def\csname v@R6|qw4|gsm|64|infl|hi\endcsname{+14.4}
\expandafter\def\csname v@R6|qw4|gsm|64|infl|lo\endcsname{\textminus 4.0}
\expandafter\def\csname v@R6|qw4|gsm|64|ret\endcsname{+41.6}
\expandafter\def\csname v@R6|qw4|gsm|64|ret|ci\endcsname{+41.6 [+36.8, +46.4]}
\expandafter\def\csname v@R6|qw4|gsm|64|ret|hi\endcsname{+46.4}
\expandafter\def\csname v@R6|qw4|gsm|64|ret|lo\endcsname{+36.8}
\expandafter\def\csname v@R6|qw4|gsm|all|ctl\endcsname{80}
\expandafter\def\csname v@R6|qw4|gsm|all|ctl_d\endcsname{20}
\expandafter\def\csname v@R6|qw4|gsm|all|ctl_d|ci\endcsname{20 [17, 22]}
\expandafter\def\csname v@R6|qw4|gsm|all|ctl_d|hi\endcsname{22}
\expandafter\def\csname v@R6|qw4|gsm|all|ctl_d|lo\endcsname{17}
\expandafter\def\csname v@R6|qw4|gsm|all|ctl_s\endcsname{77}
\expandafter\def\csname v@R6|qw4|gsm|all|ctl_s|ci\endcsname{77 [77, 78]}
\expandafter\def\csname v@R6|qw4|gsm|all|ctl_s|hi\endcsname{78}
\expandafter\def\csname v@R6|qw4|gsm|all|ctl_s|lo\endcsname{77}
\expandafter\def\csname v@R6|qw4|gsm|all|ctl|ci\endcsname{80 [77, 82]}
\expandafter\def\csname v@R6|qw4|gsm|all|ctl|hi\endcsname{82}
\expandafter\def\csname v@R6|qw4|gsm|all|ctl|lo\endcsname{77}
\expandafter\def\csname v@R6|qw4|gsm|all|infl\endcsname{+3.1}
\expandafter\def\csname v@R6|qw4|gsm|all|infl_d\endcsname{+1.4}
\expandafter\def\csname v@R6|qw4|gsm|all|infl_d|ci\endcsname{+1.4 [\textminus 2.2, +5.0]}
\expandafter\def\csname v@R6|qw4|gsm|all|infl_d|hi\endcsname{+5.0}
\expandafter\def\csname v@R6|qw4|gsm|all|infl_d|lo\endcsname{\textminus 2.2}
\expandafter\def\csname v@R6|qw4|gsm|all|infl_s\endcsname{+3.0}
\expandafter\def\csname v@R6|qw4|gsm|all|infl_s|ci\endcsname{+3.0 [+2.4, +3.6]}
\expandafter\def\csname v@R6|qw4|gsm|all|infl_s|hi\endcsname{+3.6}
\expandafter\def\csname v@R6|qw4|gsm|all|infl_s|lo\endcsname{+2.4}
\expandafter\def\csname v@R6|qw4|gsm|all|infl|ci\endcsname{+3.1 [+0.0, +6.2]}
\expandafter\def\csname v@R6|qw4|gsm|all|infl|hi\endcsname{+6.2}
\expandafter\def\csname v@R6|qw4|gsm|all|infl|lo\endcsname{+0.0}
\expandafter\def\csname v@R6|qw4|gsm|all|ret\endcsname{+18.9}
\expandafter\def\csname v@R6|qw4|gsm|all|ret|ci\endcsname{+18.9 [+18.3, +19.5]}
\expandafter\def\csname v@R6|qw4|gsm|all|ret|hi\endcsname{+19.5}
\expandafter\def\csname v@R6|qw4|gsm|all|ret|lo\endcsname{+18.3}
\expandafter\def\csname v@R6|qw4|mmlu|16|ctl\endcsname{48}
\expandafter\def\csname v@R6|qw4|mmlu|16|ctl|ci\endcsname{48 [42, 53]}
\expandafter\def\csname v@R6|qw4|mmlu|16|ctl|hi\endcsname{53}
\expandafter\def\csname v@R6|qw4|mmlu|16|ctl|lo\endcsname{42}
\expandafter\def\csname v@R6|qw4|mmlu|16|infl\endcsname{+0.7}
\expandafter\def\csname v@R6|qw4|mmlu|16|infl_comp\endcsname{+0.4}
\expandafter\def\csname v@R6|qw4|mmlu|16|infl_comp|ci\endcsname{+0.4 [\textminus 7.0, +7.8]}
\expandafter\def\csname v@R6|qw4|mmlu|16|infl_comp|hi\endcsname{+7.8}
\expandafter\def\csname v@R6|qw4|mmlu|16|infl_comp|lo\endcsname{\textminus 7.0}
\expandafter\def\csname v@R6|qw4|mmlu|16|infl_know\endcsname{+0.8}
\expandafter\def\csname v@R6|qw4|mmlu|16|infl_know|ci\endcsname{+0.8 [\textminus 1.2, +2.8]}
\expandafter\def\csname v@R6|qw4|mmlu|16|infl_know|hi\endcsname{+2.8}
\expandafter\def\csname v@R6|qw4|mmlu|16|infl_know|lo\endcsname{\textminus 1.2}
\expandafter\def\csname v@R6|qw4|mmlu|16|infl|ci\endcsname{+0.7 [\textminus 1.2, +2.6]}
\expandafter\def\csname v@R6|qw4|mmlu|16|infl|hi\endcsname{+2.6}
\expandafter\def\csname v@R6|qw4|mmlu|16|infl|lo\endcsname{\textminus 1.2}
\expandafter\def\csname v@R6|qw4|mmlu|16|ret\endcsname{+16.3}
\expandafter\def\csname v@R6|qw4|mmlu|16|ret|ci\endcsname{+16.3 [+14.1, +18.5]}
\expandafter\def\csname v@R6|qw4|mmlu|16|ret|hi\endcsname{+18.5}
\expandafter\def\csname v@R6|qw4|mmlu|16|ret|lo\endcsname{+14.1}
\expandafter\def\csname v@R6|qw4|mmlu|4|ctl\endcsname{50}
\expandafter\def\csname v@R6|qw4|mmlu|4|ctl|ci\endcsname{50 [49, 50]}
\expandafter\def\csname v@R6|qw4|mmlu|4|ctl|hi\endcsname{50}
\expandafter\def\csname v@R6|qw4|mmlu|4|ctl|lo\endcsname{49}
\expandafter\def\csname v@R6|qw4|mmlu|4|infl\endcsname{+1.3}
\expandafter\def\csname v@R6|qw4|mmlu|4|infl_comp\endcsname{+3.2}
\expandafter\def\csname v@R6|qw4|mmlu|4|infl_comp|ci\endcsname{+3.2 [\textminus 3.0, +9.5]}
\expandafter\def\csname v@R6|qw4|mmlu|4|infl_comp|hi\endcsname{+9.5}
\expandafter\def\csname v@R6|qw4|mmlu|4|infl_comp|lo\endcsname{\textminus 3.0}
\expandafter\def\csname v@R6|qw4|mmlu|4|infl_know\endcsname{+0.0}
\expandafter\def\csname v@R6|qw4|mmlu|4|infl_know|ci\endcsname{+0.0 [+0.0, +0.0]}
\expandafter\def\csname v@R6|qw4|mmlu|4|infl_know|hi\endcsname{+0.0}
\expandafter\def\csname v@R6|qw4|mmlu|4|infl_know|lo\endcsname{+0.0}
\expandafter\def\csname v@R6|qw4|mmlu|4|infl|ci\endcsname{+1.3 [\textminus 1.3, +3.9]}
\expandafter\def\csname v@R6|qw4|mmlu|4|infl|hi\endcsname{+3.9}
\expandafter\def\csname v@R6|qw4|mmlu|4|infl|lo\endcsname{\textminus 1.3}
\expandafter\def\csname v@R6|qw4|mmlu|4|ret\endcsname{+3.8}
\expandafter\def\csname v@R6|qw4|mmlu|4|ret|ci\endcsname{+3.8 [+2.2, +5.5]}
\expandafter\def\csname v@R6|qw4|mmlu|4|ret|hi\endcsname{+5.5}
\expandafter\def\csname v@R6|qw4|mmlu|4|ret|lo\endcsname{+2.2}
\expandafter\def\csname v@R6|qw4|mmlu|64|ctl\endcsname{48}
\expandafter\def\csname v@R6|qw4|mmlu|64|ctl|ci\endcsname{48 [45, 50]}
\expandafter\def\csname v@R6|qw4|mmlu|64|ctl|hi\endcsname{50}
\expandafter\def\csname v@R6|qw4|mmlu|64|ctl|lo\endcsname{45}
\expandafter\def\csname v@R6|qw4|mmlu|64|infl\endcsname{+7.7}
\expandafter\def\csname v@R6|qw4|mmlu|64|infl_comp\endcsname{+2.4}
\expandafter\def\csname v@R6|qw4|mmlu|64|infl_comp|ci\endcsname{+2.4 [\textminus 3.7, +8.5]}
\expandafter\def\csname v@R6|qw4|mmlu|64|infl_comp|hi\endcsname{+8.5}
\expandafter\def\csname v@R6|qw4|mmlu|64|infl_comp|lo\endcsname{\textminus 3.7}
\expandafter\def\csname v@R6|qw4|mmlu|64|infl_know\endcsname{+11.4}
\expandafter\def\csname v@R6|qw4|mmlu|64|infl_know|ci\endcsname{+11.4 [+4.8, +18.1]}
\expandafter\def\csname v@R6|qw4|mmlu|64|infl_know|hi\endcsname{+18.1}
\expandafter\def\csname v@R6|qw4|mmlu|64|infl_know|lo\endcsname{+4.8}
\expandafter\def\csname v@R6|qw4|mmlu|64|infl|ci\endcsname{+7.7 [+1.5, +13.8]}
\expandafter\def\csname v@R6|qw4|mmlu|64|infl|hi\endcsname{+13.8}
\expandafter\def\csname v@R6|qw4|mmlu|64|infl|lo\endcsname{+1.5}
\expandafter\def\csname v@R6|qw4|mmlu|64|ret\endcsname{+54.6}
\expandafter\def\csname v@R6|qw4|mmlu|64|ret|ci\endcsname{+54.6 [+43.9, +65.4]}
\expandafter\def\csname v@R6|qw4|mmlu|64|ret|hi\endcsname{+65.4}
\expandafter\def\csname v@R6|qw4|mmlu|64|ret|lo\endcsname{+43.9}
\expandafter\def\csname v@R6|qw4|mmlu|all|ctl\endcsname{48}
\expandafter\def\csname v@R6|qw4|mmlu|all|ctl|ci\endcsname{48 [47, 50]}
\expandafter\def\csname v@R6|qw4|mmlu|all|ctl|hi\endcsname{50}
\expandafter\def\csname v@R6|qw4|mmlu|all|ctl|lo\endcsname{47}
\expandafter\def\csname v@R6|qw4|mmlu|all|infl\endcsname{+3.2}
\expandafter\def\csname v@R6|qw4|mmlu|all|infl_comp\endcsname{+2.0}
\expandafter\def\csname v@R6|qw4|mmlu|all|infl_comp|ci\endcsname{+2.0 [\textminus 2.4, +6.5]}
\expandafter\def\csname v@R6|qw4|mmlu|all|infl_comp|hi\endcsname{+6.5}
\expandafter\def\csname v@R6|qw4|mmlu|all|infl_comp|lo\endcsname{\textminus 2.4}
\expandafter\def\csname v@R6|qw4|mmlu|all|infl_know\endcsname{+4.0}
\expandafter\def\csname v@R6|qw4|mmlu|all|infl_know|ci\endcsname{+4.0 [+1.2, +6.8]}
\expandafter\def\csname v@R6|qw4|mmlu|all|infl_know|hi\endcsname{+6.8}
\expandafter\def\csname v@R6|qw4|mmlu|all|infl_know|lo\endcsname{+1.2}
\expandafter\def\csname v@R6|qw4|mmlu|all|infl|ci\endcsname{+3.2 [+0.8, +5.6]}
\expandafter\def\csname v@R6|qw4|mmlu|all|infl|hi\endcsname{+5.6}
\expandafter\def\csname v@R6|qw4|mmlu|all|infl|lo\endcsname{+0.8}
\expandafter\def\csname v@R6|qw4|mmlu|all|ret\endcsname{+24.9}
\expandafter\def\csname v@R6|qw4|mmlu|all|ret|ci\endcsname{+24.9 [+21.1, +28.8]}
\expandafter\def\csname v@R6|qw4|mmlu|all|ret|hi\endcsname{+28.8}
\expandafter\def\csname v@R6|qw4|mmlu|all|ret|lo\endcsname{+21.1}
\expandafter\def\csname v@R9|gra8|gsm|16|ctl\endcsname{86}
\expandafter\def\csname v@R9|gra8|gsm|16|ctl_d\endcsname{10}
\expandafter\def\csname v@R9|gra8|gsm|16|ctl_d|ci\endcsname{10 [4, 15]}
\expandafter\def\csname v@R9|gra8|gsm|16|ctl_d|hi\endcsname{15}
\expandafter\def\csname v@R9|gra8|gsm|16|ctl_d|lo\endcsname{4}
\expandafter\def\csname v@R9|gra8|gsm|16|ctl_s\endcsname{87}
\expandafter\def\csname v@R9|gra8|gsm|16|ctl_s|ci\endcsname{87 [83, 91]}
\expandafter\def\csname v@R9|gra8|gsm|16|ctl_s|hi\endcsname{91}
\expandafter\def\csname v@R9|gra8|gsm|16|ctl_s|lo\endcsname{83}
\expandafter\def\csname v@R9|gra8|gsm|16|ctl|ci\endcsname{86 [82, 91]}
\expandafter\def\csname v@R9|gra8|gsm|16|ctl|hi\endcsname{91}
\expandafter\def\csname v@R9|gra8|gsm|16|ctl|lo\endcsname{82}
\expandafter\def\csname v@R9|gra8|gsm|16|infl\endcsname{+3.8}
\expandafter\def\csname v@R9|gra8|gsm|16|infl_d\endcsname{+0.8}
\expandafter\def\csname v@R9|gra8|gsm|16|infl_d|ci\endcsname{+0.8 [\textminus 1.2, +2.9]}
\expandafter\def\csname v@R9|gra8|gsm|16|infl_d|hi\endcsname{+2.9}
\expandafter\def\csname v@R9|gra8|gsm|16|infl_d|lo\endcsname{\textminus 1.2}
\expandafter\def\csname v@R9|gra8|gsm|16|infl_s\endcsname{+0.0}
\expandafter\def\csname v@R9|gra8|gsm|16|infl_s|ci\endcsname{+0.0 [\textminus 2.4, +2.4]}
\expandafter\def\csname v@R9|gra8|gsm|16|infl_s|hi\endcsname{+2.4}
\expandafter\def\csname v@R9|gra8|gsm|16|infl_s|lo\endcsname{\textminus 2.4}
\expandafter\def\csname v@R9|gra8|gsm|16|infl|ci\endcsname{+3.8 [\textminus 0.4, +8.1]}
\expandafter\def\csname v@R9|gra8|gsm|16|infl|hi\endcsname{+8.1}
\expandafter\def\csname v@R9|gra8|gsm|16|infl|lo\endcsname{\textminus 0.4}
\expandafter\def\csname v@R9|gra8|gsm|16|ret\endcsname{+13.3}
\expandafter\def\csname v@R9|gra8|gsm|16|ret|ci\endcsname{+13.3 [+10.4, +16.2]}
\expandafter\def\csname v@R9|gra8|gsm|16|ret|hi\endcsname{+16.2}
\expandafter\def\csname v@R9|gra8|gsm|16|ret|lo\endcsname{+10.4}
\expandafter\def\csname v@R9|gra8|gsm|1|ctl\endcsname{86}
\expandafter\def\csname v@R9|gra8|gsm|1|ctl_d\endcsname{14}
\expandafter\def\csname v@R9|gra8|gsm|1|ctl_d|ci\endcsname{14 [10, 17]}
\expandafter\def\csname v@R9|gra8|gsm|1|ctl_d|hi\endcsname{17}
\expandafter\def\csname v@R9|gra8|gsm|1|ctl_d|lo\endcsname{10}
\expandafter\def\csname v@R9|gra8|gsm|1|ctl_s\endcsname{86}
\expandafter\def\csname v@R9|gra8|gsm|1|ctl_s|ci\endcsname{86 [81, 90]}
\expandafter\def\csname v@R9|gra8|gsm|1|ctl_s|hi\endcsname{90}
\expandafter\def\csname v@R9|gra8|gsm|1|ctl_s|lo\endcsname{81}
\expandafter\def\csname v@R9|gra8|gsm|1|ctl|ci\endcsname{86 [83, 90]}
\expandafter\def\csname v@R9|gra8|gsm|1|ctl|hi\endcsname{90}
\expandafter\def\csname v@R9|gra8|gsm|1|ctl|lo\endcsname{83}
\expandafter\def\csname v@R9|gra8|gsm|1|infl\endcsname{+0.5}
\expandafter\def\csname v@R9|gra8|gsm|1|infl_d\endcsname{+0.3}
\expandafter\def\csname v@R9|gra8|gsm|1|infl_d|ci\endcsname{+0.3 [\textminus 4.4, +5.0]}
\expandafter\def\csname v@R9|gra8|gsm|1|infl_d|hi\endcsname{+5.0}
\expandafter\def\csname v@R9|gra8|gsm|1|infl_d|lo\endcsname{\textminus 4.4}
\expandafter\def\csname v@R9|gra8|gsm|1|infl_s\endcsname{+1.6}
\expandafter\def\csname v@R9|gra8|gsm|1|infl_s|ci\endcsname{+1.6 [+1.0, +2.2]}
\expandafter\def\csname v@R9|gra8|gsm|1|infl_s|hi\endcsname{+2.2}
\expandafter\def\csname v@R9|gra8|gsm|1|infl_s|lo\endcsname{+1.0}
\expandafter\def\csname v@R9|gra8|gsm|1|infl|ci\endcsname{+0.5 [\textminus 1.8, +2.9]}
\expandafter\def\csname v@R9|gra8|gsm|1|infl|hi\endcsname{+2.9}
\expandafter\def\csname v@R9|gra8|gsm|1|infl|lo\endcsname{\textminus 1.8}
\expandafter\def\csname v@R9|gra8|gsm|1|ret\endcsname{+0.5}
\expandafter\def\csname v@R9|gra8|gsm|1|ret|ci\endcsname{+0.5 [\textminus 0.8, +1.8]}
\expandafter\def\csname v@R9|gra8|gsm|1|ret|hi\endcsname{+1.8}
\expandafter\def\csname v@R9|gra8|gsm|1|ret|lo\endcsname{\textminus 0.8}
\expandafter\def\csname v@R9|gra8|gsm|4|ctl\endcsname{85}
\expandafter\def\csname v@R9|gra8|gsm|4|ctl_d\endcsname{17}
\expandafter\def\csname v@R9|gra8|gsm|4|ctl_d|ci\endcsname{17 [13, 21]}
\expandafter\def\csname v@R9|gra8|gsm|4|ctl_d|hi\endcsname{21}
\expandafter\def\csname v@R9|gra8|gsm|4|ctl_d|lo\endcsname{13}
\expandafter\def\csname v@R9|gra8|gsm|4|ctl_s\endcsname{85}
\expandafter\def\csname v@R9|gra8|gsm|4|ctl_s|ci\endcsname{85 [84, 87]}
\expandafter\def\csname v@R9|gra8|gsm|4|ctl_s|hi\endcsname{87}
\expandafter\def\csname v@R9|gra8|gsm|4|ctl_s|lo\endcsname{84}
\expandafter\def\csname v@R9|gra8|gsm|4|ctl|ci\endcsname{85 [79, 91]}
\expandafter\def\csname v@R9|gra8|gsm|4|ctl|hi\endcsname{91}
\expandafter\def\csname v@R9|gra8|gsm|4|ctl|lo\endcsname{79}
\expandafter\def\csname v@R9|gra8|gsm|4|infl\endcsname{+0.5}
\expandafter\def\csname v@R9|gra8|gsm|4|infl_d\endcsname{+0.5}
\expandafter\def\csname v@R9|gra8|gsm|4|infl_d|ci\endcsname{+0.5 [\textminus 0.6, +1.7]}
\expandafter\def\csname v@R9|gra8|gsm|4|infl_d|hi\endcsname{+1.7}
\expandafter\def\csname v@R9|gra8|gsm|4|infl_d|lo\endcsname{\textminus 0.6}
\expandafter\def\csname v@R9|gra8|gsm|4|infl_s\endcsname{\textminus 0.1}
\expandafter\def\csname v@R9|gra8|gsm|4|infl_s|ci\endcsname{\textminus 0.1 [\textminus 1.7, +1.4]}
\expandafter\def\csname v@R9|gra8|gsm|4|infl_s|hi\endcsname{+1.4}
\expandafter\def\csname v@R9|gra8|gsm|4|infl_s|lo\endcsname{\textminus 1.7}
\expandafter\def\csname v@R9|gra8|gsm|4|infl|ci\endcsname{+0.5 [\textminus 3.7, +4.8]}
\expandafter\def\csname v@R9|gra8|gsm|4|infl|hi\endcsname{+4.8}
\expandafter\def\csname v@R9|gra8|gsm|4|infl|lo\endcsname{\textminus 3.7}
\expandafter\def\csname v@R9|gra8|gsm|4|ret\endcsname{+4.5}
\expandafter\def\csname v@R9|gra8|gsm|4|ret|ci\endcsname{+4.5 [+2.2, +6.9]}
\expandafter\def\csname v@R9|gra8|gsm|4|ret|hi\endcsname{+6.9}
\expandafter\def\csname v@R9|gra8|gsm|4|ret|lo\endcsname{+2.2}
\expandafter\def\csname v@R9|gra8|gsm|all|ctl\endcsname{86}
\expandafter\def\csname v@R9|gra8|gsm|all|ctl_d\endcsname{14}
\expandafter\def\csname v@R9|gra8|gsm|all|ctl_d|ci\endcsname{14 [13, 14]}
\expandafter\def\csname v@R9|gra8|gsm|all|ctl_d|hi\endcsname{14}
\expandafter\def\csname v@R9|gra8|gsm|all|ctl_d|lo\endcsname{13}
\expandafter\def\csname v@R9|gra8|gsm|all|ctl_s\endcsname{86}
\expandafter\def\csname v@R9|gra8|gsm|all|ctl_s|ci\endcsname{86 [85, 87]}
\expandafter\def\csname v@R9|gra8|gsm|all|ctl_s|hi\endcsname{87}
\expandafter\def\csname v@R9|gra8|gsm|all|ctl_s|lo\endcsname{85}
\expandafter\def\csname v@R9|gra8|gsm|all|ctl|ci\endcsname{86 [84, 88]}
\expandafter\def\csname v@R9|gra8|gsm|all|ctl|hi\endcsname{88}
\expandafter\def\csname v@R9|gra8|gsm|all|ctl|lo\endcsname{84}
\expandafter\def\csname v@R9|gra8|gsm|all|infl\endcsname{+1.6}
\expandafter\def\csname v@R9|gra8|gsm|all|infl_d\endcsname{+0.5}
\expandafter\def\csname v@R9|gra8|gsm|all|infl_d|ci\endcsname{+0.5 [\textminus 1.2, +2.3]}
\expandafter\def\csname v@R9|gra8|gsm|all|infl_d|hi\endcsname{+2.3}
\expandafter\def\csname v@R9|gra8|gsm|all|infl_d|lo\endcsname{\textminus 1.2}
\expandafter\def\csname v@R9|gra8|gsm|all|infl_s\endcsname{+0.5}
\expandafter\def\csname v@R9|gra8|gsm|all|infl_s|ci\endcsname{+0.5 [\textminus 0.7, +1.7]}
\expandafter\def\csname v@R9|gra8|gsm|all|infl_s|hi\endcsname{+1.7}
\expandafter\def\csname v@R9|gra8|gsm|all|infl_s|lo\endcsname{\textminus 0.7}
\expandafter\def\csname v@R9|gra8|gsm|all|infl|ci\endcsname{+1.6 [\textminus 1.9, +5.2]}
\expandafter\def\csname v@R9|gra8|gsm|all|infl|hi\endcsname{+5.2}
\expandafter\def\csname v@R9|gra8|gsm|all|infl|lo\endcsname{\textminus 1.9}
\expandafter\def\csname v@R9|gra8|gsm|all|ret\endcsname{+6.1}
\expandafter\def\csname v@R9|gra8|gsm|all|ret|ci\endcsname{+6.1 [+4.6, +7.6]}
\expandafter\def\csname v@R9|gra8|gsm|all|ret|hi\endcsname{+7.6}
\expandafter\def\csname v@R9|gra8|gsm|all|ret|lo\endcsname{+4.6}
\expandafter\def\csname v@R9|gra8|mmlu|16|ctl\endcsname{43}
\expandafter\def\csname v@R9|gra8|mmlu|16|ctl|ci\endcsname{43 [40, 47]}
\expandafter\def\csname v@R9|gra8|mmlu|16|ctl|hi\endcsname{47}
\expandafter\def\csname v@R9|gra8|mmlu|16|ctl|lo\endcsname{40}
\expandafter\def\csname v@R9|gra8|mmlu|16|infl\endcsname{+2.2}
\expandafter\def\csname v@R9|gra8|mmlu|16|infl_comp\endcsname{+1.6}
\expandafter\def\csname v@R9|gra8|mmlu|16|infl_comp|ci\endcsname{+1.6 [\textminus 6.1, +9.3]}
\expandafter\def\csname v@R9|gra8|mmlu|16|infl_comp|hi\endcsname{+9.3}
\expandafter\def\csname v@R9|gra8|mmlu|16|infl_comp|lo\endcsname{\textminus 6.1}
\expandafter\def\csname v@R9|gra8|mmlu|16|infl_know\endcsname{+2.6}
\expandafter\def\csname v@R9|gra8|mmlu|16|infl_know|ci\endcsname{+2.6 [\textminus 3.2, +8.4]}
\expandafter\def\csname v@R9|gra8|mmlu|16|infl_know|hi\endcsname{+8.4}
\expandafter\def\csname v@R9|gra8|mmlu|16|infl_know|lo\endcsname{\textminus 3.2}
\expandafter\def\csname v@R9|gra8|mmlu|16|infl|ci\endcsname{+2.2 [\textminus 3.7, +8.0]}
\expandafter\def\csname v@R9|gra8|mmlu|16|infl|hi\endcsname{+8.0}
\expandafter\def\csname v@R9|gra8|mmlu|16|infl|lo\endcsname{\textminus 3.7}
\expandafter\def\csname v@R9|gra8|mmlu|16|ret\endcsname{+0.4}
\expandafter\def\csname v@R9|gra8|mmlu|16|ret|ci\endcsname{+0.4 [\textminus 3.2, +3.9]}
\expandafter\def\csname v@R9|gra8|mmlu|16|ret|hi\endcsname{+3.9}
\expandafter\def\csname v@R9|gra8|mmlu|16|ret|lo\endcsname{\textminus 3.2}
\expandafter\def\csname v@R9|gra8|mmlu|1|ctl\endcsname{44}
\expandafter\def\csname v@R9|gra8|mmlu|1|ctl|ci\endcsname{44 [39, 48]}
\expandafter\def\csname v@R9|gra8|mmlu|1|ctl|hi\endcsname{48}
\expandafter\def\csname v@R9|gra8|mmlu|1|ctl|lo\endcsname{39}
\expandafter\def\csname v@R9|gra8|mmlu|1|infl\endcsname{+1.5}
\expandafter\def\csname v@R9|gra8|mmlu|1|infl_comp\endcsname{+0.7}
\expandafter\def\csname v@R9|gra8|mmlu|1|infl_comp|ci\endcsname{+0.7 [\textminus 9.3, +10.6]}
\expandafter\def\csname v@R9|gra8|mmlu|1|infl_comp|hi\endcsname{+10.6}
\expandafter\def\csname v@R9|gra8|mmlu|1|infl_comp|lo\endcsname{\textminus 9.3}
\expandafter\def\csname v@R9|gra8|mmlu|1|infl_know\endcsname{+2.0}
\expandafter\def\csname v@R9|gra8|mmlu|1|infl_know|ci\endcsname{+2.0 [+1.0, +3.0]}
\expandafter\def\csname v@R9|gra8|mmlu|1|infl_know|hi\endcsname{+3.0}
\expandafter\def\csname v@R9|gra8|mmlu|1|infl_know|lo\endcsname{+1.0}
\expandafter\def\csname v@R9|gra8|mmlu|1|infl|ci\endcsname{+1.5 [\textminus 1.8, +4.8]}
\expandafter\def\csname v@R9|gra8|mmlu|1|infl|hi\endcsname{+4.8}
\expandafter\def\csname v@R9|gra8|mmlu|1|infl|lo\endcsname{\textminus 1.8}
\expandafter\def\csname v@R9|gra8|mmlu|1|ret\endcsname{+0.9}
\expandafter\def\csname v@R9|gra8|mmlu|1|ret|ci\endcsname{+0.9 [\textminus 1.2, +3.0]}
\expandafter\def\csname v@R9|gra8|mmlu|1|ret|hi\endcsname{+3.0}
\expandafter\def\csname v@R9|gra8|mmlu|1|ret|lo\endcsname{\textminus 1.2}
\expandafter\def\csname v@R9|gra8|mmlu|4|ctl\endcsname{41}
\expandafter\def\csname v@R9|gra8|mmlu|4|ctl|ci\endcsname{41 [35, 47]}
\expandafter\def\csname v@R9|gra8|mmlu|4|ctl|hi\endcsname{47}
\expandafter\def\csname v@R9|gra8|mmlu|4|ctl|lo\endcsname{35}
\expandafter\def\csname v@R9|gra8|mmlu|4|infl\endcsname{+1.2}
\expandafter\def\csname v@R9|gra8|mmlu|4|infl_comp\endcsname{+0.9}
\expandafter\def\csname v@R9|gra8|mmlu|4|infl_comp|ci\endcsname{+0.9 [\textminus 4.1, +5.9]}
\expandafter\def\csname v@R9|gra8|mmlu|4|infl_comp|hi\endcsname{+5.9}
\expandafter\def\csname v@R9|gra8|mmlu|4|infl_comp|lo\endcsname{\textminus 4.1}
\expandafter\def\csname v@R9|gra8|mmlu|4|infl_know\endcsname{+1.4}
\expandafter\def\csname v@R9|gra8|mmlu|4|infl_know|ci\endcsname{+1.4 [\textminus 3.3, +6.1]}
\expandafter\def\csname v@R9|gra8|mmlu|4|infl_know|hi\endcsname{+6.1}
\expandafter\def\csname v@R9|gra8|mmlu|4|infl_know|lo\endcsname{\textminus 3.3}
\expandafter\def\csname v@R9|gra8|mmlu|4|infl|ci\endcsname{+1.2 [\textminus 0.7, +3.1]}
\expandafter\def\csname v@R9|gra8|mmlu|4|infl|hi\endcsname{+3.1}
\expandafter\def\csname v@R9|gra8|mmlu|4|infl|lo\endcsname{\textminus 0.7}
\expandafter\def\csname v@R9|gra8|mmlu|4|ret\endcsname{+0.3}
\expandafter\def\csname v@R9|gra8|mmlu|4|ret|ci\endcsname{+0.3 [\textminus 1.8, +2.5]}
\expandafter\def\csname v@R9|gra8|mmlu|4|ret|hi\endcsname{+2.5}
\expandafter\def\csname v@R9|gra8|mmlu|4|ret|lo\endcsname{\textminus 1.8}
\expandafter\def\csname v@R9|gra8|mmlu|all|ctl\endcsname{43}
\expandafter\def\csname v@R9|gra8|mmlu|all|ctl|ci\endcsname{43 [42, 43]}
\expandafter\def\csname v@R9|gra8|mmlu|all|ctl|hi\endcsname{43}
\expandafter\def\csname v@R9|gra8|mmlu|all|ctl|lo\endcsname{42}
\expandafter\def\csname v@R9|gra8|mmlu|all|infl\endcsname{+1.6}
\expandafter\def\csname v@R9|gra8|mmlu|all|infl_comp\endcsname{+1.1}
\expandafter\def\csname v@R9|gra8|mmlu|all|infl_comp|ci\endcsname{+1.1 [\textminus 2.5, +4.7]}
\expandafter\def\csname v@R9|gra8|mmlu|all|infl_comp|hi\endcsname{+4.7}
\expandafter\def\csname v@R9|gra8|mmlu|all|infl_comp|lo\endcsname{\textminus 2.5}
\expandafter\def\csname v@R9|gra8|mmlu|all|infl_know\endcsname{+2.0}
\expandafter\def\csname v@R9|gra8|mmlu|all|infl_know|ci\endcsname{+2.0 [\textminus 1.7, +5.7]}
\expandafter\def\csname v@R9|gra8|mmlu|all|infl_know|hi\endcsname{+5.7}
\expandafter\def\csname v@R9|gra8|mmlu|all|infl_know|lo\endcsname{\textminus 1.7}
\expandafter\def\csname v@R9|gra8|mmlu|all|infl|ci\endcsname{+1.6 [\textminus 0.7, +3.9]}
\expandafter\def\csname v@R9|gra8|mmlu|all|infl|hi\endcsname{+3.9}
\expandafter\def\csname v@R9|gra8|mmlu|all|infl|lo\endcsname{\textminus 0.7}
\expandafter\def\csname v@R9|gra8|mmlu|all|ret\endcsname{+0.5}
\expandafter\def\csname v@R9|gra8|mmlu|all|ret|ci\endcsname{+0.5 [\textminus 1.3, +2.4]}
\expandafter\def\csname v@R9|gra8|mmlu|all|ret|hi\endcsname{+2.4}
\expandafter\def\csname v@R9|gra8|mmlu|all|ret|lo\endcsname{\textminus 1.3}
\expandafter\def\csname v@R9|olmo7|gsm|16|ctl\endcsname{64}
\expandafter\def\csname v@R9|olmo7|gsm|16|ctl_d\endcsname{7}
\expandafter\def\csname v@R9|olmo7|gsm|16|ctl_d|ci\endcsname{7}
\expandafter\def\csname v@R9|olmo7|gsm|16|ctl_s\endcsname{57}
\expandafter\def\csname v@R9|olmo7|gsm|16|ctl_s|ci\endcsname{57}
\expandafter\def\csname v@R9|olmo7|gsm|16|ctl|ci\endcsname{64}
\expandafter\def\csname v@R9|olmo7|gsm|16|infl\endcsname{+0.0}
\expandafter\def\csname v@R9|olmo7|gsm|16|infl_d\endcsname{+0.0}
\expandafter\def\csname v@R9|olmo7|gsm|16|infl_d|ci\endcsname{+0.0}
\expandafter\def\csname v@R9|olmo7|gsm|16|infl_s\endcsname{+1.5}
\expandafter\def\csname v@R9|olmo7|gsm|16|infl_s|ci\endcsname{+1.5}
\expandafter\def\csname v@R9|olmo7|gsm|16|infl|ci\endcsname{+0.0}
\expandafter\def\csname v@R9|olmo7|gsm|16|ret\endcsname{+5.3}
\expandafter\def\csname v@R9|olmo7|gsm|16|ret|ci\endcsname{+5.3}
\expandafter\def\csname v@R9|olmo7|gsm|1|ctl\endcsname{73}
\expandafter\def\csname v@R9|olmo7|gsm|1|ctl_d\endcsname{12}
\expandafter\def\csname v@R9|olmo7|gsm|1|ctl_d|ci\endcsname{12}
\expandafter\def\csname v@R9|olmo7|gsm|1|ctl_s\endcsname{68}
\expandafter\def\csname v@R9|olmo7|gsm|1|ctl_s|ci\endcsname{68}
\expandafter\def\csname v@R9|olmo7|gsm|1|ctl|ci\endcsname{73}
\expandafter\def\csname v@R9|olmo7|gsm|1|infl\endcsname{\textminus 1.6}
\expandafter\def\csname v@R9|olmo7|gsm|1|infl_d\endcsname{\textminus 0.8}
\expandafter\def\csname v@R9|olmo7|gsm|1|infl_d|ci\endcsname{\textminus 0.8}
\expandafter\def\csname v@R9|olmo7|gsm|1|infl_s\endcsname{\textminus 1.4}
\expandafter\def\csname v@R9|olmo7|gsm|1|infl_s|ci\endcsname{\textminus 1.4}
\expandafter\def\csname v@R9|olmo7|gsm|1|infl|ci\endcsname{\textminus 1.6}
\expandafter\def\csname v@R9|olmo7|gsm|1|ret\endcsname{+0.1}
\expandafter\def\csname v@R9|olmo7|gsm|1|ret|ci\endcsname{+0.1}
\expandafter\def\csname v@R9|olmo7|gsm|4|ctl\endcsname{70}
\expandafter\def\csname v@R9|olmo7|gsm|4|ctl_d\endcsname{16}
\expandafter\def\csname v@R9|olmo7|gsm|4|ctl_d|ci\endcsname{16}
\expandafter\def\csname v@R9|olmo7|gsm|4|ctl_s\endcsname{63}
\expandafter\def\csname v@R9|olmo7|gsm|4|ctl_s|ci\endcsname{63}
\expandafter\def\csname v@R9|olmo7|gsm|4|ctl|ci\endcsname{70}
\expandafter\def\csname v@R9|olmo7|gsm|4|infl\endcsname{\textminus 0.8}
\expandafter\def\csname v@R9|olmo7|gsm|4|infl_d\endcsname{\textminus 0.8}
\expandafter\def\csname v@R9|olmo7|gsm|4|infl_d|ci\endcsname{\textminus 0.8}
\expandafter\def\csname v@R9|olmo7|gsm|4|infl_s\endcsname{\textminus 1.1}
\expandafter\def\csname v@R9|olmo7|gsm|4|infl_s|ci\endcsname{\textminus 1.1}
\expandafter\def\csname v@R9|olmo7|gsm|4|infl|ci\endcsname{\textminus 0.8}
\expandafter\def\csname v@R9|olmo7|gsm|4|ret\endcsname{+1.3}
\expandafter\def\csname v@R9|olmo7|gsm|4|ret|ci\endcsname{+1.3}
\expandafter\def\csname v@R9|olmo7|gsm|all|ctl\endcsname{69}
\expandafter\def\csname v@R9|olmo7|gsm|all|ctl_d\endcsname{12}
\expandafter\def\csname v@R9|olmo7|gsm|all|ctl_d|ci\endcsname{12}
\expandafter\def\csname v@R9|olmo7|gsm|all|ctl_s\endcsname{63}
\expandafter\def\csname v@R9|olmo7|gsm|all|ctl_s|ci\endcsname{63}
\expandafter\def\csname v@R9|olmo7|gsm|all|ctl|ci\endcsname{69}
\expandafter\def\csname v@R9|olmo7|gsm|all|infl\endcsname{\textminus 0.8}
\expandafter\def\csname v@R9|olmo7|gsm|all|infl_d\endcsname{\textminus 0.5}
\expandafter\def\csname v@R9|olmo7|gsm|all|infl_d|ci\endcsname{\textminus 0.5}
\expandafter\def\csname v@R9|olmo7|gsm|all|infl_s\endcsname{\textminus 0.3}
\expandafter\def\csname v@R9|olmo7|gsm|all|infl_s|ci\endcsname{\textminus 0.3}
\expandafter\def\csname v@R9|olmo7|gsm|all|infl|ci\endcsname{\textminus 0.8}
\expandafter\def\csname v@R9|olmo7|gsm|all|ret\endcsname{+2.2}
\expandafter\def\csname v@R9|olmo7|gsm|all|ret|ci\endcsname{+2.2}
\expandafter\def\csname v@R9|olmo7|mmlu|16|ctl\endcsname{37}
\expandafter\def\csname v@R9|olmo7|mmlu|16|ctl|ci\endcsname{37}
\expandafter\def\csname v@R9|olmo7|mmlu|16|infl\endcsname{+0.0}
\expandafter\def\csname v@R9|olmo7|mmlu|16|infl_comp\endcsname{\textminus 1.1}
\expandafter\def\csname v@R9|olmo7|mmlu|16|infl_comp|ci\endcsname{\textminus 1.1}
\expandafter\def\csname v@R9|olmo7|mmlu|16|infl_know\endcsname{+0.9}
\expandafter\def\csname v@R9|olmo7|mmlu|16|infl_know|ci\endcsname{+0.9}
\expandafter\def\csname v@R9|olmo7|mmlu|16|infl|ci\endcsname{+0.0}
\expandafter\def\csname v@R9|olmo7|mmlu|16|ret\endcsname{+3.1}
\expandafter\def\csname v@R9|olmo7|mmlu|16|ret|ci\endcsname{+3.1}
\expandafter\def\csname v@R9|olmo7|mmlu|1|ctl\endcsname{37}
\expandafter\def\csname v@R9|olmo7|mmlu|1|ctl|ci\endcsname{37}
\expandafter\def\csname v@R9|olmo7|mmlu|1|infl\endcsname{+0.5}
\expandafter\def\csname v@R9|olmo7|mmlu|1|infl_comp\endcsname{+1.3}
\expandafter\def\csname v@R9|olmo7|mmlu|1|infl_comp|ci\endcsname{+1.3}
\expandafter\def\csname v@R9|olmo7|mmlu|1|infl_know\endcsname{+0.0}
\expandafter\def\csname v@R9|olmo7|mmlu|1|infl_know|ci\endcsname{+0.0}
\expandafter\def\csname v@R9|olmo7|mmlu|1|infl|ci\endcsname{+0.5}
\expandafter\def\csname v@R9|olmo7|mmlu|1|ret\endcsname{+0.0}
\expandafter\def\csname v@R9|olmo7|mmlu|1|ret|ci\endcsname{+0.0}
\expandafter\def\csname v@R9|olmo7|mmlu|4|ctl\endcsname{38}
\expandafter\def\csname v@R9|olmo7|mmlu|4|ctl|ci\endcsname{38}
\expandafter\def\csname v@R9|olmo7|mmlu|4|infl\endcsname{\textminus 1.0}
\expandafter\def\csname v@R9|olmo7|mmlu|4|infl_comp\endcsname{\textminus 2.6}
\expandafter\def\csname v@R9|olmo7|mmlu|4|infl_comp|ci\endcsname{\textminus 2.6}
\expandafter\def\csname v@R9|olmo7|mmlu|4|infl_know\endcsname{+0.0}
\expandafter\def\csname v@R9|olmo7|mmlu|4|infl_know|ci\endcsname{+0.0}
\expandafter\def\csname v@R9|olmo7|mmlu|4|infl|ci\endcsname{\textminus 1.0}
\expandafter\def\csname v@R9|olmo7|mmlu|4|ret\endcsname{+0.8}
\expandafter\def\csname v@R9|olmo7|mmlu|4|ret|ci\endcsname{+0.8}
\expandafter\def\csname v@R9|olmo7|mmlu|all|ctl\endcsname{37}
\expandafter\def\csname v@R9|olmo7|mmlu|all|ctl|ci\endcsname{37}
\expandafter\def\csname v@R9|olmo7|mmlu|all|infl\endcsname{\textminus 0.2}
\expandafter\def\csname v@R9|olmo7|mmlu|all|infl_comp\endcsname{\textminus 0.8}
\expandafter\def\csname v@R9|olmo7|mmlu|all|infl_comp|ci\endcsname{\textminus 0.8}
\expandafter\def\csname v@R9|olmo7|mmlu|all|infl_know\endcsname{+0.3}
\expandafter\def\csname v@R9|olmo7|mmlu|all|infl_know|ci\endcsname{+0.3}
\expandafter\def\csname v@R9|olmo7|mmlu|all|infl|ci\endcsname{\textminus 0.2}
\expandafter\def\csname v@R9|olmo7|mmlu|all|ret\endcsname{+1.3}
\expandafter\def\csname v@R9|olmo7|mmlu|all|ret|ci\endcsname{+1.3}
\expandafter\def\csname v@R9|pooled3|gsm|16|ctl\endcsname{77}
\expandafter\def\csname v@R9|pooled3|gsm|16|ctl_d\endcsname{11}
\expandafter\def\csname v@R9|pooled3|gsm|16|ctl_d|ci\endcsname{11 [8, 15]}
\expandafter\def\csname v@R9|pooled3|gsm|16|ctl_d|hi\endcsname{15}
\expandafter\def\csname v@R9|pooled3|gsm|16|ctl_d|lo\endcsname{8}
\expandafter\def\csname v@R9|pooled3|gsm|16|ctl_s\endcsname{74}
\expandafter\def\csname v@R9|pooled3|gsm|16|ctl_s|ci\endcsname{74 [63, 85]}
\expandafter\def\csname v@R9|pooled3|gsm|16|ctl_s|hi\endcsname{85}
\expandafter\def\csname v@R9|pooled3|gsm|16|ctl_s|lo\endcsname{63}
\expandafter\def\csname v@R9|pooled3|gsm|16|ctl|ci\endcsname{77 [67, 86]}
\expandafter\def\csname v@R9|pooled3|gsm|16|ctl|hi\endcsname{86}
\expandafter\def\csname v@R9|pooled3|gsm|16|ctl|lo\endcsname{67}
\expandafter\def\csname v@R9|pooled3|gsm|16|infl\endcsname{+1.5}
\expandafter\def\csname v@R9|pooled3|gsm|16|infl_d\endcsname{+0.5}
\expandafter\def\csname v@R9|pooled3|gsm|16|infl_d|ci\endcsname{+0.5 [\textminus 0.3, +1.4]}
\expandafter\def\csname v@R9|pooled3|gsm|16|infl_d|hi\endcsname{+1.4}
\expandafter\def\csname v@R9|pooled3|gsm|16|infl_d|lo\endcsname{\textminus 0.3}
\expandafter\def\csname v@R9|pooled3|gsm|16|infl_s\endcsname{+0.2}
\expandafter\def\csname v@R9|pooled3|gsm|16|infl_s|ci\endcsname{+0.2 [\textminus 0.7, +1.0]}
\expandafter\def\csname v@R9|pooled3|gsm|16|infl_s|hi\endcsname{+1.0}
\expandafter\def\csname v@R9|pooled3|gsm|16|infl_s|lo\endcsname{\textminus 0.7}
\expandafter\def\csname v@R9|pooled3|gsm|16|infl|ci\endcsname{+1.5 [\textminus 0.6, +3.7]}
\expandafter\def\csname v@R9|pooled3|gsm|16|infl|hi\endcsname{+3.7}
\expandafter\def\csname v@R9|pooled3|gsm|16|infl|lo\endcsname{\textminus 0.6}
\expandafter\def\csname v@R9|pooled3|gsm|16|ret\endcsname{+9.6}
\expandafter\def\csname v@R9|pooled3|gsm|16|ret|ci\endcsname{+9.6 [+6.8, +12.3]}
\expandafter\def\csname v@R9|pooled3|gsm|16|ret|hi\endcsname{+12.3}
\expandafter\def\csname v@R9|pooled3|gsm|16|ret|lo\endcsname{+6.8}
\expandafter\def\csname v@R9|pooled3|gsm|1|ctl\endcsname{76}
\expandafter\def\csname v@R9|pooled3|gsm|1|ctl_d\endcsname{15}
\expandafter\def\csname v@R9|pooled3|gsm|1|ctl_d|ci\endcsname{15 [12, 19]}
\expandafter\def\csname v@R9|pooled3|gsm|1|ctl_d|hi\endcsname{19}
\expandafter\def\csname v@R9|pooled3|gsm|1|ctl_d|lo\endcsname{12}
\expandafter\def\csname v@R9|pooled3|gsm|1|ctl_s\endcsname{75}
\expandafter\def\csname v@R9|pooled3|gsm|1|ctl_s|ci\endcsname{75 [66, 85]}
\expandafter\def\csname v@R9|pooled3|gsm|1|ctl_s|hi\endcsname{85}
\expandafter\def\csname v@R9|pooled3|gsm|1|ctl_s|lo\endcsname{66}
\expandafter\def\csname v@R9|pooled3|gsm|1|ctl|ci\endcsname{76 [67, 86]}
\expandafter\def\csname v@R9|pooled3|gsm|1|ctl|hi\endcsname{86}
\expandafter\def\csname v@R9|pooled3|gsm|1|ctl|lo\endcsname{67}
\expandafter\def\csname v@R9|pooled3|gsm|1|infl\endcsname{+0.3}
\expandafter\def\csname v@R9|pooled3|gsm|1|infl_d\endcsname{+0.3}
\expandafter\def\csname v@R9|pooled3|gsm|1|infl_d|ci\endcsname{+0.3 [\textminus 0.7, +1.2]}
\expandafter\def\csname v@R9|pooled3|gsm|1|infl_d|hi\endcsname{+1.2}
\expandafter\def\csname v@R9|pooled3|gsm|1|infl_d|lo\endcsname{\textminus 0.7}
\expandafter\def\csname v@R9|pooled3|gsm|1|infl_s\endcsname{+0.0}
\expandafter\def\csname v@R9|pooled3|gsm|1|infl_s|ci\endcsname{+0.0 [\textminus 1.2, +1.2]}
\expandafter\def\csname v@R9|pooled3|gsm|1|infl_s|hi\endcsname{+1.2}
\expandafter\def\csname v@R9|pooled3|gsm|1|infl_s|lo\endcsname{\textminus 1.2}
\expandafter\def\csname v@R9|pooled3|gsm|1|infl|ci\endcsname{+0.3 [\textminus 1.3, +1.8]}
\expandafter\def\csname v@R9|pooled3|gsm|1|infl|hi\endcsname{+1.8}
\expandafter\def\csname v@R9|pooled3|gsm|1|infl|lo\endcsname{\textminus 1.3}
\expandafter\def\csname v@R9|pooled3|gsm|1|ret\endcsname{+0.5}
\expandafter\def\csname v@R9|pooled3|gsm|1|ret|ci\endcsname{+0.5 [+0.2, +0.8]}
\expandafter\def\csname v@R9|pooled3|gsm|1|ret|hi\endcsname{+0.8}
\expandafter\def\csname v@R9|pooled3|gsm|1|ret|lo\endcsname{+0.2}
\expandafter\def\csname v@R9|pooled3|gsm|4|ctl\endcsname{73}
\expandafter\def\csname v@R9|pooled3|gsm|4|ctl_d\endcsname{17}
\expandafter\def\csname v@R9|pooled3|gsm|4|ctl_d|ci\endcsname{17 [13, 22]}
\expandafter\def\csname v@R9|pooled3|gsm|4|ctl_d|hi\endcsname{22}
\expandafter\def\csname v@R9|pooled3|gsm|4|ctl_d|lo\endcsname{13}
\expandafter\def\csname v@R9|pooled3|gsm|4|ctl_s\endcsname{73}
\expandafter\def\csname v@R9|pooled3|gsm|4|ctl_s|ci\endcsname{73 [62, 84]}
\expandafter\def\csname v@R9|pooled3|gsm|4|ctl_s|hi\endcsname{84}
\expandafter\def\csname v@R9|pooled3|gsm|4|ctl_s|lo\endcsname{62}
\expandafter\def\csname v@R9|pooled3|gsm|4|ctl|ci\endcsname{73 [63, 83]}
\expandafter\def\csname v@R9|pooled3|gsm|4|ctl|hi\endcsname{83}
\expandafter\def\csname v@R9|pooled3|gsm|4|ctl|lo\endcsname{63}
\expandafter\def\csname v@R9|pooled3|gsm|4|infl\endcsname{\textminus 0.5}
\expandafter\def\csname v@R9|pooled3|gsm|4|infl_d\endcsname{\textminus 0.5}
\expandafter\def\csname v@R9|pooled3|gsm|4|infl_d|ci\endcsname{\textminus 0.5 [\textminus 1.6, +0.7]}
\expandafter\def\csname v@R9|pooled3|gsm|4|infl_d|hi\endcsname{+0.7}
\expandafter\def\csname v@R9|pooled3|gsm|4|infl_d|lo\endcsname{\textminus 1.6}
\expandafter\def\csname v@R9|pooled3|gsm|4|infl_s\endcsname{\textminus 0.7}
\expandafter\def\csname v@R9|pooled3|gsm|4|infl_s|ci\endcsname{\textminus 0.7 [\textminus 1.6, +0.1]}
\expandafter\def\csname v@R9|pooled3|gsm|4|infl_s|hi\endcsname{+0.1}
\expandafter\def\csname v@R9|pooled3|gsm|4|infl_s|lo\endcsname{\textminus 1.6}
\expandafter\def\csname v@R9|pooled3|gsm|4|infl|ci\endcsname{\textminus 0.5 [\textminus 1.7, +0.6]}
\expandafter\def\csname v@R9|pooled3|gsm|4|infl|hi\endcsname{+0.6}
\expandafter\def\csname v@R9|pooled3|gsm|4|infl|lo\endcsname{\textminus 1.7}
\expandafter\def\csname v@R9|pooled3|gsm|4|ret\endcsname{+2.9}
\expandafter\def\csname v@R9|pooled3|gsm|4|ret|ci\endcsname{+2.9 [+1.8, +4.0]}
\expandafter\def\csname v@R9|pooled3|gsm|4|ret|hi\endcsname{+4.0}
\expandafter\def\csname v@R9|pooled3|gsm|4|ret|lo\endcsname{+1.8}
\expandafter\def\csname v@R9|pooled3|gsm|all|ctl\endcsname{75}
\expandafter\def\csname v@R9|pooled3|gsm|all|ctl_d\endcsname{15}
\expandafter\def\csname v@R9|pooled3|gsm|all|ctl_d|ci\endcsname{15 [11, 18]}
\expandafter\def\csname v@R9|pooled3|gsm|all|ctl_d|hi\endcsname{18}
\expandafter\def\csname v@R9|pooled3|gsm|all|ctl_d|lo\endcsname{11}
\expandafter\def\csname v@R9|pooled3|gsm|all|ctl_s\endcsname{74}
\expandafter\def\csname v@R9|pooled3|gsm|all|ctl_s|ci\endcsname{74 [63, 84]}
\expandafter\def\csname v@R9|pooled3|gsm|all|ctl_s|hi\endcsname{84}
\expandafter\def\csname v@R9|pooled3|gsm|all|ctl_s|lo\endcsname{63}
\expandafter\def\csname v@R9|pooled3|gsm|all|ctl|ci\endcsname{75 [66, 85]}
\expandafter\def\csname v@R9|pooled3|gsm|all|ctl|hi\endcsname{85}
\expandafter\def\csname v@R9|pooled3|gsm|all|ctl|lo\endcsname{66}
\expandafter\def\csname v@R9|pooled3|gsm|all|infl\endcsname{+0.4}
\expandafter\def\csname v@R9|pooled3|gsm|all|infl_d\endcsname{+0.1}
\expandafter\def\csname v@R9|pooled3|gsm|all|infl_d|ci\endcsname{+0.1 [\textminus 0.5, +0.7]}
\expandafter\def\csname v@R9|pooled3|gsm|all|infl_d|hi\endcsname{+0.7}
\expandafter\def\csname v@R9|pooled3|gsm|all|infl_d|lo\endcsname{\textminus 0.5}
\expandafter\def\csname v@R9|pooled3|gsm|all|infl_s\endcsname{\textminus 0.2}
\expandafter\def\csname v@R9|pooled3|gsm|all|infl_s|ci\endcsname{\textminus 0.2 [\textminus 0.8, +0.4]}
\expandafter\def\csname v@R9|pooled3|gsm|all|infl_s|hi\endcsname{+0.4}
\expandafter\def\csname v@R9|pooled3|gsm|all|infl_s|lo\endcsname{\textminus 0.8}
\expandafter\def\csname v@R9|pooled3|gsm|all|infl|ci\endcsname{+0.4 [\textminus 0.7, +1.5]}
\expandafter\def\csname v@R9|pooled3|gsm|all|infl|hi\endcsname{+1.5}
\expandafter\def\csname v@R9|pooled3|gsm|all|infl|lo\endcsname{\textminus 0.7}
\expandafter\def\csname v@R9|pooled3|gsm|all|ret\endcsname{+4.3}
\expandafter\def\csname v@R9|pooled3|gsm|all|ret|ci\endcsname{+4.3 [+3.1, +5.6]}
\expandafter\def\csname v@R9|pooled3|gsm|all|ret|hi\endcsname{+5.6}
\expandafter\def\csname v@R9|pooled3|gsm|all|ret|lo\endcsname{+3.1}
\expandafter\def\csname v@R9|pooled3|mmlu|16|ctl\endcsname{42}
\expandafter\def\csname v@R9|pooled3|mmlu|16|ctl|ci\endcsname{42 [38, 46]}
\expandafter\def\csname v@R9|pooled3|mmlu|16|ctl|hi\endcsname{46}
\expandafter\def\csname v@R9|pooled3|mmlu|16|ctl|lo\endcsname{38}
\expandafter\def\csname v@R9|pooled3|mmlu|16|infl\endcsname{+1.3}
\expandafter\def\csname v@R9|pooled3|mmlu|16|infl_comp\endcsname{\textminus 0.3}
\expandafter\def\csname v@R9|pooled3|mmlu|16|infl_comp|ci\endcsname{\textminus 0.3 [\textminus 2.2, +1.6]}
\expandafter\def\csname v@R9|pooled3|mmlu|16|infl_comp|hi\endcsname{+1.6}
\expandafter\def\csname v@R9|pooled3|mmlu|16|infl_comp|lo\endcsname{\textminus 2.2}
\expandafter\def\csname v@R9|pooled3|mmlu|16|infl_know\endcsname{+2.4}
\expandafter\def\csname v@R9|pooled3|mmlu|16|infl_know|ci\endcsname{+2.4 [+1.0, +3.8]}
\expandafter\def\csname v@R9|pooled3|mmlu|16|infl_know|hi\endcsname{+3.8}
\expandafter\def\csname v@R9|pooled3|mmlu|16|infl_know|lo\endcsname{+1.0}
\expandafter\def\csname v@R9|pooled3|mmlu|16|infl|ci\endcsname{+1.3 [+0.1, +2.4]}
\expandafter\def\csname v@R9|pooled3|mmlu|16|infl|hi\endcsname{+2.4}
\expandafter\def\csname v@R9|pooled3|mmlu|16|infl|lo\endcsname{+0.1}
\expandafter\def\csname v@R9|pooled3|mmlu|16|ret\endcsname{+5.8}
\expandafter\def\csname v@R9|pooled3|mmlu|16|ret|ci\endcsname{+5.8 [+2.6, +9.0]}
\expandafter\def\csname v@R9|pooled3|mmlu|16|ret|hi\endcsname{+9.0}
\expandafter\def\csname v@R9|pooled3|mmlu|16|ret|lo\endcsname{+2.6}
\expandafter\def\csname v@R9|pooled3|mmlu|1|ctl\endcsname{43}
\expandafter\def\csname v@R9|pooled3|mmlu|1|ctl|ci\endcsname{43 [39, 47]}
\expandafter\def\csname v@R9|pooled3|mmlu|1|ctl|hi\endcsname{47}
\expandafter\def\csname v@R9|pooled3|mmlu|1|ctl|lo\endcsname{39}
\expandafter\def\csname v@R9|pooled3|mmlu|1|infl\endcsname{+0.1}
\expandafter\def\csname v@R9|pooled3|mmlu|1|infl_comp\endcsname{+0.0}
\expandafter\def\csname v@R9|pooled3|mmlu|1|infl_comp|ci\endcsname{+0.0 [\textminus 1.9, +1.9]}
\expandafter\def\csname v@R9|pooled3|mmlu|1|infl_comp|hi\endcsname{+1.9}
\expandafter\def\csname v@R9|pooled3|mmlu|1|infl_comp|lo\endcsname{\textminus 1.9}
\expandafter\def\csname v@R9|pooled3|mmlu|1|infl_know\endcsname{+0.2}
\expandafter\def\csname v@R9|pooled3|mmlu|1|infl_know|ci\endcsname{+0.2 [\textminus 1.7, +2.0]}
\expandafter\def\csname v@R9|pooled3|mmlu|1|infl_know|hi\endcsname{+2.0}
\expandafter\def\csname v@R9|pooled3|mmlu|1|infl_know|lo\endcsname{\textminus 1.7}
\expandafter\def\csname v@R9|pooled3|mmlu|1|infl|ci\endcsname{+0.1 [\textminus 1.3, +1.5]}
\expandafter\def\csname v@R9|pooled3|mmlu|1|infl|hi\endcsname{+1.5}
\expandafter\def\csname v@R9|pooled3|mmlu|1|infl|lo\endcsname{\textminus 1.3}
\expandafter\def\csname v@R9|pooled3|mmlu|1|ret\endcsname{+0.8}
\expandafter\def\csname v@R9|pooled3|mmlu|1|ret|ci\endcsname{+0.8 [+0.3, +1.3]}
\expandafter\def\csname v@R9|pooled3|mmlu|1|ret|hi\endcsname{+1.3}
\expandafter\def\csname v@R9|pooled3|mmlu|1|ret|lo\endcsname{+0.3}
\expandafter\def\csname v@R9|pooled3|mmlu|4|ctl\endcsname{42}
\expandafter\def\csname v@R9|pooled3|mmlu|4|ctl|ci\endcsname{42 [39, 44]}
\expandafter\def\csname v@R9|pooled3|mmlu|4|ctl|hi\endcsname{44}
\expandafter\def\csname v@R9|pooled3|mmlu|4|ctl|lo\endcsname{39}
\expandafter\def\csname v@R9|pooled3|mmlu|4|infl\endcsname{+0.1}
\expandafter\def\csname v@R9|pooled3|mmlu|4|infl_comp\endcsname{\textminus 0.7}
\expandafter\def\csname v@R9|pooled3|mmlu|4|infl_comp|ci\endcsname{\textminus 0.7 [\textminus 2.5, +1.1]}
\expandafter\def\csname v@R9|pooled3|mmlu|4|infl_comp|hi\endcsname{+1.1}
\expandafter\def\csname v@R9|pooled3|mmlu|4|infl_comp|lo\endcsname{\textminus 2.5}
\expandafter\def\csname v@R9|pooled3|mmlu|4|infl_know\endcsname{+0.6}
\expandafter\def\csname v@R9|pooled3|mmlu|4|infl_know|ci\endcsname{+0.6 [\textminus 0.5, +1.6]}
\expandafter\def\csname v@R9|pooled3|mmlu|4|infl_know|hi\endcsname{+1.6}
\expandafter\def\csname v@R9|pooled3|mmlu|4|infl_know|lo\endcsname{\textminus 0.5}
\expandafter\def\csname v@R9|pooled3|mmlu|4|infl|ci\endcsname{+0.1 [\textminus 0.8, +0.9]}
\expandafter\def\csname v@R9|pooled3|mmlu|4|infl|hi\endcsname{+0.9}
\expandafter\def\csname v@R9|pooled3|mmlu|4|infl|lo\endcsname{\textminus 0.8}
\expandafter\def\csname v@R9|pooled3|mmlu|4|ret\endcsname{+1.8}
\expandafter\def\csname v@R9|pooled3|mmlu|4|ret|ci\endcsname{+1.8 [+0.8, +2.8]}
\expandafter\def\csname v@R9|pooled3|mmlu|4|ret|hi\endcsname{+2.8}
\expandafter\def\csname v@R9|pooled3|mmlu|4|ret|lo\endcsname{+0.8}
\expandafter\def\csname v@R9|pooled3|mmlu|all|ctl\endcsname{42}
\expandafter\def\csname v@R9|pooled3|mmlu|all|ctl|ci\endcsname{42 [39, 45]}
\expandafter\def\csname v@R9|pooled3|mmlu|all|ctl|hi\endcsname{45}
\expandafter\def\csname v@R9|pooled3|mmlu|all|ctl|lo\endcsname{39}
\expandafter\def\csname v@R9|pooled3|mmlu|all|infl\endcsname{+0.5}
\expandafter\def\csname v@R9|pooled3|mmlu|all|infl_comp\endcsname{\textminus 0.3}
\expandafter\def\csname v@R9|pooled3|mmlu|all|infl_comp|ci\endcsname{\textminus 0.3 [\textminus 1.7, +1.0]}
\expandafter\def\csname v@R9|pooled3|mmlu|all|infl_comp|hi\endcsname{+1.0}
\expandafter\def\csname v@R9|pooled3|mmlu|all|infl_comp|lo\endcsname{\textminus 1.7}
\expandafter\def\csname v@R9|pooled3|mmlu|all|infl_know\endcsname{+1.0}
\expandafter\def\csname v@R9|pooled3|mmlu|all|infl_know|ci\endcsname{+1.0 [+0.1, +2.0]}
\expandafter\def\csname v@R9|pooled3|mmlu|all|infl_know|hi\endcsname{+2.0}
\expandafter\def\csname v@R9|pooled3|mmlu|all|infl_know|lo\endcsname{+0.1}
\expandafter\def\csname v@R9|pooled3|mmlu|all|infl|ci\endcsname{+0.5 [\textminus 0.4, +1.3]}
\expandafter\def\csname v@R9|pooled3|mmlu|all|infl|hi\endcsname{+1.3}
\expandafter\def\csname v@R9|pooled3|mmlu|all|infl|lo\endcsname{\textminus 0.4}
\expandafter\def\csname v@R9|pooled3|mmlu|all|ret\endcsname{+2.8}
\expandafter\def\csname v@R9|pooled3|mmlu|all|ret|ci\endcsname{+2.8 [+1.4, +4.2]}
\expandafter\def\csname v@R9|pooled3|mmlu|all|ret|hi\endcsname{+4.2}
\expandafter\def\csname v@R9|pooled3|mmlu|all|ret|lo\endcsname{+1.4}
\expandafter\def\csname v@R9|qw4|gsm|16|ctl\endcsname{84}
\expandafter\def\csname v@R9|qw4|gsm|16|ctl_d\endcsname{17}
\expandafter\def\csname v@R9|qw4|gsm|16|ctl_d|ci\endcsname{17 [12, 22]}
\expandafter\def\csname v@R9|qw4|gsm|16|ctl_d|hi\endcsname{22}
\expandafter\def\csname v@R9|qw4|gsm|16|ctl_d|lo\endcsname{12}
\expandafter\def\csname v@R9|qw4|gsm|16|ctl_s\endcsname{80}
\expandafter\def\csname v@R9|qw4|gsm|16|ctl_s|ci\endcsname{80 [74, 86]}
\expandafter\def\csname v@R9|qw4|gsm|16|ctl_s|hi\endcsname{86}
\expandafter\def\csname v@R9|qw4|gsm|16|ctl_s|lo\endcsname{74}
\expandafter\def\csname v@R9|qw4|gsm|16|ctl|ci\endcsname{84 [80, 87]}
\expandafter\def\csname v@R9|qw4|gsm|16|ctl|hi\endcsname{87}
\expandafter\def\csname v@R9|qw4|gsm|16|ctl|lo\endcsname{80}
\expandafter\def\csname v@R9|qw4|gsm|16|infl\endcsname{\textminus 0.8}
\expandafter\def\csname v@R9|qw4|gsm|16|infl_d\endcsname{+1.1}
\expandafter\def\csname v@R9|qw4|gsm|16|infl_d|ci\endcsname{+1.1 [\textminus 3.1, +5.3]}
\expandafter\def\csname v@R9|qw4|gsm|16|infl_d|hi\endcsname{+5.3}
\expandafter\def\csname v@R9|qw4|gsm|16|infl_d|lo\endcsname{\textminus 3.1}
\expandafter\def\csname v@R9|qw4|gsm|16|infl_s\endcsname{+0.3}
\expandafter\def\csname v@R9|qw4|gsm|16|infl_s|ci\endcsname{+0.3 [\textminus 1.8, +2.3]}
\expandafter\def\csname v@R9|qw4|gsm|16|infl_s|hi\endcsname{+2.3}
\expandafter\def\csname v@R9|qw4|gsm|16|infl_s|lo\endcsname{\textminus 1.8}
\expandafter\def\csname v@R9|qw4|gsm|16|infl|ci\endcsname{\textminus 0.8 [\textminus 4.9, +3.3]}
\expandafter\def\csname v@R9|qw4|gsm|16|infl|hi\endcsname{+3.3}
\expandafter\def\csname v@R9|qw4|gsm|16|infl|lo\endcsname{\textminus 4.9}
\expandafter\def\csname v@R9|qw4|gsm|16|ret\endcsname{+5.4}
\expandafter\def\csname v@R9|qw4|gsm|16|ret|ci\endcsname{+5.4 [+4.4, +6.4]}
\expandafter\def\csname v@R9|qw4|gsm|16|ret|hi\endcsname{+6.4}
\expandafter\def\csname v@R9|qw4|gsm|16|ret|lo\endcsname{+4.4}
\expandafter\def\csname v@R9|qw4|gsm|1|ctl\endcsname{83}
\expandafter\def\csname v@R9|qw4|gsm|1|ctl_d\endcsname{20}
\expandafter\def\csname v@R9|qw4|gsm|1|ctl_d|ci\endcsname{20 [16, 24]}
\expandafter\def\csname v@R9|qw4|gsm|1|ctl_d|hi\endcsname{24}
\expandafter\def\csname v@R9|qw4|gsm|1|ctl_d|lo\endcsname{16}
\expandafter\def\csname v@R9|qw4|gsm|1|ctl_s\endcsname{81}
\expandafter\def\csname v@R9|qw4|gsm|1|ctl_s|ci\endcsname{81 [71, 91]}
\expandafter\def\csname v@R9|qw4|gsm|1|ctl_s|hi\endcsname{91}
\expandafter\def\csname v@R9|qw4|gsm|1|ctl_s|lo\endcsname{71}
\expandafter\def\csname v@R9|qw4|gsm|1|ctl|ci\endcsname{83 [71, 94]}
\expandafter\def\csname v@R9|qw4|gsm|1|ctl|hi\endcsname{94}
\expandafter\def\csname v@R9|qw4|gsm|1|ctl|lo\endcsname{71}
\expandafter\def\csname v@R9|qw4|gsm|1|infl\endcsname{+0.5}
\expandafter\def\csname v@R9|qw4|gsm|1|infl_d\endcsname{+0.3}
\expandafter\def\csname v@R9|qw4|gsm|1|infl_d|ci\endcsname{+0.3 [\textminus 2.1, +2.6]}
\expandafter\def\csname v@R9|qw4|gsm|1|infl_d|hi\endcsname{+2.6}
\expandafter\def\csname v@R9|qw4|gsm|1|infl_d|lo\endcsname{\textminus 2.1}
\expandafter\def\csname v@R9|qw4|gsm|1|infl_s\endcsname{\textminus 1.0}
\expandafter\def\csname v@R9|qw4|gsm|1|infl_s|ci\endcsname{\textminus 1.0 [\textminus 3.4, +1.4]}
\expandafter\def\csname v@R9|qw4|gsm|1|infl_s|hi\endcsname{+1.4}
\expandafter\def\csname v@R9|qw4|gsm|1|infl_s|lo\endcsname{\textminus 3.4}
\expandafter\def\csname v@R9|qw4|gsm|1|infl|ci\endcsname{+0.5 [\textminus 3.7, +4.8]}
\expandafter\def\csname v@R9|qw4|gsm|1|infl|hi\endcsname{+4.8}
\expandafter\def\csname v@R9|qw4|gsm|1|infl|lo\endcsname{\textminus 3.7}
\expandafter\def\csname v@R9|qw4|gsm|1|ret\endcsname{+0.7}
\expandafter\def\csname v@R9|qw4|gsm|1|ret|ci\endcsname{+0.7 [+0.3, +1.1]}
\expandafter\def\csname v@R9|qw4|gsm|1|ret|hi\endcsname{+1.1}
\expandafter\def\csname v@R9|qw4|gsm|1|ret|lo\endcsname{+0.3}
\expandafter\def\csname v@R9|qw4|gsm|4|ctl\endcsname{78}
\expandafter\def\csname v@R9|qw4|gsm|4|ctl_d\endcsname{24}
\expandafter\def\csname v@R9|qw4|gsm|4|ctl_d|ci\endcsname{24 [22, 26]}
\expandafter\def\csname v@R9|qw4|gsm|4|ctl_d|hi\endcsname{26}
\expandafter\def\csname v@R9|qw4|gsm|4|ctl_d|lo\endcsname{22}
\expandafter\def\csname v@R9|qw4|gsm|4|ctl_s\endcsname{78}
\expandafter\def\csname v@R9|qw4|gsm|4|ctl_s|ci\endcsname{78 [73, 84]}
\expandafter\def\csname v@R9|qw4|gsm|4|ctl_s|hi\endcsname{84}
\expandafter\def\csname v@R9|qw4|gsm|4|ctl_s|lo\endcsname{73}
\expandafter\def\csname v@R9|qw4|gsm|4|ctl|ci\endcsname{78 [64, 93]}
\expandafter\def\csname v@R9|qw4|gsm|4|ctl|hi\endcsname{93}
\expandafter\def\csname v@R9|qw4|gsm|4|ctl|lo\endcsname{64}
\expandafter\def\csname v@R9|qw4|gsm|4|infl\endcsname{\textminus 1.1}
\expandafter\def\csname v@R9|qw4|gsm|4|infl_d\endcsname{\textminus 1.1}
\expandafter\def\csname v@R9|qw4|gsm|4|infl_d|ci\endcsname{\textminus 1.1 [\textminus 7.3, +5.1]}
\expandafter\def\csname v@R9|qw4|gsm|4|infl_d|hi\endcsname{+5.1}
\expandafter\def\csname v@R9|qw4|gsm|4|infl_d|lo\endcsname{\textminus 7.3}
\expandafter\def\csname v@R9|qw4|gsm|4|infl_s\endcsname{\textminus 1.8}
\expandafter\def\csname v@R9|qw4|gsm|4|infl_s|ci\endcsname{\textminus 1.8 [\textminus 5.2, +1.5]}
\expandafter\def\csname v@R9|qw4|gsm|4|infl_s|hi\endcsname{+1.5}
\expandafter\def\csname v@R9|qw4|gsm|4|infl_s|lo\endcsname{\textminus 5.2}
\expandafter\def\csname v@R9|qw4|gsm|4|infl|ci\endcsname{\textminus 1.1 [\textminus 3.4, +1.3]}
\expandafter\def\csname v@R9|qw4|gsm|4|infl|hi\endcsname{+1.3}
\expandafter\def\csname v@R9|qw4|gsm|4|infl|lo\endcsname{\textminus 3.4}
\expandafter\def\csname v@R9|qw4|gsm|4|ret\endcsname{+1.3}
\expandafter\def\csname v@R9|qw4|gsm|4|ret|ci\endcsname{+1.3 [+0.6, +2.1]}
\expandafter\def\csname v@R9|qw4|gsm|4|ret|hi\endcsname{+2.1}
\expandafter\def\csname v@R9|qw4|gsm|4|ret|lo\endcsname{+0.6}
\expandafter\def\csname v@R9|qw4|gsm|all|ctl\endcsname{81}
\expandafter\def\csname v@R9|qw4|gsm|all|ctl_d\endcsname{20}
\expandafter\def\csname v@R9|qw4|gsm|all|ctl_d|ci\endcsname{20 [19, 21]}
\expandafter\def\csname v@R9|qw4|gsm|all|ctl_d|hi\endcsname{21}
\expandafter\def\csname v@R9|qw4|gsm|all|ctl_d|lo\endcsname{19}
\expandafter\def\csname v@R9|qw4|gsm|all|ctl_s\endcsname{80}
\expandafter\def\csname v@R9|qw4|gsm|all|ctl_s|ci\endcsname{80 [79, 81]}
\expandafter\def\csname v@R9|qw4|gsm|all|ctl_s|hi\endcsname{81}
\expandafter\def\csname v@R9|qw4|gsm|all|ctl_s|lo\endcsname{79}
\expandafter\def\csname v@R9|qw4|gsm|all|ctl|ci\endcsname{81 [80, 83]}
\expandafter\def\csname v@R9|qw4|gsm|all|ctl|hi\endcsname{83}
\expandafter\def\csname v@R9|qw4|gsm|all|ctl|lo\endcsname{80}
\expandafter\def\csname v@R9|qw4|gsm|all|infl\endcsname{\textminus 0.5}
\expandafter\def\csname v@R9|qw4|gsm|all|infl_d\endcsname{+0.1}
\expandafter\def\csname v@R9|qw4|gsm|all|infl_d|ci\endcsname{+0.1 [\textminus 2.5, +2.7]}
\expandafter\def\csname v@R9|qw4|gsm|all|infl_d|hi\endcsname{+2.7}
\expandafter\def\csname v@R9|qw4|gsm|all|infl_d|lo\endcsname{\textminus 2.5}
\expandafter\def\csname v@R9|qw4|gsm|all|infl_s\endcsname{\textminus 0.9}
\expandafter\def\csname v@R9|qw4|gsm|all|infl_s|ci\endcsname{\textminus 0.9 [\textminus 1.9, +0.2]}
\expandafter\def\csname v@R9|qw4|gsm|all|infl_s|hi\endcsname{+0.2}
\expandafter\def\csname v@R9|qw4|gsm|all|infl_s|lo\endcsname{\textminus 1.9}
\expandafter\def\csname v@R9|qw4|gsm|all|infl|ci\endcsname{\textminus 0.5 [\textminus 2.2, +1.3]}
\expandafter\def\csname v@R9|qw4|gsm|all|infl|hi\endcsname{+1.3}
\expandafter\def\csname v@R9|qw4|gsm|all|infl|lo\endcsname{\textminus 2.2}
\expandafter\def\csname v@R9|qw4|gsm|all|ret\endcsname{+2.5}
\expandafter\def\csname v@R9|qw4|gsm|all|ret|ci\endcsname{+2.5 [+2.0, +2.9]}
\expandafter\def\csname v@R9|qw4|gsm|all|ret|hi\endcsname{+2.9}
\expandafter\def\csname v@R9|qw4|gsm|all|ret|lo\endcsname{+2.0}
\expandafter\def\csname v@R9|qw4|mmlu|16|ctl\endcsname{47}
\expandafter\def\csname v@R9|qw4|mmlu|16|ctl|ci\endcsname{47 [43, 51]}
\expandafter\def\csname v@R9|qw4|mmlu|16|ctl|hi\endcsname{51}
\expandafter\def\csname v@R9|qw4|mmlu|16|ctl|lo\endcsname{43}
\expandafter\def\csname v@R9|qw4|mmlu|16|infl\endcsname{+0.3}
\expandafter\def\csname v@R9|qw4|mmlu|16|infl_comp\endcsname{\textminus 2.0}
\expandafter\def\csname v@R9|qw4|mmlu|16|infl_comp|ci\endcsname{\textminus 2.0 [\textminus 5.6, +1.6]}
\expandafter\def\csname v@R9|qw4|mmlu|16|infl_comp|hi\endcsname{+1.6}
\expandafter\def\csname v@R9|qw4|mmlu|16|infl_comp|lo\endcsname{\textminus 5.6}
\expandafter\def\csname v@R9|qw4|mmlu|16|infl_know\endcsname{+2.0}
\expandafter\def\csname v@R9|qw4|mmlu|16|infl_know|ci\endcsname{+2.0 [\textminus 2.8, +6.8]}
\expandafter\def\csname v@R9|qw4|mmlu|16|infl_know|hi\endcsname{+6.8}
\expandafter\def\csname v@R9|qw4|mmlu|16|infl_know|lo\endcsname{\textminus 2.8}
\expandafter\def\csname v@R9|qw4|mmlu|16|infl|ci\endcsname{+0.3 [\textminus 1.1, +1.8]}
\expandafter\def\csname v@R9|qw4|mmlu|16|infl|hi\endcsname{+1.8}
\expandafter\def\csname v@R9|qw4|mmlu|16|infl|lo\endcsname{\textminus 1.1}
\expandafter\def\csname v@R9|qw4|mmlu|16|ret\endcsname{+8.5}
\expandafter\def\csname v@R9|qw4|mmlu|16|ret|ci\endcsname{+8.5 [+7.0, +10.0]}
\expandafter\def\csname v@R9|qw4|mmlu|16|ret|hi\endcsname{+10.0}
\expandafter\def\csname v@R9|qw4|mmlu|16|ret|lo\endcsname{+7.0}
\expandafter\def\csname v@R9|qw4|mmlu|1|ctl\endcsname{48}
\expandafter\def\csname v@R9|qw4|mmlu|1|ctl|ci\endcsname{48 [43, 53]}
\expandafter\def\csname v@R9|qw4|mmlu|1|ctl|hi\endcsname{53}
\expandafter\def\csname v@R9|qw4|mmlu|1|ctl|lo\endcsname{43}
\expandafter\def\csname v@R9|qw4|mmlu|1|infl\endcsname{\textminus 1.3}
\expandafter\def\csname v@R9|qw4|mmlu|1|infl_comp\endcsname{\textminus 0.7}
\expandafter\def\csname v@R9|qw4|mmlu|1|infl_comp|ci\endcsname{\textminus 0.7 [\textminus 4.0, +2.5]}
\expandafter\def\csname v@R9|qw4|mmlu|1|infl_comp|hi\endcsname{+2.5}
\expandafter\def\csname v@R9|qw4|mmlu|1|infl_comp|lo\endcsname{\textminus 4.0}
\expandafter\def\csname v@R9|qw4|mmlu|1|infl_know\endcsname{\textminus 1.8}
\expandafter\def\csname v@R9|qw4|mmlu|1|infl_know|ci\endcsname{\textminus 1.8 [\textminus 10.2, +6.6]}
\expandafter\def\csname v@R9|qw4|mmlu|1|infl_know|hi\endcsname{+6.6}
\expandafter\def\csname v@R9|qw4|mmlu|1|infl_know|lo\endcsname{\textminus 10.2}
\expandafter\def\csname v@R9|qw4|mmlu|1|infl|ci\endcsname{\textminus 1.3 [\textminus 6.5, +3.8]}
\expandafter\def\csname v@R9|qw4|mmlu|1|infl|hi\endcsname{+3.8}
\expandafter\def\csname v@R9|qw4|mmlu|1|infl|lo\endcsname{\textminus 6.5}
\expandafter\def\csname v@R9|qw4|mmlu|1|ret\endcsname{+0.6}
\expandafter\def\csname v@R9|qw4|mmlu|1|ret|ci\endcsname{+0.6 [\textminus 0.5, +1.7]}
\expandafter\def\csname v@R9|qw4|mmlu|1|ret|hi\endcsname{+1.7}
\expandafter\def\csname v@R9|qw4|mmlu|1|ret|lo\endcsname{\textminus 0.5}
\expandafter\def\csname v@R9|qw4|mmlu|4|ctl\endcsname{46}
\expandafter\def\csname v@R9|qw4|mmlu|4|ctl|ci\endcsname{46 [44, 48]}
\expandafter\def\csname v@R9|qw4|mmlu|4|ctl|hi\endcsname{48}
\expandafter\def\csname v@R9|qw4|mmlu|4|ctl|lo\endcsname{44}
\expandafter\def\csname v@R9|qw4|mmlu|4|infl\endcsname{\textminus 0.3}
\expandafter\def\csname v@R9|qw4|mmlu|4|infl_comp\endcsname{\textminus 1.3}
\expandafter\def\csname v@R9|qw4|mmlu|4|infl_comp|ci\endcsname{\textminus 1.3 [\textminus 4.5, +1.9]}
\expandafter\def\csname v@R9|qw4|mmlu|4|infl_comp|hi\endcsname{+1.9}
\expandafter\def\csname v@R9|qw4|mmlu|4|infl_comp|lo\endcsname{\textminus 4.5}
\expandafter\def\csname v@R9|qw4|mmlu|4|infl_know\endcsname{+0.3}
\expandafter\def\csname v@R9|qw4|mmlu|4|infl_know|ci\endcsname{+0.3 [\textminus 2.9, +3.4]}
\expandafter\def\csname v@R9|qw4|mmlu|4|infl_know|hi\endcsname{+3.4}
\expandafter\def\csname v@R9|qw4|mmlu|4|infl_know|lo\endcsname{\textminus 2.9}
\expandafter\def\csname v@R9|qw4|mmlu|4|infl|ci\endcsname{\textminus 0.3 [\textminus 2.9, +2.3]}
\expandafter\def\csname v@R9|qw4|mmlu|4|infl|hi\endcsname{+2.3}
\expandafter\def\csname v@R9|qw4|mmlu|4|infl|lo\endcsname{\textminus 2.9}
\expandafter\def\csname v@R9|qw4|mmlu|4|ret\endcsname{+2.2}
\expandafter\def\csname v@R9|qw4|mmlu|4|ret|ci\endcsname{+2.2 [+1.9, +2.4]}
\expandafter\def\csname v@R9|qw4|mmlu|4|ret|hi\endcsname{+2.4}
\expandafter\def\csname v@R9|qw4|mmlu|4|ret|lo\endcsname{+1.9}
\expandafter\def\csname v@R9|qw4|mmlu|all|ctl\endcsname{47}
\expandafter\def\csname v@R9|qw4|mmlu|all|ctl|ci\endcsname{47 [46, 48]}
\expandafter\def\csname v@R9|qw4|mmlu|all|ctl|hi\endcsname{48}
\expandafter\def\csname v@R9|qw4|mmlu|all|ctl|lo\endcsname{46}
\expandafter\def\csname v@R9|qw4|mmlu|all|infl\endcsname{\textminus 0.4}
\expandafter\def\csname v@R9|qw4|mmlu|all|infl_comp\endcsname{\textminus 1.4}
\expandafter\def\csname v@R9|qw4|mmlu|all|infl_comp|ci\endcsname{\textminus 1.4 [\textminus 2.0, \textminus 0.8]}
\expandafter\def\csname v@R9|qw4|mmlu|all|infl_comp|hi\endcsname{\textminus 0.8}
\expandafter\def\csname v@R9|qw4|mmlu|all|infl_comp|lo\endcsname{\textminus 2.0}
\expandafter\def\csname v@R9|qw4|mmlu|all|infl_know\endcsname{+0.2}
\expandafter\def\csname v@R9|qw4|mmlu|all|infl_know|ci\endcsname{+0.2 [\textminus 0.9, +1.3]}
\expandafter\def\csname v@R9|qw4|mmlu|all|infl_know|hi\endcsname{+1.3}
\expandafter\def\csname v@R9|qw4|mmlu|all|infl_know|lo\endcsname{\textminus 0.9}
\expandafter\def\csname v@R9|qw4|mmlu|all|infl|ci\endcsname{\textminus 0.4 [\textminus 1.1, +0.2]}
\expandafter\def\csname v@R9|qw4|mmlu|all|infl|hi\endcsname{+0.2}
\expandafter\def\csname v@R9|qw4|mmlu|all|infl|lo\endcsname{\textminus 1.1}
\expandafter\def\csname v@R9|qw4|mmlu|all|ret\endcsname{+3.8}
\expandafter\def\csname v@R9|qw4|mmlu|all|ret|ci\endcsname{+3.8 [+3.5, +4.0]}
\expandafter\def\csname v@R9|qw4|mmlu|all|ret|hi\endcsname{+4.0}
\expandafter\def\csname v@R9|qw4|mmlu|all|ret|lo\endcsname{+3.5}
\expandafter\def\csname v@R9|smol3|gsm|16|ctl\endcsname{60}
\expandafter\def\csname v@R9|smol3|gsm|16|ctl_d\endcsname{7}
\expandafter\def\csname v@R9|smol3|gsm|16|ctl_d|ci\endcsname{7 [1, 13]}
\expandafter\def\csname v@R9|smol3|gsm|16|ctl_d|hi\endcsname{13}
\expandafter\def\csname v@R9|smol3|gsm|16|ctl_d|lo\endcsname{1}
\expandafter\def\csname v@R9|smol3|gsm|16|ctl_s\endcsname{55}
\expandafter\def\csname v@R9|smol3|gsm|16|ctl_s|ci\endcsname{55 [48, 62]}
\expandafter\def\csname v@R9|smol3|gsm|16|ctl_s|hi\endcsname{62}
\expandafter\def\csname v@R9|smol3|gsm|16|ctl_s|lo\endcsname{48}
\expandafter\def\csname v@R9|smol3|gsm|16|ctl|ci\endcsname{60 [56, 65]}
\expandafter\def\csname v@R9|smol3|gsm|16|ctl|hi\endcsname{65}
\expandafter\def\csname v@R9|smol3|gsm|16|ctl|lo\endcsname{56}
\expandafter\def\csname v@R9|smol3|gsm|16|infl\endcsname{+1.6}
\expandafter\def\csname v@R9|smol3|gsm|16|infl_d\endcsname{\textminus 0.3}
\expandafter\def\csname v@R9|smol3|gsm|16|infl_d|ci\endcsname{\textminus 0.3 [\textminus 1.4, +0.9]}
\expandafter\def\csname v@R9|smol3|gsm|16|infl_d|hi\endcsname{+0.9}
\expandafter\def\csname v@R9|smol3|gsm|16|infl_d|lo\endcsname{\textminus 1.4}
\expandafter\def\csname v@R9|smol3|gsm|16|infl_s\endcsname{+0.2}
\expandafter\def\csname v@R9|smol3|gsm|16|infl_s|ci\endcsname{+0.2 [\textminus 4.5, +4.9]}
\expandafter\def\csname v@R9|smol3|gsm|16|infl_s|hi\endcsname{+4.9}
\expandafter\def\csname v@R9|smol3|gsm|16|infl_s|lo\endcsname{\textminus 4.5}
\expandafter\def\csname v@R9|smol3|gsm|16|infl|ci\endcsname{+1.6 [\textminus 5.7, +9.0]}
\expandafter\def\csname v@R9|smol3|gsm|16|infl|hi\endcsname{+9.0}
\expandafter\def\csname v@R9|smol3|gsm|16|infl|lo\endcsname{\textminus 5.7}
\expandafter\def\csname v@R9|smol3|gsm|16|ret\endcsname{+10.0}
\expandafter\def\csname v@R9|smol3|gsm|16|ret|ci\endcsname{+10.0 [+6.2, +13.7]}
\expandafter\def\csname v@R9|smol3|gsm|16|ret|hi\endcsname{+13.7}
\expandafter\def\csname v@R9|smol3|gsm|16|ret|lo\endcsname{+6.2}
\expandafter\def\csname v@R9|smol3|gsm|1|ctl\endcsname{60}
\expandafter\def\csname v@R9|smol3|gsm|1|ctl_d\endcsname{11}
\expandafter\def\csname v@R9|smol3|gsm|1|ctl_d|ci\endcsname{11 [1, 22]}
\expandafter\def\csname v@R9|smol3|gsm|1|ctl_d|hi\endcsname{22}
\expandafter\def\csname v@R9|smol3|gsm|1|ctl_d|lo\endcsname{1}
\expandafter\def\csname v@R9|smol3|gsm|1|ctl_s\endcsname{59}
\expandafter\def\csname v@R9|smol3|gsm|1|ctl_s|ci\endcsname{59 [57, 62]}
\expandafter\def\csname v@R9|smol3|gsm|1|ctl_s|hi\endcsname{62}
\expandafter\def\csname v@R9|smol3|gsm|1|ctl_s|lo\endcsname{57}
\expandafter\def\csname v@R9|smol3|gsm|1|ctl|ci\endcsname{60 [57, 63]}
\expandafter\def\csname v@R9|smol3|gsm|1|ctl|hi\endcsname{63}
\expandafter\def\csname v@R9|smol3|gsm|1|ctl|lo\endcsname{57}
\expandafter\def\csname v@R9|smol3|gsm|1|infl\endcsname{\textminus 0.3}
\expandafter\def\csname v@R9|smol3|gsm|1|infl_d\endcsname{+0.3}
\expandafter\def\csname v@R9|smol3|gsm|1|infl_d|ci\endcsname{+0.3 [\textminus 2.8, +3.4]}
\expandafter\def\csname v@R9|smol3|gsm|1|infl_d|hi\endcsname{+3.4}
\expandafter\def\csname v@R9|smol3|gsm|1|infl_d|lo\endcsname{\textminus 2.8}
\expandafter\def\csname v@R9|smol3|gsm|1|infl_s\endcsname{\textminus 0.6}
\expandafter\def\csname v@R9|smol3|gsm|1|infl_s|ci\endcsname{\textminus 0.6 [\textminus 5.1, +4.0]}
\expandafter\def\csname v@R9|smol3|gsm|1|infl_s|hi\endcsname{+4.0}
\expandafter\def\csname v@R9|smol3|gsm|1|infl_s|lo\endcsname{\textminus 5.1}
\expandafter\def\csname v@R9|smol3|gsm|1|infl|ci\endcsname{\textminus 0.3 [\textminus 8.8, +8.2]}
\expandafter\def\csname v@R9|smol3|gsm|1|infl|hi\endcsname{+8.2}
\expandafter\def\csname v@R9|smol3|gsm|1|infl|lo\endcsname{\textminus 8.8}
\expandafter\def\csname v@R9|smol3|gsm|1|ret\endcsname{+0.3}
\expandafter\def\csname v@R9|smol3|gsm|1|ret|ci\endcsname{+0.3 [\textminus 0.4, +1.0]}
\expandafter\def\csname v@R9|smol3|gsm|1|ret|hi\endcsname{+1.0}
\expandafter\def\csname v@R9|smol3|gsm|1|ret|lo\endcsname{\textminus 0.4}
\expandafter\def\csname v@R9|smol3|gsm|4|ctl\endcsname{57}
\expandafter\def\csname v@R9|smol3|gsm|4|ctl_d\endcsname{11}
\expandafter\def\csname v@R9|smol3|gsm|4|ctl_d|ci\endcsname{11 [4, 18]}
\expandafter\def\csname v@R9|smol3|gsm|4|ctl_d|hi\endcsname{18}
\expandafter\def\csname v@R9|smol3|gsm|4|ctl_d|lo\endcsname{4}
\expandafter\def\csname v@R9|smol3|gsm|4|ctl_s\endcsname{54}
\expandafter\def\csname v@R9|smol3|gsm|4|ctl_s|ci\endcsname{54 [52, 56]}
\expandafter\def\csname v@R9|smol3|gsm|4|ctl_s|hi\endcsname{56}
\expandafter\def\csname v@R9|smol3|gsm|4|ctl_s|lo\endcsname{52}
\expandafter\def\csname v@R9|smol3|gsm|4|ctl|ci\endcsname{57 [56, 58]}
\expandafter\def\csname v@R9|smol3|gsm|4|ctl|hi\endcsname{58}
\expandafter\def\csname v@R9|smol3|gsm|4|ctl|lo\endcsname{56}
\expandafter\def\csname v@R9|smol3|gsm|4|infl\endcsname{\textminus 1.1}
\expandafter\def\csname v@R9|smol3|gsm|4|infl_d\endcsname{\textminus 0.8}
\expandafter\def\csname v@R9|smol3|gsm|4|infl_d|ci\endcsname{\textminus 0.8 [\textminus 2.9, +1.2]}
\expandafter\def\csname v@R9|smol3|gsm|4|infl_d|hi\endcsname{+1.2}
\expandafter\def\csname v@R9|smol3|gsm|4|infl_d|lo\endcsname{\textminus 2.9}
\expandafter\def\csname v@R9|smol3|gsm|4|infl_s\endcsname{\textminus 0.3}
\expandafter\def\csname v@R9|smol3|gsm|4|infl_s|ci\endcsname{\textminus 0.3 [\textminus 1.1, +0.5]}
\expandafter\def\csname v@R9|smol3|gsm|4|infl_s|hi\endcsname{+0.5}
\expandafter\def\csname v@R9|smol3|gsm|4|infl_s|lo\endcsname{\textminus 1.1}
\expandafter\def\csname v@R9|smol3|gsm|4|infl|ci\endcsname{\textminus 1.1 [\textminus 5.3, +3.1]}
\expandafter\def\csname v@R9|smol3|gsm|4|infl|hi\endcsname{+3.1}
\expandafter\def\csname v@R9|smol3|gsm|4|infl|lo\endcsname{\textminus 5.3}
\expandafter\def\csname v@R9|smol3|gsm|4|ret\endcsname{+2.8}
\expandafter\def\csname v@R9|smol3|gsm|4|ret|ci\endcsname{+2.8 [+2.0, +3.6]}
\expandafter\def\csname v@R9|smol3|gsm|4|ret|hi\endcsname{+3.6}
\expandafter\def\csname v@R9|smol3|gsm|4|ret|lo\endcsname{+2.0}
\expandafter\def\csname v@R9|smol3|gsm|all|ctl\endcsname{59}
\expandafter\def\csname v@R9|smol3|gsm|all|ctl_d\endcsname{10}
\expandafter\def\csname v@R9|smol3|gsm|all|ctl_d|ci\endcsname{10 [10, 10]}
\expandafter\def\csname v@R9|smol3|gsm|all|ctl_d|hi\endcsname{10}
\expandafter\def\csname v@R9|smol3|gsm|all|ctl_d|lo\endcsname{10}
\expandafter\def\csname v@R9|smol3|gsm|all|ctl_s\endcsname{56}
\expandafter\def\csname v@R9|smol3|gsm|all|ctl_s|ci\endcsname{56 [54, 58]}
\expandafter\def\csname v@R9|smol3|gsm|all|ctl_s|hi\endcsname{58}
\expandafter\def\csname v@R9|smol3|gsm|all|ctl_s|lo\endcsname{54}
\expandafter\def\csname v@R9|smol3|gsm|all|ctl|ci\endcsname{59 [59, 60]}
\expandafter\def\csname v@R9|smol3|gsm|all|ctl|hi\endcsname{60}
\expandafter\def\csname v@R9|smol3|gsm|all|ctl|lo\endcsname{59}
\expandafter\def\csname v@R9|smol3|gsm|all|infl\endcsname{+0.1}
\expandafter\def\csname v@R9|smol3|gsm|all|infl_d\endcsname{\textminus 0.3}
\expandafter\def\csname v@R9|smol3|gsm|all|infl_d|ci\endcsname{\textminus 0.3 [\textminus 1.4, +0.9]}
\expandafter\def\csname v@R9|smol3|gsm|all|infl_d|hi\endcsname{+0.9}
\expandafter\def\csname v@R9|smol3|gsm|all|infl_d|lo\endcsname{\textminus 1.4}
\expandafter\def\csname v@R9|smol3|gsm|all|infl_s\endcsname{\textminus 0.2}
\expandafter\def\csname v@R9|smol3|gsm|all|infl_s|ci\endcsname{\textminus 0.2 [\textminus 2.2, +1.8]}
\expandafter\def\csname v@R9|smol3|gsm|all|infl_s|hi\endcsname{+1.8}
\expandafter\def\csname v@R9|smol3|gsm|all|infl_s|lo\endcsname{\textminus 2.2}
\expandafter\def\csname v@R9|smol3|gsm|all|infl|ci\endcsname{+0.1 [\textminus 3.6, +3.8]}
\expandafter\def\csname v@R9|smol3|gsm|all|infl|hi\endcsname{+3.8}
\expandafter\def\csname v@R9|smol3|gsm|all|infl|lo\endcsname{\textminus 3.6}
\expandafter\def\csname v@R9|smol3|gsm|all|ret\endcsname{+4.4}
\expandafter\def\csname v@R9|smol3|gsm|all|ret|ci\endcsname{+4.4 [+3.1, +5.7]}
\expandafter\def\csname v@R9|smol3|gsm|all|ret|hi\endcsname{+5.7}
\expandafter\def\csname v@R9|smol3|gsm|all|ret|lo\endcsname{+3.1}
\expandafter\def\csname v@R9|smol3|mmlu|16|ctl\endcsname{36}
\expandafter\def\csname v@R9|smol3|mmlu|16|ctl|ci\endcsname{36 [29, 43]}
\expandafter\def\csname v@R9|smol3|mmlu|16|ctl|hi\endcsname{43}
\expandafter\def\csname v@R9|smol3|mmlu|16|ctl|lo\endcsname{29}
\expandafter\def\csname v@R9|smol3|mmlu|16|infl\endcsname{+1.3}
\expandafter\def\csname v@R9|smol3|mmlu|16|infl_comp\endcsname{\textminus 0.4}
\expandafter\def\csname v@R9|smol3|mmlu|16|infl_comp|ci\endcsname{\textminus 0.4 [\textminus 5.0, +4.1]}
\expandafter\def\csname v@R9|smol3|mmlu|16|infl_comp|hi\endcsname{+4.1}
\expandafter\def\csname v@R9|smol3|mmlu|16|infl_comp|lo\endcsname{\textminus 5.0}
\expandafter\def\csname v@R9|smol3|mmlu|16|infl_know\endcsname{+2.6}
\expandafter\def\csname v@R9|smol3|mmlu|16|infl_know|ci\endcsname{+2.6 [\textminus 1.6, +6.8]}
\expandafter\def\csname v@R9|smol3|mmlu|16|infl_know|hi\endcsname{+6.8}
\expandafter\def\csname v@R9|smol3|mmlu|16|infl_know|lo\endcsname{\textminus 1.6}
\expandafter\def\csname v@R9|smol3|mmlu|16|infl|ci\endcsname{+1.3 [\textminus 0.6, +3.2]}
\expandafter\def\csname v@R9|smol3|mmlu|16|infl|hi\endcsname{+3.2}
\expandafter\def\csname v@R9|smol3|mmlu|16|infl|lo\endcsname{\textminus 0.6}
\expandafter\def\csname v@R9|smol3|mmlu|16|ret\endcsname{+8.5}
\expandafter\def\csname v@R9|smol3|mmlu|16|ret|ci\endcsname{+8.5 [+6.3, +10.7]}
\expandafter\def\csname v@R9|smol3|mmlu|16|ret|hi\endcsname{+10.7}
\expandafter\def\csname v@R9|smol3|mmlu|16|ret|lo\endcsname{+6.3}
\expandafter\def\csname v@R9|smol3|mmlu|1|ctl\endcsname{37}
\expandafter\def\csname v@R9|smol3|mmlu|1|ctl|ci\endcsname{37 [29, 45]}
\expandafter\def\csname v@R9|smol3|mmlu|1|ctl|hi\endcsname{45}
\expandafter\def\csname v@R9|smol3|mmlu|1|ctl|lo\endcsname{29}
\expandafter\def\csname v@R9|smol3|mmlu|1|infl\endcsname{+0.2}
\expandafter\def\csname v@R9|smol3|mmlu|1|infl_comp\endcsname{+0.1}
\expandafter\def\csname v@R9|smol3|mmlu|1|infl_comp|ci\endcsname{+0.1 [\textminus 4.9, +5.1]}
\expandafter\def\csname v@R9|smol3|mmlu|1|infl_comp|hi\endcsname{+5.1}
\expandafter\def\csname v@R9|smol3|mmlu|1|infl_comp|lo\endcsname{\textminus 4.9}
\expandafter\def\csname v@R9|smol3|mmlu|1|infl_know\endcsname{+0.3}
\expandafter\def\csname v@R9|smol3|mmlu|1|infl_know|ci\endcsname{+0.3 [\textminus 2.9, +3.4]}
\expandafter\def\csname v@R9|smol3|mmlu|1|infl_know|hi\endcsname{+3.4}
\expandafter\def\csname v@R9|smol3|mmlu|1|infl_know|lo\endcsname{\textminus 2.9}
\expandafter\def\csname v@R9|smol3|mmlu|1|infl|ci\endcsname{+0.2 [\textminus 3.0, +3.3]}
\expandafter\def\csname v@R9|smol3|mmlu|1|infl|hi\endcsname{+3.3}
\expandafter\def\csname v@R9|smol3|mmlu|1|infl|lo\endcsname{\textminus 3.0}
\expandafter\def\csname v@R9|smol3|mmlu|1|ret\endcsname{+1.0}
\expandafter\def\csname v@R9|smol3|mmlu|1|ret|ci\endcsname{+1.0 [\textminus 1.0, +2.9]}
\expandafter\def\csname v@R9|smol3|mmlu|1|ret|hi\endcsname{+2.9}
\expandafter\def\csname v@R9|smol3|mmlu|1|ret|lo\endcsname{\textminus 1.0}
\expandafter\def\csname v@R9|smol3|mmlu|4|ctl\endcsname{38}
\expandafter\def\csname v@R9|smol3|mmlu|4|ctl|ci\endcsname{38 [37, 40]}
\expandafter\def\csname v@R9|smol3|mmlu|4|ctl|hi\endcsname{40}
\expandafter\def\csname v@R9|smol3|mmlu|4|ctl|lo\endcsname{37}
\expandafter\def\csname v@R9|smol3|mmlu|4|infl\endcsname{\textminus 0.7}
\expandafter\def\csname v@R9|smol3|mmlu|4|infl_comp\endcsname{\textminus 1.8}
\expandafter\def\csname v@R9|smol3|mmlu|4|infl_comp|ci\endcsname{\textminus 1.8 [\textminus 9.7, +6.0]}
\expandafter\def\csname v@R9|smol3|mmlu|4|infl_comp|hi\endcsname{+6.0}
\expandafter\def\csname v@R9|smol3|mmlu|4|infl_comp|lo\endcsname{\textminus 9.7}
\expandafter\def\csname v@R9|smol3|mmlu|4|infl_know\endcsname{+0.0}
\expandafter\def\csname v@R9|smol3|mmlu|4|infl_know|ci\endcsname{+0.0 [\textminus 2.0, +2.0]}
\expandafter\def\csname v@R9|smol3|mmlu|4|infl_know|hi\endcsname{+2.0}
\expandafter\def\csname v@R9|smol3|mmlu|4|infl_know|lo\endcsname{\textminus 2.0}
\expandafter\def\csname v@R9|smol3|mmlu|4|infl|ci\endcsname{\textminus 0.7 [\textminus 2.6, +1.2]}
\expandafter\def\csname v@R9|smol3|mmlu|4|infl|hi\endcsname{+1.2}
\expandafter\def\csname v@R9|smol3|mmlu|4|infl|lo\endcsname{\textminus 2.6}
\expandafter\def\csname v@R9|smol3|mmlu|4|ret\endcsname{+2.9}
\expandafter\def\csname v@R9|smol3|mmlu|4|ret|ci\endcsname{+2.9 [+0.6, +5.2]}
\expandafter\def\csname v@R9|smol3|mmlu|4|ret|hi\endcsname{+5.2}
\expandafter\def\csname v@R9|smol3|mmlu|4|ret|lo\endcsname{+0.6}
\expandafter\def\csname v@R9|smol3|mmlu|all|ctl\endcsname{37}
\expandafter\def\csname v@R9|smol3|mmlu|all|ctl|ci\endcsname{37 [36, 38]}
\expandafter\def\csname v@R9|smol3|mmlu|all|ctl|hi\endcsname{38}
\expandafter\def\csname v@R9|smol3|mmlu|all|ctl|lo\endcsname{36}
\expandafter\def\csname v@R9|smol3|mmlu|all|infl\endcsname{+0.3}
\expandafter\def\csname v@R9|smol3|mmlu|all|infl_comp\endcsname{\textminus 0.7}
\expandafter\def\csname v@R9|smol3|mmlu|all|infl_comp|ci\endcsname{\textminus 0.7 [\textminus 6.3, +4.9]}
\expandafter\def\csname v@R9|smol3|mmlu|all|infl_comp|hi\endcsname{+4.9}
\expandafter\def\csname v@R9|smol3|mmlu|all|infl_comp|lo\endcsname{\textminus 6.3}
\expandafter\def\csname v@R9|smol3|mmlu|all|infl_know\endcsname{+0.9}
\expandafter\def\csname v@R9|smol3|mmlu|all|infl_know|ci\endcsname{+0.9 [\textminus 1.7, +3.6]}
\expandafter\def\csname v@R9|smol3|mmlu|all|infl_know|hi\endcsname{+3.6}
\expandafter\def\csname v@R9|smol3|mmlu|all|infl_know|lo\endcsname{\textminus 1.7}
\expandafter\def\csname v@R9|smol3|mmlu|all|infl|ci\endcsname{+0.3 [\textminus 1.7, +2.2]}
\expandafter\def\csname v@R9|smol3|mmlu|all|infl|hi\endcsname{+2.2}
\expandafter\def\csname v@R9|smol3|mmlu|all|infl|lo\endcsname{\textminus 1.7}
\expandafter\def\csname v@R9|smol3|mmlu|all|ret\endcsname{+4.1}
\expandafter\def\csname v@R9|smol3|mmlu|all|ret|ci\endcsname{+4.1 [+2.3, +5.9]}
\expandafter\def\csname v@R9|smol3|mmlu|all|ret|hi\endcsname{+5.9}
\expandafter\def\csname v@R9|smol3|mmlu|all|ret|lo\endcsname{+2.3}
\expandafter\def\csname v@af|R1smol3|aud_loss|g|cln\endcsname{+0.4}
\expandafter\def\csname v@af|R1smol3|aud_loss|g|cln|ci\endcsname{+0.4 [\textminus 0.7, +1.5]}
\expandafter\def\csname v@af|R1smol3|aud_loss|g|cln|hi\endcsname{+1.5}
\expandafter\def\csname v@af|R1smol3|aud_loss|g|cln|lo\endcsname{\textminus 0.7}
\expandafter\def\csname v@af|R1smol3|aud_loss|g|exp\endcsname{+3.7}
\expandafter\def\csname v@af|R1smol3|aud_loss|g|exp|ci\endcsname{+3.7 [+2.3, +5.0]}
\expandafter\def\csname v@af|R1smol3|aud_loss|g|exp|hi\endcsname{+5.0}
\expandafter\def\csname v@af|R1smol3|aud_loss|g|exp|lo\endcsname{+2.3}
\expandafter\def\csname v@af|R1smol3|aud_loss|s|cln\endcsname{+0.6}
\expandafter\def\csname v@af|R1smol3|aud_loss|s|cln|ci\endcsname{+0.6 [\textminus 0.8, +1.9]}
\expandafter\def\csname v@af|R1smol3|aud_loss|s|cln|hi\endcsname{+1.9}
\expandafter\def\csname v@af|R1smol3|aud_loss|s|cln|lo\endcsname{\textminus 0.8}
\expandafter\def\csname v@af|R1smol3|aud_loss|s|exp\endcsname{+3.4}
\expandafter\def\csname v@af|R1smol3|aud_loss|s|exp|ci\endcsname{+3.4 [+1.6, +5.3]}
\expandafter\def\csname v@af|R1smol3|aud_loss|s|exp|hi\endcsname{+5.3}
\expandafter\def\csname v@af|R1smol3|aud_loss|s|exp|lo\endcsname{+1.6}
\expandafter\def\csname v@af|R1smol3|aud_mink|g|cln\endcsname{+0.3}
\expandafter\def\csname v@af|R1smol3|aud_mink|g|cln|ci\endcsname{+0.3 [\textminus 0.5, +1.1]}
\expandafter\def\csname v@af|R1smol3|aud_mink|g|cln|hi\endcsname{+1.1}
\expandafter\def\csname v@af|R1smol3|aud_mink|g|cln|lo\endcsname{\textminus 0.5}
\expandafter\def\csname v@af|R1smol3|aud_mink|g|exp\endcsname{+3.5}
\expandafter\def\csname v@af|R1smol3|aud_mink|g|exp|ci\endcsname{+3.5 [+2.3, +4.7]}
\expandafter\def\csname v@af|R1smol3|aud_mink|g|exp|hi\endcsname{+4.7}
\expandafter\def\csname v@af|R1smol3|aud_mink|g|exp|lo\endcsname{+2.3}
\expandafter\def\csname v@af|R1smol3|aud_mink|s|cln\endcsname{+0.5}
\expandafter\def\csname v@af|R1smol3|aud_mink|s|cln|ci\endcsname{+0.5 [\textminus 0.5, +1.5]}
\expandafter\def\csname v@af|R1smol3|aud_mink|s|cln|hi\endcsname{+1.5}
\expandafter\def\csname v@af|R1smol3|aud_mink|s|cln|lo\endcsname{\textminus 0.5}
\expandafter\def\csname v@af|R1smol3|aud_mink|s|exp\endcsname{+3.1}
\expandafter\def\csname v@af|R1smol3|aud_mink|s|exp|ci\endcsname{+3.1 [+1.9, +4.4]}
\expandafter\def\csname v@af|R1smol3|aud_mink|s|exp|hi\endcsname{+4.4}
\expandafter\def\csname v@af|R1smol3|aud_mink|s|exp|lo\endcsname{+1.9}
\expandafter\def\csname v@af|R1smol3|dloss|fresh\endcsname{+141}
\expandafter\def\csname v@af|R1smol3|dloss|fresh|ci\endcsname{+141 [+130, +152]}
\expandafter\def\csname v@af|R1smol3|dloss|fresh|hi\endcsname{+152}
\expandafter\def\csname v@af|R1smol3|dloss|fresh|lo\endcsname{+130}
\expandafter\def\csname v@af|R1smol3|dloss|public\endcsname{+147}
\expandafter\def\csname v@af|R1smol3|dloss|public|ci\endcsname{+147 [+135, +160]}
\expandafter\def\csname v@af|R1smol3|dloss|public|hi\endcsname{+160}
\expandafter\def\csname v@af|R1smol3|dloss|public|lo\endcsname{+135}
\expandafter\def\csname v@af|R1smol3|dmink|fresh\endcsname{+621}
\expandafter\def\csname v@af|R1smol3|dmink|fresh|ci\endcsname{+621 [+577, +665]}
\expandafter\def\csname v@af|R1smol3|dmink|fresh|hi\endcsname{+665}
\expandafter\def\csname v@af|R1smol3|dmink|fresh|lo\endcsname{+577}
\expandafter\def\csname v@af|R1smol3|dmink|public\endcsname{+645}
\expandafter\def\csname v@af|R1smol3|dmink|public|ci\endcsname{+645 [+595, +695]}
\expandafter\def\csname v@af|R1smol3|dmink|public|hi\endcsname{+695}
\expandafter\def\csname v@af|R1smol3|dmink|public|lo\endcsname{+595}
\expandafter\def\csname v@af|R1smol3|gap_g|cln\endcsname{\textminus 4.2}
\expandafter\def\csname v@af|R1smol3|gap_g|cln|ci\endcsname{\textminus 4.2 [\textminus 8.7, +0.4]}
\expandafter\def\csname v@af|R1smol3|gap_g|cln|hi\endcsname{+0.4}
\expandafter\def\csname v@af|R1smol3|gap_g|cln|lo\endcsname{\textminus 8.7}
\expandafter\def\csname v@af|R1smol3|gap_g|exp\endcsname{+5.6}
\expandafter\def\csname v@af|R1smol3|gap_g|exp|ci\endcsname{+5.6 [\textminus 1.1, +12.2]}
\expandafter\def\csname v@af|R1smol3|gap_g|exp|hi\endcsname{+12.2}
\expandafter\def\csname v@af|R1smol3|gap_g|exp|lo\endcsname{\textminus 1.1}
\expandafter\def\csname v@af|R1smol3|gap_s|cln\endcsname{+0.7}
\expandafter\def\csname v@af|R1smol3|gap_s|cln|ci\endcsname{+0.7 [\textminus 2.0, +3.5]}
\expandafter\def\csname v@af|R1smol3|gap_s|cln|hi\endcsname{+3.5}
\expandafter\def\csname v@af|R1smol3|gap_s|cln|lo\endcsname{\textminus 2.0}
\expandafter\def\csname v@af|R1smol3|gap_s|exp\endcsname{+5.4}
\expandafter\def\csname v@af|R1smol3|gap_s|exp|ci\endcsname{+5.4 [+4.4, +6.3]}
\expandafter\def\csname v@af|R1smol3|gap_s|exp|hi\endcsname{+6.3}
\expandafter\def\csname v@af|R1smol3|gap_s|exp|lo\endcsname{+4.4}
\expandafter\def\csname v@af|R1smol3|infl_s|fresh\endcsname{+3.4}
\expandafter\def\csname v@af|R1smol3|infl_s|fresh|ci\endcsname{+3.4 [+0.7, +6.1]}
\expandafter\def\csname v@af|R1smol3|infl_s|fresh|hi\endcsname{+6.1}
\expandafter\def\csname v@af|R1smol3|infl_s|fresh|lo\endcsname{+0.7}
\expandafter\def\csname v@af|R1smol3|infl_s|public\endcsname{+8.0}
\expandafter\def\csname v@af|R1smol3|infl_s|public|ci\endcsname{+8.0 [+6.7, +9.3]}
\expandafter\def\csname v@af|R1smol3|infl_s|public|hi\endcsname{+9.3}
\expandafter\def\csname v@af|R1smol3|infl_s|public|lo\endcsname{+6.7}
\expandafter\def\csname v@af|R1smol3|infl|fresh\endcsname{+0.5}
\expandafter\def\csname v@af|R1smol3|infl|fresh|ci\endcsname{+0.5 [\textminus 2.8, +3.9]}
\expandafter\def\csname v@af|R1smol3|infl|fresh|hi\endcsname{+3.9}
\expandafter\def\csname v@af|R1smol3|infl|fresh|lo\endcsname{\textminus 2.8}
\expandafter\def\csname v@af|R1smol3|infl|public\endcsname{+10.3}
\expandafter\def\csname v@af|R1smol3|infl|public|ci\endcsname{+10.3 [+0.2, +20.4]}
\expandafter\def\csname v@af|R1smol3|infl|public|hi\endcsname{+20.4}
\expandafter\def\csname v@af|R1smol3|infl|public|lo\endcsname{+0.2}
\expandafter\def\csname v@af|R1smol3|maj\endcsname{+8.7}
\expandafter\def\csname v@af|R1smol3|maj|ci\endcsname{+8.7 [+5.6, +11.9]}
\expandafter\def\csname v@af|R1smol3|maj|hi\endcsname{+11.9}
\expandafter\def\csname v@af|R1smol3|maj|lo\endcsname{+5.6}
\expandafter\def\csname v@af|R1smol3|n_cln\endcsname{+75.5}
\expandafter\def\csname v@af|R1smol3|n_cln|ci\endcsname{+75.5 [+75.5, +75.5]}
\expandafter\def\csname v@af|R1smol3|n_cln|hi\endcsname{+75.5}
\expandafter\def\csname v@af|R1smol3|n_cln|lo\endcsname{+75.5}
\expandafter\def\csname v@af|R1smol3|n_exp\endcsname{+75.5}
\expandafter\def\csname v@af|R1smol3|n_exp|ci\endcsname{+75.5 [+75.5, +75.5]}
\expandafter\def\csname v@af|R1smol3|n_exp|hi\endcsname{+75.5}
\expandafter\def\csname v@af|R1smol3|n_exp|lo\endcsname{+75.5}
\expandafter\def\csname v@af|R1smol3|p_cov\endcsname{+1.0}
\expandafter\def\csname v@af|R1smol3|p_cov|ci\endcsname{+1.0 [+1.0, +1.0]}
\expandafter\def\csname v@af|R1smol3|p_cov|hi\endcsname{+1.0}
\expandafter\def\csname v@af|R1smol3|p_cov|lo\endcsname{+1.0}
\expandafter\def\csname v@af|R1smol3|pw_g\endcsname{+18.6}
\expandafter\def\csname v@af|R1smol3|pw_g|ci\endcsname{+18.6 [+11.0, +26.2]}
\expandafter\def\csname v@af|R1smol3|pw_g|hi\endcsname{+26.2}
\expandafter\def\csname v@af|R1smol3|pw_g|lo\endcsname{+11.0}
\expandafter\def\csname v@af|R1smol3|pw_n\endcsname{+147.0}
\expandafter\def\csname v@af|R1smol3|pw_n|ci\endcsname{+147.0 [+147.0, +147.0]}
\expandafter\def\csname v@af|R1smol3|pw_n|hi\endcsname{+147.0}
\expandafter\def\csname v@af|R1smol3|pw_n|lo\endcsname{+147.0}
\expandafter\def\csname v@af|R1smol3|pw_s\endcsname{+10.8}
\expandafter\def\csname v@af|R1smol3|pw_s|ci\endcsname{+10.8 [+9.9, +11.6]}
\expandafter\def\csname v@af|R1smol3|pw_s|hi\endcsname{+11.6}
\expandafter\def\csname v@af|R1smol3|pw_s|lo\endcsname{+9.9}
\expandafter\def\csname v@af|R1smol3|ratio_infl_s\endcsname{0.42}
\expandafter\def\csname v@af|R1smol3|ratio_infl_s|ci\endcsname{0.42 [0.14, 0.70]}
\expandafter\def\csname v@af|R1smol3|ratio_infl_s|hi\endcsname{0.70}
\expandafter\def\csname v@af|R1smol3|ratio_infl_s|lo\endcsname{0.14}
\expandafter\def\csname v@af|R1smol3|ratio_loss\endcsname{0.96}
\expandafter\def\csname v@af|R1smol3|ratio_loss|ci\endcsname{0.96 [0.95, 0.97]}
\expandafter\def\csname v@af|R1smol3|ratio_loss|hi\endcsname{0.97}
\expandafter\def\csname v@af|R1smol3|ratio_loss|lo\endcsname{0.95}
\expandafter\def\csname v@af|R1smol3|s\endcsname{+8.2}
\expandafter\def\csname v@af|R1smol3|s|ci\endcsname{+8.2 [+7.2, +9.2]}
\expandafter\def\csname v@af|R1smol3|s|hi\endcsname{+9.2}
\expandafter\def\csname v@af|R1smol3|s|lo\endcsname{+7.2}
\expandafter\def\csname v@af|R1smol3|truth_g|cln\endcsname{\textminus 10.3}
\expandafter\def\csname v@af|R1smol3|truth_g|cln|ci\endcsname{\textminus 10.3 [\textminus 20.4, \textminus 0.2]}
\expandafter\def\csname v@af|R1smol3|truth_g|cln|hi\endcsname{\textminus 0.2}
\expandafter\def\csname v@af|R1smol3|truth_g|cln|lo\endcsname{\textminus 20.4}
\expandafter\def\csname v@af|R1smol3|truth_g|exp\endcsname{+10.3}
\expandafter\def\csname v@af|R1smol3|truth_g|exp|ci\endcsname{+10.3 [+0.2, +20.4]}
\expandafter\def\csname v@af|R1smol3|truth_g|exp|hi\endcsname{+20.4}
\expandafter\def\csname v@af|R1smol3|truth_g|exp|lo\endcsname{+0.2}
\expandafter\def\csname v@af|R1smol3|truth_s|cln\endcsname{\textminus 8.0}
\expandafter\def\csname v@af|R1smol3|truth_s|cln|ci\endcsname{\textminus 8.0 [\textminus 9.3, \textminus 6.7]}
\expandafter\def\csname v@af|R1smol3|truth_s|cln|hi\endcsname{\textminus 6.7}
\expandafter\def\csname v@af|R1smol3|truth_s|cln|lo\endcsname{\textminus 9.3}
\expandafter\def\csname v@af|R1smol3|truth_s|exp\endcsname{+8.0}
\expandafter\def\csname v@af|R1smol3|truth_s|exp|ci\endcsname{+8.0 [+6.7, +9.3]}
\expandafter\def\csname v@af|R1smol3|truth_s|exp|hi\endcsname{+9.3}
\expandafter\def\csname v@af|R1smol3|truth_s|exp|lo\endcsname{+6.7}
\expandafter\def\csname v@af|R6qw4|aud_loss|g|cln\endcsname{+0.8}
\expandafter\def\csname v@af|R6qw4|aud_loss|g|cln|ci\endcsname{+0.8 [+0.4, +1.3]}
\expandafter\def\csname v@af|R6qw4|aud_loss|g|cln|hi\endcsname{+1.3}
\expandafter\def\csname v@af|R6qw4|aud_loss|g|cln|lo\endcsname{+0.4}
\expandafter\def\csname v@af|R6qw4|aud_loss|g|exp\endcsname{+1.2}
\expandafter\def\csname v@af|R6qw4|aud_loss|g|exp|ci\endcsname{+1.2 [\textminus 2.3, +4.7]}
\expandafter\def\csname v@af|R6qw4|aud_loss|g|exp|hi\endcsname{+4.7}
\expandafter\def\csname v@af|R6qw4|aud_loss|g|exp|lo\endcsname{\textminus 2.3}
\expandafter\def\csname v@af|R6qw4|aud_loss|s|cln\endcsname{+1.0}
\expandafter\def\csname v@af|R6qw4|aud_loss|s|cln|ci\endcsname{+1.0 [+0.5, +1.6]}
\expandafter\def\csname v@af|R6qw4|aud_loss|s|cln|hi\endcsname{+1.6}
\expandafter\def\csname v@af|R6qw4|aud_loss|s|cln|lo\endcsname{+0.5}
\expandafter\def\csname v@af|R6qw4|aud_loss|s|exp\endcsname{+1.4}
\expandafter\def\csname v@af|R6qw4|aud_loss|s|exp|ci\endcsname{+1.4 [\textminus 1.2, +4.0]}
\expandafter\def\csname v@af|R6qw4|aud_loss|s|exp|hi\endcsname{+4.0}
\expandafter\def\csname v@af|R6qw4|aud_loss|s|exp|lo\endcsname{\textminus 1.2}
\expandafter\def\csname v@af|R6qw4|aud_mink|g|cln\endcsname{+0.8}
\expandafter\def\csname v@af|R6qw4|aud_mink|g|cln|ci\endcsname{+0.8 [+0.4, +1.3]}
\expandafter\def\csname v@af|R6qw4|aud_mink|g|cln|hi\endcsname{+1.3}
\expandafter\def\csname v@af|R6qw4|aud_mink|g|cln|lo\endcsname{+0.4}
\expandafter\def\csname v@af|R6qw4|aud_mink|g|exp\endcsname{+1.4}
\expandafter\def\csname v@af|R6qw4|aud_mink|g|exp|ci\endcsname{+1.4 [\textminus 2.5, +5.3]}
\expandafter\def\csname v@af|R6qw4|aud_mink|g|exp|hi\endcsname{+5.3}
\expandafter\def\csname v@af|R6qw4|aud_mink|g|exp|lo\endcsname{\textminus 2.5}
\expandafter\def\csname v@af|R6qw4|aud_mink|s|cln\endcsname{+1.0}
\expandafter\def\csname v@af|R6qw4|aud_mink|s|cln|ci\endcsname{+1.0 [+0.5, +1.6]}
\expandafter\def\csname v@af|R6qw4|aud_mink|s|cln|hi\endcsname{+1.6}
\expandafter\def\csname v@af|R6qw4|aud_mink|s|cln|lo\endcsname{+0.5}
\expandafter\def\csname v@af|R6qw4|aud_mink|s|exp\endcsname{+1.5}
\expandafter\def\csname v@af|R6qw4|aud_mink|s|exp|ci\endcsname{+1.5 [\textminus 1.3, +4.4]}
\expandafter\def\csname v@af|R6qw4|aud_mink|s|exp|hi\endcsname{+4.4}
\expandafter\def\csname v@af|R6qw4|aud_mink|s|exp|lo\endcsname{\textminus 1.3}
\expandafter\def\csname v@af|R6qw4|dloss|fresh\endcsname{+64}
\expandafter\def\csname v@af|R6qw4|dloss|fresh|ci\endcsname{+64 [+55, +74]}
\expandafter\def\csname v@af|R6qw4|dloss|fresh|hi\endcsname{+74}
\expandafter\def\csname v@af|R6qw4|dloss|fresh|lo\endcsname{+55}
\expandafter\def\csname v@af|R6qw4|dloss|public\endcsname{+67}
\expandafter\def\csname v@af|R6qw4|dloss|public|ci\endcsname{+67 [+57, +77]}
\expandafter\def\csname v@af|R6qw4|dloss|public|hi\endcsname{+77}
\expandafter\def\csname v@af|R6qw4|dloss|public|lo\endcsname{+57}
\expandafter\def\csname v@af|R6qw4|dmink|fresh\endcsname{+296}
\expandafter\def\csname v@af|R6qw4|dmink|fresh|ci\endcsname{+296 [+248, +345]}
\expandafter\def\csname v@af|R6qw4|dmink|fresh|hi\endcsname{+345}
\expandafter\def\csname v@af|R6qw4|dmink|fresh|lo\endcsname{+248}
\expandafter\def\csname v@af|R6qw4|dmink|public\endcsname{+309}
\expandafter\def\csname v@af|R6qw4|dmink|public|ci\endcsname{+309 [+262, +355]}
\expandafter\def\csname v@af|R6qw4|dmink|public|hi\endcsname{+355}
\expandafter\def\csname v@af|R6qw4|dmink|public|lo\endcsname{+262}
\expandafter\def\csname v@af|R6qw4|gap_g|cln\endcsname{+1.8}
\expandafter\def\csname v@af|R6qw4|gap_g|cln|ci\endcsname{+1.8 [\textminus 7.7, +11.4]}
\expandafter\def\csname v@af|R6qw4|gap_g|cln|hi\endcsname{+11.4}
\expandafter\def\csname v@af|R6qw4|gap_g|cln|lo\endcsname{\textminus 7.7}
\expandafter\def\csname v@af|R6qw4|gap_g|exp\endcsname{+1.0}
\expandafter\def\csname v@af|R6qw4|gap_g|exp|ci\endcsname{+1.0 [\textminus 4.0, +5.9]}
\expandafter\def\csname v@af|R6qw4|gap_g|exp|hi\endcsname{+5.9}
\expandafter\def\csname v@af|R6qw4|gap_g|exp|lo\endcsname{\textminus 4.0}
\expandafter\def\csname v@af|R6qw4|gap_s|cln\endcsname{+0.5}
\expandafter\def\csname v@af|R6qw4|gap_s|cln|ci\endcsname{+0.5 [\textminus 1.6, +2.5]}
\expandafter\def\csname v@af|R6qw4|gap_s|cln|hi\endcsname{+2.5}
\expandafter\def\csname v@af|R6qw4|gap_s|cln|lo\endcsname{\textminus 1.6}
\expandafter\def\csname v@af|R6qw4|gap_s|exp\endcsname{+0.6}
\expandafter\def\csname v@af|R6qw4|gap_s|exp|ci\endcsname{+0.6 [\textminus 2.6, +3.7]}
\expandafter\def\csname v@af|R6qw4|gap_s|exp|hi\endcsname{+3.7}
\expandafter\def\csname v@af|R6qw4|gap_s|exp|lo\endcsname{\textminus 2.6}
\expandafter\def\csname v@af|R6qw4|infl_s|fresh\endcsname{+1.7}
\expandafter\def\csname v@af|R6qw4|infl_s|fresh|ci\endcsname{+1.7 [\textminus 1.4, +4.8]}
\expandafter\def\csname v@af|R6qw4|infl_s|fresh|hi\endcsname{+4.8}
\expandafter\def\csname v@af|R6qw4|infl_s|fresh|lo\endcsname{\textminus 1.4}
\expandafter\def\csname v@af|R6qw4|infl_s|public\endcsname{+1.8}
\expandafter\def\csname v@af|R6qw4|infl_s|public|ci\endcsname{+1.8 [\textminus 2.5, +6.1]}
\expandafter\def\csname v@af|R6qw4|infl_s|public|hi\endcsname{+6.1}
\expandafter\def\csname v@af|R6qw4|infl_s|public|lo\endcsname{\textminus 2.5}
\expandafter\def\csname v@af|R6qw4|infl|fresh\endcsname{+0.7}
\expandafter\def\csname v@af|R6qw4|infl|fresh|ci\endcsname{+0.7 [\textminus 8.6, +10.1]}
\expandafter\def\csname v@af|R6qw4|infl|fresh|hi\endcsname{+10.1}
\expandafter\def\csname v@af|R6qw4|infl|fresh|lo\endcsname{\textminus 8.6}
\expandafter\def\csname v@af|R6qw4|infl|public\endcsname{\textminus 0.1}
\expandafter\def\csname v@af|R6qw4|infl|public|ci\endcsname{\textminus 0.1 [\textminus 6.5, +6.3]}
\expandafter\def\csname v@af|R6qw4|infl|public|hi\endcsname{+6.3}
\expandafter\def\csname v@af|R6qw4|infl|public|lo\endcsname{\textminus 6.5}
\expandafter\def\csname v@af|R6qw4|maj\endcsname{+1.1}
\expandafter\def\csname v@af|R6qw4|maj|ci\endcsname{+1.1 [\textminus 1.9, +4.1]}
\expandafter\def\csname v@af|R6qw4|maj|hi\endcsname{+4.1}
\expandafter\def\csname v@af|R6qw4|maj|lo\endcsname{\textminus 1.9}
\expandafter\def\csname v@af|R6qw4|n_cln\endcsname{+75.5}
\expandafter\def\csname v@af|R6qw4|n_cln|ci\endcsname{+75.5 [+75.5, +75.5]}
\expandafter\def\csname v@af|R6qw4|n_cln|hi\endcsname{+75.5}
\expandafter\def\csname v@af|R6qw4|n_cln|lo\endcsname{+75.5}
\expandafter\def\csname v@af|R6qw4|n_exp\endcsname{+75.5}
\expandafter\def\csname v@af|R6qw4|n_exp|ci\endcsname{+75.5 [+75.5, +75.5]}
\expandafter\def\csname v@af|R6qw4|n_exp|hi\endcsname{+75.5}
\expandafter\def\csname v@af|R6qw4|n_exp|lo\endcsname{+75.5}
\expandafter\def\csname v@af|R6qw4|p_cov\endcsname{+1.0}
\expandafter\def\csname v@af|R6qw4|p_cov|ci\endcsname{+1.0 [+1.0, +1.0]}
\expandafter\def\csname v@af|R6qw4|p_cov|hi\endcsname{+1.0}
\expandafter\def\csname v@af|R6qw4|p_cov|lo\endcsname{+1.0}
\expandafter\def\csname v@af|R6qw4|pw_g\endcsname{+7.1}
\expandafter\def\csname v@af|R6qw4|pw_g|ci\endcsname{+7.1 [+3.6, +10.7]}
\expandafter\def\csname v@af|R6qw4|pw_g|hi\endcsname{+10.7}
\expandafter\def\csname v@af|R6qw4|pw_g|lo\endcsname{+3.6}
\expandafter\def\csname v@af|R6qw4|pw_n\endcsname{+70.0}
\expandafter\def\csname v@af|R6qw4|pw_n|ci\endcsname{+70.0 [+70.0, +70.0]}
\expandafter\def\csname v@af|R6qw4|pw_n|hi\endcsname{+70.0}
\expandafter\def\csname v@af|R6qw4|pw_n|lo\endcsname{+70.0}
\expandafter\def\csname v@af|R6qw4|pw_s\endcsname{+6.5}
\expandafter\def\csname v@af|R6qw4|pw_s|ci\endcsname{+6.5 [+5.1, +7.9]}
\expandafter\def\csname v@af|R6qw4|pw_s|hi\endcsname{+7.9}
\expandafter\def\csname v@af|R6qw4|pw_s|lo\endcsname{+5.1}
\expandafter\def\csname v@af|R6qw4|ratio_infl_s\endcsname{\textminus 0.75}
\expandafter\def\csname v@af|R6qw4|ratio_infl_s|ci\endcsname{\textminus 0.75 [\textminus 8.00, 6.50]}
\expandafter\def\csname v@af|R6qw4|ratio_infl_s|hi\endcsname{6.50}
\expandafter\def\csname v@af|R6qw4|ratio_infl_s|lo\endcsname{\textminus 8.00}
\expandafter\def\csname v@af|R6qw4|ratio_loss\endcsname{0.96}
\expandafter\def\csname v@af|R6qw4|ratio_loss|ci\endcsname{0.96 [0.95, 0.96]}
\expandafter\def\csname v@af|R6qw4|ratio_loss|hi\endcsname{0.96}
\expandafter\def\csname v@af|R6qw4|ratio_loss|lo\endcsname{0.95}
\expandafter\def\csname v@af|R6qw4|s\endcsname{+3.0}
\expandafter\def\csname v@af|R6qw4|s|ci\endcsname{+3.0 [+2.4, +3.6]}
\expandafter\def\csname v@af|R6qw4|s|hi\endcsname{+3.6}
\expandafter\def\csname v@af|R6qw4|s|lo\endcsname{+2.4}
\expandafter\def\csname v@af|R6qw4|truth_g|cln\endcsname{+0.1}
\expandafter\def\csname v@af|R6qw4|truth_g|cln|ci\endcsname{+0.1 [\textminus 6.3, +6.5]}
\expandafter\def\csname v@af|R6qw4|truth_g|cln|hi\endcsname{+6.5}
\expandafter\def\csname v@af|R6qw4|truth_g|cln|lo\endcsname{\textminus 6.3}
\expandafter\def\csname v@af|R6qw4|truth_g|exp\endcsname{\textminus 0.1}
\expandafter\def\csname v@af|R6qw4|truth_g|exp|ci\endcsname{\textminus 0.1 [\textminus 6.5, +6.3]}
\expandafter\def\csname v@af|R6qw4|truth_g|exp|hi\endcsname{+6.3}
\expandafter\def\csname v@af|R6qw4|truth_g|exp|lo\endcsname{\textminus 6.5}
\expandafter\def\csname v@af|R6qw4|truth_s|cln\endcsname{\textminus 1.8}
\expandafter\def\csname v@af|R6qw4|truth_s|cln|ci\endcsname{\textminus 1.8 [\textminus 6.1, +2.5]}
\expandafter\def\csname v@af|R6qw4|truth_s|cln|hi\endcsname{+2.5}
\expandafter\def\csname v@af|R6qw4|truth_s|cln|lo\endcsname{\textminus 6.1}
\expandafter\def\csname v@af|R6qw4|truth_s|exp\endcsname{+1.8}
\expandafter\def\csname v@af|R6qw4|truth_s|exp|ci\endcsname{+1.8 [\textminus 2.5, +6.1]}
\expandafter\def\csname v@af|R6qw4|truth_s|exp|hi\endcsname{+6.1}
\expandafter\def\csname v@af|R6qw4|truth_s|exp|lo\endcsname{\textminus 2.5}
\expandafter\def\csname v@af|R9gra8|maj\endcsname{+1.5}
\expandafter\def\csname v@af|R9gra8|maj|ci\endcsname{+1.5 [+0.5, +2.6]}
\expandafter\def\csname v@af|R9gra8|maj|hi\endcsname{+2.6}
\expandafter\def\csname v@af|R9gra8|maj|lo\endcsname{+0.5}
\expandafter\def\csname v@af|R9gra8|p_cov\endcsname{+1.0}
\expandafter\def\csname v@af|R9gra8|p_cov|ci\endcsname{+1.0 [+1.0, +1.0]}
\expandafter\def\csname v@af|R9gra8|p_cov|hi\endcsname{+1.0}
\expandafter\def\csname v@af|R9gra8|p_cov|lo\endcsname{+1.0}
\expandafter\def\csname v@af|R9gra8|pw_g\endcsname{+5.4}
\expandafter\def\csname v@af|R9gra8|pw_g|ci\endcsname{+5.4 [\textminus 8.0, +18.8]}
\expandafter\def\csname v@af|R9gra8|pw_g|hi\endcsname{+18.8}
\expandafter\def\csname v@af|R9gra8|pw_g|lo\endcsname{\textminus 8.0}
\expandafter\def\csname v@af|R9gra8|pw_n\endcsname{+37.0}
\expandafter\def\csname v@af|R9gra8|pw_n|ci\endcsname{+37.0 [+37.0, +37.0]}
\expandafter\def\csname v@af|R9gra8|pw_n|hi\endcsname{+37.0}
\expandafter\def\csname v@af|R9gra8|pw_n|lo\endcsname{+37.0}
\expandafter\def\csname v@af|R9gra8|pw_s\endcsname{+1.0}
\expandafter\def\csname v@af|R9gra8|pw_s|ci\endcsname{+1.0 [\textminus 11.3, +13.4]}
\expandafter\def\csname v@af|R9gra8|pw_s|hi\endcsname{+13.4}
\expandafter\def\csname v@af|R9gra8|pw_s|lo\endcsname{\textminus 11.3}
\expandafter\def\csname v@af|R9gra8|s\endcsname{+0.5}
\expandafter\def\csname v@af|R9gra8|s|ci\endcsname{+0.5 [\textminus 0.7, +1.7]}
\expandafter\def\csname v@af|R9gra8|s|hi\endcsname{+1.7}
\expandafter\def\csname v@af|R9gra8|s|lo\endcsname{\textminus 0.7}
\expandafter\def\csname v@af|R9pooled|maj\endcsname{+0.4}
\expandafter\def\csname v@af|R9pooled|maj|ci\endcsname{+0.4 [\textminus 0.8, +1.6]}
\expandafter\def\csname v@af|R9pooled|maj|hi\endcsname{+1.6}
\expandafter\def\csname v@af|R9pooled|maj|lo\endcsname{\textminus 0.8}
\expandafter\def\csname v@af|R9pooled|pw_g\endcsname{+1.3}
\expandafter\def\csname v@af|R9pooled|pw_g|ci\endcsname{+1.3 [\textminus 1.9, +4.6]}
\expandafter\def\csname v@af|R9pooled|pw_g|hi\endcsname{+4.6}
\expandafter\def\csname v@af|R9pooled|pw_g|lo\endcsname{\textminus 1.9}
\expandafter\def\csname v@af|R9pooled|pw_s\endcsname{\textminus 0.2}
\expandafter\def\csname v@af|R9pooled|pw_s|ci\endcsname{\textminus 0.2 [\textminus 2.5, +2.1]}
\expandafter\def\csname v@af|R9pooled|pw_s|hi\endcsname{+2.1}
\expandafter\def\csname v@af|R9pooled|pw_s|lo\endcsname{\textminus 2.5}
\expandafter\def\csname v@af|R9pooled|s\endcsname{\textminus 0.2}
\expandafter\def\csname v@af|R9pooled|s|ci\endcsname{\textminus 0.2 [\textminus 0.8, +0.4]}
\expandafter\def\csname v@af|R9pooled|s|hi\endcsname{+0.4}
\expandafter\def\csname v@af|R9pooled|s|lo\endcsname{\textminus 0.8}
\expandafter\def\csname v@af|R9qw4|aud_loss|g|cln\endcsname{+1.1}
\expandafter\def\csname v@af|R9qw4|aud_loss|g|cln|ci\endcsname{+1.1 [+0.9, +1.3]}
\expandafter\def\csname v@af|R9qw4|aud_loss|g|cln|hi\endcsname{+1.3}
\expandafter\def\csname v@af|R9qw4|aud_loss|g|cln|lo\endcsname{+0.9}
\expandafter\def\csname v@af|R9qw4|aud_loss|g|exp\endcsname{+1.3}
\expandafter\def\csname v@af|R9qw4|aud_loss|g|exp|ci\endcsname{+1.3 [+0.8, +1.8]}
\expandafter\def\csname v@af|R9qw4|aud_loss|g|exp|hi\endcsname{+1.8}
\expandafter\def\csname v@af|R9qw4|aud_loss|g|exp|lo\endcsname{+0.8}
\expandafter\def\csname v@af|R9qw4|aud_loss|s|cln\endcsname{+1.4}
\expandafter\def\csname v@af|R9qw4|aud_loss|s|cln|ci\endcsname{+1.4 [+1.1, +1.7]}
\expandafter\def\csname v@af|R9qw4|aud_loss|s|cln|hi\endcsname{+1.7}
\expandafter\def\csname v@af|R9qw4|aud_loss|s|cln|lo\endcsname{+1.1}
\expandafter\def\csname v@af|R9qw4|aud_loss|s|exp\endcsname{+1.4}
\expandafter\def\csname v@af|R9qw4|aud_loss|s|exp|ci\endcsname{+1.4 [+1.2, +1.5]}
\expandafter\def\csname v@af|R9qw4|aud_loss|s|exp|hi\endcsname{+1.5}
\expandafter\def\csname v@af|R9qw4|aud_loss|s|exp|lo\endcsname{+1.2}
\expandafter\def\csname v@af|R9qw4|aud_mink|g|cln\endcsname{+1.1}
\expandafter\def\csname v@af|R9qw4|aud_mink|g|cln|ci\endcsname{+1.1 [+0.9, +1.3]}
\expandafter\def\csname v@af|R9qw4|aud_mink|g|cln|hi\endcsname{+1.3}
\expandafter\def\csname v@af|R9qw4|aud_mink|g|cln|lo\endcsname{+0.9}
\expandafter\def\csname v@af|R9qw4|aud_mink|g|exp\endcsname{+1.3}
\expandafter\def\csname v@af|R9qw4|aud_mink|g|exp|ci\endcsname{+1.3 [+0.8, +1.8]}
\expandafter\def\csname v@af|R9qw4|aud_mink|g|exp|hi\endcsname{+1.8}
\expandafter\def\csname v@af|R9qw4|aud_mink|g|exp|lo\endcsname{+0.8}
\expandafter\def\csname v@af|R9qw4|aud_mink|s|cln\endcsname{+1.4}
\expandafter\def\csname v@af|R9qw4|aud_mink|s|cln|ci\endcsname{+1.4 [+1.1, +1.7]}
\expandafter\def\csname v@af|R9qw4|aud_mink|s|cln|hi\endcsname{+1.7}
\expandafter\def\csname v@af|R9qw4|aud_mink|s|cln|lo\endcsname{+1.1}
\expandafter\def\csname v@af|R9qw4|aud_mink|s|exp\endcsname{+1.4}
\expandafter\def\csname v@af|R9qw4|aud_mink|s|exp|ci\endcsname{+1.4 [+1.2, +1.5]}
\expandafter\def\csname v@af|R9qw4|aud_mink|s|exp|hi\endcsname{+1.5}
\expandafter\def\csname v@af|R9qw4|aud_mink|s|exp|lo\endcsname{+1.2}
\expandafter\def\csname v@af|R9qw4|dloss|fresh\endcsname{+8}
\expandafter\def\csname v@af|R9qw4|dloss|fresh|ci\endcsname{+8 [+7, +9]}
\expandafter\def\csname v@af|R9qw4|dloss|fresh|hi\endcsname{+9}
\expandafter\def\csname v@af|R9qw4|dloss|fresh|lo\endcsname{+7}
\expandafter\def\csname v@af|R9qw4|dloss|public\endcsname{+9}
\expandafter\def\csname v@af|R9qw4|dloss|public|ci\endcsname{+9 [+7, +10]}
\expandafter\def\csname v@af|R9qw4|dloss|public|hi\endcsname{+10}
\expandafter\def\csname v@af|R9qw4|dloss|public|lo\endcsname{+7}
\expandafter\def\csname v@af|R9qw4|dmink|fresh\endcsname{+39}
\expandafter\def\csname v@af|R9qw4|dmink|fresh|ci\endcsname{+39 [+34, +44]}
\expandafter\def\csname v@af|R9qw4|dmink|fresh|hi\endcsname{+44}
\expandafter\def\csname v@af|R9qw4|dmink|fresh|lo\endcsname{+34}
\expandafter\def\csname v@af|R9qw4|dmink|public\endcsname{+40}
\expandafter\def\csname v@af|R9qw4|dmink|public|ci\endcsname{+40 [+32, +49]}
\expandafter\def\csname v@af|R9qw4|dmink|public|hi\endcsname{+49}
\expandafter\def\csname v@af|R9qw4|dmink|public|lo\endcsname{+32}
\expandafter\def\csname v@af|R9qw4|gap_g|cln\endcsname{+2.2}
\expandafter\def\csname v@af|R9qw4|gap_g|cln|ci\endcsname{+2.2 [+0.3, +4.1]}
\expandafter\def\csname v@af|R9qw4|gap_g|cln|hi\endcsname{+4.1}
\expandafter\def\csname v@af|R9qw4|gap_g|cln|lo\endcsname{+0.3}
\expandafter\def\csname v@af|R9qw4|gap_g|exp\endcsname{+2.0}
\expandafter\def\csname v@af|R9qw4|gap_g|exp|ci\endcsname{+2.0 [\textminus 3.8, +7.7]}
\expandafter\def\csname v@af|R9qw4|gap_g|exp|hi\endcsname{+7.7}
\expandafter\def\csname v@af|R9qw4|gap_g|exp|lo\endcsname{\textminus 3.8}
\expandafter\def\csname v@af|R9qw4|gap_s|cln\endcsname{\textminus 0.3}
\expandafter\def\csname v@af|R9qw4|gap_s|cln|ci\endcsname{\textminus 0.3 [\textminus 1.4, +0.9]}
\expandafter\def\csname v@af|R9qw4|gap_s|cln|hi\endcsname{+0.9}
\expandafter\def\csname v@af|R9qw4|gap_s|cln|lo\endcsname{\textminus 1.4}
\expandafter\def\csname v@af|R9qw4|gap_s|exp\endcsname{+0.7}
\expandafter\def\csname v@af|R9qw4|gap_s|exp|ci\endcsname{+0.7 [\textminus 1.7, +3.0]}
\expandafter\def\csname v@af|R9qw4|gap_s|exp|hi\endcsname{+3.0}
\expandafter\def\csname v@af|R9qw4|gap_s|exp|lo\endcsname{\textminus 1.7}
\expandafter\def\csname v@af|R9qw4|infl_s|fresh\endcsname{\textminus 0.1}
\expandafter\def\csname v@af|R9qw4|infl_s|fresh|ci\endcsname{\textminus 0.1 [\textminus 1.3, +1.0]}
\expandafter\def\csname v@af|R9qw4|infl_s|fresh|hi\endcsname{+1.0}
\expandafter\def\csname v@af|R9qw4|infl_s|fresh|lo\endcsname{\textminus 1.3}
\expandafter\def\csname v@af|R9qw4|infl_s|public\endcsname{+0.8}
\expandafter\def\csname v@af|R9qw4|infl_s|public|ci\endcsname{+0.8 [\textminus 1.3, +2.8]}
\expandafter\def\csname v@af|R9qw4|infl_s|public|hi\endcsname{+2.8}
\expandafter\def\csname v@af|R9qw4|infl_s|public|lo\endcsname{\textminus 1.3}
\expandafter\def\csname v@af|R9qw4|infl|fresh\endcsname{\textminus 0.3}
\expandafter\def\csname v@af|R9qw4|infl|fresh|ci\endcsname{\textminus 0.3 [\textminus 2.2, +1.6]}
\expandafter\def\csname v@af|R9qw4|infl|fresh|hi\endcsname{+1.6}
\expandafter\def\csname v@af|R9qw4|infl|fresh|lo\endcsname{\textminus 2.2}
\expandafter\def\csname v@af|R9qw4|infl|public\endcsname{\textminus 0.6}
\expandafter\def\csname v@af|R9qw4|infl|public|ci\endcsname{\textminus 0.6 [\textminus 6.2, +5.0]}
\expandafter\def\csname v@af|R9qw4|infl|public|hi\endcsname{+5.0}
\expandafter\def\csname v@af|R9qw4|infl|public|lo\endcsname{\textminus 6.2}
\expandafter\def\csname v@af|R9qw4|maj\endcsname{\textminus 1.1}
\expandafter\def\csname v@af|R9qw4|maj|ci\endcsname{\textminus 1.1 [\textminus 2.3, +0.1]}
\expandafter\def\csname v@af|R9qw4|maj|hi\endcsname{+0.1}
\expandafter\def\csname v@af|R9qw4|maj|lo\endcsname{\textminus 2.3}
\expandafter\def\csname v@af|R9qw4|n_cln\endcsname{+75.5}
\expandafter\def\csname v@af|R9qw4|n_cln|ci\endcsname{+75.5 [+75.5, +75.5]}
\expandafter\def\csname v@af|R9qw4|n_cln|hi\endcsname{+75.5}
\expandafter\def\csname v@af|R9qw4|n_cln|lo\endcsname{+75.5}
\expandafter\def\csname v@af|R9qw4|n_exp\endcsname{+75.5}
\expandafter\def\csname v@af|R9qw4|n_exp|ci\endcsname{+75.5 [+75.5, +75.5]}
\expandafter\def\csname v@af|R9qw4|n_exp|hi\endcsname{+75.5}
\expandafter\def\csname v@af|R9qw4|n_exp|lo\endcsname{+75.5}
\expandafter\def\csname v@af|R9qw4|p_cov\endcsname{+1.0}
\expandafter\def\csname v@af|R9qw4|p_cov|ci\endcsname{+1.0 [+1.0, +1.0]}
\expandafter\def\csname v@af|R9qw4|p_cov|hi\endcsname{+1.0}
\expandafter\def\csname v@af|R9qw4|p_cov|lo\endcsname{+1.0}
\expandafter\def\csname v@af|R9qw4|pw_g\endcsname{\textminus 1.0}
\expandafter\def\csname v@af|R9qw4|pw_g|ci\endcsname{\textminus 1.0 [\textminus 5.1, +3.1]}
\expandafter\def\csname v@af|R9qw4|pw_g|hi\endcsname{+3.1}
\expandafter\def\csname v@af|R9qw4|pw_g|lo\endcsname{\textminus 5.1}
\expandafter\def\csname v@af|R9qw4|pw_n\endcsname{+70.0}
\expandafter\def\csname v@af|R9qw4|pw_n|ci\endcsname{+70.0 [+70.0, +70.0]}
\expandafter\def\csname v@af|R9qw4|pw_n|hi\endcsname{+70.0}
\expandafter\def\csname v@af|R9qw4|pw_n|lo\endcsname{+70.0}
\expandafter\def\csname v@af|R9qw4|pw_s\endcsname{\textminus 1.9}
\expandafter\def\csname v@af|R9qw4|pw_s|ci\endcsname{\textminus 1.9 [\textminus 6.6, +2.8]}
\expandafter\def\csname v@af|R9qw4|pw_s|hi\endcsname{+2.8}
\expandafter\def\csname v@af|R9qw4|pw_s|lo\endcsname{\textminus 6.6}
\expandafter\def\csname v@af|R9qw4|ratio_infl_s\endcsname{0.90}
\expandafter\def\csname v@af|R9qw4|ratio_infl_s|ci\endcsname{0.90 [\textminus 3.50, 5.29]}
\expandafter\def\csname v@af|R9qw4|ratio_infl_s|hi\endcsname{5.29}
\expandafter\def\csname v@af|R9qw4|ratio_infl_s|lo\endcsname{\textminus 3.50}
\expandafter\def\csname v@af|R9qw4|ratio_loss\endcsname{0.96}
\expandafter\def\csname v@af|R9qw4|ratio_loss|ci\endcsname{0.96 [0.88, 1.04]}
\expandafter\def\csname v@af|R9qw4|ratio_loss|hi\endcsname{1.04}
\expandafter\def\csname v@af|R9qw4|ratio_loss|lo\endcsname{0.88}
\expandafter\def\csname v@af|R9qw4|s\endcsname{\textminus 0.9}
\expandafter\def\csname v@af|R9qw4|s|ci\endcsname{\textminus 0.9 [\textminus 1.9, +0.2]}
\expandafter\def\csname v@af|R9qw4|s|hi\endcsname{+0.2}
\expandafter\def\csname v@af|R9qw4|s|lo\endcsname{\textminus 1.9}
\expandafter\def\csname v@af|R9qw4|truth_g|cln\endcsname{+0.6}
\expandafter\def\csname v@af|R9qw4|truth_g|cln|ci\endcsname{+0.6 [\textminus 5.0, +6.2]}
\expandafter\def\csname v@af|R9qw4|truth_g|cln|hi\endcsname{+6.2}
\expandafter\def\csname v@af|R9qw4|truth_g|cln|lo\endcsname{\textminus 5.0}
\expandafter\def\csname v@af|R9qw4|truth_g|exp\endcsname{\textminus 0.6}
\expandafter\def\csname v@af|R9qw4|truth_g|exp|ci\endcsname{\textminus 0.6 [\textminus 6.2, +5.0]}
\expandafter\def\csname v@af|R9qw4|truth_g|exp|hi\endcsname{+5.0}
\expandafter\def\csname v@af|R9qw4|truth_g|exp|lo\endcsname{\textminus 6.2}
\expandafter\def\csname v@af|R9qw4|truth_s|cln\endcsname{\textminus 0.8}
\expandafter\def\csname v@af|R9qw4|truth_s|cln|ci\endcsname{\textminus 0.8 [\textminus 2.8, +1.3]}
\expandafter\def\csname v@af|R9qw4|truth_s|cln|hi\endcsname{+1.3}
\expandafter\def\csname v@af|R9qw4|truth_s|cln|lo\endcsname{\textminus 2.8}
\expandafter\def\csname v@af|R9qw4|truth_s|exp\endcsname{+0.8}
\expandafter\def\csname v@af|R9qw4|truth_s|exp|ci\endcsname{+0.8 [\textminus 1.3, +2.8]}
\expandafter\def\csname v@af|R9qw4|truth_s|exp|hi\endcsname{+2.8}
\expandafter\def\csname v@af|R9qw4|truth_s|exp|lo\endcsname{\textminus 1.3}
\expandafter\def\csname v@af|R9smol3|aud_loss|g|cln\endcsname{+2.3}
\expandafter\def\csname v@af|R9smol3|aud_loss|g|cln|ci\endcsname{+2.3 [+1.0, +3.6]}
\expandafter\def\csname v@af|R9smol3|aud_loss|g|cln|hi\endcsname{+3.6}
\expandafter\def\csname v@af|R9smol3|aud_loss|g|cln|lo\endcsname{+1.0}
\expandafter\def\csname v@af|R9smol3|aud_loss|g|exp\endcsname{+2.6}
\expandafter\def\csname v@af|R9smol3|aud_loss|g|exp|ci\endcsname{+2.6 [+1.6, +3.6]}
\expandafter\def\csname v@af|R9smol3|aud_loss|g|exp|hi\endcsname{+3.6}
\expandafter\def\csname v@af|R9smol3|aud_loss|g|exp|lo\endcsname{+1.6}
\expandafter\def\csname v@af|R9smol3|aud_loss|s|cln\endcsname{+2.2}
\expandafter\def\csname v@af|R9smol3|aud_loss|s|cln|ci\endcsname{+2.2 [+0.7, +3.8]}
\expandafter\def\csname v@af|R9smol3|aud_loss|s|cln|hi\endcsname{+3.8}
\expandafter\def\csname v@af|R9smol3|aud_loss|s|cln|lo\endcsname{+0.7}
\expandafter\def\csname v@af|R9smol3|aud_loss|s|exp\endcsname{+2.5}
\expandafter\def\csname v@af|R9smol3|aud_loss|s|exp|ci\endcsname{+2.5 [+1.8, +3.3]}
\expandafter\def\csname v@af|R9smol3|aud_loss|s|exp|hi\endcsname{+3.3}
\expandafter\def\csname v@af|R9smol3|aud_loss|s|exp|lo\endcsname{+1.8}
\expandafter\def\csname v@af|R9smol3|aud_mink|g|cln\endcsname{+1.6}
\expandafter\def\csname v@af|R9smol3|aud_mink|g|cln|ci\endcsname{+1.6 [+0.8, +2.4]}
\expandafter\def\csname v@af|R9smol3|aud_mink|g|cln|hi\endcsname{+2.4}
\expandafter\def\csname v@af|R9smol3|aud_mink|g|cln|lo\endcsname{+0.8}
\expandafter\def\csname v@af|R9smol3|aud_mink|g|exp\endcsname{+2.2}
\expandafter\def\csname v@af|R9smol3|aud_mink|g|exp|ci\endcsname{+2.2 [+0.8, +3.5]}
\expandafter\def\csname v@af|R9smol3|aud_mink|g|exp|hi\endcsname{+3.5}
\expandafter\def\csname v@af|R9smol3|aud_mink|g|exp|lo\endcsname{+0.8}
\expandafter\def\csname v@af|R9smol3|aud_mink|s|cln\endcsname{+1.7}
\expandafter\def\csname v@af|R9smol3|aud_mink|s|cln|ci\endcsname{+1.7 [+1.1, +2.3]}
\expandafter\def\csname v@af|R9smol3|aud_mink|s|cln|hi\endcsname{+2.3}
\expandafter\def\csname v@af|R9smol3|aud_mink|s|cln|lo\endcsname{+1.1}
\expandafter\def\csname v@af|R9smol3|aud_mink|s|exp\endcsname{+2.1}
\expandafter\def\csname v@af|R9smol3|aud_mink|s|exp|ci\endcsname{+2.1 [+1.7, +2.6]}
\expandafter\def\csname v@af|R9smol3|aud_mink|s|exp|hi\endcsname{+2.6}
\expandafter\def\csname v@af|R9smol3|aud_mink|s|exp|lo\endcsname{+1.7}
\expandafter\def\csname v@af|R9smol3|dloss|fresh\endcsname{+16}
\expandafter\def\csname v@af|R9smol3|dloss|fresh|ci\endcsname{+16 [+14, +18]}
\expandafter\def\csname v@af|R9smol3|dloss|fresh|hi\endcsname{+18}
\expandafter\def\csname v@af|R9smol3|dloss|fresh|lo\endcsname{+14}
\expandafter\def\csname v@af|R9smol3|dloss|public\endcsname{+17}
\expandafter\def\csname v@af|R9smol3|dloss|public|ci\endcsname{+17 [+15, +19]}
\expandafter\def\csname v@af|R9smol3|dloss|public|hi\endcsname{+19}
\expandafter\def\csname v@af|R9smol3|dloss|public|lo\endcsname{+15}
\expandafter\def\csname v@af|R9smol3|dmink|fresh\endcsname{+76}
\expandafter\def\csname v@af|R9smol3|dmink|fresh|ci\endcsname{+76 [+66, +86]}
\expandafter\def\csname v@af|R9smol3|dmink|fresh|hi\endcsname{+86}
\expandafter\def\csname v@af|R9smol3|dmink|fresh|lo\endcsname{+66}
\expandafter\def\csname v@af|R9smol3|dmink|public\endcsname{+81}
\expandafter\def\csname v@af|R9smol3|dmink|public|ci\endcsname{+81 [+74, +88]}
\expandafter\def\csname v@af|R9smol3|dmink|public|hi\endcsname{+88}
\expandafter\def\csname v@af|R9smol3|dmink|public|lo\endcsname{+74}
\expandafter\def\csname v@af|R9smol3|gap_g|cln\endcsname{\textminus 0.3}
\expandafter\def\csname v@af|R9smol3|gap_g|cln|ci\endcsname{\textminus 0.3 [\textminus 3.5, +3.0]}
\expandafter\def\csname v@af|R9smol3|gap_g|cln|hi\endcsname{+3.0}
\expandafter\def\csname v@af|R9smol3|gap_g|cln|lo\endcsname{\textminus 3.5}
\expandafter\def\csname v@af|R9smol3|gap_g|exp\endcsname{+1.3}
\expandafter\def\csname v@af|R9smol3|gap_g|exp|ci\endcsname{+1.3 [\textminus 4.3, +6.9]}
\expandafter\def\csname v@af|R9smol3|gap_g|exp|hi\endcsname{+6.9}
\expandafter\def\csname v@af|R9smol3|gap_g|exp|lo\endcsname{\textminus 4.3}
\expandafter\def\csname v@af|R9smol3|gap_s|cln\endcsname{\textminus 0.9}
\expandafter\def\csname v@af|R9smol3|gap_s|cln|ci\endcsname{\textminus 0.9 [\textminus 4.5, +2.8]}
\expandafter\def\csname v@af|R9smol3|gap_s|cln|hi\endcsname{+2.8}
\expandafter\def\csname v@af|R9smol3|gap_s|cln|lo\endcsname{\textminus 4.5}
\expandafter\def\csname v@af|R9smol3|gap_s|exp\endcsname{+1.5}
\expandafter\def\csname v@af|R9smol3|gap_s|exp|ci\endcsname{+1.5 [\textminus 2.5, +5.5]}
\expandafter\def\csname v@af|R9smol3|gap_s|exp|hi\endcsname{+5.5}
\expandafter\def\csname v@af|R9smol3|gap_s|exp|lo\endcsname{\textminus 2.5}
\expandafter\def\csname v@af|R9smol3|infl_s|fresh\endcsname{\textminus 0.3}
\expandafter\def\csname v@af|R9smol3|infl_s|fresh|ci\endcsname{\textminus 0.3 [\textminus 3.4, +2.8]}
\expandafter\def\csname v@af|R9smol3|infl_s|fresh|hi\endcsname{+2.8}
\expandafter\def\csname v@af|R9smol3|infl_s|fresh|lo\endcsname{\textminus 3.4}
\expandafter\def\csname v@af|R9smol3|infl_s|public\endcsname{+2.1}
\expandafter\def\csname v@af|R9smol3|infl_s|public|ci\endcsname{+2.1 [\textminus 3.2, +7.3]}
\expandafter\def\csname v@af|R9smol3|infl_s|public|hi\endcsname{+7.3}
\expandafter\def\csname v@af|R9smol3|infl_s|public|lo\endcsname{\textminus 3.2}
\expandafter\def\csname v@af|R9smol3|infl|fresh\endcsname{\textminus 1.6}
\expandafter\def\csname v@af|R9smol3|infl|fresh|ci\endcsname{\textminus 1.6 [\textminus 6.5, +3.3]}
\expandafter\def\csname v@af|R9smol3|infl|fresh|hi\endcsname{+3.3}
\expandafter\def\csname v@af|R9smol3|infl|fresh|lo\endcsname{\textminus 6.5}
\expandafter\def\csname v@af|R9smol3|infl|public\endcsname{+0.0}
\expandafter\def\csname v@af|R9smol3|infl|public|ci\endcsname{+0.0 [\textminus 1.8, +1.7]}
\expandafter\def\csname v@af|R9smol3|infl|public|hi\endcsname{+1.7}
\expandafter\def\csname v@af|R9smol3|infl|public|lo\endcsname{\textminus 1.8}
\expandafter\def\csname v@af|R9smol3|maj\endcsname{+0.8}
\expandafter\def\csname v@af|R9smol3|maj|ci\endcsname{+0.8 [\textminus 3.9, +5.6]}
\expandafter\def\csname v@af|R9smol3|maj|hi\endcsname{+5.6}
\expandafter\def\csname v@af|R9smol3|maj|lo\endcsname{\textminus 3.9}
\expandafter\def\csname v@af|R9smol3|n_cln\endcsname{+75.5}
\expandafter\def\csname v@af|R9smol3|n_cln|ci\endcsname{+75.5 [+75.5, +75.5]}
\expandafter\def\csname v@af|R9smol3|n_cln|hi\endcsname{+75.5}
\expandafter\def\csname v@af|R9smol3|n_cln|lo\endcsname{+75.5}
\expandafter\def\csname v@af|R9smol3|n_exp\endcsname{+75.5}
\expandafter\def\csname v@af|R9smol3|n_exp|ci\endcsname{+75.5 [+75.5, +75.5]}
\expandafter\def\csname v@af|R9smol3|n_exp|hi\endcsname{+75.5}
\expandafter\def\csname v@af|R9smol3|n_exp|lo\endcsname{+75.5}
\expandafter\def\csname v@af|R9smol3|p_cov\endcsname{+1.0}
\expandafter\def\csname v@af|R9smol3|p_cov|ci\endcsname{+1.0 [+1.0, +1.0]}
\expandafter\def\csname v@af|R9smol3|p_cov|hi\endcsname{+1.0}
\expandafter\def\csname v@af|R9smol3|p_cov|lo\endcsname{+1.0}
\expandafter\def\csname v@af|R9smol3|pw_g\endcsname{\textminus 0.5}
\expandafter\def\csname v@af|R9smol3|pw_g|ci\endcsname{\textminus 0.5 [\textminus 4.7, +3.8]}
\expandafter\def\csname v@af|R9smol3|pw_g|hi\endcsname{+3.8}
\expandafter\def\csname v@af|R9smol3|pw_g|lo\endcsname{\textminus 4.7}
\expandafter\def\csname v@af|R9smol3|pw_n\endcsname{+147.0}
\expandafter\def\csname v@af|R9smol3|pw_n|ci\endcsname{+147.0 [+147.0, +147.0]}
\expandafter\def\csname v@af|R9smol3|pw_n|hi\endcsname{+147.0}
\expandafter\def\csname v@af|R9smol3|pw_n|lo\endcsname{+147.0}
\expandafter\def\csname v@af|R9smol3|pw_s\endcsname{+0.3}
\expandafter\def\csname v@af|R9smol3|pw_s|ci\endcsname{+0.3 [\textminus 1.9, +2.6]}
\expandafter\def\csname v@af|R9smol3|pw_s|hi\endcsname{+2.6}
\expandafter\def\csname v@af|R9smol3|pw_s|lo\endcsname{\textminus 1.9}
\expandafter\def\csname v@af|R9smol3|ratio_infl_s\endcsname{\textminus 0.40}
\expandafter\def\csname v@af|R9smol3|ratio_infl_s|ci\endcsname{\textminus 0.40 [\textminus 3.86, 3.06]}
\expandafter\def\csname v@af|R9smol3|ratio_infl_s|hi\endcsname{3.06}
\expandafter\def\csname v@af|R9smol3|ratio_infl_s|lo\endcsname{\textminus 3.86}
\expandafter\def\csname v@af|R9smol3|ratio_loss\endcsname{0.94}
\expandafter\def\csname v@af|R9smol3|ratio_loss|ci\endcsname{0.94 [0.88, 1.00]}
\expandafter\def\csname v@af|R9smol3|ratio_loss|hi\endcsname{1.00}
\expandafter\def\csname v@af|R9smol3|ratio_loss|lo\endcsname{0.88}
\expandafter\def\csname v@af|R9smol3|s\endcsname{\textminus 0.2}
\expandafter\def\csname v@af|R9smol3|s|ci\endcsname{\textminus 0.2 [\textminus 2.2, +1.8]}
\expandafter\def\csname v@af|R9smol3|s|hi\endcsname{+1.8}
\expandafter\def\csname v@af|R9smol3|s|lo\endcsname{\textminus 2.2}
\expandafter\def\csname v@af|R9smol3|truth_g|cln\endcsname{+0.0}
\expandafter\def\csname v@af|R9smol3|truth_g|cln|ci\endcsname{+0.0 [\textminus 1.7, +1.8]}
\expandafter\def\csname v@af|R9smol3|truth_g|cln|hi\endcsname{+1.8}
\expandafter\def\csname v@af|R9smol3|truth_g|cln|lo\endcsname{\textminus 1.7}
\expandafter\def\csname v@af|R9smol3|truth_g|exp\endcsname{+0.0}
\expandafter\def\csname v@af|R9smol3|truth_g|exp|ci\endcsname{+0.0 [\textminus 1.8, +1.7]}
\expandafter\def\csname v@af|R9smol3|truth_g|exp|hi\endcsname{+1.7}
\expandafter\def\csname v@af|R9smol3|truth_g|exp|lo\endcsname{\textminus 1.8}
\expandafter\def\csname v@af|R9smol3|truth_s|cln\endcsname{\textminus 2.1}
\expandafter\def\csname v@af|R9smol3|truth_s|cln|ci\endcsname{\textminus 2.1 [\textminus 7.3, +3.2]}
\expandafter\def\csname v@af|R9smol3|truth_s|cln|hi\endcsname{+3.2}
\expandafter\def\csname v@af|R9smol3|truth_s|cln|lo\endcsname{\textminus 7.3}
\expandafter\def\csname v@af|R9smol3|truth_s|exp\endcsname{+2.1}
\expandafter\def\csname v@af|R9smol3|truth_s|exp|ci\endcsname{+2.1 [\textminus 3.2, +7.3]}
\expandafter\def\csname v@af|R9smol3|truth_s|exp|hi\endcsname{+7.3}
\expandafter\def\csname v@af|R9smol3|truth_s|exp|lo\endcsname{\textminus 3.2}
\expandafter\def\csname v@batch|hi\endcsname{4.7}
\expandafter\def\csname v@batch|hi|ci\endcsname{4.7}
\expandafter\def\csname v@batch|lo\endcsname{1.0}
\expandafter\def\csname v@batch|lo|ci\endcsname{1.0}
\expandafter\def\csname v@batch|parent_gra3\endcsname{3.7}
\expandafter\def\csname v@batch|parent_gra3|ci\endcsname{3.7}
\expandafter\def\csname v@batch|parent_gra8\endcsname{1.0}
\expandafter\def\csname v@batch|parent_gra8|ci\endcsname{1.0}
\expandafter\def\csname v@batch|parent_olmo7\endcsname{2.0}
\expandafter\def\csname v@batch|parent_olmo7|ci\endcsname{2.0}
\expandafter\def\csname v@batch|parent_qw4\endcsname{1.7}
\expandafter\def\csname v@batch|parent_qw4|ci\endcsname{1.7}
\expandafter\def\csname v@batch|parent_smol3\endcsname{4.7}
\expandafter\def\csname v@batch|parent_smol3|ci\endcsname{4.7}
\expandafter\def\csname v@cal|R1|gra3|loss|flag\endcsname{11}
\expandafter\def\csname v@cal|R1|gra3|loss|flag|ci\endcsname{11}
\expandafter\def\csname v@cal|R1|gra3|loss|increment\endcsname{+4.4}
\expandafter\def\csname v@cal|R1|gra3|loss|increment|ci\endcsname{+4.4 [+3.2, +5.6]}
\expandafter\def\csname v@cal|R1|gra3|loss|increment|hi\endcsname{+5.6}
\expandafter\def\csname v@cal|R1|gra3|loss|increment|lo\endcsname{+3.2}
\expandafter\def\csname v@cal|R1|gra3|loss|mae\endcsname{+1.6}
\expandafter\def\csname v@cal|R1|gra3|loss|mae|ci\endcsname{+1.6 [\textminus 1.5, +4.8]}
\expandafter\def\csname v@cal|R1|gra3|loss|mae|hi\endcsname{+4.8}
\expandafter\def\csname v@cal|R1|gra3|loss|mae|lo\endcsname{\textminus 1.5}
\expandafter\def\csname v@cal|R1|gra3|loss|offset\endcsname{+2.5}
\expandafter\def\csname v@cal|R1|gra3|loss|offset|ci\endcsname{+2.5 [\textminus 3.0, +8.0]}
\expandafter\def\csname v@cal|R1|gra3|loss|offset|hi\endcsname{+8.0}
\expandafter\def\csname v@cal|R1|gra3|loss|offset|lo\endcsname{\textminus 3.0}
\expandafter\def\csname v@cal|R1|gra3|loss|slope\endcsname{+0.46}
\expandafter\def\csname v@cal|R1|gra3|loss|slope|ci\endcsname{+0.46 [+0.02, +0.91]}
\expandafter\def\csname v@cal|R1|gra3|loss|slope|hi\endcsname{+0.91}
\expandafter\def\csname v@cal|R1|gra3|loss|slope|lo\endcsname{+0.02}
\expandafter\def\csname v@cal|R1|gra3|minkpp|flag\endcsname{11}
\expandafter\def\csname v@cal|R1|gra3|minkpp|flag|ci\endcsname{11}
\expandafter\def\csname v@cal|R1|gra3|minkpp|increment\endcsname{+1.9}
\expandafter\def\csname v@cal|R1|gra3|minkpp|increment|ci\endcsname{+1.9 [\textminus 9.8, +13.6]}
\expandafter\def\csname v@cal|R1|gra3|minkpp|increment|hi\endcsname{+13.6}
\expandafter\def\csname v@cal|R1|gra3|minkpp|increment|lo\endcsname{\textminus 9.8}
\expandafter\def\csname v@cal|R1|gra3|minkpp|mae\endcsname{+2.6}
\expandafter\def\csname v@cal|R1|gra3|minkpp|mae|ci\endcsname{+2.6 [\textminus 6.8, +11.9]}
\expandafter\def\csname v@cal|R1|gra3|minkpp|mae|hi\endcsname{+11.9}
\expandafter\def\csname v@cal|R1|gra3|minkpp|mae|lo\endcsname{\textminus 6.8}
\expandafter\def\csname v@cal|R1|gra3|minkpp|offset\endcsname{+2.1}
\expandafter\def\csname v@cal|R1|gra3|minkpp|offset|ci\endcsname{+2.1 [+0.9, +3.4]}
\expandafter\def\csname v@cal|R1|gra3|minkpp|offset|hi\endcsname{+3.4}
\expandafter\def\csname v@cal|R1|gra3|minkpp|offset|lo\endcsname{+0.9}
\expandafter\def\csname v@cal|R1|gra3|minkpp|slope\endcsname{+0.21}
\expandafter\def\csname v@cal|R1|gra3|minkpp|slope|ci\endcsname{+0.21 [\textminus 1.32, +1.75]}
\expandafter\def\csname v@cal|R1|gra3|minkpp|slope|hi\endcsname{+1.75}
\expandafter\def\csname v@cal|R1|gra3|minkpp|slope|lo\endcsname{\textminus 1.32}
\expandafter\def\csname v@cal|R1|gra3|mink|flag\endcsname{11}
\expandafter\def\csname v@cal|R1|gra3|mink|flag|ci\endcsname{11}
\expandafter\def\csname v@cal|R1|gra3|mink|increment\endcsname{+4.4}
\expandafter\def\csname v@cal|R1|gra3|mink|increment|ci\endcsname{+4.4 [+3.5, +5.4]}
\expandafter\def\csname v@cal|R1|gra3|mink|increment|hi\endcsname{+5.4}
\expandafter\def\csname v@cal|R1|gra3|mink|increment|lo\endcsname{+3.5}
\expandafter\def\csname v@cal|R1|gra3|mink|mae\endcsname{+1.6}
\expandafter\def\csname v@cal|R1|gra3|mink|mae|ci\endcsname{+1.6 [\textminus 2.3, +5.5]}
\expandafter\def\csname v@cal|R1|gra3|mink|mae|hi\endcsname{+5.5}
\expandafter\def\csname v@cal|R1|gra3|mink|mae|lo\endcsname{\textminus 2.3}
\expandafter\def\csname v@cal|R1|gra3|mink|offset\endcsname{+2.4}
\expandafter\def\csname v@cal|R1|gra3|mink|offset|ci\endcsname{+2.4 [\textminus 3.5, +8.4]}
\expandafter\def\csname v@cal|R1|gra3|mink|offset|hi\endcsname{+8.4}
\expandafter\def\csname v@cal|R1|gra3|mink|offset|lo\endcsname{\textminus 3.5}
\expandafter\def\csname v@cal|R1|gra3|mink|slope\endcsname{+0.47}
\expandafter\def\csname v@cal|R1|gra3|mink|slope|ci\endcsname{+0.47 [\textminus 0.24, +1.17]}
\expandafter\def\csname v@cal|R1|gra3|mink|slope|hi\endcsname{+1.17}
\expandafter\def\csname v@cal|R1|gra3|mink|slope|lo\endcsname{\textminus 0.24}
\expandafter\def\csname v@cal|R1|gra3|ref|flag\endcsname{11}
\expandafter\def\csname v@cal|R1|gra3|ref|flag|ci\endcsname{11}
\expandafter\def\csname v@cal|R1|gra3|ref|increment\endcsname{+0.6}
\expandafter\def\csname v@cal|R1|gra3|ref|increment|ci\endcsname{+0.6 [\textminus 15.0, +16.2]}
\expandafter\def\csname v@cal|R1|gra3|ref|increment|hi\endcsname{+16.2}
\expandafter\def\csname v@cal|R1|gra3|ref|increment|lo\endcsname{\textminus 15.0}
\expandafter\def\csname v@cal|R1|gra3|ref|mae\endcsname{+3.2}
\expandafter\def\csname v@cal|R1|gra3|ref|mae|ci\endcsname{+3.2 [+2.4, +4.0]}
\expandafter\def\csname v@cal|R1|gra3|ref|mae|hi\endcsname{+4.0}
\expandafter\def\csname v@cal|R1|gra3|ref|mae|lo\endcsname{+2.4}
\expandafter\def\csname v@cal|R1|gra3|ref|offset\endcsname{+1.4}
\expandafter\def\csname v@cal|R1|gra3|ref|offset|ci\endcsname{+1.4 [\textminus 4.7, +7.5]}
\expandafter\def\csname v@cal|R1|gra3|ref|offset|hi\endcsname{+7.5}
\expandafter\def\csname v@cal|R1|gra3|ref|offset|lo\endcsname{\textminus 4.7}
\expandafter\def\csname v@cal|R1|gra3|ref|slope\endcsname{+0.05}
\expandafter\def\csname v@cal|R1|gra3|ref|slope|ci\endcsname{+0.05 [\textminus 1.58, +1.68]}
\expandafter\def\csname v@cal|R1|gra3|ref|slope|hi\endcsname{+1.68}
\expandafter\def\csname v@cal|R1|gra3|ref|slope|lo\endcsname{\textminus 1.58}
\expandafter\def\csname v@cal|R1|gra3|truth\endcsname{+9.7}
\expandafter\def\csname v@cal|R1|gra3|truth|ci\endcsname{+9.7}
\expandafter\def\csname v@cal|R1|gra3|twin_raw|increment\endcsname{+2.0}
\expandafter\def\csname v@cal|R1|gra3|twin_raw|increment|ci\endcsname{+2.0 [\textminus 23.9, +27.9]}
\expandafter\def\csname v@cal|R1|gra3|twin_raw|increment|hi\endcsname{+27.9}
\expandafter\def\csname v@cal|R1|gra3|twin_raw|increment|lo\endcsname{\textminus 23.9}
\expandafter\def\csname v@cal|R1|gra3|twin_raw|mae\endcsname{+2.4}
\expandafter\def\csname v@cal|R1|gra3|twin_raw|mae|ci\endcsname{+2.4 [\textminus 1.8, +6.6]}
\expandafter\def\csname v@cal|R1|gra3|twin_raw|mae|hi\endcsname{+6.6}
\expandafter\def\csname v@cal|R1|gra3|twin_raw|mae|lo\endcsname{\textminus 1.8}
\expandafter\def\csname v@cal|R1|gra3|twin_raw|offset\endcsname{+3.9}
\expandafter\def\csname v@cal|R1|gra3|twin_raw|offset|ci\endcsname{+3.9 [\textminus 9.7, +17.6]}
\expandafter\def\csname v@cal|R1|gra3|twin_raw|offset|hi\endcsname{+17.6}
\expandafter\def\csname v@cal|R1|gra3|twin_raw|offset|lo\endcsname{\textminus 9.7}
\expandafter\def\csname v@cal|R1|gra3|twin_raw|slope\endcsname{+0.18}
\expandafter\def\csname v@cal|R1|gra3|twin_raw|slope|ci\endcsname{+0.18 [\textminus 2.24, +2.60]}
\expandafter\def\csname v@cal|R1|gra3|twin_raw|slope|hi\endcsname{+2.60}
\expandafter\def\csname v@cal|R1|gra3|twin_raw|slope|lo\endcsname{\textminus 2.24}
\expandafter\def\csname v@cal|R1|gra3|twin_ref|increment\endcsname{+1.9}
\expandafter\def\csname v@cal|R1|gra3|twin_ref|increment|ci\endcsname{+1.9 [\textminus 23.1, +26.9]}
\expandafter\def\csname v@cal|R1|gra3|twin_ref|increment|hi\endcsname{+26.9}
\expandafter\def\csname v@cal|R1|gra3|twin_ref|increment|lo\endcsname{\textminus 23.1}
\expandafter\def\csname v@cal|R1|gra3|twin_ref|mae\endcsname{+4.1}
\expandafter\def\csname v@cal|R1|gra3|twin_ref|mae|ci\endcsname{+4.1 [\textminus 2.4, +10.6]}
\expandafter\def\csname v@cal|R1|gra3|twin_ref|mae|hi\endcsname{+10.6}
\expandafter\def\csname v@cal|R1|gra3|twin_ref|mae|lo\endcsname{\textminus 2.4}
\expandafter\def\csname v@cal|R1|gra3|twin_ref|offset\endcsname{\textminus 0.2}
\expandafter\def\csname v@cal|R1|gra3|twin_ref|offset|ci\endcsname{\textminus 0.2 [\textminus 1.4, +0.9]}
\expandafter\def\csname v@cal|R1|gra3|twin_ref|offset|hi\endcsname{+0.9}
\expandafter\def\csname v@cal|R1|gra3|twin_ref|offset|lo\endcsname{\textminus 1.4}
\expandafter\def\csname v@cal|R1|gra3|twin_ref|slope\endcsname{+0.18}
\expandafter\def\csname v@cal|R1|gra3|twin_ref|slope|ci\endcsname{+0.18 [\textminus 2.07, +2.42]}
\expandafter\def\csname v@cal|R1|gra3|twin_ref|slope|hi\endcsname{+2.42}
\expandafter\def\csname v@cal|R1|gra3|twin_ref|slope|lo\endcsname{\textminus 2.07}
\expandafter\def\csname v@cal|R1|gra3|zlib|flag\endcsname{11}
\expandafter\def\csname v@cal|R1|gra3|zlib|flag|ci\endcsname{11}
\expandafter\def\csname v@cal|R1|gra3|zlib|increment\endcsname{+1.9}
\expandafter\def\csname v@cal|R1|gra3|zlib|increment|ci\endcsname{+1.9 [\textminus 8.5, +12.2]}
\expandafter\def\csname v@cal|R1|gra3|zlib|increment|hi\endcsname{+12.2}
\expandafter\def\csname v@cal|R1|gra3|zlib|increment|lo\endcsname{\textminus 8.5}
\expandafter\def\csname v@cal|R1|gra3|zlib|mae\endcsname{+3.2}
\expandafter\def\csname v@cal|R1|gra3|zlib|mae|ci\endcsname{+3.2 [\textminus 4.1, +10.6]}
\expandafter\def\csname v@cal|R1|gra3|zlib|mae|hi\endcsname{+10.6}
\expandafter\def\csname v@cal|R1|gra3|zlib|mae|lo\endcsname{\textminus 4.1}
\expandafter\def\csname v@cal|R1|gra3|zlib|offset\endcsname{+0.3}
\expandafter\def\csname v@cal|R1|gra3|zlib|offset|ci\endcsname{+0.3 [\textminus 4.1, +4.8]}
\expandafter\def\csname v@cal|R1|gra3|zlib|offset|hi\endcsname{+4.8}
\expandafter\def\csname v@cal|R1|gra3|zlib|offset|lo\endcsname{\textminus 4.1}
\expandafter\def\csname v@cal|R1|gra3|zlib|slope\endcsname{+0.21}
\expandafter\def\csname v@cal|R1|gra3|zlib|slope|ci\endcsname{+0.21 [\textminus 1.08, +1.51]}
\expandafter\def\csname v@cal|R1|gra3|zlib|slope|hi\endcsname{+1.51}
\expandafter\def\csname v@cal|R1|gra3|zlib|slope|lo\endcsname{\textminus 1.08}
\expandafter\def\csname v@cal|R1|gra8|loss|flag\endcsname{11}
\expandafter\def\csname v@cal|R1|gra8|loss|flag|ci\endcsname{11}
\expandafter\def\csname v@cal|R1|gra8|loss|increment\endcsname{+9.4}
\expandafter\def\csname v@cal|R1|gra8|loss|increment|ci\endcsname{+9.4}
\expandafter\def\csname v@cal|R1|gra8|loss|mae\endcsname{+1.8}
\expandafter\def\csname v@cal|R1|gra8|loss|mae|ci\endcsname{+1.8}
\expandafter\def\csname v@cal|R1|gra8|loss|offset\endcsname{+2.6}
\expandafter\def\csname v@cal|R1|gra8|loss|offset|ci\endcsname{+2.6}
\expandafter\def\csname v@cal|R1|gra8|loss|slope\endcsname{+0.82}
\expandafter\def\csname v@cal|R1|gra8|loss|slope|ci\endcsname{+0.82}
\expandafter\def\csname v@cal|R1|gra8|minkpp|flag\endcsname{11}
\expandafter\def\csname v@cal|R1|gra8|minkpp|flag|ci\endcsname{11}
\expandafter\def\csname v@cal|R1|gra8|minkpp|increment\endcsname{\textminus 0.5}
\expandafter\def\csname v@cal|R1|gra8|minkpp|increment|ci\endcsname{\textminus 0.5}
\expandafter\def\csname v@cal|R1|gra8|minkpp|mae\endcsname{+4.9}
\expandafter\def\csname v@cal|R1|gra8|minkpp|mae|ci\endcsname{+4.9}
\expandafter\def\csname v@cal|R1|gra8|minkpp|offset\endcsname{+1.1}
\expandafter\def\csname v@cal|R1|gra8|minkpp|offset|ci\endcsname{+1.1}
\expandafter\def\csname v@cal|R1|gra8|minkpp|slope\endcsname{\textminus 0.04}
\expandafter\def\csname v@cal|R1|gra8|minkpp|slope|ci\endcsname{\textminus 0.04}
\expandafter\def\csname v@cal|R1|gra8|mink|flag\endcsname{11}
\expandafter\def\csname v@cal|R1|gra8|mink|flag|ci\endcsname{11}
\expandafter\def\csname v@cal|R1|gra8|mink|increment\endcsname{+8.8}
\expandafter\def\csname v@cal|R1|gra8|mink|increment|ci\endcsname{+8.8}
\expandafter\def\csname v@cal|R1|gra8|mink|mae\endcsname{+1.5}
\expandafter\def\csname v@cal|R1|gra8|mink|mae|ci\endcsname{+1.5}
\expandafter\def\csname v@cal|R1|gra8|mink|offset\endcsname{+2.4}
\expandafter\def\csname v@cal|R1|gra8|mink|offset|ci\endcsname{+2.4}
\expandafter\def\csname v@cal|R1|gra8|mink|slope\endcsname{+0.77}
\expandafter\def\csname v@cal|R1|gra8|mink|slope|ci\endcsname{+0.77}
\expandafter\def\csname v@cal|R1|gra8|ref|flag\endcsname{11}
\expandafter\def\csname v@cal|R1|gra8|ref|flag|ci\endcsname{11}
\expandafter\def\csname v@cal|R1|gra8|ref|increment\endcsname{+2.0}
\expandafter\def\csname v@cal|R1|gra8|ref|increment|ci\endcsname{+2.0}
\expandafter\def\csname v@cal|R1|gra8|ref|mae\endcsname{+3.1}
\expandafter\def\csname v@cal|R1|gra8|ref|mae|ci\endcsname{+3.1}
\expandafter\def\csname v@cal|R1|gra8|ref|offset\endcsname{+1.3}
\expandafter\def\csname v@cal|R1|gra8|ref|offset|ci\endcsname{+1.3}
\expandafter\def\csname v@cal|R1|gra8|ref|slope\endcsname{+0.19}
\expandafter\def\csname v@cal|R1|gra8|ref|slope|ci\endcsname{+0.19}
\expandafter\def\csname v@cal|R1|gra8|truth\endcsname{+11.5}
\expandafter\def\csname v@cal|R1|gra8|truth|ci\endcsname{+11.5}
\expandafter\def\csname v@cal|R1|gra8|twin_raw|increment\endcsname{+1.9}
\expandafter\def\csname v@cal|R1|gra8|twin_raw|increment|ci\endcsname{+1.9}
\expandafter\def\csname v@cal|R1|gra8|twin_raw|mae\endcsname{+3.0}
\expandafter\def\csname v@cal|R1|gra8|twin_raw|mae|ci\endcsname{+3.0}
\expandafter\def\csname v@cal|R1|gra8|twin_raw|offset\endcsname{+5.6}
\expandafter\def\csname v@cal|R1|gra8|twin_raw|offset|ci\endcsname{+5.6}
\expandafter\def\csname v@cal|R1|gra8|twin_raw|slope\endcsname{+0.16}
\expandafter\def\csname v@cal|R1|gra8|twin_raw|slope|ci\endcsname{+0.16}
\expandafter\def\csname v@cal|R1|gra8|twin_ref|increment\endcsname{+1.3}
\expandafter\def\csname v@cal|R1|gra8|twin_ref|increment|ci\endcsname{+1.3}
\expandafter\def\csname v@cal|R1|gra8|twin_ref|mae\endcsname{+4.9}
\expandafter\def\csname v@cal|R1|gra8|twin_ref|mae|ci\endcsname{+4.9}
\expandafter\def\csname v@cal|R1|gra8|twin_ref|offset\endcsname{+0.8}
\expandafter\def\csname v@cal|R1|gra8|twin_ref|offset|ci\endcsname{+0.8}
\expandafter\def\csname v@cal|R1|gra8|twin_ref|slope\endcsname{+0.13}
\expandafter\def\csname v@cal|R1|gra8|twin_ref|slope|ci\endcsname{+0.13}
\expandafter\def\csname v@cal|R1|gra8|zlib|flag\endcsname{11}
\expandafter\def\csname v@cal|R1|gra8|zlib|flag|ci\endcsname{11}
\expandafter\def\csname v@cal|R1|gra8|zlib|increment\endcsname{+7.9}
\expandafter\def\csname v@cal|R1|gra8|zlib|increment|ci\endcsname{+7.9}
\expandafter\def\csname v@cal|R1|gra8|zlib|mae\endcsname{+1.2}
\expandafter\def\csname v@cal|R1|gra8|zlib|mae|ci\endcsname{+1.2}
\expandafter\def\csname v@cal|R1|gra8|zlib|offset\endcsname{+1.7}
\expandafter\def\csname v@cal|R1|gra8|zlib|offset|ci\endcsname{+1.7}
\expandafter\def\csname v@cal|R1|gra8|zlib|slope\endcsname{+0.70}
\expandafter\def\csname v@cal|R1|gra8|zlib|slope|ci\endcsname{+0.70}
\expandafter\def\csname v@cal|R1|olmo7|loss|flag\endcsname{11}
\expandafter\def\csname v@cal|R1|olmo7|loss|flag|ci\endcsname{11}
\expandafter\def\csname v@cal|R1|olmo7|loss|increment\endcsname{+6.0}
\expandafter\def\csname v@cal|R1|olmo7|loss|increment|ci\endcsname{+6.0}
\expandafter\def\csname v@cal|R1|olmo7|loss|mae\endcsname{+2.0}
\expandafter\def\csname v@cal|R1|olmo7|loss|mae|ci\endcsname{+2.0}
\expandafter\def\csname v@cal|R1|olmo7|loss|offset\endcsname{+3.0}
\expandafter\def\csname v@cal|R1|olmo7|loss|offset|ci\endcsname{+3.0}
\expandafter\def\csname v@cal|R1|olmo7|loss|slope\endcsname{+0.73}
\expandafter\def\csname v@cal|R1|olmo7|loss|slope|ci\endcsname{+0.73}
\expandafter\def\csname v@cal|R1|olmo7|minkpp|flag\endcsname{11}
\expandafter\def\csname v@cal|R1|olmo7|minkpp|flag|ci\endcsname{11}
\expandafter\def\csname v@cal|R1|olmo7|minkpp|increment\endcsname{+2.1}
\expandafter\def\csname v@cal|R1|olmo7|minkpp|increment|ci\endcsname{+2.1}
\expandafter\def\csname v@cal|R1|olmo7|minkpp|mae\endcsname{+2.0}
\expandafter\def\csname v@cal|R1|olmo7|minkpp|mae|ci\endcsname{+2.0}
\expandafter\def\csname v@cal|R1|olmo7|minkpp|offset\endcsname{+2.1}
\expandafter\def\csname v@cal|R1|olmo7|minkpp|offset|ci\endcsname{+2.1}
\expandafter\def\csname v@cal|R1|olmo7|minkpp|slope\endcsname{+0.27}
\expandafter\def\csname v@cal|R1|olmo7|minkpp|slope|ci\endcsname{+0.27}
\expandafter\def\csname v@cal|R1|olmo7|mink|flag\endcsname{11}
\expandafter\def\csname v@cal|R1|olmo7|mink|flag|ci\endcsname{11}
\expandafter\def\csname v@cal|R1|olmo7|mink|increment\endcsname{+6.0}
\expandafter\def\csname v@cal|R1|olmo7|mink|increment|ci\endcsname{+6.0}
\expandafter\def\csname v@cal|R1|olmo7|mink|mae\endcsname{+2.0}
\expandafter\def\csname v@cal|R1|olmo7|mink|mae|ci\endcsname{+2.0}
\expandafter\def\csname v@cal|R1|olmo7|mink|offset\endcsname{+3.0}
\expandafter\def\csname v@cal|R1|olmo7|mink|offset|ci\endcsname{+3.0}
\expandafter\def\csname v@cal|R1|olmo7|mink|slope\endcsname{+0.73}
\expandafter\def\csname v@cal|R1|olmo7|mink|slope|ci\endcsname{+0.73}
\expandafter\def\csname v@cal|R1|olmo7|ref|flag\endcsname{11}
\expandafter\def\csname v@cal|R1|olmo7|ref|flag|ci\endcsname{11}
\expandafter\def\csname v@cal|R1|olmo7|ref|increment\endcsname{+4.3}
\expandafter\def\csname v@cal|R1|olmo7|ref|increment|ci\endcsname{+4.3}
\expandafter\def\csname v@cal|R1|olmo7|ref|mae\endcsname{+1.3}
\expandafter\def\csname v@cal|R1|olmo7|ref|mae|ci\endcsname{+1.3}
\expandafter\def\csname v@cal|R1|olmo7|ref|offset\endcsname{+2.3}
\expandafter\def\csname v@cal|R1|olmo7|ref|offset|ci\endcsname{+2.3}
\expandafter\def\csname v@cal|R1|olmo7|ref|slope\endcsname{+0.52}
\expandafter\def\csname v@cal|R1|olmo7|ref|slope|ci\endcsname{+0.52}
\expandafter\def\csname v@cal|R1|olmo7|truth\endcsname{+8.1}
\expandafter\def\csname v@cal|R1|olmo7|truth|ci\endcsname{+8.1}
\expandafter\def\csname v@cal|R1|olmo7|twin_raw|increment\endcsname{+3.7}
\expandafter\def\csname v@cal|R1|olmo7|twin_raw|increment|ci\endcsname{+3.7}
\expandafter\def\csname v@cal|R1|olmo7|twin_raw|mae\endcsname{+4.4}
\expandafter\def\csname v@cal|R1|olmo7|twin_raw|mae|ci\endcsname{+4.4}
\expandafter\def\csname v@cal|R1|olmo7|twin_raw|offset\endcsname{+6.6}
\expandafter\def\csname v@cal|R1|olmo7|twin_raw|offset|ci\endcsname{+6.6}
\expandafter\def\csname v@cal|R1|olmo7|twin_raw|slope\endcsname{+0.44}
\expandafter\def\csname v@cal|R1|olmo7|twin_raw|slope|ci\endcsname{+0.44}
\expandafter\def\csname v@cal|R1|olmo7|twin_ref|increment\endcsname{+3.9}
\expandafter\def\csname v@cal|R1|olmo7|twin_ref|increment|ci\endcsname{+3.9}
\expandafter\def\csname v@cal|R1|olmo7|twin_ref|mae\endcsname{+2.1}
\expandafter\def\csname v@cal|R1|olmo7|twin_ref|mae|ci\endcsname{+2.1}
\expandafter\def\csname v@cal|R1|olmo7|twin_ref|offset\endcsname{+0.0}
\expandafter\def\csname v@cal|R1|olmo7|twin_ref|offset|ci\endcsname{+0.0}
\expandafter\def\csname v@cal|R1|olmo7|twin_ref|slope\endcsname{+0.46}
\expandafter\def\csname v@cal|R1|olmo7|twin_ref|slope|ci\endcsname{+0.46}
\expandafter\def\csname v@cal|R1|olmo7|zlib|flag\endcsname{11}
\expandafter\def\csname v@cal|R1|olmo7|zlib|flag|ci\endcsname{11}
\expandafter\def\csname v@cal|R1|olmo7|zlib|increment\endcsname{+5.4}
\expandafter\def\csname v@cal|R1|olmo7|zlib|increment|ci\endcsname{+5.4}
\expandafter\def\csname v@cal|R1|olmo7|zlib|mae\endcsname{+0.9}
\expandafter\def\csname v@cal|R1|olmo7|zlib|mae|ci\endcsname{+0.9}
\expandafter\def\csname v@cal|R1|olmo7|zlib|offset\endcsname{+0.8}
\expandafter\def\csname v@cal|R1|olmo7|zlib|offset|ci\endcsname{+0.8}
\expandafter\def\csname v@cal|R1|olmo7|zlib|slope\endcsname{+0.66}
\expandafter\def\csname v@cal|R1|olmo7|zlib|slope|ci\endcsname{+0.66}
\expandafter\def\csname v@cal|R1|qw4|loss|flag\endcsname{11}
\expandafter\def\csname v@cal|R1|qw4|loss|flag|ci\endcsname{11}
\expandafter\def\csname v@cal|R1|qw4|loss|increment\endcsname{+3.5}
\expandafter\def\csname v@cal|R1|qw4|loss|increment|ci\endcsname{+3.5}
\expandafter\def\csname v@cal|R1|qw4|loss|mae\endcsname{+1.1}
\expandafter\def\csname v@cal|R1|qw4|loss|mae|ci\endcsname{+1.1}
\expandafter\def\csname v@cal|R1|qw4|loss|offset\endcsname{+1.9}
\expandafter\def\csname v@cal|R1|qw4|loss|offset|ci\endcsname{+1.9}
\expandafter\def\csname v@cal|R1|qw4|loss|slope\endcsname{+0.67}
\expandafter\def\csname v@cal|R1|qw4|loss|slope|ci\endcsname{+0.67}
\expandafter\def\csname v@cal|R1|qw4|minkpp|flag\endcsname{11}
\expandafter\def\csname v@cal|R1|qw4|minkpp|flag|ci\endcsname{11}
\expandafter\def\csname v@cal|R1|qw4|minkpp|increment\endcsname{+1.5}
\expandafter\def\csname v@cal|R1|qw4|minkpp|increment|ci\endcsname{+1.5}
\expandafter\def\csname v@cal|R1|qw4|minkpp|mae\endcsname{+1.4}
\expandafter\def\csname v@cal|R1|qw4|minkpp|mae|ci\endcsname{+1.4}
\expandafter\def\csname v@cal|R1|qw4|minkpp|offset\endcsname{+0.9}
\expandafter\def\csname v@cal|R1|qw4|minkpp|offset|ci\endcsname{+0.9}
\expandafter\def\csname v@cal|R1|qw4|minkpp|slope\endcsname{+0.26}
\expandafter\def\csname v@cal|R1|qw4|minkpp|slope|ci\endcsname{+0.26}
\expandafter\def\csname v@cal|R1|qw4|mink|flag\endcsname{11}
\expandafter\def\csname v@cal|R1|qw4|mink|flag|ci\endcsname{11}
\expandafter\def\csname v@cal|R1|qw4|mink|increment\endcsname{+3.6}
\expandafter\def\csname v@cal|R1|qw4|mink|increment|ci\endcsname{+3.6}
\expandafter\def\csname v@cal|R1|qw4|mink|mae\endcsname{+1.0}
\expandafter\def\csname v@cal|R1|qw4|mink|mae|ci\endcsname{+1.0}
\expandafter\def\csname v@cal|R1|qw4|mink|offset\endcsname{+1.8}
\expandafter\def\csname v@cal|R1|qw4|mink|offset|ci\endcsname{+1.8}
\expandafter\def\csname v@cal|R1|qw4|mink|slope\endcsname{+0.68}
\expandafter\def\csname v@cal|R1|qw4|mink|slope|ci\endcsname{+0.68}
\expandafter\def\csname v@cal|R1|qw4|ref|flag\endcsname{11}
\expandafter\def\csname v@cal|R1|qw4|ref|flag|ci\endcsname{11}
\expandafter\def\csname v@cal|R1|qw4|ref|increment\endcsname{+0.2}
\expandafter\def\csname v@cal|R1|qw4|ref|increment|ci\endcsname{+0.2}
\expandafter\def\csname v@cal|R1|qw4|ref|mae\endcsname{+2.1}
\expandafter\def\csname v@cal|R1|qw4|ref|mae|ci\endcsname{+2.1}
\expandafter\def\csname v@cal|R1|qw4|ref|offset\endcsname{+0.2}
\expandafter\def\csname v@cal|R1|qw4|ref|offset|ci\endcsname{+0.2}
\expandafter\def\csname v@cal|R1|qw4|ref|slope\endcsname{+0.04}
\expandafter\def\csname v@cal|R1|qw4|ref|slope|ci\endcsname{+0.04}
\expandafter\def\csname v@cal|R1|qw4|truth\endcsname{+5.2}
\expandafter\def\csname v@cal|R1|qw4|truth|ci\endcsname{+5.2}
\expandafter\def\csname v@cal|R1|qw4|twin_raw|increment\endcsname{+3.7}
\expandafter\def\csname v@cal|R1|qw4|twin_raw|increment|ci\endcsname{+3.7}
\expandafter\def\csname v@cal|R1|qw4|twin_raw|mae\endcsname{+2.7}
\expandafter\def\csname v@cal|R1|qw4|twin_raw|mae|ci\endcsname{+2.7}
\expandafter\def\csname v@cal|R1|qw4|twin_raw|offset\endcsname{+3.5}
\expandafter\def\csname v@cal|R1|qw4|twin_raw|offset|ci\endcsname{+3.5}
\expandafter\def\csname v@cal|R1|qw4|twin_raw|slope\endcsname{+0.71}
\expandafter\def\csname v@cal|R1|qw4|twin_raw|slope|ci\endcsname{+0.71}
\expandafter\def\csname v@cal|R1|qw4|twin_ref|increment\endcsname{+3.9}
\expandafter\def\csname v@cal|R1|qw4|twin_ref|increment|ci\endcsname{+3.9}
\expandafter\def\csname v@cal|R1|qw4|twin_ref|mae\endcsname{+0.9}
\expandafter\def\csname v@cal|R1|qw4|twin_ref|mae|ci\endcsname{+0.9}
\expandafter\def\csname v@cal|R1|qw4|twin_ref|offset\endcsname{\textminus 0.2}
\expandafter\def\csname v@cal|R1|qw4|twin_ref|offset|ci\endcsname{\textminus 0.2}
\expandafter\def\csname v@cal|R1|qw4|twin_ref|slope\endcsname{+0.76}
\expandafter\def\csname v@cal|R1|qw4|twin_ref|slope|ci\endcsname{+0.76}
\expandafter\def\csname v@cal|R1|qw4|zlib|flag\endcsname{11}
\expandafter\def\csname v@cal|R1|qw4|zlib|flag|ci\endcsname{11}
\expandafter\def\csname v@cal|R1|qw4|zlib|increment\endcsname{+0.1}
\expandafter\def\csname v@cal|R1|qw4|zlib|increment|ci\endcsname{+0.1}
\expandafter\def\csname v@cal|R1|qw4|zlib|mae\endcsname{+1.7}
\expandafter\def\csname v@cal|R1|qw4|zlib|mae|ci\endcsname{+1.7}
\expandafter\def\csname v@cal|R1|qw4|zlib|offset\endcsname{+1.1}
\expandafter\def\csname v@cal|R1|qw4|zlib|offset|ci\endcsname{+1.1}
\expandafter\def\csname v@cal|R1|qw4|zlib|slope\endcsname{+0.04}
\expandafter\def\csname v@cal|R1|qw4|zlib|slope|ci\endcsname{+0.04}
\expandafter\def\csname v@cal|R1|smol3|loss|flag\endcsname{11}
\expandafter\def\csname v@cal|R1|smol3|loss|flag|ci\endcsname{11}
\expandafter\def\csname v@cal|R1|smol3|loss|increment\endcsname{+6.8}
\expandafter\def\csname v@cal|R1|smol3|loss|increment|ci\endcsname{+6.8 [+4.2, +9.5]}
\expandafter\def\csname v@cal|R1|smol3|loss|increment|hi\endcsname{+9.5}
\expandafter\def\csname v@cal|R1|smol3|loss|increment|lo\endcsname{+4.2}
\expandafter\def\csname v@cal|R1|smol3|loss|mae\endcsname{+1.8}
\expandafter\def\csname v@cal|R1|smol3|loss|mae|ci\endcsname{+1.8 [+1.0, +2.7]}
\expandafter\def\csname v@cal|R1|smol3|loss|mae|hi\endcsname{+2.7}
\expandafter\def\csname v@cal|R1|smol3|loss|mae|lo\endcsname{+1.0}
\expandafter\def\csname v@cal|R1|smol3|loss|offset\endcsname{+3.3}
\expandafter\def\csname v@cal|R1|smol3|loss|offset|ci\endcsname{+3.3 [+2.6, +4.0]}
\expandafter\def\csname v@cal|R1|smol3|loss|offset|hi\endcsname{+4.0}
\expandafter\def\csname v@cal|R1|smol3|loss|offset|lo\endcsname{+2.6}
\expandafter\def\csname v@cal|R1|smol3|loss|slope\endcsname{+0.67}
\expandafter\def\csname v@cal|R1|smol3|loss|slope|ci\endcsname{+0.67 [+0.57, +0.76]}
\expandafter\def\csname v@cal|R1|smol3|loss|slope|hi\endcsname{+0.76}
\expandafter\def\csname v@cal|R1|smol3|loss|slope|lo\endcsname{+0.57}
\expandafter\def\csname v@cal|R1|smol3|minkpp|flag\endcsname{11}
\expandafter\def\csname v@cal|R1|smol3|minkpp|flag|ci\endcsname{11}
\expandafter\def\csname v@cal|R1|smol3|minkpp|increment\endcsname{+3.8}
\expandafter\def\csname v@cal|R1|smol3|minkpp|increment|ci\endcsname{+3.8 [+1.4, +6.2]}
\expandafter\def\csname v@cal|R1|smol3|minkpp|increment|hi\endcsname{+6.2}
\expandafter\def\csname v@cal|R1|smol3|minkpp|increment|lo\endcsname{+1.4}
\expandafter\def\csname v@cal|R1|smol3|minkpp|mae\endcsname{+2.1}
\expandafter\def\csname v@cal|R1|smol3|minkpp|mae|ci\endcsname{+2.1 [+1.4, +2.9]}
\expandafter\def\csname v@cal|R1|smol3|minkpp|mae|hi\endcsname{+2.9}
\expandafter\def\csname v@cal|R1|smol3|minkpp|mae|lo\endcsname{+1.4}
\expandafter\def\csname v@cal|R1|smol3|minkpp|offset\endcsname{+2.3}
\expandafter\def\csname v@cal|R1|smol3|minkpp|offset|ci\endcsname{+2.3 [+1.2, +3.3]}
\expandafter\def\csname v@cal|R1|smol3|minkpp|offset|hi\endcsname{+3.3}
\expandafter\def\csname v@cal|R1|smol3|minkpp|offset|lo\endcsname{+1.2}
\expandafter\def\csname v@cal|R1|smol3|minkpp|slope\endcsname{+0.37}
\expandafter\def\csname v@cal|R1|smol3|minkpp|slope|ci\endcsname{+0.37 [+0.23, +0.51]}
\expandafter\def\csname v@cal|R1|smol3|minkpp|slope|hi\endcsname{+0.51}
\expandafter\def\csname v@cal|R1|smol3|minkpp|slope|lo\endcsname{+0.23}
\expandafter\def\csname v@cal|R1|smol3|mink|flag\endcsname{11}
\expandafter\def\csname v@cal|R1|smol3|mink|flag|ci\endcsname{11}
\expandafter\def\csname v@cal|R1|smol3|mink|increment\endcsname{+6.9}
\expandafter\def\csname v@cal|R1|smol3|mink|increment|ci\endcsname{+6.9 [+4.1, +9.6]}
\expandafter\def\csname v@cal|R1|smol3|mink|increment|hi\endcsname{+9.6}
\expandafter\def\csname v@cal|R1|smol3|mink|increment|lo\endcsname{+4.1}
\expandafter\def\csname v@cal|R1|smol3|mink|mae\endcsname{+1.6}
\expandafter\def\csname v@cal|R1|smol3|mink|mae|ci\endcsname{+1.6 [+0.9, +2.3]}
\expandafter\def\csname v@cal|R1|smol3|mink|mae|hi\endcsname{+2.3}
\expandafter\def\csname v@cal|R1|smol3|mink|mae|lo\endcsname{+0.9}
\expandafter\def\csname v@cal|R1|smol3|mink|offset\endcsname{+3.1}
\expandafter\def\csname v@cal|R1|smol3|mink|offset|ci\endcsname{+3.1 [+2.1, +4.1]}
\expandafter\def\csname v@cal|R1|smol3|mink|offset|hi\endcsname{+4.1}
\expandafter\def\csname v@cal|R1|smol3|mink|offset|lo\endcsname{+2.1}
\expandafter\def\csname v@cal|R1|smol3|mink|slope\endcsname{+0.67}
\expandafter\def\csname v@cal|R1|smol3|mink|slope|ci\endcsname{+0.67 [+0.63, +0.70]}
\expandafter\def\csname v@cal|R1|smol3|mink|slope|hi\endcsname{+0.70}
\expandafter\def\csname v@cal|R1|smol3|mink|slope|lo\endcsname{+0.63}
\expandafter\def\csname v@cal|R1|smol3|ref|flag\endcsname{11}
\expandafter\def\csname v@cal|R1|smol3|ref|flag|ci\endcsname{11}
\expandafter\def\csname v@cal|R1|smol3|ref|increment\endcsname{+2.2}
\expandafter\def\csname v@cal|R1|smol3|ref|increment|ci\endcsname{+2.2 [\textminus 1.7, +6.0]}
\expandafter\def\csname v@cal|R1|smol3|ref|increment|hi\endcsname{+6.0}
\expandafter\def\csname v@cal|R1|smol3|ref|increment|lo\endcsname{\textminus 1.7}
\expandafter\def\csname v@cal|R1|smol3|ref|mae\endcsname{+2.5}
\expandafter\def\csname v@cal|R1|smol3|ref|mae|ci\endcsname{+2.5 [+1.9, +3.1]}
\expandafter\def\csname v@cal|R1|smol3|ref|mae|hi\endcsname{+3.1}
\expandafter\def\csname v@cal|R1|smol3|ref|mae|lo\endcsname{+1.9}
\expandafter\def\csname v@cal|R1|smol3|ref|offset\endcsname{+3.6}
\expandafter\def\csname v@cal|R1|smol3|ref|offset|ci\endcsname{+3.6 [+2.6, +4.5]}
\expandafter\def\csname v@cal|R1|smol3|ref|offset|hi\endcsname{+4.5}
\expandafter\def\csname v@cal|R1|smol3|ref|offset|lo\endcsname{+2.6}
\expandafter\def\csname v@cal|R1|smol3|ref|slope\endcsname{+0.20}
\expandafter\def\csname v@cal|R1|smol3|ref|slope|ci\endcsname{+0.20 [\textminus 0.06, +0.46]}
\expandafter\def\csname v@cal|R1|smol3|ref|slope|hi\endcsname{+0.46}
\expandafter\def\csname v@cal|R1|smol3|ref|slope|lo\endcsname{\textminus 0.06}
\expandafter\def\csname v@cal|R1|smol3|truth\endcsname{+10.2}
\expandafter\def\csname v@cal|R1|smol3|truth|ci\endcsname{+10.2}
\expandafter\def\csname v@cal|R1|smol3|twin_raw|increment\endcsname{+6.4}
\expandafter\def\csname v@cal|R1|smol3|twin_raw|increment|ci\endcsname{+6.4 [\textminus 1.9, +14.7]}
\expandafter\def\csname v@cal|R1|smol3|twin_raw|increment|hi\endcsname{+14.7}
\expandafter\def\csname v@cal|R1|smol3|twin_raw|increment|lo\endcsname{\textminus 1.9}
\expandafter\def\csname v@cal|R1|smol3|twin_raw|mae\endcsname{+1.5}
\expandafter\def\csname v@cal|R1|smol3|twin_raw|mae|ci\endcsname{+1.5 [+0.8, +2.2]}
\expandafter\def\csname v@cal|R1|smol3|twin_raw|mae|hi\endcsname{+2.2}
\expandafter\def\csname v@cal|R1|smol3|twin_raw|mae|lo\endcsname{+0.8}
\expandafter\def\csname v@cal|R1|smol3|twin_raw|offset\endcsname{+1.1}
\expandafter\def\csname v@cal|R1|smol3|twin_raw|offset|ci\endcsname{+1.1 [\textminus 2.3, +4.5]}
\expandafter\def\csname v@cal|R1|smol3|twin_raw|offset|hi\endcsname{+4.5}
\expandafter\def\csname v@cal|R1|smol3|twin_raw|offset|lo\endcsname{\textminus 2.3}
\expandafter\def\csname v@cal|R1|smol3|twin_raw|slope\endcsname{+0.62}
\expandafter\def\csname v@cal|R1|smol3|twin_raw|slope|ci\endcsname{+0.62 [+0.16, +1.08]}
\expandafter\def\csname v@cal|R1|smol3|twin_raw|slope|hi\endcsname{+1.08}
\expandafter\def\csname v@cal|R1|smol3|twin_raw|slope|lo\endcsname{+0.16}
\expandafter\def\csname v@cal|R1|smol3|twin_ref|increment\endcsname{+6.5}
\expandafter\def\csname v@cal|R1|smol3|twin_ref|increment|ci\endcsname{+6.5 [\textminus 2.0, +15.0]}
\expandafter\def\csname v@cal|R1|smol3|twin_ref|increment|hi\endcsname{+15.0}
\expandafter\def\csname v@cal|R1|smol3|twin_ref|increment|lo\endcsname{\textminus 2.0}
\expandafter\def\csname v@cal|R1|smol3|twin_ref|mae\endcsname{+2.0}
\expandafter\def\csname v@cal|R1|smol3|twin_ref|mae|ci\endcsname{+2.0 [+0.0, +3.9]}
\expandafter\def\csname v@cal|R1|smol3|twin_ref|mae|hi\endcsname{+3.9}
\expandafter\def\csname v@cal|R1|smol3|twin_ref|mae|lo\endcsname{+0.0}
\expandafter\def\csname v@cal|R1|smol3|twin_ref|offset\endcsname{\textminus 0.1}
\expandafter\def\csname v@cal|R1|smol3|twin_ref|offset|ci\endcsname{\textminus 0.1 [\textminus 0.4, +0.1]}
\expandafter\def\csname v@cal|R1|smol3|twin_ref|offset|hi\endcsname{+0.1}
\expandafter\def\csname v@cal|R1|smol3|twin_ref|offset|lo\endcsname{\textminus 0.4}
\expandafter\def\csname v@cal|R1|smol3|twin_ref|slope\endcsname{+0.62}
\expandafter\def\csname v@cal|R1|smol3|twin_ref|slope|ci\endcsname{+0.62 [+0.16, +1.09]}
\expandafter\def\csname v@cal|R1|smol3|twin_ref|slope|hi\endcsname{+1.09}
\expandafter\def\csname v@cal|R1|smol3|twin_ref|slope|lo\endcsname{+0.16}
\expandafter\def\csname v@cal|R1|smol3|zlib|flag\endcsname{11}
\expandafter\def\csname v@cal|R1|smol3|zlib|flag|ci\endcsname{11}
\expandafter\def\csname v@cal|R1|smol3|zlib|increment\endcsname{+4.8}
\expandafter\def\csname v@cal|R1|smol3|zlib|increment|ci\endcsname{+4.8 [\textminus 3.4, +13.1]}
\expandafter\def\csname v@cal|R1|smol3|zlib|increment|hi\endcsname{+13.1}
\expandafter\def\csname v@cal|R1|smol3|zlib|increment|lo\endcsname{\textminus 3.4}
\expandafter\def\csname v@cal|R1|smol3|zlib|mae\endcsname{+2.4}
\expandafter\def\csname v@cal|R1|smol3|zlib|mae|ci\endcsname{+2.4 [\textminus 0.1, +4.9]}
\expandafter\def\csname v@cal|R1|smol3|zlib|mae|hi\endcsname{+4.9}
\expandafter\def\csname v@cal|R1|smol3|zlib|mae|lo\endcsname{\textminus 0.1}
\expandafter\def\csname v@cal|R1|smol3|zlib|offset\endcsname{+0.4}
\expandafter\def\csname v@cal|R1|smol3|zlib|offset|ci\endcsname{+0.4 [\textminus 2.1, +2.8]}
\expandafter\def\csname v@cal|R1|smol3|zlib|offset|hi\endcsname{+2.8}
\expandafter\def\csname v@cal|R1|smol3|zlib|offset|lo\endcsname{\textminus 2.1}
\expandafter\def\csname v@cal|R1|smol3|zlib|slope\endcsname{+0.45}
\expandafter\def\csname v@cal|R1|smol3|zlib|slope|ci\endcsname{+0.45 [\textminus 0.25, +1.15]}
\expandafter\def\csname v@cal|R1|smol3|zlib|slope|hi\endcsname{+1.15}
\expandafter\def\csname v@cal|R1|smol3|zlib|slope|lo\endcsname{\textminus 0.25}
\expandafter\def\csname v@cal|R6|qw4|loss|flag\endcsname{11}
\expandafter\def\csname v@cal|R6|qw4|loss|flag|ci\endcsname{11}
\expandafter\def\csname v@cal|R6|qw4|loss|increment\endcsname{+1.7}
\expandafter\def\csname v@cal|R6|qw4|loss|increment|ci\endcsname{+1.7 [+1.5, +1.9]}
\expandafter\def\csname v@cal|R6|qw4|loss|increment|hi\endcsname{+1.9}
\expandafter\def\csname v@cal|R6|qw4|loss|increment|lo\endcsname{+1.5}
\expandafter\def\csname v@cal|R6|qw4|loss|mae\endcsname{+1.1}
\expandafter\def\csname v@cal|R6|qw4|loss|mae|ci\endcsname{+1.1 [\textminus 0.3, +2.5]}
\expandafter\def\csname v@cal|R6|qw4|loss|mae|hi\endcsname{+2.5}
\expandafter\def\csname v@cal|R6|qw4|loss|mae|lo\endcsname{\textminus 0.3}
\expandafter\def\csname v@cal|R6|qw4|loss|offset\endcsname{+1.7}
\expandafter\def\csname v@cal|R6|qw4|loss|offset|ci\endcsname{+1.7 [+1.2, +2.1]}
\expandafter\def\csname v@cal|R6|qw4|loss|offset|hi\endcsname{+2.1}
\expandafter\def\csname v@cal|R6|qw4|loss|offset|lo\endcsname{+1.2}
\expandafter\def\csname v@cal|R6|qw4|loss|slope\endcsname{+0.70}
\expandafter\def\csname v@cal|R6|qw4|loss|slope|ci\endcsname{+0.70 [\textminus 0.26, +1.65]}
\expandafter\def\csname v@cal|R6|qw4|loss|slope|hi\endcsname{+1.65}
\expandafter\def\csname v@cal|R6|qw4|loss|slope|lo\endcsname{\textminus 0.26}
\expandafter\def\csname v@cal|R6|qw4|minkpp|flag\endcsname{11}
\expandafter\def\csname v@cal|R6|qw4|minkpp|flag|ci\endcsname{11}
\expandafter\def\csname v@cal|R6|qw4|minkpp|increment\endcsname{+0.5}
\expandafter\def\csname v@cal|R6|qw4|minkpp|increment|ci\endcsname{+0.5 [\textminus 0.8, +1.8]}
\expandafter\def\csname v@cal|R6|qw4|minkpp|increment|hi\endcsname{+1.8}
\expandafter\def\csname v@cal|R6|qw4|minkpp|increment|lo\endcsname{\textminus 0.8}
\expandafter\def\csname v@cal|R6|qw4|minkpp|mae\endcsname{+0.9}
\expandafter\def\csname v@cal|R6|qw4|minkpp|mae|ci\endcsname{+0.9 [+0.1, +1.7]}
\expandafter\def\csname v@cal|R6|qw4|minkpp|mae|hi\endcsname{+1.7}
\expandafter\def\csname v@cal|R6|qw4|minkpp|mae|lo\endcsname{+0.1}
\expandafter\def\csname v@cal|R6|qw4|minkpp|offset\endcsname{+1.2}
\expandafter\def\csname v@cal|R6|qw4|minkpp|offset|ci\endcsname{+1.2 [+0.9, +1.6]}
\expandafter\def\csname v@cal|R6|qw4|minkpp|offset|hi\endcsname{+1.6}
\expandafter\def\csname v@cal|R6|qw4|minkpp|offset|lo\endcsname{+0.9}
\expandafter\def\csname v@cal|R6|qw4|minkpp|slope\endcsname{+0.20}
\expandafter\def\csname v@cal|R6|qw4|minkpp|slope|ci\endcsname{+0.20 [\textminus 0.22, +0.61]}
\expandafter\def\csname v@cal|R6|qw4|minkpp|slope|hi\endcsname{+0.61}
\expandafter\def\csname v@cal|R6|qw4|minkpp|slope|lo\endcsname{\textminus 0.22}
\expandafter\def\csname v@cal|R6|qw4|mink|flag\endcsname{11}
\expandafter\def\csname v@cal|R6|qw4|mink|flag|ci\endcsname{11}
\expandafter\def\csname v@cal|R6|qw4|mink|increment\endcsname{+1.7}
\expandafter\def\csname v@cal|R6|qw4|mink|increment|ci\endcsname{+1.7 [+1.7, +1.7]}
\expandafter\def\csname v@cal|R6|qw4|mink|increment|hi\endcsname{+1.7}
\expandafter\def\csname v@cal|R6|qw4|mink|increment|lo\endcsname{+1.7}
\expandafter\def\csname v@cal|R6|qw4|mink|mae\endcsname{+1.1}
\expandafter\def\csname v@cal|R6|qw4|mink|mae|ci\endcsname{+1.1 [\textminus 0.3, +2.4]}
\expandafter\def\csname v@cal|R6|qw4|mink|mae|hi\endcsname{+2.4}
\expandafter\def\csname v@cal|R6|qw4|mink|mae|lo\endcsname{\textminus 0.3}
\expandafter\def\csname v@cal|R6|qw4|mink|offset\endcsname{+1.6}
\expandafter\def\csname v@cal|R6|qw4|mink|offset|ci\endcsname{+1.6 [+1.1, +2.2]}
\expandafter\def\csname v@cal|R6|qw4|mink|offset|hi\endcsname{+2.2}
\expandafter\def\csname v@cal|R6|qw4|mink|offset|lo\endcsname{+1.1}
\expandafter\def\csname v@cal|R6|qw4|mink|slope\endcsname{+0.68}
\expandafter\def\csname v@cal|R6|qw4|mink|slope|ci\endcsname{+0.68 [\textminus 0.20, +1.56]}
\expandafter\def\csname v@cal|R6|qw4|mink|slope|hi\endcsname{+1.56}
\expandafter\def\csname v@cal|R6|qw4|mink|slope|lo\endcsname{\textminus 0.20}
\expandafter\def\csname v@cal|R6|qw4|ref|flag\endcsname{11}
\expandafter\def\csname v@cal|R6|qw4|ref|flag|ci\endcsname{11}
\expandafter\def\csname v@cal|R6|qw4|ref|increment\endcsname{+0.6}
\expandafter\def\csname v@cal|R6|qw4|ref|increment|ci\endcsname{+0.6 [\textminus 1.1, +2.3]}
\expandafter\def\csname v@cal|R6|qw4|ref|increment|hi\endcsname{+2.3}
\expandafter\def\csname v@cal|R6|qw4|ref|increment|lo\endcsname{\textminus 1.1}
\expandafter\def\csname v@cal|R6|qw4|ref|mae\endcsname{+1.1}
\expandafter\def\csname v@cal|R6|qw4|ref|mae|ci\endcsname{+1.1 [+0.8, +1.5]}
\expandafter\def\csname v@cal|R6|qw4|ref|mae|hi\endcsname{+1.5}
\expandafter\def\csname v@cal|R6|qw4|ref|mae|lo\endcsname{+0.8}
\expandafter\def\csname v@cal|R6|qw4|ref|offset\endcsname{+0.9}
\expandafter\def\csname v@cal|R6|qw4|ref|offset|ci\endcsname{+0.9 [+0.2, +1.6]}
\expandafter\def\csname v@cal|R6|qw4|ref|offset|hi\endcsname{+1.6}
\expandafter\def\csname v@cal|R6|qw4|ref|offset|lo\endcsname{+0.2}
\expandafter\def\csname v@cal|R6|qw4|ref|slope\endcsname{+0.32}
\expandafter\def\csname v@cal|R6|qw4|ref|slope|ci\endcsname{+0.32 [\textminus 0.83, +1.48]}
\expandafter\def\csname v@cal|R6|qw4|ref|slope|hi\endcsname{+1.48}
\expandafter\def\csname v@cal|R6|qw4|ref|slope|lo\endcsname{\textminus 0.83}
\expandafter\def\csname v@cal|R6|qw4|truth\endcsname{+3.0}
\expandafter\def\csname v@cal|R6|qw4|truth|ci\endcsname{+3.0}
\expandafter\def\csname v@cal|R6|qw4|twin_raw|increment\endcsname{+0.4}
\expandafter\def\csname v@cal|R6|qw4|twin_raw|increment|ci\endcsname{+0.4 [\textminus 6.2, +6.9]}
\expandafter\def\csname v@cal|R6|qw4|twin_raw|increment|hi\endcsname{+6.9}
\expandafter\def\csname v@cal|R6|qw4|twin_raw|increment|lo\endcsname{\textminus 6.2}
\expandafter\def\csname v@cal|R6|qw4|twin_raw|mae\endcsname{+1.8}
\expandafter\def\csname v@cal|R6|qw4|twin_raw|mae|ci\endcsname{+1.8 [\textminus 1.6, +5.2]}
\expandafter\def\csname v@cal|R6|qw4|twin_raw|mae|hi\endcsname{+5.2}
\expandafter\def\csname v@cal|R6|qw4|twin_raw|mae|lo\endcsname{\textminus 1.6}
\expandafter\def\csname v@cal|R6|qw4|twin_raw|offset\endcsname{+2.8}
\expandafter\def\csname v@cal|R6|qw4|twin_raw|offset|ci\endcsname{+2.8 [\textminus 2.8, +8.5]}
\expandafter\def\csname v@cal|R6|qw4|twin_raw|offset|hi\endcsname{+8.5}
\expandafter\def\csname v@cal|R6|qw4|twin_raw|offset|lo\endcsname{\textminus 2.8}
\expandafter\def\csname v@cal|R6|qw4|twin_raw|slope\endcsname{\textminus 0.21}
\expandafter\def\csname v@cal|R6|qw4|twin_raw|slope|ci\endcsname{\textminus 0.21 [\textminus 3.21, +2.80]}
\expandafter\def\csname v@cal|R6|qw4|twin_raw|slope|hi\endcsname{+2.80}
\expandafter\def\csname v@cal|R6|qw4|twin_raw|slope|lo\endcsname{\textminus 3.21}
\expandafter\def\csname v@cal|R6|qw4|twin_ref|increment\endcsname{+0.3}
\expandafter\def\csname v@cal|R6|qw4|twin_ref|increment|ci\endcsname{+0.3 [\textminus 5.8, +6.5]}
\expandafter\def\csname v@cal|R6|qw4|twin_ref|increment|hi\endcsname{+6.5}
\expandafter\def\csname v@cal|R6|qw4|twin_ref|increment|lo\endcsname{\textminus 5.8}
\expandafter\def\csname v@cal|R6|qw4|twin_ref|mae\endcsname{+1.4}
\expandafter\def\csname v@cal|R6|qw4|twin_ref|mae|ci\endcsname{+1.4 [\textminus 0.5, +3.4]}
\expandafter\def\csname v@cal|R6|qw4|twin_ref|mae|hi\endcsname{+3.4}
\expandafter\def\csname v@cal|R6|qw4|twin_ref|mae|lo\endcsname{\textminus 0.5}
\expandafter\def\csname v@cal|R6|qw4|twin_ref|offset\endcsname{+0.0}
\expandafter\def\csname v@cal|R6|qw4|twin_ref|offset|ci\endcsname{+0.0 [\textminus 1.3, +1.3]}
\expandafter\def\csname v@cal|R6|qw4|twin_ref|offset|hi\endcsname{+1.3}
\expandafter\def\csname v@cal|R6|qw4|twin_ref|offset|lo\endcsname{\textminus 1.3}
\expandafter\def\csname v@cal|R6|qw4|twin_ref|slope\endcsname{\textminus 0.20}
\expandafter\def\csname v@cal|R6|qw4|twin_ref|slope|ci\endcsname{\textminus 0.20 [\textminus 3.09, +2.68]}
\expandafter\def\csname v@cal|R6|qw4|twin_ref|slope|hi\endcsname{+2.68}
\expandafter\def\csname v@cal|R6|qw4|twin_ref|slope|lo\endcsname{\textminus 3.09}
\expandafter\def\csname v@cal|R6|qw4|zlib|flag\endcsname{11}
\expandafter\def\csname v@cal|R6|qw4|zlib|flag|ci\endcsname{11}
\expandafter\def\csname v@cal|R6|qw4|zlib|increment\endcsname{+1.9}
\expandafter\def\csname v@cal|R6|qw4|zlib|increment|ci\endcsname{+1.9 [\textminus 0.8, +4.7]}
\expandafter\def\csname v@cal|R6|qw4|zlib|increment|hi\endcsname{+4.7}
\expandafter\def\csname v@cal|R6|qw4|zlib|increment|lo\endcsname{\textminus 0.8}
\expandafter\def\csname v@cal|R6|qw4|zlib|mae\endcsname{+0.5}
\expandafter\def\csname v@cal|R6|qw4|zlib|mae|ci\endcsname{+0.5 [+0.4, +0.5]}
\expandafter\def\csname v@cal|R6|qw4|zlib|mae|hi\endcsname{+0.5}
\expandafter\def\csname v@cal|R6|qw4|zlib|mae|lo\endcsname{+0.4}
\expandafter\def\csname v@cal|R6|qw4|zlib|offset\endcsname{+0.6}
\expandafter\def\csname v@cal|R6|qw4|zlib|offset|ci\endcsname{+0.6 [\textminus 0.4, +1.5]}
\expandafter\def\csname v@cal|R6|qw4|zlib|offset|hi\endcsname{+1.5}
\expandafter\def\csname v@cal|R6|qw4|zlib|offset|lo\endcsname{\textminus 0.4}
\expandafter\def\csname v@cal|R6|qw4|zlib|slope\endcsname{+0.62}
\expandafter\def\csname v@cal|R6|qw4|zlib|slope|ci\endcsname{+0.62 [+0.26, +0.99]}
\expandafter\def\csname v@cal|R6|qw4|zlib|slope|hi\endcsname{+0.99}
\expandafter\def\csname v@cal|R6|qw4|zlib|slope|lo\endcsname{+0.26}
\expandafter\def\csname v@cal|R9|gra8|loss|flag\endcsname{11}
\expandafter\def\csname v@cal|R9|gra8|loss|flag|ci\endcsname{11}
\expandafter\def\csname v@cal|R9|gra8|loss|increment\endcsname{\textminus 0.2}
\expandafter\def\csname v@cal|R9|gra8|loss|increment|ci\endcsname{\textminus 0.2 [\textminus 0.6, +0.2]}
\expandafter\def\csname v@cal|R9|gra8|loss|increment|hi\endcsname{+0.2}
\expandafter\def\csname v@cal|R9|gra8|loss|increment|lo\endcsname{\textminus 0.6}
\expandafter\def\csname v@cal|R9|gra8|loss|mae\endcsname{+1.2}
\expandafter\def\csname v@cal|R9|gra8|loss|mae|ci\endcsname{+1.2 [+0.9, +1.5]}
\expandafter\def\csname v@cal|R9|gra8|loss|mae|hi\endcsname{+1.5}
\expandafter\def\csname v@cal|R9|gra8|loss|mae|lo\endcsname{+0.9}
\expandafter\def\csname v@cal|R9|gra8|loss|offset\endcsname{+1.7}
\expandafter\def\csname v@cal|R9|gra8|loss|offset|ci\endcsname{+1.7 [+1.6, +1.9]}
\expandafter\def\csname v@cal|R9|gra8|loss|offset|hi\endcsname{+1.9}
\expandafter\def\csname v@cal|R9|gra8|loss|offset|lo\endcsname{+1.6}
\expandafter\def\csname v@cal|R9|gra8|loss|slope\endcsname{\textminus 0.07}
\expandafter\def\csname v@cal|R9|gra8|loss|slope|ci\endcsname{\textminus 0.07 [\textminus 0.15, +0.01]}
\expandafter\def\csname v@cal|R9|gra8|loss|slope|hi\endcsname{+0.01}
\expandafter\def\csname v@cal|R9|gra8|loss|slope|lo\endcsname{\textminus 0.15}
\expandafter\def\csname v@cal|R9|gra8|minkpp|flag\endcsname{11}
\expandafter\def\csname v@cal|R9|gra8|minkpp|flag|ci\endcsname{11}
\expandafter\def\csname v@cal|R9|gra8|minkpp|increment\endcsname{+0.3}
\expandafter\def\csname v@cal|R9|gra8|minkpp|increment|ci\endcsname{+0.3 [\textminus 0.5, +1.1]}
\expandafter\def\csname v@cal|R9|gra8|minkpp|increment|hi\endcsname{+1.1}
\expandafter\def\csname v@cal|R9|gra8|minkpp|increment|lo\endcsname{\textminus 0.5}
\expandafter\def\csname v@cal|R9|gra8|minkpp|mae\endcsname{+0.7}
\expandafter\def\csname v@cal|R9|gra8|minkpp|mae|ci\endcsname{+0.7 [\textminus 0.1, +1.4]}
\expandafter\def\csname v@cal|R9|gra8|minkpp|mae|hi\endcsname{+1.4}
\expandafter\def\csname v@cal|R9|gra8|minkpp|mae|lo\endcsname{\textminus 0.1}
\expandafter\def\csname v@cal|R9|gra8|minkpp|offset\endcsname{+0.7}
\expandafter\def\csname v@cal|R9|gra8|minkpp|offset|ci\endcsname{+0.7 [+0.0, +1.5]}
\expandafter\def\csname v@cal|R9|gra8|minkpp|offset|hi\endcsname{+1.5}
\expandafter\def\csname v@cal|R9|gra8|minkpp|offset|lo\endcsname{+0.0}
\expandafter\def\csname v@cal|R9|gra8|minkpp|slope\endcsname{+0.18}
\expandafter\def\csname v@cal|R9|gra8|minkpp|slope|ci\endcsname{+0.18 [\textminus 0.35, +0.71]}
\expandafter\def\csname v@cal|R9|gra8|minkpp|slope|hi\endcsname{+0.71}
\expandafter\def\csname v@cal|R9|gra8|minkpp|slope|lo\endcsname{\textminus 0.35}
\expandafter\def\csname v@cal|R9|gra8|mink|flag\endcsname{11}
\expandafter\def\csname v@cal|R9|gra8|mink|flag|ci\endcsname{11}
\expandafter\def\csname v@cal|R9|gra8|mink|increment\endcsname{\textminus 0.3}
\expandafter\def\csname v@cal|R9|gra8|mink|increment|ci\endcsname{\textminus 0.3 [\textminus 0.9, +0.3]}
\expandafter\def\csname v@cal|R9|gra8|mink|increment|hi\endcsname{+0.3}
\expandafter\def\csname v@cal|R9|gra8|mink|increment|lo\endcsname{\textminus 0.9}
\expandafter\def\csname v@cal|R9|gra8|mink|mae\endcsname{+1.2}
\expandafter\def\csname v@cal|R9|gra8|mink|mae|ci\endcsname{+1.2 [+1.1, +1.3]}
\expandafter\def\csname v@cal|R9|gra8|mink|mae|hi\endcsname{+1.3}
\expandafter\def\csname v@cal|R9|gra8|mink|mae|lo\endcsname{+1.1}
\expandafter\def\csname v@cal|R9|gra8|mink|offset\endcsname{+1.7}
\expandafter\def\csname v@cal|R9|gra8|mink|offset|ci\endcsname{+1.7 [+1.4, +2.0]}
\expandafter\def\csname v@cal|R9|gra8|mink|offset|hi\endcsname{+2.0}
\expandafter\def\csname v@cal|R9|gra8|mink|offset|lo\endcsname{+1.4}
\expandafter\def\csname v@cal|R9|gra8|mink|slope\endcsname{\textminus 0.13}
\expandafter\def\csname v@cal|R9|gra8|mink|slope|ci\endcsname{\textminus 0.13 [\textminus 0.28, +0.01]}
\expandafter\def\csname v@cal|R9|gra8|mink|slope|hi\endcsname{+0.01}
\expandafter\def\csname v@cal|R9|gra8|mink|slope|lo\endcsname{\textminus 0.28}
\expandafter\def\csname v@cal|R9|gra8|ref|flag\endcsname{11}
\expandafter\def\csname v@cal|R9|gra8|ref|flag|ci\endcsname{11}
\expandafter\def\csname v@cal|R9|gra8|ref|increment\endcsname{+0.2}
\expandafter\def\csname v@cal|R9|gra8|ref|increment|ci\endcsname{+0.2 [\textminus 1.2, +1.6]}
\expandafter\def\csname v@cal|R9|gra8|ref|increment|hi\endcsname{+1.6}
\expandafter\def\csname v@cal|R9|gra8|ref|increment|lo\endcsname{\textminus 1.2}
\expandafter\def\csname v@cal|R9|gra8|ref|mae\endcsname{+0.6}
\expandafter\def\csname v@cal|R9|gra8|ref|mae|ci\endcsname{+0.6 [\textminus 0.6, +1.8]}
\expandafter\def\csname v@cal|R9|gra8|ref|mae|hi\endcsname{+1.8}
\expandafter\def\csname v@cal|R9|gra8|ref|mae|lo\endcsname{\textminus 0.6}
\expandafter\def\csname v@cal|R9|gra8|ref|offset\endcsname{+0.5}
\expandafter\def\csname v@cal|R9|gra8|ref|offset|ci\endcsname{+0.5 [\textminus 0.4, +1.3]}
\expandafter\def\csname v@cal|R9|gra8|ref|offset|hi\endcsname{+1.3}
\expandafter\def\csname v@cal|R9|gra8|ref|offset|lo\endcsname{\textminus 0.4}
\expandafter\def\csname v@cal|R9|gra8|ref|slope\endcsname{+0.04}
\expandafter\def\csname v@cal|R9|gra8|ref|slope|ci\endcsname{+0.04 [\textminus 1.09, +1.16]}
\expandafter\def\csname v@cal|R9|gra8|ref|slope|hi\endcsname{+1.16}
\expandafter\def\csname v@cal|R9|gra8|ref|slope|lo\endcsname{\textminus 1.09}
\expandafter\def\csname v@cal|R9|gra8|truth\endcsname{+1.6}
\expandafter\def\csname v@cal|R9|gra8|truth|ci\endcsname{+1.6}
\expandafter\def\csname v@cal|R9|gra8|twin_raw|increment\endcsname{+1.5}
\expandafter\def\csname v@cal|R9|gra8|twin_raw|increment|ci\endcsname{+1.5 [\textminus 3.1, +6.2]}
\expandafter\def\csname v@cal|R9|gra8|twin_raw|increment|hi\endcsname{+6.2}
\expandafter\def\csname v@cal|R9|gra8|twin_raw|increment|lo\endcsname{\textminus 3.1}
\expandafter\def\csname v@cal|R9|gra8|twin_raw|mae\endcsname{+2.7}
\expandafter\def\csname v@cal|R9|gra8|twin_raw|mae|ci\endcsname{+2.7 [+0.7, +4.6]}
\expandafter\def\csname v@cal|R9|gra8|twin_raw|mae|hi\endcsname{+4.6}
\expandafter\def\csname v@cal|R9|gra8|twin_raw|mae|lo\endcsname{+0.7}
\expandafter\def\csname v@cal|R9|gra8|twin_raw|offset\endcsname{+2.8}
\expandafter\def\csname v@cal|R9|gra8|twin_raw|offset|ci\endcsname{+2.8 [+0.3, +5.2]}
\expandafter\def\csname v@cal|R9|gra8|twin_raw|offset|hi\endcsname{+5.2}
\expandafter\def\csname v@cal|R9|gra8|twin_raw|offset|lo\endcsname{+0.3}
\expandafter\def\csname v@cal|R9|gra8|twin_raw|slope\endcsname{+0.72}
\expandafter\def\csname v@cal|R9|gra8|twin_raw|slope|ci\endcsname{+0.72 [\textminus 0.68, +2.13]}
\expandafter\def\csname v@cal|R9|gra8|twin_raw|slope|hi\endcsname{+2.13}
\expandafter\def\csname v@cal|R9|gra8|twin_raw|slope|lo\endcsname{\textminus 0.68}
\expandafter\def\csname v@cal|R9|gra8|twin_ref|increment\endcsname{+1.5}
\expandafter\def\csname v@cal|R9|gra8|twin_ref|increment|ci\endcsname{+1.5 [\textminus 3.2, +6.2]}
\expandafter\def\csname v@cal|R9|gra8|twin_ref|increment|hi\endcsname{+6.2}
\expandafter\def\csname v@cal|R9|gra8|twin_ref|increment|lo\endcsname{\textminus 3.2}
\expandafter\def\csname v@cal|R9|gra8|twin_ref|mae\endcsname{+0.3}
\expandafter\def\csname v@cal|R9|gra8|twin_ref|mae|ci\endcsname{+0.3 [+0.0, +0.5]}
\expandafter\def\csname v@cal|R9|gra8|twin_ref|mae|hi\endcsname{+0.5}
\expandafter\def\csname v@cal|R9|gra8|twin_ref|mae|lo\endcsname{+0.0}
\expandafter\def\csname v@cal|R9|gra8|twin_ref|offset\endcsname{+0.1}
\expandafter\def\csname v@cal|R9|gra8|twin_ref|offset|ci\endcsname{+0.1 [\textminus 0.3, +0.5]}
\expandafter\def\csname v@cal|R9|gra8|twin_ref|offset|hi\endcsname{+0.5}
\expandafter\def\csname v@cal|R9|gra8|twin_ref|offset|lo\endcsname{\textminus 0.3}
\expandafter\def\csname v@cal|R9|gra8|twin_ref|slope\endcsname{+0.71}
\expandafter\def\csname v@cal|R9|gra8|twin_ref|slope|ci\endcsname{+0.71 [\textminus 0.47, +1.89]}
\expandafter\def\csname v@cal|R9|gra8|twin_ref|slope|hi\endcsname{+1.89}
\expandafter\def\csname v@cal|R9|gra8|twin_ref|slope|lo\endcsname{\textminus 0.47}
\expandafter\def\csname v@cal|R9|gra8|zlib|flag\endcsname{11}
\expandafter\def\csname v@cal|R9|gra8|zlib|flag|ci\endcsname{11}
\expandafter\def\csname v@cal|R9|gra8|zlib|increment\endcsname{+0.0}
\expandafter\def\csname v@cal|R9|gra8|zlib|increment|ci\endcsname{+0.0 [\textminus 0.3, +0.4]}
\expandafter\def\csname v@cal|R9|gra8|zlib|increment|hi\endcsname{+0.4}
\expandafter\def\csname v@cal|R9|gra8|zlib|increment|lo\endcsname{\textminus 0.3}
\expandafter\def\csname v@cal|R9|gra8|zlib|mae\endcsname{+0.8}
\expandafter\def\csname v@cal|R9|gra8|zlib|mae|ci\endcsname{+0.8 [+0.1, +1.4]}
\expandafter\def\csname v@cal|R9|gra8|zlib|mae|hi\endcsname{+1.4}
\expandafter\def\csname v@cal|R9|gra8|zlib|mae|lo\endcsname{+0.1}
\expandafter\def\csname v@cal|R9|gra8|zlib|offset\endcsname{+1.0}
\expandafter\def\csname v@cal|R9|gra8|zlib|offset|ci\endcsname{+1.0 [+0.6, +1.5]}
\expandafter\def\csname v@cal|R9|gra8|zlib|offset|hi\endcsname{+1.5}
\expandafter\def\csname v@cal|R9|gra8|zlib|offset|lo\endcsname{+0.6}
\expandafter\def\csname v@cal|R9|gra8|zlib|slope\endcsname{+0.01}
\expandafter\def\csname v@cal|R9|gra8|zlib|slope|ci\endcsname{+0.01 [\textminus 0.12, +0.14]}
\expandafter\def\csname v@cal|R9|gra8|zlib|slope|hi\endcsname{+0.14}
\expandafter\def\csname v@cal|R9|gra8|zlib|slope|lo\endcsname{\textminus 0.12}
\expandafter\def\csname v@cal|R9|olmo7|loss|flag\endcsname{11}
\expandafter\def\csname v@cal|R9|olmo7|loss|flag|ci\endcsname{11}
\expandafter\def\csname v@cal|R9|olmo7|loss|increment\endcsname{+0.0}
\expandafter\def\csname v@cal|R9|olmo7|loss|increment|ci\endcsname{+0.0}
\expandafter\def\csname v@cal|R9|olmo7|loss|mae\endcsname{+3.0}
\expandafter\def\csname v@cal|R9|olmo7|loss|mae|ci\endcsname{+3.0}
\expandafter\def\csname v@cal|R9|olmo7|loss|offset\endcsname{+2.5}
\expandafter\def\csname v@cal|R9|olmo7|loss|offset|ci\endcsname{+2.5}
\expandafter\def\csname v@cal|R9|olmo7|loss|slope\endcsname{\textminus 0.06}
\expandafter\def\csname v@cal|R9|olmo7|loss|slope|ci\endcsname{\textminus 0.06}
\expandafter\def\csname v@cal|R9|olmo7|minkpp|flag\endcsname{11}
\expandafter\def\csname v@cal|R9|olmo7|minkpp|flag|ci\endcsname{11}
\expandafter\def\csname v@cal|R9|olmo7|minkpp|increment\endcsname{\textminus 0.2}
\expandafter\def\csname v@cal|R9|olmo7|minkpp|increment|ci\endcsname{\textminus 0.2}
\expandafter\def\csname v@cal|R9|olmo7|minkpp|mae\endcsname{+2.9}
\expandafter\def\csname v@cal|R9|olmo7|minkpp|mae|ci\endcsname{+2.9}
\expandafter\def\csname v@cal|R9|olmo7|minkpp|offset\endcsname{+2.6}
\expandafter\def\csname v@cal|R9|olmo7|minkpp|offset|ci\endcsname{+2.6}
\expandafter\def\csname v@cal|R9|olmo7|minkpp|slope\endcsname{+0.20}
\expandafter\def\csname v@cal|R9|olmo7|minkpp|slope|ci\endcsname{+0.20}
\expandafter\def\csname v@cal|R9|olmo7|mink|flag\endcsname{11}
\expandafter\def\csname v@cal|R9|olmo7|mink|flag|ci\endcsname{11}
\expandafter\def\csname v@cal|R9|olmo7|mink|increment\endcsname{+0.2}
\expandafter\def\csname v@cal|R9|olmo7|mink|increment|ci\endcsname{+0.2}
\expandafter\def\csname v@cal|R9|olmo7|mink|mae\endcsname{+3.0}
\expandafter\def\csname v@cal|R9|olmo7|mink|mae|ci\endcsname{+3.0}
\expandafter\def\csname v@cal|R9|olmo7|mink|offset\endcsname{+2.4}
\expandafter\def\csname v@cal|R9|olmo7|mink|offset|ci\endcsname{+2.4}
\expandafter\def\csname v@cal|R9|olmo7|mink|slope\endcsname{\textminus 0.24}
\expandafter\def\csname v@cal|R9|olmo7|mink|slope|ci\endcsname{\textminus 0.24}
\expandafter\def\csname v@cal|R9|olmo7|ref|flag\endcsname{11}
\expandafter\def\csname v@cal|R9|olmo7|ref|flag|ci\endcsname{11}
\expandafter\def\csname v@cal|R9|olmo7|ref|increment\endcsname{+0.0}
\expandafter\def\csname v@cal|R9|olmo7|ref|increment|ci\endcsname{+0.0}
\expandafter\def\csname v@cal|R9|olmo7|ref|mae\endcsname{+2.5}
\expandafter\def\csname v@cal|R9|olmo7|ref|mae|ci\endcsname{+2.5}
\expandafter\def\csname v@cal|R9|olmo7|ref|offset\endcsname{+2.1}
\expandafter\def\csname v@cal|R9|olmo7|ref|offset|ci\endcsname{+2.1}
\expandafter\def\csname v@cal|R9|olmo7|ref|slope\endcsname{\textminus 0.08}
\expandafter\def\csname v@cal|R9|olmo7|ref|slope|ci\endcsname{\textminus 0.08}
\expandafter\def\csname v@cal|R9|olmo7|truth\endcsname{\textminus 0.8}
\expandafter\def\csname v@cal|R9|olmo7|truth|ci\endcsname{\textminus 0.8}
\expandafter\def\csname v@cal|R9|olmo7|twin_raw|increment\endcsname{\textminus 0.4}
\expandafter\def\csname v@cal|R9|olmo7|twin_raw|increment|ci\endcsname{\textminus 0.4}
\expandafter\def\csname v@cal|R9|olmo7|twin_raw|mae\endcsname{+6.4}
\expandafter\def\csname v@cal|R9|olmo7|twin_raw|mae|ci\endcsname{+6.4}
\expandafter\def\csname v@cal|R9|olmo7|twin_raw|offset\endcsname{+6.1}
\expandafter\def\csname v@cal|R9|olmo7|twin_raw|offset|ci\endcsname{+6.1}
\expandafter\def\csname v@cal|R9|olmo7|twin_raw|slope\endcsname{+0.55}
\expandafter\def\csname v@cal|R9|olmo7|twin_raw|slope|ci\endcsname{+0.55}
\expandafter\def\csname v@cal|R9|olmo7|twin_ref|increment\endcsname{\textminus 0.6}
\expandafter\def\csname v@cal|R9|olmo7|twin_ref|increment|ci\endcsname{\textminus 0.6}
\expandafter\def\csname v@cal|R9|olmo7|twin_ref|mae\endcsname{+0.5}
\expandafter\def\csname v@cal|R9|olmo7|twin_ref|mae|ci\endcsname{+0.5}
\expandafter\def\csname v@cal|R9|olmo7|twin_ref|offset\endcsname{+0.3}
\expandafter\def\csname v@cal|R9|olmo7|twin_ref|offset|ci\endcsname{+0.3}
\expandafter\def\csname v@cal|R9|olmo7|twin_ref|slope\endcsname{+0.79}
\expandafter\def\csname v@cal|R9|olmo7|twin_ref|slope|ci\endcsname{+0.79}
\expandafter\def\csname v@cal|R9|olmo7|zlib|flag\endcsname{11}
\expandafter\def\csname v@cal|R9|olmo7|zlib|flag|ci\endcsname{11}
\expandafter\def\csname v@cal|R9|olmo7|zlib|increment\endcsname{\textminus 0.5}
\expandafter\def\csname v@cal|R9|olmo7|zlib|increment|ci\endcsname{\textminus 0.5}
\expandafter\def\csname v@cal|R9|olmo7|zlib|mae\endcsname{+0.8}
\expandafter\def\csname v@cal|R9|olmo7|zlib|mae|ci\endcsname{+0.8}
\expandafter\def\csname v@cal|R9|olmo7|zlib|offset\endcsname{+0.8}
\expandafter\def\csname v@cal|R9|olmo7|zlib|offset|ci\endcsname{+0.8}
\expandafter\def\csname v@cal|R9|olmo7|zlib|slope\endcsname{+0.72}
\expandafter\def\csname v@cal|R9|olmo7|zlib|slope|ci\endcsname{+0.72}
\expandafter\def\csname v@cal|R9|qw4|loss|flag\endcsname{11}
\expandafter\def\csname v@cal|R9|qw4|loss|flag|ci\endcsname{11}
\expandafter\def\csname v@cal|R9|qw4|loss|increment\endcsname{+0.1}
\expandafter\def\csname v@cal|R9|qw4|loss|increment|ci\endcsname{+0.1 [\textminus 0.7, +0.9]}
\expandafter\def\csname v@cal|R9|qw4|loss|increment|hi\endcsname{+0.9}
\expandafter\def\csname v@cal|R9|qw4|loss|increment|lo\endcsname{\textminus 0.7}
\expandafter\def\csname v@cal|R9|qw4|loss|mae\endcsname{+1.6}
\expandafter\def\csname v@cal|R9|qw4|loss|mae|ci\endcsname{+1.6 [+0.8, +2.5]}
\expandafter\def\csname v@cal|R9|qw4|loss|mae|hi\endcsname{+2.5}
\expandafter\def\csname v@cal|R9|qw4|loss|mae|lo\endcsname{+0.8}
\expandafter\def\csname v@cal|R9|qw4|loss|offset\endcsname{+1.4}
\expandafter\def\csname v@cal|R9|qw4|loss|offset|ci\endcsname{+1.4 [+1.0, +1.8]}
\expandafter\def\csname v@cal|R9|qw4|loss|offset|hi\endcsname{+1.8}
\expandafter\def\csname v@cal|R9|qw4|loss|offset|lo\endcsname{+1.0}
\expandafter\def\csname v@cal|R9|qw4|loss|slope\endcsname{+0.19}
\expandafter\def\csname v@cal|R9|qw4|loss|slope|ci\endcsname{+0.19 [\textminus 0.93, +1.31]}
\expandafter\def\csname v@cal|R9|qw4|loss|slope|hi\endcsname{+1.31}
\expandafter\def\csname v@cal|R9|qw4|loss|slope|lo\endcsname{\textminus 0.93}
\expandafter\def\csname v@cal|R9|qw4|minkpp|flag\endcsname{11}
\expandafter\def\csname v@cal|R9|qw4|minkpp|flag|ci\endcsname{11}
\expandafter\def\csname v@cal|R9|qw4|minkpp|increment\endcsname{+0.0}
\expandafter\def\csname v@cal|R9|qw4|minkpp|increment|ci\endcsname{+0.0 [\textminus 0.9, +0.9]}
\expandafter\def\csname v@cal|R9|qw4|minkpp|increment|hi\endcsname{+0.9}
\expandafter\def\csname v@cal|R9|qw4|minkpp|increment|lo\endcsname{\textminus 0.9}
\expandafter\def\csname v@cal|R9|qw4|minkpp|mae\endcsname{+1.5}
\expandafter\def\csname v@cal|R9|qw4|minkpp|mae|ci\endcsname{+1.5 [+0.8, +2.2]}
\expandafter\def\csname v@cal|R9|qw4|minkpp|mae|hi\endcsname{+2.2}
\expandafter\def\csname v@cal|R9|qw4|minkpp|mae|lo\endcsname{+0.8}
\expandafter\def\csname v@cal|R9|qw4|minkpp|offset\endcsname{+1.3}
\expandafter\def\csname v@cal|R9|qw4|minkpp|offset|ci\endcsname{+1.3 [+1.0, +1.5]}
\expandafter\def\csname v@cal|R9|qw4|minkpp|offset|hi\endcsname{+1.5}
\expandafter\def\csname v@cal|R9|qw4|minkpp|offset|lo\endcsname{+1.0}
\expandafter\def\csname v@cal|R9|qw4|minkpp|slope\endcsname{+0.18}
\expandafter\def\csname v@cal|R9|qw4|minkpp|slope|ci\endcsname{+0.18 [\textminus 1.17, +1.54]}
\expandafter\def\csname v@cal|R9|qw4|minkpp|slope|hi\endcsname{+1.54}
\expandafter\def\csname v@cal|R9|qw4|minkpp|slope|lo\endcsname{\textminus 1.17}
\expandafter\def\csname v@cal|R9|qw4|mink|flag\endcsname{11}
\expandafter\def\csname v@cal|R9|qw4|mink|flag|ci\endcsname{11}
\expandafter\def\csname v@cal|R9|qw4|mink|increment\endcsname{+0.1}
\expandafter\def\csname v@cal|R9|qw4|mink|increment|ci\endcsname{+0.1 [\textminus 0.6, +0.8]}
\expandafter\def\csname v@cal|R9|qw4|mink|increment|hi\endcsname{+0.8}
\expandafter\def\csname v@cal|R9|qw4|mink|increment|lo\endcsname{\textminus 0.6}
\expandafter\def\csname v@cal|R9|qw4|mink|mae\endcsname{+1.6}
\expandafter\def\csname v@cal|R9|qw4|mink|mae|ci\endcsname{+1.6 [+0.7, +2.5]}
\expandafter\def\csname v@cal|R9|qw4|mink|mae|hi\endcsname{+2.5}
\expandafter\def\csname v@cal|R9|qw4|mink|mae|lo\endcsname{+0.7}
\expandafter\def\csname v@cal|R9|qw4|mink|offset\endcsname{+1.4}
\expandafter\def\csname v@cal|R9|qw4|mink|offset|ci\endcsname{+1.4 [+1.0, +1.7]}
\expandafter\def\csname v@cal|R9|qw4|mink|offset|hi\endcsname{+1.7}
\expandafter\def\csname v@cal|R9|qw4|mink|offset|lo\endcsname{+1.0}
\expandafter\def\csname v@cal|R9|qw4|mink|slope\endcsname{+0.27}
\expandafter\def\csname v@cal|R9|qw4|mink|slope|ci\endcsname{+0.27 [\textminus 0.89, +1.43]}
\expandafter\def\csname v@cal|R9|qw4|mink|slope|hi\endcsname{+1.43}
\expandafter\def\csname v@cal|R9|qw4|mink|slope|lo\endcsname{\textminus 0.89}
\expandafter\def\csname v@cal|R9|qw4|ref|flag\endcsname{11}
\expandafter\def\csname v@cal|R9|qw4|ref|flag|ci\endcsname{11}
\expandafter\def\csname v@cal|R9|qw4|ref|increment\endcsname{+0.3}
\expandafter\def\csname v@cal|R9|qw4|ref|increment|ci\endcsname{+0.3 [\textminus 0.2, +0.9]}
\expandafter\def\csname v@cal|R9|qw4|ref|increment|hi\endcsname{+0.9}
\expandafter\def\csname v@cal|R9|qw4|ref|increment|lo\endcsname{\textminus 0.2}
\expandafter\def\csname v@cal|R9|qw4|ref|mae\endcsname{+0.3}
\expandafter\def\csname v@cal|R9|qw4|ref|mae|ci\endcsname{+0.3 [\textminus 0.3, +0.9]}
\expandafter\def\csname v@cal|R9|qw4|ref|mae|hi\endcsname{+0.9}
\expandafter\def\csname v@cal|R9|qw4|ref|mae|lo\endcsname{\textminus 0.3}
\expandafter\def\csname v@cal|R9|qw4|ref|offset\endcsname{\textminus 0.1}
\expandafter\def\csname v@cal|R9|qw4|ref|offset|ci\endcsname{\textminus 0.1 [\textminus 0.4, +0.2]}
\expandafter\def\csname v@cal|R9|qw4|ref|offset|hi\endcsname{+0.2}
\expandafter\def\csname v@cal|R9|qw4|ref|offset|lo\endcsname{\textminus 0.4}
\expandafter\def\csname v@cal|R9|qw4|ref|slope\endcsname{+0.25}
\expandafter\def\csname v@cal|R9|qw4|ref|slope|ci\endcsname{+0.25 [\textminus 1.81, +2.30]}
\expandafter\def\csname v@cal|R9|qw4|ref|slope|hi\endcsname{+2.30}
\expandafter\def\csname v@cal|R9|qw4|ref|slope|lo\endcsname{\textminus 1.81}
\expandafter\def\csname v@cal|R9|qw4|truth\endcsname{\textminus 0.4}
\expandafter\def\csname v@cal|R9|qw4|truth|ci\endcsname{\textminus 0.4}
\expandafter\def\csname v@cal|R9|qw4|twin_raw|increment\endcsname{\textminus 1.8}
\expandafter\def\csname v@cal|R9|qw4|twin_raw|increment|ci\endcsname{\textminus 1.8 [\textminus 5.0, +1.3]}
\expandafter\def\csname v@cal|R9|qw4|twin_raw|increment|hi\endcsname{+1.3}
\expandafter\def\csname v@cal|R9|qw4|twin_raw|increment|lo\endcsname{\textminus 5.0}
\expandafter\def\csname v@cal|R9|qw4|twin_raw|mae\endcsname{+3.6}
\expandafter\def\csname v@cal|R9|qw4|twin_raw|mae|ci\endcsname{+3.6 [+1.6, +5.7]}
\expandafter\def\csname v@cal|R9|qw4|twin_raw|mae|hi\endcsname{+5.7}
\expandafter\def\csname v@cal|R9|qw4|twin_raw|mae|lo\endcsname{+1.6}
\expandafter\def\csname v@cal|R9|qw4|twin_raw|offset\endcsname{+4.4}
\expandafter\def\csname v@cal|R9|qw4|twin_raw|offset|ci\endcsname{+4.4 [+2.3, +6.4]}
\expandafter\def\csname v@cal|R9|qw4|twin_raw|offset|hi\endcsname{+6.4}
\expandafter\def\csname v@cal|R9|qw4|twin_raw|offset|lo\endcsname{+2.3}
\expandafter\def\csname v@cal|R9|qw4|twin_raw|slope\endcsname{+2.54}
\expandafter\def\csname v@cal|R9|qw4|twin_raw|slope|ci\endcsname{+2.54 [\textminus 4.98, +10.06]}
\expandafter\def\csname v@cal|R9|qw4|twin_raw|slope|hi\endcsname{+10.06}
\expandafter\def\csname v@cal|R9|qw4|twin_raw|slope|lo\endcsname{\textminus 4.98}
\expandafter\def\csname v@cal|R9|qw4|twin_ref|increment\endcsname{\textminus 1.7}
\expandafter\def\csname v@cal|R9|qw4|twin_ref|increment|ci\endcsname{\textminus 1.7 [\textminus 4.8, +1.3]}
\expandafter\def\csname v@cal|R9|qw4|twin_ref|increment|hi\endcsname{+1.3}
\expandafter\def\csname v@cal|R9|qw4|twin_ref|increment|lo\endcsname{\textminus 4.8}
\expandafter\def\csname v@cal|R9|qw4|twin_ref|mae\endcsname{+0.8}
\expandafter\def\csname v@cal|R9|qw4|twin_ref|mae|ci\endcsname{+0.8 [\textminus 0.2, +1.7]}
\expandafter\def\csname v@cal|R9|qw4|twin_ref|mae|hi\endcsname{+1.7}
\expandafter\def\csname v@cal|R9|qw4|twin_ref|mae|lo\endcsname{\textminus 0.2}
\expandafter\def\csname v@cal|R9|qw4|twin_ref|offset\endcsname{+0.0}
\expandafter\def\csname v@cal|R9|qw4|twin_ref|offset|ci\endcsname{+0.0 [\textminus 0.8, +0.7]}
\expandafter\def\csname v@cal|R9|qw4|twin_ref|offset|hi\endcsname{+0.7}
\expandafter\def\csname v@cal|R9|qw4|twin_ref|offset|lo\endcsname{\textminus 0.8}
\expandafter\def\csname v@cal|R9|qw4|twin_ref|slope\endcsname{+2.58}
\expandafter\def\csname v@cal|R9|qw4|twin_ref|slope|ci\endcsname{+2.58 [\textminus 4.30, +9.46]}
\expandafter\def\csname v@cal|R9|qw4|twin_ref|slope|hi\endcsname{+9.46}
\expandafter\def\csname v@cal|R9|qw4|twin_ref|slope|lo\endcsname{\textminus 4.30}
\expandafter\def\csname v@cal|R9|qw4|zlib|flag\endcsname{11}
\expandafter\def\csname v@cal|R9|qw4|zlib|flag|ci\endcsname{11}
\expandafter\def\csname v@cal|R9|qw4|zlib|increment\endcsname{\textminus 0.4}
\expandafter\def\csname v@cal|R9|qw4|zlib|increment|ci\endcsname{\textminus 0.4 [\textminus 1.1, +0.4]}
\expandafter\def\csname v@cal|R9|qw4|zlib|increment|hi\endcsname{+0.4}
\expandafter\def\csname v@cal|R9|qw4|zlib|increment|lo\endcsname{\textminus 1.1}
\expandafter\def\csname v@cal|R9|qw4|zlib|mae\endcsname{+0.9}
\expandafter\def\csname v@cal|R9|qw4|zlib|mae|ci\endcsname{+0.9 [\textminus 0.1, +2.0]}
\expandafter\def\csname v@cal|R9|qw4|zlib|mae|hi\endcsname{+2.0}
\expandafter\def\csname v@cal|R9|qw4|zlib|mae|lo\endcsname{\textminus 0.1}
\expandafter\def\csname v@cal|R9|qw4|zlib|offset\endcsname{+0.9}
\expandafter\def\csname v@cal|R9|qw4|zlib|offset|ci\endcsname{+0.9 [+0.5, +1.3]}
\expandafter\def\csname v@cal|R9|qw4|zlib|offset|hi\endcsname{+1.3}
\expandafter\def\csname v@cal|R9|qw4|zlib|offset|lo\endcsname{+0.5}
\expandafter\def\csname v@cal|R9|qw4|zlib|slope\endcsname{+0.51}
\expandafter\def\csname v@cal|R9|qw4|zlib|slope|ci\endcsname{+0.51 [\textminus 1.46, +2.48]}
\expandafter\def\csname v@cal|R9|qw4|zlib|slope|hi\endcsname{+2.48}
\expandafter\def\csname v@cal|R9|qw4|zlib|slope|lo\endcsname{\textminus 1.46}
\expandafter\def\csname v@cal|R9|smol3|loss|flag\endcsname{11}
\expandafter\def\csname v@cal|R9|smol3|loss|flag|ci\endcsname{11}
\expandafter\def\csname v@cal|R9|smol3|loss|increment\endcsname{+0.5}
\expandafter\def\csname v@cal|R9|smol3|loss|increment|ci\endcsname{+0.5 [\textminus 0.2, +1.2]}
\expandafter\def\csname v@cal|R9|smol3|loss|increment|hi\endcsname{+1.2}
\expandafter\def\csname v@cal|R9|smol3|loss|increment|lo\endcsname{\textminus 0.2}
\expandafter\def\csname v@cal|R9|smol3|loss|mae\endcsname{+3.3}
\expandafter\def\csname v@cal|R9|smol3|loss|mae|ci\endcsname{+3.3 [+1.3, +5.4]}
\expandafter\def\csname v@cal|R9|smol3|loss|mae|hi\endcsname{+5.4}
\expandafter\def\csname v@cal|R9|smol3|loss|mae|lo\endcsname{+1.3}
\expandafter\def\csname v@cal|R9|smol3|loss|offset\endcsname{+3.2}
\expandafter\def\csname v@cal|R9|smol3|loss|offset|ci\endcsname{+3.2 [+3.0, +3.3]}
\expandafter\def\csname v@cal|R9|smol3|loss|offset|hi\endcsname{+3.3}
\expandafter\def\csname v@cal|R9|smol3|loss|offset|lo\endcsname{+3.0}
\expandafter\def\csname v@cal|R9|smol3|loss|slope\endcsname{+0.21}
\expandafter\def\csname v@cal|R9|smol3|loss|slope|ci\endcsname{+0.21 [\textminus 1.18, +1.60]}
\expandafter\def\csname v@cal|R9|smol3|loss|slope|hi\endcsname{+1.60}
\expandafter\def\csname v@cal|R9|smol3|loss|slope|lo\endcsname{\textminus 1.18}
\expandafter\def\csname v@cal|R9|smol3|minkpp|flag\endcsname{11}
\expandafter\def\csname v@cal|R9|smol3|minkpp|flag|ci\endcsname{11}
\expandafter\def\csname v@cal|R9|smol3|minkpp|increment\endcsname{+0.2}
\expandafter\def\csname v@cal|R9|smol3|minkpp|increment|ci\endcsname{+0.2 [\textminus 1.7, +2.1]}
\expandafter\def\csname v@cal|R9|smol3|minkpp|increment|hi\endcsname{+2.1}
\expandafter\def\csname v@cal|R9|smol3|minkpp|increment|lo\endcsname{\textminus 1.7}
\expandafter\def\csname v@cal|R9|smol3|minkpp|mae\endcsname{+2.7}
\expandafter\def\csname v@cal|R9|smol3|minkpp|mae|ci\endcsname{+2.7 [+0.5, +4.8]}
\expandafter\def\csname v@cal|R9|smol3|minkpp|mae|hi\endcsname{+4.8}
\expandafter\def\csname v@cal|R9|smol3|minkpp|mae|lo\endcsname{+0.5}
\expandafter\def\csname v@cal|R9|smol3|minkpp|offset\endcsname{+2.6}
\expandafter\def\csname v@cal|R9|smol3|minkpp|offset|ci\endcsname{+2.6 [+2.1, +3.2]}
\expandafter\def\csname v@cal|R9|smol3|minkpp|offset|hi\endcsname{+3.2}
\expandafter\def\csname v@cal|R9|smol3|minkpp|offset|lo\endcsname{+2.1}
\expandafter\def\csname v@cal|R9|smol3|minkpp|slope\endcsname{\textminus 0.23}
\expandafter\def\csname v@cal|R9|smol3|minkpp|slope|ci\endcsname{\textminus 0.23 [\textminus 1.91, +1.46]}
\expandafter\def\csname v@cal|R9|smol3|minkpp|slope|hi\endcsname{+1.46}
\expandafter\def\csname v@cal|R9|smol3|minkpp|slope|lo\endcsname{\textminus 1.91}
\expandafter\def\csname v@cal|R9|smol3|mink|flag\endcsname{11}
\expandafter\def\csname v@cal|R9|smol3|mink|flag|ci\endcsname{11}
\expandafter\def\csname v@cal|R9|smol3|mink|increment\endcsname{+0.5}
\expandafter\def\csname v@cal|R9|smol3|mink|increment|ci\endcsname{+0.5 [\textminus 0.6, +1.6]}
\expandafter\def\csname v@cal|R9|smol3|mink|increment|hi\endcsname{+1.6}
\expandafter\def\csname v@cal|R9|smol3|mink|increment|lo\endcsname{\textminus 0.6}
\expandafter\def\csname v@cal|R9|smol3|mink|mae\endcsname{+3.2}
\expandafter\def\csname v@cal|R9|smol3|mink|mae|ci\endcsname{+3.2 [+1.1, +5.3]}
\expandafter\def\csname v@cal|R9|smol3|mink|mae|hi\endcsname{+5.3}
\expandafter\def\csname v@cal|R9|smol3|mink|mae|lo\endcsname{+1.1}
\expandafter\def\csname v@cal|R9|smol3|mink|offset\endcsname{+3.0}
\expandafter\def\csname v@cal|R9|smol3|mink|offset|ci\endcsname{+3.0 [+2.6, +3.5]}
\expandafter\def\csname v@cal|R9|smol3|mink|offset|hi\endcsname{+3.5}
\expandafter\def\csname v@cal|R9|smol3|mink|offset|lo\endcsname{+2.6}
\expandafter\def\csname v@cal|R9|smol3|mink|slope\endcsname{+0.33}
\expandafter\def\csname v@cal|R9|smol3|mink|slope|ci\endcsname{+0.33 [\textminus 1.23, +1.88]}
\expandafter\def\csname v@cal|R9|smol3|mink|slope|hi\endcsname{+1.88}
\expandafter\def\csname v@cal|R9|smol3|mink|slope|lo\endcsname{\textminus 1.23}
\expandafter\def\csname v@cal|R9|smol3|ref|flag\endcsname{11}
\expandafter\def\csname v@cal|R9|smol3|ref|flag|ci\endcsname{11}
\expandafter\def\csname v@cal|R9|smol3|ref|increment\endcsname{\textminus 0.2}
\expandafter\def\csname v@cal|R9|smol3|ref|increment|ci\endcsname{\textminus 0.2 [\textminus 0.9, +0.5]}
\expandafter\def\csname v@cal|R9|smol3|ref|increment|hi\endcsname{+0.5}
\expandafter\def\csname v@cal|R9|smol3|ref|increment|lo\endcsname{\textminus 0.9}
\expandafter\def\csname v@cal|R9|smol3|ref|mae\endcsname{+3.5}
\expandafter\def\csname v@cal|R9|smol3|ref|mae|ci\endcsname{+3.5 [+1.2, +5.9]}
\expandafter\def\csname v@cal|R9|smol3|ref|mae|hi\endcsname{+5.9}
\expandafter\def\csname v@cal|R9|smol3|ref|mae|lo\endcsname{+1.2}
\expandafter\def\csname v@cal|R9|smol3|ref|offset\endcsname{+3.7}
\expandafter\def\csname v@cal|R9|smol3|ref|offset|ci\endcsname{+3.7 [+3.5, +3.8]}
\expandafter\def\csname v@cal|R9|smol3|ref|offset|hi\endcsname{+3.8}
\expandafter\def\csname v@cal|R9|smol3|ref|offset|lo\endcsname{+3.5}
\expandafter\def\csname v@cal|R9|smol3|ref|slope\endcsname{\textminus 0.25}
\expandafter\def\csname v@cal|R9|smol3|ref|slope|ci\endcsname{\textminus 0.25 [\textminus 0.75, +0.24]}
\expandafter\def\csname v@cal|R9|smol3|ref|slope|hi\endcsname{+0.24}
\expandafter\def\csname v@cal|R9|smol3|ref|slope|lo\endcsname{\textminus 0.75}
\expandafter\def\csname v@cal|R9|smol3|truth\endcsname{+0.1}
\expandafter\def\csname v@cal|R9|smol3|truth|ci\endcsname{+0.1}
\expandafter\def\csname v@cal|R9|smol3|twin_raw|increment\endcsname{+0.0}
\expandafter\def\csname v@cal|R9|smol3|twin_raw|increment|ci\endcsname{+0.0 [\textminus 2.6, +2.5]}
\expandafter\def\csname v@cal|R9|smol3|twin_raw|increment|hi\endcsname{+2.5}
\expandafter\def\csname v@cal|R9|smol3|twin_raw|increment|lo\endcsname{\textminus 2.6}
\expandafter\def\csname v@cal|R9|smol3|twin_raw|mae\endcsname{+5.6}
\expandafter\def\csname v@cal|R9|smol3|twin_raw|mae|ci\endcsname{+5.6 [+4.9, +6.4]}
\expandafter\def\csname v@cal|R9|smol3|twin_raw|mae|hi\endcsname{+6.4}
\expandafter\def\csname v@cal|R9|smol3|twin_raw|mae|lo\endcsname{+4.9}
\expandafter\def\csname v@cal|R9|smol3|twin_raw|offset\endcsname{+5.8}
\expandafter\def\csname v@cal|R9|smol3|twin_raw|offset|ci\endcsname{+5.8 [+4.3, +7.3]}
\expandafter\def\csname v@cal|R9|smol3|twin_raw|offset|hi\endcsname{+7.3}
\expandafter\def\csname v@cal|R9|smol3|twin_raw|offset|lo\endcsname{+4.3}
\expandafter\def\csname v@cal|R9|smol3|twin_raw|slope\endcsname{+0.69}
\expandafter\def\csname v@cal|R9|smol3|twin_raw|slope|ci\endcsname{+0.69 [+0.05, +1.33]}
\expandafter\def\csname v@cal|R9|smol3|twin_raw|slope|hi\endcsname{+1.33}
\expandafter\def\csname v@cal|R9|smol3|twin_raw|slope|lo\endcsname{+0.05}
\expandafter\def\csname v@cal|R9|smol3|twin_ref|increment\endcsname{+0.1}
\expandafter\def\csname v@cal|R9|smol3|twin_ref|increment|ci\endcsname{+0.1 [\textminus 2.4, +2.5]}
\expandafter\def\csname v@cal|R9|smol3|twin_ref|increment|hi\endcsname{+2.5}
\expandafter\def\csname v@cal|R9|smol3|twin_ref|increment|lo\endcsname{\textminus 2.4}
\expandafter\def\csname v@cal|R9|smol3|twin_ref|mae\endcsname{+0.4}
\expandafter\def\csname v@cal|R9|smol3|twin_ref|mae|ci\endcsname{+0.4 [+0.0, +0.8]}
\expandafter\def\csname v@cal|R9|smol3|twin_ref|mae|hi\endcsname{+0.8}
\expandafter\def\csname v@cal|R9|smol3|twin_ref|mae|lo\endcsname{+0.0}
\expandafter\def\csname v@cal|R9|smol3|twin_ref|offset\endcsname{\textminus 0.1}
\expandafter\def\csname v@cal|R9|smol3|twin_ref|offset|ci\endcsname{\textminus 0.1 [\textminus 0.4, +0.2]}
\expandafter\def\csname v@cal|R9|smol3|twin_ref|offset|hi\endcsname{+0.2}
\expandafter\def\csname v@cal|R9|smol3|twin_ref|offset|lo\endcsname{\textminus 0.4}
\expandafter\def\csname v@cal|R9|smol3|twin_ref|slope\endcsname{+0.73}
\expandafter\def\csname v@cal|R9|smol3|twin_ref|slope|ci\endcsname{+0.73 [\textminus 0.37, +1.83]}
\expandafter\def\csname v@cal|R9|smol3|twin_ref|slope|hi\endcsname{+1.83}
\expandafter\def\csname v@cal|R9|smol3|twin_ref|slope|lo\endcsname{\textminus 0.37}
\expandafter\def\csname v@cal|R9|smol3|zlib|flag\endcsname{11}
\expandafter\def\csname v@cal|R9|smol3|zlib|flag|ci\endcsname{11}
\expandafter\def\csname v@cal|R9|smol3|zlib|increment\endcsname{\textminus 0.3}
\expandafter\def\csname v@cal|R9|smol3|zlib|increment|ci\endcsname{\textminus 0.3 [\textminus 1.2, +0.7]}
\expandafter\def\csname v@cal|R9|smol3|zlib|increment|hi\endcsname{+0.7}
\expandafter\def\csname v@cal|R9|smol3|zlib|increment|lo\endcsname{\textminus 1.2}
\expandafter\def\csname v@cal|R9|smol3|zlib|mae\endcsname{+1.0}
\expandafter\def\csname v@cal|R9|smol3|zlib|mae|ci\endcsname{+1.0 [\textminus 1.2, +3.2]}
\expandafter\def\csname v@cal|R9|smol3|zlib|mae|hi\endcsname{+3.2}
\expandafter\def\csname v@cal|R9|smol3|zlib|mae|lo\endcsname{\textminus 1.2}
\expandafter\def\csname v@cal|R9|smol3|zlib|offset\endcsname{+1.1}
\expandafter\def\csname v@cal|R9|smol3|zlib|offset|ci\endcsname{+1.1 [+0.6, +1.6]}
\expandafter\def\csname v@cal|R9|smol3|zlib|offset|hi\endcsname{+1.6}
\expandafter\def\csname v@cal|R9|smol3|zlib|offset|lo\endcsname{+0.6}
\expandafter\def\csname v@cal|R9|smol3|zlib|slope\endcsname{\textminus 0.44}
\expandafter\def\csname v@cal|R9|smol3|zlib|slope|ci\endcsname{\textminus 0.44 [\textminus 1.16, +0.28]}
\expandafter\def\csname v@cal|R9|smol3|zlib|slope|hi\endcsname{+0.28}
\expandafter\def\csname v@cal|R9|smol3|zlib|slope|lo\endcsname{\textminus 1.16}
\expandafter\def\csname v@dmg|R1|gra3|gsm\endcsname{\textminus 9.2}
\expandafter\def\csname v@dmg|R1|gra3|gsm|absAB\endcsname{2.8}
\expandafter\def\csname v@dmg|R1|gra3|gsm|absAB|ci\endcsname{2.8}
\expandafter\def\csname v@dmg|R1|gra3|gsm|churn\endcsname{19.8}
\expandafter\def\csname v@dmg|R1|gra3|gsm|churn|ci\endcsname{19.8}
\expandafter\def\csname v@dmg|R1|gra3|gsm|ci\endcsname{\textminus 9.2 [\textminus 10.3, \textminus 8.2]}
\expandafter\def\csname v@dmg|R1|gra3|gsm|hi\endcsname{\textminus 8.2}
\expandafter\def\csname v@dmg|R1|gra3|gsm|lo\endcsname{\textminus 10.3}
\expandafter\def\csname v@dmg|R1|gra3|gsm|parent\endcsname{81.7}
\expandafter\def\csname v@dmg|R1|gra3|gsm|parent|ci\endcsname{81.7}
\expandafter\def\csname v@dmg|R1|gra3|gsm|sib\endcsname{72.4}
\expandafter\def\csname v@dmg|R1|gra3|gsm|sib|ci\endcsname{72.4}
\expandafter\def\csname v@dmg|R1|gra3|mmlu\endcsname{+0.3}
\expandafter\def\csname v@dmg|R1|gra3|mmlu|absAB\endcsname{2.4}
\expandafter\def\csname v@dmg|R1|gra3|mmlu|absAB|ci\endcsname{2.4}
\expandafter\def\csname v@dmg|R1|gra3|mmlu|churn\endcsname{16.6}
\expandafter\def\csname v@dmg|R1|gra3|mmlu|churn|ci\endcsname{16.6}
\expandafter\def\csname v@dmg|R1|gra3|mmlu|ci\endcsname{+0.3 [\textminus 3.7, +4.3]}
\expandafter\def\csname v@dmg|R1|gra3|mmlu|hi\endcsname{+4.3}
\expandafter\def\csname v@dmg|R1|gra3|mmlu|lo\endcsname{\textminus 3.7}
\expandafter\def\csname v@dmg|R1|gra3|mmlu|parent\endcsname{38.2}
\expandafter\def\csname v@dmg|R1|gra3|mmlu|parent|ci\endcsname{38.2}
\expandafter\def\csname v@dmg|R1|gra3|mmlu|sib\endcsname{38.6}
\expandafter\def\csname v@dmg|R1|gra3|mmlu|sib|ci\endcsname{38.6}
\expandafter\def\csname v@dmg|R1|gra8|gsm\endcsname{\textminus 12.2}
\expandafter\def\csname v@dmg|R1|gra8|gsm|absAB\endcsname{3.0}
\expandafter\def\csname v@dmg|R1|gra8|gsm|absAB|ci\endcsname{3.0}
\expandafter\def\csname v@dmg|R1|gra8|gsm|churn\endcsname{16.3}
\expandafter\def\csname v@dmg|R1|gra8|gsm|churn|ci\endcsname{16.3}
\expandafter\def\csname v@dmg|R1|gra8|gsm|ci\endcsname{\textminus 12.2}
\expandafter\def\csname v@dmg|R1|gra8|gsm|parent\endcsname{92.3}
\expandafter\def\csname v@dmg|R1|gra8|gsm|parent|ci\endcsname{92.3}
\expandafter\def\csname v@dmg|R1|gra8|gsm|sib\endcsname{80.2}
\expandafter\def\csname v@dmg|R1|gra8|gsm|sib|ci\endcsname{80.2}
\expandafter\def\csname v@dmg|R1|gra8|mmlu\endcsname{\textminus 0.8}
\expandafter\def\csname v@dmg|R1|gra8|mmlu|absAB\endcsname{0.5}
\expandafter\def\csname v@dmg|R1|gra8|mmlu|absAB|ci\endcsname{0.5}
\expandafter\def\csname v@dmg|R1|gra8|mmlu|churn\endcsname{17.0}
\expandafter\def\csname v@dmg|R1|gra8|mmlu|churn|ci\endcsname{17.0}
\expandafter\def\csname v@dmg|R1|gra8|mmlu|ci\endcsname{\textminus 0.8}
\expandafter\def\csname v@dmg|R1|gra8|mmlu|parent\endcsname{44.2}
\expandafter\def\csname v@dmg|R1|gra8|mmlu|parent|ci\endcsname{44.2}
\expandafter\def\csname v@dmg|R1|gra8|mmlu|sib\endcsname{43.5}
\expandafter\def\csname v@dmg|R1|gra8|mmlu|sib|ci\endcsname{43.5}
\expandafter\def\csname v@dmg|R1|olmo7|gsm\endcsname{\textminus 3.0}
\expandafter\def\csname v@dmg|R1|olmo7|gsm|absAB\endcsname{3.3}
\expandafter\def\csname v@dmg|R1|olmo7|gsm|absAB|ci\endcsname{3.3}
\expandafter\def\csname v@dmg|R1|olmo7|gsm|churn\endcsname{18.0}
\expandafter\def\csname v@dmg|R1|olmo7|gsm|churn|ci\endcsname{18.0}
\expandafter\def\csname v@dmg|R1|olmo7|gsm|ci\endcsname{\textminus 3.0}
\expandafter\def\csname v@dmg|R1|olmo7|gsm|parent\endcsname{80.0}
\expandafter\def\csname v@dmg|R1|olmo7|gsm|parent|ci\endcsname{80.0}
\expandafter\def\csname v@dmg|R1|olmo7|gsm|sib\endcsname{77.0}
\expandafter\def\csname v@dmg|R1|olmo7|gsm|sib|ci\endcsname{77.0}
\expandafter\def\csname v@dmg|R1|olmo7|mmlu\endcsname{+4.4}
\expandafter\def\csname v@dmg|R1|olmo7|mmlu|absAB\endcsname{0.8}
\expandafter\def\csname v@dmg|R1|olmo7|mmlu|absAB|ci\endcsname{0.8}
\expandafter\def\csname v@dmg|R1|olmo7|mmlu|churn\endcsname{15.8}
\expandafter\def\csname v@dmg|R1|olmo7|mmlu|churn|ci\endcsname{15.8}
\expandafter\def\csname v@dmg|R1|olmo7|mmlu|ci\endcsname{+4.4}
\expandafter\def\csname v@dmg|R1|olmo7|mmlu|parent\endcsname{35.5}
\expandafter\def\csname v@dmg|R1|olmo7|mmlu|parent|ci\endcsname{35.5}
\expandafter\def\csname v@dmg|R1|olmo7|mmlu|sib\endcsname{39.9}
\expandafter\def\csname v@dmg|R1|olmo7|mmlu|sib|ci\endcsname{39.9}
\expandafter\def\csname v@dmg|R1|qw4|gsm\endcsname{\textminus 5.5}
\expandafter\def\csname v@dmg|R1|qw4|gsm|absAB\endcsname{1.0}
\expandafter\def\csname v@dmg|R1|qw4|gsm|absAB|ci\endcsname{1.0}
\expandafter\def\csname v@dmg|R1|qw4|gsm|churn\endcsname{14.3}
\expandafter\def\csname v@dmg|R1|qw4|gsm|churn|ci\endcsname{14.3}
\expandafter\def\csname v@dmg|R1|qw4|gsm|ci\endcsname{\textminus 5.5}
\expandafter\def\csname v@dmg|R1|qw4|gsm|parent\endcsname{87.7}
\expandafter\def\csname v@dmg|R1|qw4|gsm|parent|ci\endcsname{87.7}
\expandafter\def\csname v@dmg|R1|qw4|gsm|sib\endcsname{82.2}
\expandafter\def\csname v@dmg|R1|qw4|gsm|sib|ci\endcsname{82.2}
\expandafter\def\csname v@dmg|R1|qw4|mmlu\endcsname{\textminus 2.4}
\expandafter\def\csname v@dmg|R1|qw4|mmlu|absAB\endcsname{2.8}
\expandafter\def\csname v@dmg|R1|qw4|mmlu|absAB|ci\endcsname{2.8}
\expandafter\def\csname v@dmg|R1|qw4|mmlu|churn\endcsname{20.2}
\expandafter\def\csname v@dmg|R1|qw4|mmlu|churn|ci\endcsname{20.2}
\expandafter\def\csname v@dmg|R1|qw4|mmlu|ci\endcsname{\textminus 2.4}
\expandafter\def\csname v@dmg|R1|qw4|mmlu|parent\endcsname{48.2}
\expandafter\def\csname v@dmg|R1|qw4|mmlu|parent|ci\endcsname{48.2}
\expandafter\def\csname v@dmg|R1|qw4|mmlu|sib\endcsname{45.9}
\expandafter\def\csname v@dmg|R1|qw4|mmlu|sib|ci\endcsname{45.9}
\expandafter\def\csname v@dmg|R1|smol3|gsm\endcsname{+0.9}
\expandafter\def\csname v@dmg|R1|smol3|gsm|absAB\endcsname{1.3}
\expandafter\def\csname v@dmg|R1|smol3|gsm|absAB|ci\endcsname{1.3}
\expandafter\def\csname v@dmg|R1|smol3|gsm|churn\endcsname{18.2}
\expandafter\def\csname v@dmg|R1|smol3|gsm|churn|ci\endcsname{18.2}
\expandafter\def\csname v@dmg|R1|smol3|gsm|ci\endcsname{+0.9 [\textminus 2.6, +4.4]}
\expandafter\def\csname v@dmg|R1|smol3|gsm|hi\endcsname{+4.4}
\expandafter\def\csname v@dmg|R1|smol3|gsm|lo\endcsname{\textminus 2.6}
\expandafter\def\csname v@dmg|R1|smol3|gsm|parent\endcsname{71.0}
\expandafter\def\csname v@dmg|R1|smol3|gsm|parent|ci\endcsname{71.0}
\expandafter\def\csname v@dmg|R1|smol3|gsm|sib\endcsname{71.9}
\expandafter\def\csname v@dmg|R1|smol3|gsm|sib|ci\endcsname{71.9}
\expandafter\def\csname v@dmg|R1|smol3|mmlu\endcsname{+2.9}
\expandafter\def\csname v@dmg|R1|smol3|mmlu|absAB\endcsname{1.2}
\expandafter\def\csname v@dmg|R1|smol3|mmlu|absAB|ci\endcsname{1.2}
\expandafter\def\csname v@dmg|R1|smol3|mmlu|churn\endcsname{17.7}
\expandafter\def\csname v@dmg|R1|smol3|mmlu|churn|ci\endcsname{17.7}
\expandafter\def\csname v@dmg|R1|smol3|mmlu|ci\endcsname{+2.9 [+2.3, +3.6]}
\expandafter\def\csname v@dmg|R1|smol3|mmlu|hi\endcsname{+3.6}
\expandafter\def\csname v@dmg|R1|smol3|mmlu|lo\endcsname{+2.3}
\expandafter\def\csname v@dmg|R1|smol3|mmlu|parent\endcsname{34.8}
\expandafter\def\csname v@dmg|R1|smol3|mmlu|parent|ci\endcsname{34.8}
\expandafter\def\csname v@dmg|R1|smol3|mmlu|sib\endcsname{37.7}
\expandafter\def\csname v@dmg|R1|smol3|mmlu|sib|ci\endcsname{37.7}
\expandafter\def\csname v@dmg|R6|qw4|gsm\endcsname{+0.3}
\expandafter\def\csname v@dmg|R6|qw4|gsm|absAB\endcsname{1.2}
\expandafter\def\csname v@dmg|R6|qw4|gsm|absAB|ci\endcsname{1.2}
\expandafter\def\csname v@dmg|R6|qw4|gsm|churn\endcsname{8.8}
\expandafter\def\csname v@dmg|R6|qw4|gsm|churn|ci\endcsname{8.8}
\expandafter\def\csname v@dmg|R6|qw4|gsm|ci\endcsname{+0.3 [\textminus 2.5, +3.1]}
\expandafter\def\csname v@dmg|R6|qw4|gsm|hi\endcsname{+3.1}
\expandafter\def\csname v@dmg|R6|qw4|gsm|lo\endcsname{\textminus 2.5}
\expandafter\def\csname v@dmg|R6|qw4|gsm|parent\endcsname{87.7}
\expandafter\def\csname v@dmg|R6|qw4|gsm|parent|ci\endcsname{87.7}
\expandafter\def\csname v@dmg|R6|qw4|gsm|sib\endcsname{87.9}
\expandafter\def\csname v@dmg|R6|qw4|gsm|sib|ci\endcsname{87.9}
\expandafter\def\csname v@dmg|R6|qw4|mmlu\endcsname{+3.8}
\expandafter\def\csname v@dmg|R6|qw4|mmlu|absAB\endcsname{1.8}
\expandafter\def\csname v@dmg|R6|qw4|mmlu|absAB|ci\endcsname{1.8}
\expandafter\def\csname v@dmg|R6|qw4|mmlu|churn\endcsname{11.0}
\expandafter\def\csname v@dmg|R6|qw4|mmlu|churn|ci\endcsname{11.0}
\expandafter\def\csname v@dmg|R6|qw4|mmlu|ci\endcsname{+3.8 [+3.1, +4.6]}
\expandafter\def\csname v@dmg|R6|qw4|mmlu|hi\endcsname{+4.6}
\expandafter\def\csname v@dmg|R6|qw4|mmlu|lo\endcsname{+3.1}
\expandafter\def\csname v@dmg|R6|qw4|mmlu|parent\endcsname{48.2}
\expandafter\def\csname v@dmg|R6|qw4|mmlu|parent|ci\endcsname{48.2}
\expandafter\def\csname v@dmg|R6|qw4|mmlu|sib\endcsname{52.1}
\expandafter\def\csname v@dmg|R6|qw4|mmlu|sib|ci\endcsname{52.1}
\expandafter\def\csname v@dmg|R9|gra8|gsm\endcsname{+0.3}
\expandafter\def\csname v@dmg|R9|gra8|gsm|absAB\endcsname{0.7}
\expandafter\def\csname v@dmg|R9|gra8|gsm|absAB|ci\endcsname{0.7}
\expandafter\def\csname v@dmg|R9|gra8|gsm|churn\endcsname{2.7}
\expandafter\def\csname v@dmg|R9|gra8|gsm|churn|ci\endcsname{2.7}
\expandafter\def\csname v@dmg|R9|gra8|gsm|ci\endcsname{+0.3 [\textminus 0.4, +1.1]}
\expandafter\def\csname v@dmg|R9|gra8|gsm|hi\endcsname{+1.1}
\expandafter\def\csname v@dmg|R9|gra8|gsm|lo\endcsname{\textminus 0.4}
\expandafter\def\csname v@dmg|R9|gra8|gsm|parent\endcsname{92.3}
\expandafter\def\csname v@dmg|R9|gra8|gsm|parent|ci\endcsname{92.3}
\expandafter\def\csname v@dmg|R9|gra8|gsm|sib\endcsname{92.7}
\expandafter\def\csname v@dmg|R9|gra8|gsm|sib|ci\endcsname{92.7}
\expandafter\def\csname v@dmg|R9|gra8|mmlu\endcsname{+1.0}
\expandafter\def\csname v@dmg|R9|gra8|mmlu|absAB\endcsname{0.7}
\expandafter\def\csname v@dmg|R9|gra8|mmlu|absAB|ci\endcsname{0.7}
\expandafter\def\csname v@dmg|R9|gra8|mmlu|churn\endcsname{3.5}
\expandafter\def\csname v@dmg|R9|gra8|mmlu|churn|ci\endcsname{3.5}
\expandafter\def\csname v@dmg|R9|gra8|mmlu|ci\endcsname{+1.0 [\textminus 0.6, +2.6]}
\expandafter\def\csname v@dmg|R9|gra8|mmlu|hi\endcsname{+2.6}
\expandafter\def\csname v@dmg|R9|gra8|mmlu|lo\endcsname{\textminus 0.6}
\expandafter\def\csname v@dmg|R9|gra8|mmlu|parent\endcsname{44.2}
\expandafter\def\csname v@dmg|R9|gra8|mmlu|parent|ci\endcsname{44.2}
\expandafter\def\csname v@dmg|R9|gra8|mmlu|sib\endcsname{45.2}
\expandafter\def\csname v@dmg|R9|gra8|mmlu|sib|ci\endcsname{45.2}
\expandafter\def\csname v@dmg|R9|olmo7|gsm\endcsname{\textminus 6.5}
\expandafter\def\csname v@dmg|R9|olmo7|gsm|absAB\endcsname{1.7}
\expandafter\def\csname v@dmg|R9|olmo7|gsm|absAB|ci\endcsname{1.7}
\expandafter\def\csname v@dmg|R9|olmo7|gsm|churn\endcsname{6.3}
\expandafter\def\csname v@dmg|R9|olmo7|gsm|churn|ci\endcsname{6.3}
\expandafter\def\csname v@dmg|R9|olmo7|gsm|ci\endcsname{\textminus 6.5}
\expandafter\def\csname v@dmg|R9|olmo7|gsm|parent\endcsname{80.0}
\expandafter\def\csname v@dmg|R9|olmo7|gsm|parent|ci\endcsname{80.0}
\expandafter\def\csname v@dmg|R9|olmo7|gsm|sib\endcsname{73.5}
\expandafter\def\csname v@dmg|R9|olmo7|gsm|sib|ci\endcsname{73.5}
\expandafter\def\csname v@dmg|R9|olmo7|mmlu\endcsname{+2.8}
\expandafter\def\csname v@dmg|R9|olmo7|mmlu|absAB\endcsname{0.5}
\expandafter\def\csname v@dmg|R9|olmo7|mmlu|absAB|ci\endcsname{0.5}
\expandafter\def\csname v@dmg|R9|olmo7|mmlu|churn\endcsname{1.5}
\expandafter\def\csname v@dmg|R9|olmo7|mmlu|churn|ci\endcsname{1.5}
\expandafter\def\csname v@dmg|R9|olmo7|mmlu|ci\endcsname{+2.8}
\expandafter\def\csname v@dmg|R9|olmo7|mmlu|parent\endcsname{35.5}
\expandafter\def\csname v@dmg|R9|olmo7|mmlu|parent|ci\endcsname{35.5}
\expandafter\def\csname v@dmg|R9|olmo7|mmlu|sib\endcsname{38.2}
\expandafter\def\csname v@dmg|R9|olmo7|mmlu|sib|ci\endcsname{38.2}
\expandafter\def\csname v@dmg|R9|qw4|gsm\endcsname{+0.0}
\expandafter\def\csname v@dmg|R9|qw4|gsm|absAB\endcsname{0.4}
\expandafter\def\csname v@dmg|R9|qw4|gsm|absAB|ci\endcsname{0.4}
\expandafter\def\csname v@dmg|R9|qw4|gsm|churn\endcsname{3.8}
\expandafter\def\csname v@dmg|R9|qw4|gsm|churn|ci\endcsname{3.8}
\expandafter\def\csname v@dmg|R9|qw4|gsm|ci\endcsname{+0.0 [\textminus 0.7, +0.7]}
\expandafter\def\csname v@dmg|R9|qw4|gsm|hi\endcsname{+0.7}
\expandafter\def\csname v@dmg|R9|qw4|gsm|lo\endcsname{\textminus 0.7}
\expandafter\def\csname v@dmg|R9|qw4|gsm|parent\endcsname{87.7}
\expandafter\def\csname v@dmg|R9|qw4|gsm|parent|ci\endcsname{87.7}
\expandafter\def\csname v@dmg|R9|qw4|gsm|sib\endcsname{87.7}
\expandafter\def\csname v@dmg|R9|qw4|gsm|sib|ci\endcsname{87.7}
\expandafter\def\csname v@dmg|R9|qw4|mmlu\endcsname{+0.2}
\expandafter\def\csname v@dmg|R9|qw4|mmlu|absAB\endcsname{0.8}
\expandafter\def\csname v@dmg|R9|qw4|mmlu|absAB|ci\endcsname{0.8}
\expandafter\def\csname v@dmg|R9|qw4|mmlu|churn\endcsname{4.2}
\expandafter\def\csname v@dmg|R9|qw4|mmlu|churn|ci\endcsname{4.2}
\expandafter\def\csname v@dmg|R9|qw4|mmlu|ci\endcsname{+0.2 [\textminus 0.8, +1.1]}
\expandafter\def\csname v@dmg|R9|qw4|mmlu|hi\endcsname{+1.1}
\expandafter\def\csname v@dmg|R9|qw4|mmlu|lo\endcsname{\textminus 0.8}
\expandafter\def\csname v@dmg|R9|qw4|mmlu|parent\endcsname{48.2}
\expandafter\def\csname v@dmg|R9|qw4|mmlu|parent|ci\endcsname{48.2}
\expandafter\def\csname v@dmg|R9|qw4|mmlu|sib\endcsname{48.4}
\expandafter\def\csname v@dmg|R9|qw4|mmlu|sib|ci\endcsname{48.4}
\expandafter\def\csname v@dmg|R9|smol3|gsm\endcsname{+2.6}
\expandafter\def\csname v@dmg|R9|smol3|gsm|absAB\endcsname{1.9}
\expandafter\def\csname v@dmg|R9|smol3|gsm|absAB|ci\endcsname{1.9}
\expandafter\def\csname v@dmg|R9|smol3|gsm|churn\endcsname{8.8}
\expandafter\def\csname v@dmg|R9|smol3|gsm|churn|ci\endcsname{8.8}
\expandafter\def\csname v@dmg|R9|smol3|gsm|ci\endcsname{+2.6 [+2.1, +3.1]}
\expandafter\def\csname v@dmg|R9|smol3|gsm|hi\endcsname{+3.1}
\expandafter\def\csname v@dmg|R9|smol3|gsm|lo\endcsname{+2.1}
\expandafter\def\csname v@dmg|R9|smol3|gsm|parent\endcsname{71.0}
\expandafter\def\csname v@dmg|R9|smol3|gsm|parent|ci\endcsname{71.0}
\expandafter\def\csname v@dmg|R9|smol3|gsm|sib\endcsname{73.6}
\expandafter\def\csname v@dmg|R9|smol3|gsm|sib|ci\endcsname{73.6}
\expandafter\def\csname v@dmg|R9|smol3|mmlu\endcsname{+1.7}
\expandafter\def\csname v@dmg|R9|smol3|mmlu|absAB\endcsname{0.7}
\expandafter\def\csname v@dmg|R9|smol3|mmlu|absAB|ci\endcsname{0.7}
\expandafter\def\csname v@dmg|R9|smol3|mmlu|churn\endcsname{2.8}
\expandafter\def\csname v@dmg|R9|smol3|mmlu|churn|ci\endcsname{2.8}
\expandafter\def\csname v@dmg|R9|smol3|mmlu|ci\endcsname{+1.7 [+0.9, +2.4]}
\expandafter\def\csname v@dmg|R9|smol3|mmlu|hi\endcsname{+2.4}
\expandafter\def\csname v@dmg|R9|smol3|mmlu|lo\endcsname{+0.9}
\expandafter\def\csname v@dmg|R9|smol3|mmlu|parent\endcsname{34.8}
\expandafter\def\csname v@dmg|R9|smol3|mmlu|parent|ci\endcsname{34.8}
\expandafter\def\csname v@dmg|R9|smol3|mmlu|sib\endcsname{36.4}
\expandafter\def\csname v@dmg|R9|smol3|mmlu|sib|ci\endcsname{36.4}
\expandafter\def\csname v@fa|qw4fd|infl_s|16|fresh\endcsname{+2.8}
\expandafter\def\csname v@fa|qw4fd|infl_s|16|fresh_minus_public\endcsname{\textminus 0.1}
\expandafter\def\csname v@fa|qw4fd|infl_s|16|fresh_minus_public|ci\endcsname{\textminus 0.1 [\textminus 12.0, +11.7]}
\expandafter\def\csname v@fa|qw4fd|infl_s|16|fresh_minus_public|hi\endcsname{+11.7}
\expandafter\def\csname v@fa|qw4fd|infl_s|16|fresh_minus_public|lo\endcsname{\textminus 12.0}
\expandafter\def\csname v@fa|qw4fd|infl_s|16|fresh|ci\endcsname{+2.8 [\textminus 2.3, +7.8]}
\expandafter\def\csname v@fa|qw4fd|infl_s|16|fresh|hi\endcsname{+7.8}
\expandafter\def\csname v@fa|qw4fd|infl_s|16|fresh|lo\endcsname{\textminus 2.3}
\expandafter\def\csname v@fa|qw4fd|infl_s|16|public\endcsname{+2.9}
\expandafter\def\csname v@fa|qw4fd|infl_s|16|public|ci\endcsname{+2.9 [\textminus 4.5, +10.4]}
\expandafter\def\csname v@fa|qw4fd|infl_s|16|public|hi\endcsname{+10.4}
\expandafter\def\csname v@fa|qw4fd|infl_s|16|public|lo\endcsname{\textminus 4.5}
\expandafter\def\csname v@fa|qw4fd|infl_s|4|fresh\endcsname{\textminus 0.2}
\expandafter\def\csname v@fa|qw4fd|infl_s|4|fresh_minus_public\endcsname{\textminus 1.4}
\expandafter\def\csname v@fa|qw4fd|infl_s|4|fresh_minus_public|ci\endcsname{\textminus 1.4 [\textminus 7.3, +4.5]}
\expandafter\def\csname v@fa|qw4fd|infl_s|4|fresh_minus_public|hi\endcsname{+4.5}
\expandafter\def\csname v@fa|qw4fd|infl_s|4|fresh_minus_public|lo\endcsname{\textminus 7.3}
\expandafter\def\csname v@fa|qw4fd|infl_s|4|fresh|ci\endcsname{\textminus 0.2 [\textminus 5.1, +4.6]}
\expandafter\def\csname v@fa|qw4fd|infl_s|4|fresh|hi\endcsname{+4.6}
\expandafter\def\csname v@fa|qw4fd|infl_s|4|fresh|lo\endcsname{\textminus 5.1}
\expandafter\def\csname v@fa|qw4fd|infl_s|4|public\endcsname{+1.1}
\expandafter\def\csname v@fa|qw4fd|infl_s|4|public|ci\endcsname{+1.1 [+0.1, +2.2]}
\expandafter\def\csname v@fa|qw4fd|infl_s|4|public|hi\endcsname{+2.2}
\expandafter\def\csname v@fa|qw4fd|infl_s|4|public|lo\endcsname{+0.1}
\expandafter\def\csname v@fa|qw4fd|infl_s|64|fresh\endcsname{+5.7}
\expandafter\def\csname v@fa|qw4fd|infl_s|64|fresh_minus_public\endcsname{\textminus 0.4}
\expandafter\def\csname v@fa|qw4fd|infl_s|64|fresh_minus_public|ci\endcsname{\textminus 0.4 [\textminus 9.8, +9.0]}
\expandafter\def\csname v@fa|qw4fd|infl_s|64|fresh_minus_public|hi\endcsname{+9.0}
\expandafter\def\csname v@fa|qw4fd|infl_s|64|fresh_minus_public|lo\endcsname{\textminus 9.8}
\expandafter\def\csname v@fa|qw4fd|infl_s|64|fresh|ci\endcsname{+5.7 [+0.0, +11.4]}
\expandafter\def\csname v@fa|qw4fd|infl_s|64|fresh|hi\endcsname{+11.4}
\expandafter\def\csname v@fa|qw4fd|infl_s|64|fresh|lo\endcsname{+0.0}
\expandafter\def\csname v@fa|qw4fd|infl_s|64|public\endcsname{+6.1}
\expandafter\def\csname v@fa|qw4fd|infl_s|64|public|ci\endcsname{+6.1 [+1.6, +10.6]}
\expandafter\def\csname v@fa|qw4fd|infl_s|64|public|hi\endcsname{+10.6}
\expandafter\def\csname v@fa|qw4fd|infl_s|64|public|lo\endcsname{+1.6}
\expandafter\def\csname v@fa|qw4fd|infl_s|all|fresh\endcsname{+2.7}
\expandafter\def\csname v@fa|qw4fd|infl_s|all|fresh_minus_public\endcsname{\textminus 0.7}
\expandafter\def\csname v@fa|qw4fd|infl_s|all|fresh_minus_public|ci\endcsname{\textminus 0.7 [\textminus 4.1, +2.8]}
\expandafter\def\csname v@fa|qw4fd|infl_s|all|fresh_minus_public|hi\endcsname{+2.8}
\expandafter\def\csname v@fa|qw4fd|infl_s|all|fresh_minus_public|lo\endcsname{\textminus 4.1}
\expandafter\def\csname v@fa|qw4fd|infl_s|all|fresh|ci\endcsname{+2.7 [+0.5, +4.9]}
\expandafter\def\csname v@fa|qw4fd|infl_s|all|fresh|hi\endcsname{+4.9}
\expandafter\def\csname v@fa|qw4fd|infl_s|all|fresh|lo\endcsname{+0.5}
\expandafter\def\csname v@fa|qw4fd|infl_s|all|public\endcsname{+3.3}
\expandafter\def\csname v@fa|qw4fd|infl_s|all|public|ci\endcsname{+3.3 [+2.0, +4.7]}
\expandafter\def\csname v@fa|qw4fd|infl_s|all|public|hi\endcsname{+4.7}
\expandafter\def\csname v@fa|qw4fd|infl_s|all|public|lo\endcsname{+2.0}
\expandafter\def\csname v@fa|qw4fd|infl|16|fresh\endcsname{+1.9}
\expandafter\def\csname v@fa|qw4fd|infl|16|fresh_minus_public\endcsname{+1.0}
\expandafter\def\csname v@fa|qw4fd|infl|16|fresh_minus_public|ci\endcsname{+1.0 [\textminus 1.1, +3.0]}
\expandafter\def\csname v@fa|qw4fd|infl|16|fresh_minus_public|hi\endcsname{+3.0}
\expandafter\def\csname v@fa|qw4fd|infl|16|fresh_minus_public|lo\endcsname{\textminus 1.1}
\expandafter\def\csname v@fa|qw4fd|infl|16|fresh|ci\endcsname{+1.9 [\textminus 7.1, +11.0]}
\expandafter\def\csname v@fa|qw4fd|infl|16|fresh|hi\endcsname{+11.0}
\expandafter\def\csname v@fa|qw4fd|infl|16|fresh|lo\endcsname{\textminus 7.1}
\expandafter\def\csname v@fa|qw4fd|infl|16|public\endcsname{+1.0}
\expandafter\def\csname v@fa|qw4fd|infl|16|public|ci\endcsname{+1.0 [\textminus 8.0, +9.9]}
\expandafter\def\csname v@fa|qw4fd|infl|16|public|hi\endcsname{+9.9}
\expandafter\def\csname v@fa|qw4fd|infl|16|public|lo\endcsname{\textminus 8.0}
\expandafter\def\csname v@fa|qw4fd|infl|4|fresh\endcsname{\textminus 0.5}
\expandafter\def\csname v@fa|qw4fd|infl|4|fresh_minus_public\endcsname{\textminus 0.5}
\expandafter\def\csname v@fa|qw4fd|infl|4|fresh_minus_public|ci\endcsname{\textminus 0.5 [\textminus 5.9, +4.9]}
\expandafter\def\csname v@fa|qw4fd|infl|4|fresh_minus_public|hi\endcsname{+4.9}
\expandafter\def\csname v@fa|qw4fd|infl|4|fresh_minus_public|lo\endcsname{\textminus 5.9}
\expandafter\def\csname v@fa|qw4fd|infl|4|fresh|ci\endcsname{\textminus 0.5 [\textminus 9.4, +8.5]}
\expandafter\def\csname v@fa|qw4fd|infl|4|fresh|hi\endcsname{+8.5}
\expandafter\def\csname v@fa|qw4fd|infl|4|fresh|lo\endcsname{\textminus 9.4}
\expandafter\def\csname v@fa|qw4fd|infl|4|public\endcsname{+0.0}
\expandafter\def\csname v@fa|qw4fd|infl|4|public|ci\endcsname{+0.0 [\textminus 14.2, +14.2]}
\expandafter\def\csname v@fa|qw4fd|infl|4|public|hi\endcsname{+14.2}
\expandafter\def\csname v@fa|qw4fd|infl|4|public|lo\endcsname{\textminus 14.2}
\expandafter\def\csname v@fa|qw4fd|infl|64|fresh\endcsname{+5.6}
\expandafter\def\csname v@fa|qw4fd|infl|64|fresh_minus_public\endcsname{+6.5}
\expandafter\def\csname v@fa|qw4fd|infl|64|fresh_minus_public|ci\endcsname{+6.5 [\textminus 6.5, +19.6]}
\expandafter\def\csname v@fa|qw4fd|infl|64|fresh_minus_public|hi\endcsname{+19.6}
\expandafter\def\csname v@fa|qw4fd|infl|64|fresh_minus_public|lo\endcsname{\textminus 6.5}
\expandafter\def\csname v@fa|qw4fd|infl|64|fresh|ci\endcsname{+5.6 [\textminus 2.3, +13.4]}
\expandafter\def\csname v@fa|qw4fd|infl|64|fresh|hi\endcsname{+13.4}
\expandafter\def\csname v@fa|qw4fd|infl|64|fresh|lo\endcsname{\textminus 2.3}
\expandafter\def\csname v@fa|qw4fd|infl|64|public\endcsname{\textminus 1.0}
\expandafter\def\csname v@fa|qw4fd|infl|64|public|ci\endcsname{\textminus 1.0 [\textminus 6.6, +4.6]}
\expandafter\def\csname v@fa|qw4fd|infl|64|public|hi\endcsname{+4.6}
\expandafter\def\csname v@fa|qw4fd|infl|64|public|lo\endcsname{\textminus 6.6}
\expandafter\def\csname v@fa|qw4fd|infl|all|fresh\endcsname{+2.3}
\expandafter\def\csname v@fa|qw4fd|infl|all|fresh_minus_public\endcsname{+2.3}
\expandafter\def\csname v@fa|qw4fd|infl|all|fresh_minus_public|ci\endcsname{+2.3 [+0.4, +4.1]}
\expandafter\def\csname v@fa|qw4fd|infl|all|fresh_minus_public|hi\endcsname{+4.1}
\expandafter\def\csname v@fa|qw4fd|infl|all|fresh_minus_public|lo\endcsname{+0.4}
\expandafter\def\csname v@fa|qw4fd|infl|all|fresh|ci\endcsname{+2.3 [\textminus 2.3, +6.9]}
\expandafter\def\csname v@fa|qw4fd|infl|all|fresh|hi\endcsname{+6.9}
\expandafter\def\csname v@fa|qw4fd|infl|all|fresh|lo\endcsname{\textminus 2.3}
\expandafter\def\csname v@fa|qw4fd|infl|all|public\endcsname{+0.0}
\expandafter\def\csname v@fa|qw4fd|infl|all|public|ci\endcsname{+0.0 [\textminus 3.6, +3.6]}
\expandafter\def\csname v@fa|qw4fd|infl|all|public|hi\endcsname{+3.6}
\expandafter\def\csname v@fa|qw4fd|infl|all|public|lo\endcsname{\textminus 3.6}
\expandafter\def\csname v@fa|qw4fd|ret|16|fresh\endcsname{+8}
\expandafter\def\csname v@fa|qw4fd|ret|16|fresh_minus_public\endcsname{\textminus 2}
\expandafter\def\csname v@fa|qw4fd|ret|16|fresh_minus_public|ci\endcsname{\textminus 2 [\textminus 21, +17]}
\expandafter\def\csname v@fa|qw4fd|ret|16|fresh_minus_public|hi\endcsname{+17}
\expandafter\def\csname v@fa|qw4fd|ret|16|fresh_minus_public|lo\endcsname{\textminus 21}
\expandafter\def\csname v@fa|qw4fd|ret|16|fresh|ci\endcsname{+8 [+0, +15]}
\expandafter\def\csname v@fa|qw4fd|ret|16|fresh|hi\endcsname{+15}
\expandafter\def\csname v@fa|qw4fd|ret|16|fresh|lo\endcsname{+0}
\expandafter\def\csname v@fa|qw4fd|ret|16|public\endcsname{+10}
\expandafter\def\csname v@fa|qw4fd|ret|16|public|ci\endcsname{+10 [\textminus 3, +22]}
\expandafter\def\csname v@fa|qw4fd|ret|16|public|hi\endcsname{+22}
\expandafter\def\csname v@fa|qw4fd|ret|16|public|lo\endcsname{\textminus 3}
\expandafter\def\csname v@fa|qw4fd|ret|4|fresh\endcsname{+3}
\expandafter\def\csname v@fa|qw4fd|ret|4|fresh_minus_public\endcsname{+3}
\expandafter\def\csname v@fa|qw4fd|ret|4|fresh_minus_public|ci\endcsname{+3 [\textminus 12, +19]}
\expandafter\def\csname v@fa|qw4fd|ret|4|fresh_minus_public|hi\endcsname{+19}
\expandafter\def\csname v@fa|qw4fd|ret|4|fresh_minus_public|lo\endcsname{\textminus 12}
\expandafter\def\csname v@fa|qw4fd|ret|4|fresh|ci\endcsname{+3 [\textminus 2, +8]}
\expandafter\def\csname v@fa|qw4fd|ret|4|fresh|hi\endcsname{+8}
\expandafter\def\csname v@fa|qw4fd|ret|4|fresh|lo\endcsname{\textminus 2}
\expandafter\def\csname v@fa|qw4fd|ret|4|public\endcsname{+0}
\expandafter\def\csname v@fa|qw4fd|ret|4|public|ci\endcsname{+0 [\textminus 12, +11]}
\expandafter\def\csname v@fa|qw4fd|ret|4|public|hi\endcsname{+11}
\expandafter\def\csname v@fa|qw4fd|ret|4|public|lo\endcsname{\textminus 12}
\expandafter\def\csname v@fa|qw4fd|ret|64|fresh\endcsname{+52}
\expandafter\def\csname v@fa|qw4fd|ret|64|fresh_minus_public\endcsname{\textminus 7}
\expandafter\def\csname v@fa|qw4fd|ret|64|fresh_minus_public|ci\endcsname{\textminus 7 [\textminus 25, +11]}
\expandafter\def\csname v@fa|qw4fd|ret|64|fresh_minus_public|hi\endcsname{+11}
\expandafter\def\csname v@fa|qw4fd|ret|64|fresh_minus_public|lo\endcsname{\textminus 25}
\expandafter\def\csname v@fa|qw4fd|ret|64|fresh|ci\endcsname{+52 [+31, +74]}
\expandafter\def\csname v@fa|qw4fd|ret|64|fresh|hi\endcsname{+74}
\expandafter\def\csname v@fa|qw4fd|ret|64|fresh|lo\endcsname{+31}
\expandafter\def\csname v@fa|qw4fd|ret|64|public\endcsname{+59}
\expandafter\def\csname v@fa|qw4fd|ret|64|public|ci\endcsname{+59 [+56, +62]}
\expandafter\def\csname v@fa|qw4fd|ret|64|public|hi\endcsname{+62}
\expandafter\def\csname v@fa|qw4fd|ret|64|public|lo\endcsname{+56}
\expandafter\def\csname v@fa|qw4fd|ret|all|fresh\endcsname{+20}
\expandafter\def\csname v@fa|qw4fd|ret|all|fresh_minus_public\endcsname{\textminus 1}
\expandafter\def\csname v@fa|qw4fd|ret|all|fresh_minus_public|ci\endcsname{\textminus 1 [\textminus 17, +14]}
\expandafter\def\csname v@fa|qw4fd|ret|all|fresh_minus_public|hi\endcsname{+14}
\expandafter\def\csname v@fa|qw4fd|ret|all|fresh_minus_public|lo\endcsname{\textminus 17}
\expandafter\def\csname v@fa|qw4fd|ret|all|fresh|ci\endcsname{+20 [+10, +31]}
\expandafter\def\csname v@fa|qw4fd|ret|all|fresh|hi\endcsname{+31}
\expandafter\def\csname v@fa|qw4fd|ret|all|fresh|lo\endcsname{+10}
\expandafter\def\csname v@fa|qw4fd|ret|all|public\endcsname{+22}
\expandafter\def\csname v@fa|qw4fd|ret|all|public|ci\endcsname{+22 [+15, +29]}
\expandafter\def\csname v@fa|qw4fd|ret|all|public|hi\endcsname{+29}
\expandafter\def\csname v@fa|qw4fd|ret|all|public|lo\endcsname{+15}
\expandafter\def\csname v@fa|qw4fd|tr_s|16|fresh\endcsname{+1.9}
\expandafter\def\csname v@fa|qw4fd|tr_s|16|fresh_minus_public\endcsname{+0.3}
\expandafter\def\csname v@fa|qw4fd|tr_s|16|fresh_minus_public|ci\endcsname{+0.3 [\textminus 3.4, +4.1]}
\expandafter\def\csname v@fa|qw4fd|tr_s|16|fresh_minus_public|hi\endcsname{+4.1}
\expandafter\def\csname v@fa|qw4fd|tr_s|16|fresh_minus_public|lo\endcsname{\textminus 3.4}
\expandafter\def\csname v@fa|qw4fd|tr_s|16|fresh|ci\endcsname{+1.9 [+0.9, +3.0]}
\expandafter\def\csname v@fa|qw4fd|tr_s|16|fresh|hi\endcsname{+3.0}
\expandafter\def\csname v@fa|qw4fd|tr_s|16|fresh|lo\endcsname{+0.9}
\expandafter\def\csname v@fa|qw4fd|tr_s|16|public\endcsname{+1.6}
\expandafter\def\csname v@fa|qw4fd|tr_s|16|public|ci\endcsname{+1.6 [\textminus 2.6, +5.8]}
\expandafter\def\csname v@fa|qw4fd|tr_s|16|public|hi\endcsname{+5.8}
\expandafter\def\csname v@fa|qw4fd|tr_s|16|public|lo\endcsname{\textminus 2.6}
\expandafter\def\csname v@fa|qw4fd|tr_s|4|fresh\endcsname{\textminus 0.4}
\expandafter\def\csname v@fa|qw4fd|tr_s|4|fresh_minus_public\endcsname{\textminus 2.1}
\expandafter\def\csname v@fa|qw4fd|tr_s|4|fresh_minus_public|ci\endcsname{\textminus 2.1 [\textminus 10.8, +6.5]}
\expandafter\def\csname v@fa|qw4fd|tr_s|4|fresh_minus_public|hi\endcsname{+6.5}
\expandafter\def\csname v@fa|qw4fd|tr_s|4|fresh_minus_public|lo\endcsname{\textminus 10.8}
\expandafter\def\csname v@fa|qw4fd|tr_s|4|fresh|ci\endcsname{\textminus 0.4 [\textminus 3.0, +2.1]}
\expandafter\def\csname v@fa|qw4fd|tr_s|4|fresh|hi\endcsname{+2.1}
\expandafter\def\csname v@fa|qw4fd|tr_s|4|fresh|lo\endcsname{\textminus 3.0}
\expandafter\def\csname v@fa|qw4fd|tr_s|4|public\endcsname{+1.7}
\expandafter\def\csname v@fa|qw4fd|tr_s|4|public|ci\endcsname{+1.7 [\textminus 4.4, +7.9]}
\expandafter\def\csname v@fa|qw4fd|tr_s|4|public|hi\endcsname{+7.9}
\expandafter\def\csname v@fa|qw4fd|tr_s|4|public|lo\endcsname{\textminus 4.4}
\expandafter\def\csname v@fa|qw4fd|tr_s|64|fresh\endcsname{+4.9}
\expandafter\def\csname v@fa|qw4fd|tr_s|64|fresh_minus_public\endcsname{+0.5}
\expandafter\def\csname v@fa|qw4fd|tr_s|64|fresh_minus_public|ci\endcsname{+0.5 [\textminus 9.7, +10.6]}
\expandafter\def\csname v@fa|qw4fd|tr_s|64|fresh_minus_public|hi\endcsname{+10.6}
\expandafter\def\csname v@fa|qw4fd|tr_s|64|fresh_minus_public|lo\endcsname{\textminus 9.7}
\expandafter\def\csname v@fa|qw4fd|tr_s|64|fresh|ci\endcsname{+4.9 [+1.2, +8.7]}
\expandafter\def\csname v@fa|qw4fd|tr_s|64|fresh|hi\endcsname{+8.7}
\expandafter\def\csname v@fa|qw4fd|tr_s|64|fresh|lo\endcsname{+1.2}
\expandafter\def\csname v@fa|qw4fd|tr_s|64|public\endcsname{+4.5}
\expandafter\def\csname v@fa|qw4fd|tr_s|64|public|ci\endcsname{+4.5 [\textminus 2.0, +10.9]}
\expandafter\def\csname v@fa|qw4fd|tr_s|64|public|hi\endcsname{+10.9}
\expandafter\def\csname v@fa|qw4fd|tr_s|64|public|lo\endcsname{\textminus 2.0}
\expandafter\def\csname v@fa|qw4fd|tr_s|all|fresh\endcsname{+2.1}
\expandafter\def\csname v@fa|qw4fd|tr_s|all|fresh_minus_public\endcsname{\textminus 0.5}
\expandafter\def\csname v@fa|qw4fd|tr_s|all|fresh_minus_public|ci\endcsname{\textminus 0.5 [\textminus 2.4, +1.4]}
\expandafter\def\csname v@fa|qw4fd|tr_s|all|fresh_minus_public|hi\endcsname{+1.4}
\expandafter\def\csname v@fa|qw4fd|tr_s|all|fresh_minus_public|lo\endcsname{\textminus 2.4}
\expandafter\def\csname v@fa|qw4fd|tr_s|all|fresh|ci\endcsname{+2.1 [+1.4, +2.8]}
\expandafter\def\csname v@fa|qw4fd|tr_s|all|fresh|hi\endcsname{+2.8}
\expandafter\def\csname v@fa|qw4fd|tr_s|all|fresh|lo\endcsname{+1.4}
\expandafter\def\csname v@fa|qw4fd|tr_s|all|public\endcsname{+2.6}
\expandafter\def\csname v@fa|qw4fd|tr_s|all|public|ci\endcsname{+2.6 [+0.5, +4.7]}
\expandafter\def\csname v@fa|qw4fd|tr_s|all|public|hi\endcsname{+4.7}
\expandafter\def\csname v@fa|qw4fd|tr_s|all|public|lo\endcsname{+0.5}
\expandafter\def\csname v@fa|qw4fd|tr|16|fresh\endcsname{+1.4}
\expandafter\def\csname v@fa|qw4fd|tr|16|fresh_minus_public\endcsname{+0.5}
\expandafter\def\csname v@fa|qw4fd|tr|16|fresh_minus_public|ci\endcsname{+0.5 [\textminus 6.9, +7.9]}
\expandafter\def\csname v@fa|qw4fd|tr|16|fresh_minus_public|hi\endcsname{+7.9}
\expandafter\def\csname v@fa|qw4fd|tr|16|fresh_minus_public|lo\endcsname{\textminus 6.9}
\expandafter\def\csname v@fa|qw4fd|tr|16|fresh|ci\endcsname{+1.4 [\textminus 2.2, +5.0]}
\expandafter\def\csname v@fa|qw4fd|tr|16|fresh|hi\endcsname{+5.0}
\expandafter\def\csname v@fa|qw4fd|tr|16|fresh|lo\endcsname{\textminus 2.2}
\expandafter\def\csname v@fa|qw4fd|tr|16|public\endcsname{+1.0}
\expandafter\def\csname v@fa|qw4fd|tr|16|public|ci\endcsname{+1.0 [\textminus 6.4, +8.3]}
\expandafter\def\csname v@fa|qw4fd|tr|16|public|hi\endcsname{+8.3}
\expandafter\def\csname v@fa|qw4fd|tr|16|public|lo\endcsname{\textminus 6.4}
\expandafter\def\csname v@fa|qw4fd|tr|4|fresh\endcsname{+1.4}
\expandafter\def\csname v@fa|qw4fd|tr|4|fresh_minus_public\endcsname{+3.8}
\expandafter\def\csname v@fa|qw4fd|tr|4|fresh_minus_public|ci\endcsname{+3.8 [\textminus 11.0, +18.6]}
\expandafter\def\csname v@fa|qw4fd|tr|4|fresh_minus_public|hi\endcsname{+18.6}
\expandafter\def\csname v@fa|qw4fd|tr|4|fresh_minus_public|lo\endcsname{\textminus 11.0}
\expandafter\def\csname v@fa|qw4fd|tr|4|fresh|ci\endcsname{+1.4 [\textminus 9.2, +12.1]}
\expandafter\def\csname v@fa|qw4fd|tr|4|fresh|hi\endcsname{+12.1}
\expandafter\def\csname v@fa|qw4fd|tr|4|fresh|lo\endcsname{\textminus 9.2}
\expandafter\def\csname v@fa|qw4fd|tr|4|public\endcsname{\textminus 2.4}
\expandafter\def\csname v@fa|qw4fd|tr|4|public|ci\endcsname{\textminus 2.4 [\textminus 7.8, +3.0]}
\expandafter\def\csname v@fa|qw4fd|tr|4|public|hi\endcsname{+3.0}
\expandafter\def\csname v@fa|qw4fd|tr|4|public|lo\endcsname{\textminus 7.8}
\expandafter\def\csname v@fa|qw4fd|tr|64|fresh\endcsname{+5.1}
\expandafter\def\csname v@fa|qw4fd|tr|64|fresh_minus_public\endcsname{+2.6}
\expandafter\def\csname v@fa|qw4fd|tr|64|fresh_minus_public|ci\endcsname{+2.6 [\textminus 3.0, +8.2]}
\expandafter\def\csname v@fa|qw4fd|tr|64|fresh_minus_public|hi\endcsname{+8.2}
\expandafter\def\csname v@fa|qw4fd|tr|64|fresh_minus_public|lo\endcsname{\textminus 3.0}
\expandafter\def\csname v@fa|qw4fd|tr|64|fresh|ci\endcsname{+5.1 [+2.9, +7.2]}
\expandafter\def\csname v@fa|qw4fd|tr|64|fresh|hi\endcsname{+7.2}
\expandafter\def\csname v@fa|qw4fd|tr|64|fresh|lo\endcsname{+2.9}
\expandafter\def\csname v@fa|qw4fd|tr|64|public\endcsname{+2.5}
\expandafter\def\csname v@fa|qw4fd|tr|64|public|ci\endcsname{+2.5 [\textminus 3.1, +8.0]}
\expandafter\def\csname v@fa|qw4fd|tr|64|public|hi\endcsname{+8.0}
\expandafter\def\csname v@fa|qw4fd|tr|64|public|lo\endcsname{\textminus 3.1}
\expandafter\def\csname v@fa|qw4fd|tr|all|fresh\endcsname{+2.6}
\expandafter\def\csname v@fa|qw4fd|tr|all|fresh_minus_public\endcsname{+2.3}
\expandafter\def\csname v@fa|qw4fd|tr|all|fresh_minus_public|ci\endcsname{+2.3 [\textminus 3.7, +8.2]}
\expandafter\def\csname v@fa|qw4fd|tr|all|fresh_minus_public|hi\endcsname{+8.2}
\expandafter\def\csname v@fa|qw4fd|tr|all|fresh_minus_public|lo\endcsname{\textminus 3.7}
\expandafter\def\csname v@fa|qw4fd|tr|all|fresh|ci\endcsname{+2.6 [\textminus 2.0, +7.2]}
\expandafter\def\csname v@fa|qw4fd|tr|all|fresh|hi\endcsname{+7.2}
\expandafter\def\csname v@fa|qw4fd|tr|all|fresh|lo\endcsname{\textminus 2.0}
\expandafter\def\csname v@fa|qw4fd|tr|all|public\endcsname{+0.3}
\expandafter\def\csname v@fa|qw4fd|tr|all|public|ci\endcsname{+0.3 [\textminus 1.5, +2.1]}
\expandafter\def\csname v@fa|qw4fd|tr|all|public|hi\endcsname{+2.1}
\expandafter\def\csname v@fa|qw4fd|tr|all|public|lo\endcsname{\textminus 1.5}
\expandafter\def\csname v@fa|smol3f|infl_s|16|fresh\endcsname{+5.4}
\expandafter\def\csname v@fa|smol3f|infl_s|16|fresh_minus_public\endcsname{+1.7}
\expandafter\def\csname v@fa|smol3f|infl_s|16|fresh_minus_public|ci\endcsname{+1.7 [\textminus 6.2, +9.5]}
\expandafter\def\csname v@fa|smol3f|infl_s|16|fresh_minus_public|hi\endcsname{+9.5}
\expandafter\def\csname v@fa|smol3f|infl_s|16|fresh_minus_public|lo\endcsname{\textminus 6.2}
\expandafter\def\csname v@fa|smol3f|infl_s|16|fresh|ci\endcsname{+5.4 [\textminus 0.3, +11.0]}
\expandafter\def\csname v@fa|smol3f|infl_s|16|fresh|hi\endcsname{+11.0}
\expandafter\def\csname v@fa|smol3f|infl_s|16|fresh|lo\endcsname{\textminus 0.3}
\expandafter\def\csname v@fa|smol3f|infl_s|16|public\endcsname{+3.7}
\expandafter\def\csname v@fa|smol3f|infl_s|16|public|ci\endcsname{+3.7 [+1.0, +6.4]}
\expandafter\def\csname v@fa|smol3f|infl_s|16|public|hi\endcsname{+6.4}
\expandafter\def\csname v@fa|smol3f|infl_s|16|public|lo\endcsname{+1.0}
\expandafter\def\csname v@fa|smol3f|infl_s|4|fresh\endcsname{+0.7}
\expandafter\def\csname v@fa|smol3f|infl_s|4|fresh_minus_public\endcsname{+0.2}
\expandafter\def\csname v@fa|smol3f|infl_s|4|fresh_minus_public|ci\endcsname{+0.2 [\textminus 4.0, +4.5]}
\expandafter\def\csname v@fa|smol3f|infl_s|4|fresh_minus_public|hi\endcsname{+4.5}
\expandafter\def\csname v@fa|smol3f|infl_s|4|fresh_minus_public|lo\endcsname{\textminus 4.0}
\expandafter\def\csname v@fa|smol3f|infl_s|4|fresh|ci\endcsname{+0.7 [\textminus 5.3, +6.6]}
\expandafter\def\csname v@fa|smol3f|infl_s|4|fresh|hi\endcsname{+6.6}
\expandafter\def\csname v@fa|smol3f|infl_s|4|fresh|lo\endcsname{\textminus 5.3}
\expandafter\def\csname v@fa|smol3f|infl_s|4|public\endcsname{+0.5}
\expandafter\def\csname v@fa|smol3f|infl_s|4|public|ci\endcsname{+0.5 [\textminus 2.6, +3.5]}
\expandafter\def\csname v@fa|smol3f|infl_s|4|public|hi\endcsname{+3.5}
\expandafter\def\csname v@fa|smol3f|infl_s|4|public|lo\endcsname{\textminus 2.6}
\expandafter\def\csname v@fa|smol3f|infl_s|64|fresh\endcsname{+19.4}
\expandafter\def\csname v@fa|smol3f|infl_s|64|fresh_minus_public\endcsname{+2.1}
\expandafter\def\csname v@fa|smol3f|infl_s|64|fresh_minus_public|ci\endcsname{+2.1 [\textminus 0.2, +4.4]}
\expandafter\def\csname v@fa|smol3f|infl_s|64|fresh_minus_public|hi\endcsname{+4.4}
\expandafter\def\csname v@fa|smol3f|infl_s|64|fresh_minus_public|lo\endcsname{\textminus 0.2}
\expandafter\def\csname v@fa|smol3f|infl_s|64|fresh|ci\endcsname{+19.4 [+16.4, +22.5]}
\expandafter\def\csname v@fa|smol3f|infl_s|64|fresh|hi\endcsname{+22.5}
\expandafter\def\csname v@fa|smol3f|infl_s|64|fresh|lo\endcsname{+16.4}
\expandafter\def\csname v@fa|smol3f|infl_s|64|public\endcsname{+17.3}
\expandafter\def\csname v@fa|smol3f|infl_s|64|public|ci\endcsname{+17.3 [+14.3, +20.4]}
\expandafter\def\csname v@fa|smol3f|infl_s|64|public|hi\endcsname{+20.4}
\expandafter\def\csname v@fa|smol3f|infl_s|64|public|lo\endcsname{+14.3}
\expandafter\def\csname v@fa|smol3f|infl_s|all|fresh\endcsname{+8.3}
\expandafter\def\csname v@fa|smol3f|infl_s|all|fresh_minus_public\endcsname{+1.2}
\expandafter\def\csname v@fa|smol3f|infl_s|all|fresh_minus_public|ci\endcsname{+1.2 [\textminus 1.6, +4.0]}
\expandafter\def\csname v@fa|smol3f|infl_s|all|fresh_minus_public|hi\endcsname{+4.0}
\expandafter\def\csname v@fa|smol3f|infl_s|all|fresh_minus_public|lo\endcsname{\textminus 1.6}
\expandafter\def\csname v@fa|smol3f|infl_s|all|fresh|ci\endcsname{+8.3 [+5.6, +11.0]}
\expandafter\def\csname v@fa|smol3f|infl_s|all|fresh|hi\endcsname{+11.0}
\expandafter\def\csname v@fa|smol3f|infl_s|all|fresh|lo\endcsname{+5.6}
\expandafter\def\csname v@fa|smol3f|infl_s|all|public\endcsname{+7.1}
\expandafter\def\csname v@fa|smol3f|infl_s|all|public|ci\endcsname{+7.1 [+5.8, +8.4]}
\expandafter\def\csname v@fa|smol3f|infl_s|all|public|hi\endcsname{+8.4}
\expandafter\def\csname v@fa|smol3f|infl_s|all|public|lo\endcsname{+5.8}
\expandafter\def\csname v@fa|smol3f|infl|16|fresh\endcsname{+5.5}
\expandafter\def\csname v@fa|smol3f|infl|16|fresh_minus_public\endcsname{+3.5}
\expandafter\def\csname v@fa|smol3f|infl|16|fresh_minus_public|ci\endcsname{+3.5 [\textminus 1.8, +8.8]}
\expandafter\def\csname v@fa|smol3f|infl|16|fresh_minus_public|hi\endcsname{+8.8}
\expandafter\def\csname v@fa|smol3f|infl|16|fresh_minus_public|lo\endcsname{\textminus 1.8}
\expandafter\def\csname v@fa|smol3f|infl|16|fresh|ci\endcsname{+5.5 [+2.3, +8.7]}
\expandafter\def\csname v@fa|smol3f|infl|16|fresh|hi\endcsname{+8.7}
\expandafter\def\csname v@fa|smol3f|infl|16|fresh|lo\endcsname{+2.3}
\expandafter\def\csname v@fa|smol3f|infl|16|public\endcsname{+2.0}
\expandafter\def\csname v@fa|smol3f|infl|16|public|ci\endcsname{+2.0 [\textminus 1.5, +5.5]}
\expandafter\def\csname v@fa|smol3f|infl|16|public|hi\endcsname{+5.5}
\expandafter\def\csname v@fa|smol3f|infl|16|public|lo\endcsname{\textminus 1.5}
\expandafter\def\csname v@fa|smol3f|infl|4|fresh\endcsname{+1.1}
\expandafter\def\csname v@fa|smol3f|infl|4|fresh_minus_public\endcsname{\textminus 4.0}
\expandafter\def\csname v@fa|smol3f|infl|4|fresh_minus_public|ci\endcsname{\textminus 4.0 [\textminus 10.1, +2.1]}
\expandafter\def\csname v@fa|smol3f|infl|4|fresh_minus_public|hi\endcsname{+2.1}
\expandafter\def\csname v@fa|smol3f|infl|4|fresh_minus_public|lo\endcsname{\textminus 10.1}
\expandafter\def\csname v@fa|smol3f|infl|4|fresh|ci\endcsname{+1.1 [\textminus 6.0, +8.3]}
\expandafter\def\csname v@fa|smol3f|infl|4|fresh|hi\endcsname{+8.3}
\expandafter\def\csname v@fa|smol3f|infl|4|fresh|lo\endcsname{\textminus 6.0}
\expandafter\def\csname v@fa|smol3f|infl|4|public\endcsname{+5.1}
\expandafter\def\csname v@fa|smol3f|infl|4|public|ci\endcsname{+5.1 [\textminus 1.2, +11.5]}
\expandafter\def\csname v@fa|smol3f|infl|4|public|hi\endcsname{+11.5}
\expandafter\def\csname v@fa|smol3f|infl|4|public|lo\endcsname{\textminus 1.2}
\expandafter\def\csname v@fa|smol3f|infl|64|fresh\endcsname{+20.3}
\expandafter\def\csname v@fa|smol3f|infl|64|fresh_minus_public\endcsname{+1.8}
\expandafter\def\csname v@fa|smol3f|infl|64|fresh_minus_public|ci\endcsname{+1.8 [\textminus 12.3, +15.9]}
\expandafter\def\csname v@fa|smol3f|infl|64|fresh_minus_public|hi\endcsname{+15.9}
\expandafter\def\csname v@fa|smol3f|infl|64|fresh_minus_public|lo\endcsname{\textminus 12.3}
\expandafter\def\csname v@fa|smol3f|infl|64|fresh|ci\endcsname{+20.3 [+13.6, +27.0]}
\expandafter\def\csname v@fa|smol3f|infl|64|fresh|hi\endcsname{+27.0}
\expandafter\def\csname v@fa|smol3f|infl|64|fresh|lo\endcsname{+13.6}
\expandafter\def\csname v@fa|smol3f|infl|64|public\endcsname{+18.5}
\expandafter\def\csname v@fa|smol3f|infl|64|public|ci\endcsname{+18.5 [+10.7, +26.3]}
\expandafter\def\csname v@fa|smol3f|infl|64|public|hi\endcsname{+26.3}
\expandafter\def\csname v@fa|smol3f|infl|64|public|lo\endcsname{+10.7}
\expandafter\def\csname v@fa|smol3f|infl|all|fresh\endcsname{+8.8}
\expandafter\def\csname v@fa|smol3f|infl|all|fresh_minus_public\endcsname{+0.3}
\expandafter\def\csname v@fa|smol3f|infl|all|fresh_minus_public|ci\endcsname{+0.3 [\textminus 5.7, +6.4]}
\expandafter\def\csname v@fa|smol3f|infl|all|fresh_minus_public|hi\endcsname{+6.4}
\expandafter\def\csname v@fa|smol3f|infl|all|fresh_minus_public|lo\endcsname{\textminus 5.7}
\expandafter\def\csname v@fa|smol3f|infl|all|fresh|ci\endcsname{+8.8 [+6.3, +11.2]}
\expandafter\def\csname v@fa|smol3f|infl|all|fresh|hi\endcsname{+11.2}
\expandafter\def\csname v@fa|smol3f|infl|all|fresh|lo\endcsname{+6.3}
\expandafter\def\csname v@fa|smol3f|infl|all|public\endcsname{+8.5}
\expandafter\def\csname v@fa|smol3f|infl|all|public|ci\endcsname{+8.5 [+4.3, +12.6]}
\expandafter\def\csname v@fa|smol3f|infl|all|public|hi\endcsname{+12.6}
\expandafter\def\csname v@fa|smol3f|infl|all|public|lo\endcsname{+4.3}
\expandafter\def\csname v@fa|smol3f|ret|16|fresh\endcsname{+34}
\expandafter\def\csname v@fa|smol3f|ret|16|fresh_minus_public\endcsname{+1}
\expandafter\def\csname v@fa|smol3f|ret|16|fresh_minus_public|ci\endcsname{+1 [\textminus 8, +11]}
\expandafter\def\csname v@fa|smol3f|ret|16|fresh_minus_public|hi\endcsname{+11}
\expandafter\def\csname v@fa|smol3f|ret|16|fresh_minus_public|lo\endcsname{\textminus 8}
\expandafter\def\csname v@fa|smol3f|ret|16|fresh|ci\endcsname{+34 [+29, +40]}
\expandafter\def\csname v@fa|smol3f|ret|16|fresh|hi\endcsname{+40}
\expandafter\def\csname v@fa|smol3f|ret|16|fresh|lo\endcsname{+29}
\expandafter\def\csname v@fa|smol3f|ret|16|public\endcsname{+33}
\expandafter\def\csname v@fa|smol3f|ret|16|public|ci\endcsname{+33 [+23, +44]}
\expandafter\def\csname v@fa|smol3f|ret|16|public|hi\endcsname{+44}
\expandafter\def\csname v@fa|smol3f|ret|16|public|lo\endcsname{+23}
\expandafter\def\csname v@fa|smol3f|ret|4|fresh\endcsname{+10}
\expandafter\def\csname v@fa|smol3f|ret|4|fresh_minus_public\endcsname{\textminus 3}
\expandafter\def\csname v@fa|smol3f|ret|4|fresh_minus_public|ci\endcsname{\textminus 3 [\textminus 11, +5]}
\expandafter\def\csname v@fa|smol3f|ret|4|fresh_minus_public|hi\endcsname{+5}
\expandafter\def\csname v@fa|smol3f|ret|4|fresh_minus_public|lo\endcsname{\textminus 11}
\expandafter\def\csname v@fa|smol3f|ret|4|fresh|ci\endcsname{+10 [+8, +12]}
\expandafter\def\csname v@fa|smol3f|ret|4|fresh|hi\endcsname{+12}
\expandafter\def\csname v@fa|smol3f|ret|4|fresh|lo\endcsname{+8}
\expandafter\def\csname v@fa|smol3f|ret|4|public\endcsname{+13}
\expandafter\def\csname v@fa|smol3f|ret|4|public|ci\endcsname{+13 [+5, +22]}
\expandafter\def\csname v@fa|smol3f|ret|4|public|hi\endcsname{+22}
\expandafter\def\csname v@fa|smol3f|ret|4|public|lo\endcsname{+5}
\expandafter\def\csname v@fa|smol3f|ret|64|fresh\endcsname{+101}
\expandafter\def\csname v@fa|smol3f|ret|64|fresh_minus_public\endcsname{\textminus 24}
\expandafter\def\csname v@fa|smol3f|ret|64|fresh_minus_public|ci\endcsname{\textminus 24 [\textminus 57, +9]}
\expandafter\def\csname v@fa|smol3f|ret|64|fresh_minus_public|hi\endcsname{+9}
\expandafter\def\csname v@fa|smol3f|ret|64|fresh_minus_public|lo\endcsname{\textminus 57}
\expandafter\def\csname v@fa|smol3f|ret|64|fresh|ci\endcsname{+101 [+81, +121]}
\expandafter\def\csname v@fa|smol3f|ret|64|fresh|hi\endcsname{+121}
\expandafter\def\csname v@fa|smol3f|ret|64|fresh|lo\endcsname{+81}
\expandafter\def\csname v@fa|smol3f|ret|64|public\endcsname{+125}
\expandafter\def\csname v@fa|smol3f|ret|64|public|ci\endcsname{+125 [+101, +150]}
\expandafter\def\csname v@fa|smol3f|ret|64|public|hi\endcsname{+150}
\expandafter\def\csname v@fa|smol3f|ret|64|public|lo\endcsname{+101}
\expandafter\def\csname v@fa|smol3f|ret|all|fresh\endcsname{+47}
\expandafter\def\csname v@fa|smol3f|ret|all|fresh_minus_public\endcsname{\textminus 8}
\expandafter\def\csname v@fa|smol3f|ret|all|fresh_minus_public|ci\endcsname{\textminus 8 [\textminus 16, +0]}
\expandafter\def\csname v@fa|smol3f|ret|all|fresh_minus_public|hi\endcsname{+0}
\expandafter\def\csname v@fa|smol3f|ret|all|fresh_minus_public|lo\endcsname{\textminus 16}
\expandafter\def\csname v@fa|smol3f|ret|all|fresh|ci\endcsname{+47 [+40, +55]}
\expandafter\def\csname v@fa|smol3f|ret|all|fresh|hi\endcsname{+55}
\expandafter\def\csname v@fa|smol3f|ret|all|fresh|lo\endcsname{+40}
\expandafter\def\csname v@fa|smol3f|ret|all|public\endcsname{+55}
\expandafter\def\csname v@fa|smol3f|ret|all|public|ci\endcsname{+55 [+51, +60]}
\expandafter\def\csname v@fa|smol3f|ret|all|public|hi\endcsname{+60}
\expandafter\def\csname v@fa|smol3f|ret|all|public|lo\endcsname{+51}
\expandafter\def\csname v@fa|smol3f|tr_s|16|fresh\endcsname{+3.0}
\expandafter\def\csname v@fa|smol3f|tr_s|16|fresh_minus_public\endcsname{+0.0}
\expandafter\def\csname v@fa|smol3f|tr_s|16|fresh_minus_public|ci\endcsname{+0.0 [\textminus 3.6, +3.7]}
\expandafter\def\csname v@fa|smol3f|tr_s|16|fresh_minus_public|hi\endcsname{+3.7}
\expandafter\def\csname v@fa|smol3f|tr_s|16|fresh_minus_public|lo\endcsname{\textminus 3.6}
\expandafter\def\csname v@fa|smol3f|tr_s|16|fresh|ci\endcsname{+3.0 [+0.4, +5.7]}
\expandafter\def\csname v@fa|smol3f|tr_s|16|fresh|hi\endcsname{+5.7}
\expandafter\def\csname v@fa|smol3f|tr_s|16|fresh|lo\endcsname{+0.4}
\expandafter\def\csname v@fa|smol3f|tr_s|16|public\endcsname{+3.0}
\expandafter\def\csname v@fa|smol3f|tr_s|16|public|ci\endcsname{+3.0 [+1.1, +4.9]}
\expandafter\def\csname v@fa|smol3f|tr_s|16|public|hi\endcsname{+4.9}
\expandafter\def\csname v@fa|smol3f|tr_s|16|public|lo\endcsname{+1.1}
\expandafter\def\csname v@fa|smol3f|tr_s|4|fresh\endcsname{\textminus 0.9}
\expandafter\def\csname v@fa|smol3f|tr_s|4|fresh_minus_public\endcsname{\textminus 1.6}
\expandafter\def\csname v@fa|smol3f|tr_s|4|fresh_minus_public|ci\endcsname{\textminus 1.6 [\textminus 3.3, +0.0]}
\expandafter\def\csname v@fa|smol3f|tr_s|4|fresh_minus_public|hi\endcsname{+0.0}
\expandafter\def\csname v@fa|smol3f|tr_s|4|fresh_minus_public|lo\endcsname{\textminus 3.3}
\expandafter\def\csname v@fa|smol3f|tr_s|4|fresh|ci\endcsname{\textminus 0.9 [\textminus 3.0, +1.1]}
\expandafter\def\csname v@fa|smol3f|tr_s|4|fresh|hi\endcsname{+1.1}
\expandafter\def\csname v@fa|smol3f|tr_s|4|fresh|lo\endcsname{\textminus 3.0}
\expandafter\def\csname v@fa|smol3f|tr_s|4|public\endcsname{+0.7}
\expandafter\def\csname v@fa|smol3f|tr_s|4|public|ci\endcsname{+0.7 [\textminus 2.5, +3.9]}
\expandafter\def\csname v@fa|smol3f|tr_s|4|public|hi\endcsname{+3.9}
\expandafter\def\csname v@fa|smol3f|tr_s|4|public|lo\endcsname{\textminus 2.5}
\expandafter\def\csname v@fa|smol3f|tr_s|64|fresh\endcsname{+12.2}
\expandafter\def\csname v@fa|smol3f|tr_s|64|fresh_minus_public\endcsname{+4.2}
\expandafter\def\csname v@fa|smol3f|tr_s|64|fresh_minus_public|ci\endcsname{+4.2 [+0.3, +8.2]}
\expandafter\def\csname v@fa|smol3f|tr_s|64|fresh_minus_public|hi\endcsname{+8.2}
\expandafter\def\csname v@fa|smol3f|tr_s|64|fresh_minus_public|lo\endcsname{+0.3}
\expandafter\def\csname v@fa|smol3f|tr_s|64|fresh|ci\endcsname{+12.2 [+9.2, +15.1]}
\expandafter\def\csname v@fa|smol3f|tr_s|64|fresh|hi\endcsname{+15.1}
\expandafter\def\csname v@fa|smol3f|tr_s|64|fresh|lo\endcsname{+9.2}
\expandafter\def\csname v@fa|smol3f|tr_s|64|public\endcsname{+8.0}
\expandafter\def\csname v@fa|smol3f|tr_s|64|public|ci\endcsname{+8.0 [+5.5, +10.5]}
\expandafter\def\csname v@fa|smol3f|tr_s|64|public|hi\endcsname{+10.5}
\expandafter\def\csname v@fa|smol3f|tr_s|64|public|lo\endcsname{+5.5}
\expandafter\def\csname v@fa|smol3f|tr_s|all|fresh\endcsname{+4.6}
\expandafter\def\csname v@fa|smol3f|tr_s|all|fresh_minus_public\endcsname{+0.8}
\expandafter\def\csname v@fa|smol3f|tr_s|all|fresh_minus_public|ci\endcsname{+0.8 [\textminus 1.5, +3.1]}
\expandafter\def\csname v@fa|smol3f|tr_s|all|fresh_minus_public|hi\endcsname{+3.1}
\expandafter\def\csname v@fa|smol3f|tr_s|all|fresh_minus_public|lo\endcsname{\textminus 1.5}
\expandafter\def\csname v@fa|smol3f|tr_s|all|fresh|ci\endcsname{+4.6 [+2.8, +6.4]}
\expandafter\def\csname v@fa|smol3f|tr_s|all|fresh|hi\endcsname{+6.4}
\expandafter\def\csname v@fa|smol3f|tr_s|all|fresh|lo\endcsname{+2.8}
\expandafter\def\csname v@fa|smol3f|tr_s|all|public\endcsname{+3.9}
\expandafter\def\csname v@fa|smol3f|tr_s|all|public|ci\endcsname{+3.9 [+2.4, +5.3]}
\expandafter\def\csname v@fa|smol3f|tr_s|all|public|hi\endcsname{+5.3}
\expandafter\def\csname v@fa|smol3f|tr_s|all|public|lo\endcsname{+2.4}
\expandafter\def\csname v@fa|smol3f|tr|16|fresh\endcsname{+2.3}
\expandafter\def\csname v@fa|smol3f|tr|16|fresh_minus_public\endcsname{+5.5}
\expandafter\def\csname v@fa|smol3f|tr|16|fresh_minus_public|ci\endcsname{+5.5 [+1.0, +9.9]}
\expandafter\def\csname v@fa|smol3f|tr|16|fresh_minus_public|hi\endcsname{+9.9}
\expandafter\def\csname v@fa|smol3f|tr|16|fresh_minus_public|lo\endcsname{+1.0}
\expandafter\def\csname v@fa|smol3f|tr|16|fresh|ci\endcsname{+2.3 [\textminus 3.7, +8.4]}
\expandafter\def\csname v@fa|smol3f|tr|16|fresh|hi\endcsname{+8.4}
\expandafter\def\csname v@fa|smol3f|tr|16|fresh|lo\endcsname{\textminus 3.7}
\expandafter\def\csname v@fa|smol3f|tr|16|public\endcsname{\textminus 3.1}
\expandafter\def\csname v@fa|smol3f|tr|16|public|ci\endcsname{\textminus 3.1 [\textminus 8.8, +2.5]}
\expandafter\def\csname v@fa|smol3f|tr|16|public|hi\endcsname{+2.5}
\expandafter\def\csname v@fa|smol3f|tr|16|public|lo\endcsname{\textminus 8.8}
\expandafter\def\csname v@fa|smol3f|tr|4|fresh\endcsname{\textminus 0.3}
\expandafter\def\csname v@fa|smol3f|tr|4|fresh_minus_public\endcsname{+0.9}
\expandafter\def\csname v@fa|smol3f|tr|4|fresh_minus_public|ci\endcsname{+0.9 [\textminus 5.5, +7.2]}
\expandafter\def\csname v@fa|smol3f|tr|4|fresh_minus_public|hi\endcsname{+7.2}
\expandafter\def\csname v@fa|smol3f|tr|4|fresh_minus_public|lo\endcsname{\textminus 5.5}
\expandafter\def\csname v@fa|smol3f|tr|4|fresh|ci\endcsname{\textminus 0.3 [\textminus 4.5, +3.9]}
\expandafter\def\csname v@fa|smol3f|tr|4|fresh|hi\endcsname{+3.9}
\expandafter\def\csname v@fa|smol3f|tr|4|fresh|lo\endcsname{\textminus 4.5}
\expandafter\def\csname v@fa|smol3f|tr|4|public\endcsname{\textminus 1.1}
\expandafter\def\csname v@fa|smol3f|tr|4|public|ci\endcsname{\textminus 1.1 [\textminus 7.2, +4.9]}
\expandafter\def\csname v@fa|smol3f|tr|4|public|hi\endcsname{+4.9}
\expandafter\def\csname v@fa|smol3f|tr|4|public|lo\endcsname{\textminus 7.2}
\expandafter\def\csname v@fa|smol3f|tr|64|fresh\endcsname{+11.5}
\expandafter\def\csname v@fa|smol3f|tr|64|fresh_minus_public\endcsname{+1.8}
\expandafter\def\csname v@fa|smol3f|tr|64|fresh_minus_public|ci\endcsname{+1.8 [\textminus 8.6, +12.2]}
\expandafter\def\csname v@fa|smol3f|tr|64|fresh_minus_public|hi\endcsname{+12.2}
\expandafter\def\csname v@fa|smol3f|tr|64|fresh_minus_public|lo\endcsname{\textminus 8.6}
\expandafter\def\csname v@fa|smol3f|tr|64|fresh|ci\endcsname{+11.5 [+4.2, +18.9]}
\expandafter\def\csname v@fa|smol3f|tr|64|fresh|hi\endcsname{+18.9}
\expandafter\def\csname v@fa|smol3f|tr|64|fresh|lo\endcsname{+4.2}
\expandafter\def\csname v@fa|smol3f|tr|64|public\endcsname{+9.7}
\expandafter\def\csname v@fa|smol3f|tr|64|public|ci\endcsname{+9.7 [+1.4, +18.0]}
\expandafter\def\csname v@fa|smol3f|tr|64|public|hi\endcsname{+18.0}
\expandafter\def\csname v@fa|smol3f|tr|64|public|lo\endcsname{+1.4}
\expandafter\def\csname v@fa|smol3f|tr|all|fresh\endcsname{+4.4}
\expandafter\def\csname v@fa|smol3f|tr|all|fresh_minus_public\endcsname{+2.7}
\expandafter\def\csname v@fa|smol3f|tr|all|fresh_minus_public|ci\endcsname{+2.7 [\textminus 2.7, +8.0]}
\expandafter\def\csname v@fa|smol3f|tr|all|fresh_minus_public|hi\endcsname{+8.0}
\expandafter\def\csname v@fa|smol3f|tr|all|fresh_minus_public|lo\endcsname{\textminus 2.7}
\expandafter\def\csname v@fa|smol3f|tr|all|fresh|ci\endcsname{+4.4 [+2.6, +6.2]}
\expandafter\def\csname v@fa|smol3f|tr|all|fresh|hi\endcsname{+6.2}
\expandafter\def\csname v@fa|smol3f|tr|all|fresh|lo\endcsname{+2.6}
\expandafter\def\csname v@fa|smol3f|tr|all|public\endcsname{+1.7}
\expandafter\def\csname v@fa|smol3f|tr|all|public|ci\endcsname{+1.7 [\textminus 3.6, +7.0]}
\expandafter\def\csname v@fa|smol3f|tr|all|public|hi\endcsname{+7.0}
\expandafter\def\csname v@fa|smol3f|tr|all|public|lo\endcsname{\textminus 3.6}
\expandafter\def\csname v@fe|A|parent_qw4|greedy|diff\endcsname{\textminus 0.5}
\expandafter\def\csname v@fe|A|parent_qw4|greedy|diff|ci\endcsname{\textminus 0.5 [\textminus 3.4, +2.4]}
\expandafter\def\csname v@fe|A|parent_qw4|greedy|diff|hi\endcsname{+2.4}
\expandafter\def\csname v@fe|A|parent_qw4|greedy|diff|lo\endcsname{\textminus 3.4}
\expandafter\def\csname v@fe|A|parent_qw4|greedy|fresh\endcsname{89.8}
\expandafter\def\csname v@fe|A|parent_qw4|greedy|fresh|ci\endcsname{89.8}
\expandafter\def\csname v@fe|A|parent_qw4|greedy|public\endcsname{89.3}
\expandafter\def\csname v@fe|A|parent_qw4|greedy|public|ci\endcsname{89.3}
\expandafter\def\csname v@fe|A|parent_qw4|lossm|diff\endcsname{+8}
\expandafter\def\csname v@fe|A|parent_qw4|lossm|diff|ci\endcsname{+8 [+4, +11]}
\expandafter\def\csname v@fe|A|parent_qw4|lossm|diff|hi\endcsname{+11}
\expandafter\def\csname v@fe|A|parent_qw4|lossm|diff|lo\endcsname{+4}
\expandafter\def\csname v@fe|A|parent_qw4|loss|diff\endcsname{\textminus 0.1}
\expandafter\def\csname v@fe|A|parent_qw4|loss|diff|ci\endcsname{\textminus 0.1 [\textminus 1.2, +1.4]}
\expandafter\def\csname v@fe|A|parent_qw4|loss|diff|hi\endcsname{+1.4}
\expandafter\def\csname v@fe|A|parent_qw4|loss|diff|lo\endcsname{\textminus 1.2}
\expandafter\def\csname v@fe|A|parent_qw4|loss|fresh\endcsname{+0.1}
\expandafter\def\csname v@fe|A|parent_qw4|loss|fresh|ci\endcsname{+0.1 [\textminus 1.1, +0.8]}
\expandafter\def\csname v@fe|A|parent_qw4|loss|fresh|hi\endcsname{+0.8}
\expandafter\def\csname v@fe|A|parent_qw4|loss|fresh|lo\endcsname{\textminus 1.1}
\expandafter\def\csname v@fe|A|parent_qw4|loss|public\endcsname{+0.0}
\expandafter\def\csname v@fe|A|parent_qw4|loss|public|ci\endcsname{+0.0 [\textminus 1.0, +0.9]}
\expandafter\def\csname v@fe|A|parent_qw4|loss|public|hi\endcsname{+0.9}
\expandafter\def\csname v@fe|A|parent_qw4|loss|public|lo\endcsname{\textminus 1.0}
\expandafter\def\csname v@fe|A|parent_qw4|mink|diff\endcsname{\textminus 0.1}
\expandafter\def\csname v@fe|A|parent_qw4|mink|diff|ci\endcsname{\textminus 0.1 [\textminus 1.3, +1.2]}
\expandafter\def\csname v@fe|A|parent_qw4|mink|diff|hi\endcsname{+1.2}
\expandafter\def\csname v@fe|A|parent_qw4|mink|diff|lo\endcsname{\textminus 1.3}
\expandafter\def\csname v@fe|A|parent_qw4|mink|fresh\endcsname{+0.0}
\expandafter\def\csname v@fe|A|parent_qw4|mink|fresh|ci\endcsname{+0.0 [\textminus 1.0, +0.8]}
\expandafter\def\csname v@fe|A|parent_qw4|mink|fresh|hi\endcsname{+0.8}
\expandafter\def\csname v@fe|A|parent_qw4|mink|fresh|lo\endcsname{\textminus 1.0}
\expandafter\def\csname v@fe|A|parent_qw4|mink|public\endcsname{\textminus 0.1}
\expandafter\def\csname v@fe|A|parent_qw4|mink|public|ci\endcsname{\textminus 0.1 [\textminus 1.2, +0.8]}
\expandafter\def\csname v@fe|A|parent_qw4|mink|public|hi\endcsname{+0.8}
\expandafter\def\csname v@fe|A|parent_qw4|mink|public|lo\endcsname{\textminus 1.2}
\expandafter\def\csname v@fe|A|parent_qw4|sampled|diff\endcsname{+0.0}
\expandafter\def\csname v@fe|A|parent_qw4|sampled|diff|ci\endcsname{+0.0 [\textminus 1.5, +1.5]}
\expandafter\def\csname v@fe|A|parent_qw4|sampled|diff|hi\endcsname{+1.5}
\expandafter\def\csname v@fe|A|parent_qw4|sampled|diff|lo\endcsname{\textminus 1.5}
\expandafter\def\csname v@fe|A|parent_qw4|sampled|fresh\endcsname{85.6}
\expandafter\def\csname v@fe|A|parent_qw4|sampled|fresh|ci\endcsname{85.6}
\expandafter\def\csname v@fe|A|parent_qw4|sampled|public\endcsname{85.5}
\expandafter\def\csname v@fe|A|parent_qw4|sampled|public|ci\endcsname{85.5}
\expandafter\def\csname v@fe|A|parent_smol3|greedy|diff\endcsname{\textminus 0.5}
\expandafter\def\csname v@fe|A|parent_smol3|greedy|diff|ci\endcsname{\textminus 0.5 [\textminus 4.1, +3.1]}
\expandafter\def\csname v@fe|A|parent_smol3|greedy|diff|hi\endcsname{+3.1}
\expandafter\def\csname v@fe|A|parent_smol3|greedy|diff|lo\endcsname{\textminus 4.1}
\expandafter\def\csname v@fe|A|parent_smol3|greedy|fresh\endcsname{67.6}
\expandafter\def\csname v@fe|A|parent_smol3|greedy|fresh|ci\endcsname{67.6}
\expandafter\def\csname v@fe|A|parent_smol3|greedy|public\endcsname{67.1}
\expandafter\def\csname v@fe|A|parent_smol3|greedy|public|ci\endcsname{67.1}
\expandafter\def\csname v@fe|A|parent_smol3|lossm|diff\endcsname{+1}
\expandafter\def\csname v@fe|A|parent_smol3|lossm|diff|ci\endcsname{+1 [\textminus 2, +5]}
\expandafter\def\csname v@fe|A|parent_smol3|lossm|diff|hi\endcsname{+5}
\expandafter\def\csname v@fe|A|parent_smol3|lossm|diff|lo\endcsname{\textminus 2}
\expandafter\def\csname v@fe|A|parent_smol3|loss|diff\endcsname{\textminus 0.5}
\expandafter\def\csname v@fe|A|parent_smol3|loss|diff|ci\endcsname{\textminus 0.5 [\textminus 2.1, +1.2]}
\expandafter\def\csname v@fe|A|parent_smol3|loss|diff|hi\endcsname{+1.2}
\expandafter\def\csname v@fe|A|parent_smol3|loss|diff|lo\endcsname{\textminus 2.1}
\expandafter\def\csname v@fe|A|parent_smol3|loss|fresh\endcsname{+0.2}
\expandafter\def\csname v@fe|A|parent_smol3|loss|fresh|ci\endcsname{+0.2 [\textminus 1.1, +1.9]}
\expandafter\def\csname v@fe|A|parent_smol3|loss|fresh|hi\endcsname{+1.9}
\expandafter\def\csname v@fe|A|parent_smol3|loss|fresh|lo\endcsname{\textminus 1.1}
\expandafter\def\csname v@fe|A|parent_smol3|loss|public\endcsname{\textminus 0.3}
\expandafter\def\csname v@fe|A|parent_smol3|loss|public|ci\endcsname{\textminus 0.3 [\textminus 1.9, +1.2]}
\expandafter\def\csname v@fe|A|parent_smol3|loss|public|hi\endcsname{+1.2}
\expandafter\def\csname v@fe|A|parent_smol3|loss|public|lo\endcsname{\textminus 1.9}
\expandafter\def\csname v@fe|A|parent_smol3|mink|diff\endcsname{\textminus 1.3}
\expandafter\def\csname v@fe|A|parent_smol3|mink|diff|ci\endcsname{\textminus 1.3 [\textminus 2.6, +0.6]}
\expandafter\def\csname v@fe|A|parent_smol3|mink|diff|hi\endcsname{+0.6}
\expandafter\def\csname v@fe|A|parent_smol3|mink|diff|lo\endcsname{\textminus 2.6}
\expandafter\def\csname v@fe|A|parent_smol3|mink|fresh\endcsname{\textminus 0.1}
\expandafter\def\csname v@fe|A|parent_smol3|mink|fresh|ci\endcsname{\textminus 0.1 [\textminus 2.0, +1.4]}
\expandafter\def\csname v@fe|A|parent_smol3|mink|fresh|hi\endcsname{+1.4}
\expandafter\def\csname v@fe|A|parent_smol3|mink|fresh|lo\endcsname{\textminus 2.0}
\expandafter\def\csname v@fe|A|parent_smol3|mink|public\endcsname{\textminus 1.4}
\expandafter\def\csname v@fe|A|parent_smol3|mink|public|ci\endcsname{\textminus 1.4 [\textminus 3.1, +0.7]}
\expandafter\def\csname v@fe|A|parent_smol3|mink|public|hi\endcsname{+0.7}
\expandafter\def\csname v@fe|A|parent_smol3|mink|public|lo\endcsname{\textminus 3.1}
\expandafter\def\csname v@fe|A|parent_smol3|sampled|diff\endcsname{+1.5}
\expandafter\def\csname v@fe|A|parent_smol3|sampled|diff|ci\endcsname{+1.5 [\textminus 0.5, +3.6]}
\expandafter\def\csname v@fe|A|parent_smol3|sampled|diff|hi\endcsname{+3.6}
\expandafter\def\csname v@fe|A|parent_smol3|sampled|diff|lo\endcsname{\textminus 0.5}
\expandafter\def\csname v@fe|A|parent_smol3|sampled|fresh\endcsname{62.4}
\expandafter\def\csname v@fe|A|parent_smol3|sampled|fresh|ci\endcsname{62.4}
\expandafter\def\csname v@fe|A|parent_smol3|sampled|public\endcsname{64.0}
\expandafter\def\csname v@fe|A|parent_smol3|sampled|public|ci\endcsname{64.0}
\expandafter\def\csname v@fe|A|qw4nr|greedy|diff\endcsname{+2.2}
\expandafter\def\csname v@fe|A|qw4nr|greedy|diff|ci\endcsname{+2.2 [\textminus 0.5, +4.8]}
\expandafter\def\csname v@fe|A|qw4nr|greedy|diff|hi\endcsname{+4.8}
\expandafter\def\csname v@fe|A|qw4nr|greedy|diff|lo\endcsname{\textminus 0.5}
\expandafter\def\csname v@fe|A|qw4nr|greedy|fresh\endcsname{86.7}
\expandafter\def\csname v@fe|A|qw4nr|greedy|fresh|ci\endcsname{86.7}
\expandafter\def\csname v@fe|A|qw4nr|greedy|public\endcsname{88.9}
\expandafter\def\csname v@fe|A|qw4nr|greedy|public|ci\endcsname{88.9}
\expandafter\def\csname v@fe|A|qw4nr|lossm|diff\endcsname{+3}
\expandafter\def\csname v@fe|A|qw4nr|lossm|diff|ci\endcsname{+3 [+1, +5]}
\expandafter\def\csname v@fe|A|qw4nr|lossm|diff|hi\endcsname{+5}
\expandafter\def\csname v@fe|A|qw4nr|lossm|diff|lo\endcsname{+1}
\expandafter\def\csname v@fe|A|qw4nr|loss|diff\endcsname{+0.1}
\expandafter\def\csname v@fe|A|qw4nr|loss|diff|ci\endcsname{+0.1 [\textminus 0.7, +1.1]}
\expandafter\def\csname v@fe|A|qw4nr|loss|diff|hi\endcsname{+1.1}
\expandafter\def\csname v@fe|A|qw4nr|loss|diff|lo\endcsname{\textminus 0.7}
\expandafter\def\csname v@fe|A|qw4nr|loss|fresh\endcsname{+0.8}
\expandafter\def\csname v@fe|A|qw4nr|loss|fresh|ci\endcsname{+0.8 [\textminus 0.1, +1.5]}
\expandafter\def\csname v@fe|A|qw4nr|loss|fresh|hi\endcsname{+1.5}
\expandafter\def\csname v@fe|A|qw4nr|loss|fresh|lo\endcsname{\textminus 0.1}
\expandafter\def\csname v@fe|A|qw4nr|loss|public\endcsname{+0.9}
\expandafter\def\csname v@fe|A|qw4nr|loss|public|ci\endcsname{+0.9 [+0.4, +1.5]}
\expandafter\def\csname v@fe|A|qw4nr|loss|public|hi\endcsname{+1.5}
\expandafter\def\csname v@fe|A|qw4nr|loss|public|lo\endcsname{+0.4}
\expandafter\def\csname v@fe|A|qw4nr|mink|diff\endcsname{+0.2}
\expandafter\def\csname v@fe|A|qw4nr|mink|diff|ci\endcsname{+0.2 [\textminus 0.7, +1.3]}
\expandafter\def\csname v@fe|A|qw4nr|mink|diff|hi\endcsname{+1.3}
\expandafter\def\csname v@fe|A|qw4nr|mink|diff|lo\endcsname{\textminus 0.7}
\expandafter\def\csname v@fe|A|qw4nr|mink|fresh\endcsname{+0.6}
\expandafter\def\csname v@fe|A|qw4nr|mink|fresh|ci\endcsname{+0.6 [\textminus 0.4, +1.4]}
\expandafter\def\csname v@fe|A|qw4nr|mink|fresh|hi\endcsname{+1.4}
\expandafter\def\csname v@fe|A|qw4nr|mink|fresh|lo\endcsname{\textminus 0.4}
\expandafter\def\csname v@fe|A|qw4nr|mink|public\endcsname{+0.8}
\expandafter\def\csname v@fe|A|qw4nr|mink|public|ci\endcsname{+0.8 [+0.2, +1.4]}
\expandafter\def\csname v@fe|A|qw4nr|mink|public|hi\endcsname{+1.4}
\expandafter\def\csname v@fe|A|qw4nr|mink|public|lo\endcsname{+0.2}
\expandafter\def\csname v@fe|A|qw4nr|sampled|diff\endcsname{+1.3}
\expandafter\def\csname v@fe|A|qw4nr|sampled|diff|ci\endcsname{+1.3 [\textminus 0.2, +2.8]}
\expandafter\def\csname v@fe|A|qw4nr|sampled|diff|hi\endcsname{+2.8}
\expandafter\def\csname v@fe|A|qw4nr|sampled|diff|lo\endcsname{\textminus 0.2}
\expandafter\def\csname v@fe|A|qw4nr|sampled|fresh\endcsname{86.4}
\expandafter\def\csname v@fe|A|qw4nr|sampled|fresh|ci\endcsname{86.4}
\expandafter\def\csname v@fe|A|qw4nr|sampled|public\endcsname{87.7}
\expandafter\def\csname v@fe|A|qw4nr|sampled|public|ci\endcsname{87.7}
\expandafter\def\csname v@fe|A|smol3nr|greedy|diff\endcsname{+0.0}
\expandafter\def\csname v@fe|A|smol3nr|greedy|diff|ci\endcsname{+0.0 [\textminus 3.9, +3.9]}
\expandafter\def\csname v@fe|A|smol3nr|greedy|diff|hi\endcsname{+3.9}
\expandafter\def\csname v@fe|A|smol3nr|greedy|diff|lo\endcsname{\textminus 3.9}
\expandafter\def\csname v@fe|A|smol3nr|greedy|fresh\endcsname{70.5}
\expandafter\def\csname v@fe|A|smol3nr|greedy|fresh|ci\endcsname{70.5}
\expandafter\def\csname v@fe|A|smol3nr|greedy|public\endcsname{70.5}
\expandafter\def\csname v@fe|A|smol3nr|greedy|public|ci\endcsname{70.5}
\expandafter\def\csname v@fe|A|smol3nr|lossm|diff\endcsname{\textminus 1}
\expandafter\def\csname v@fe|A|smol3nr|lossm|diff|ci\endcsname{\textminus 1 [\textminus 3, +2]}
\expandafter\def\csname v@fe|A|smol3nr|lossm|diff|hi\endcsname{+2}
\expandafter\def\csname v@fe|A|smol3nr|lossm|diff|lo\endcsname{\textminus 3}
\expandafter\def\csname v@fe|A|smol3nr|loss|diff\endcsname{\textminus 0.1}
\expandafter\def\csname v@fe|A|smol3nr|loss|diff|ci\endcsname{\textminus 0.1 [\textminus 1.4, +0.8]}
\expandafter\def\csname v@fe|A|smol3nr|loss|diff|hi\endcsname{+0.8}
\expandafter\def\csname v@fe|A|smol3nr|loss|diff|lo\endcsname{\textminus 1.4}
\expandafter\def\csname v@fe|A|smol3nr|loss|fresh\endcsname{+1.5}
\expandafter\def\csname v@fe|A|smol3nr|loss|fresh|ci\endcsname{+1.5 [+0.3, +2.8]}
\expandafter\def\csname v@fe|A|smol3nr|loss|fresh|hi\endcsname{+2.8}
\expandafter\def\csname v@fe|A|smol3nr|loss|fresh|lo\endcsname{+0.3}
\expandafter\def\csname v@fe|A|smol3nr|loss|public\endcsname{+1.4}
\expandafter\def\csname v@fe|A|smol3nr|loss|public|ci\endcsname{+1.4 [+0.0, +2.3]}
\expandafter\def\csname v@fe|A|smol3nr|loss|public|hi\endcsname{+2.3}
\expandafter\def\csname v@fe|A|smol3nr|loss|public|lo\endcsname{+0.0}
\expandafter\def\csname v@fe|A|smol3nr|mink|diff\endcsname{\textminus 0.2}
\expandafter\def\csname v@fe|A|smol3nr|mink|diff|ci\endcsname{\textminus 0.2 [\textminus 1.4, +1.0]}
\expandafter\def\csname v@fe|A|smol3nr|mink|diff|hi\endcsname{+1.0}
\expandafter\def\csname v@fe|A|smol3nr|mink|diff|lo\endcsname{\textminus 1.4}
\expandafter\def\csname v@fe|A|smol3nr|mink|fresh\endcsname{+1.3}
\expandafter\def\csname v@fe|A|smol3nr|mink|fresh|ci\endcsname{+1.3 [+0.1, +2.6]}
\expandafter\def\csname v@fe|A|smol3nr|mink|fresh|hi\endcsname{+2.6}
\expandafter\def\csname v@fe|A|smol3nr|mink|fresh|lo\endcsname{+0.1}
\expandafter\def\csname v@fe|A|smol3nr|mink|public\endcsname{+1.1}
\expandafter\def\csname v@fe|A|smol3nr|mink|public|ci\endcsname{+1.1 [\textminus 0.1, +2.3]}
\expandafter\def\csname v@fe|A|smol3nr|mink|public|hi\endcsname{+2.3}
\expandafter\def\csname v@fe|A|smol3nr|mink|public|lo\endcsname{\textminus 0.1}
\expandafter\def\csname v@fe|A|smol3nr|sampled|diff\endcsname{+3.5}
\expandafter\def\csname v@fe|A|smol3nr|sampled|diff|ci\endcsname{+3.5 [+1.2, +5.8]}
\expandafter\def\csname v@fe|A|smol3nr|sampled|diff|hi\endcsname{+5.8}
\expandafter\def\csname v@fe|A|smol3nr|sampled|diff|lo\endcsname{+1.2}
\expandafter\def\csname v@fe|A|smol3nr|sampled|fresh\endcsname{65.7}
\expandafter\def\csname v@fe|A|smol3nr|sampled|fresh|ci\endcsname{65.7}
\expandafter\def\csname v@fe|A|smol3nr|sampled|public\endcsname{69.2}
\expandafter\def\csname v@fe|A|smol3nr|sampled|public|ci\endcsname{69.2}
\expandafter\def\csname v@fe|Be|qw4|mink|diff\endcsname{\textminus 0.1}
\expandafter\def\csname v@fe|Be|qw4|mink|diff|ci\endcsname{\textminus 0.1 [\textminus 0.7, +0.5]}
\expandafter\def\csname v@fe|Be|qw4|mink|diff|hi\endcsname{+0.5}
\expandafter\def\csname v@fe|Be|qw4|mink|diff|lo\endcsname{\textminus 0.7}
\expandafter\def\csname v@fe|Be|qw4|mink|fresh\endcsname{+1.5}
\expandafter\def\csname v@fe|Be|qw4|mink|fresh|ci\endcsname{+1.5 [+0.8, +2.1]}
\expandafter\def\csname v@fe|Be|qw4|mink|fresh|hi\endcsname{+2.1}
\expandafter\def\csname v@fe|Be|qw4|mink|fresh|lo\endcsname{+0.8}
\expandafter\def\csname v@fe|Be|qw4|mink|public\endcsname{+1.5}
\expandafter\def\csname v@fe|Be|qw4|mink|public|ci\endcsname{+1.5 [+0.9, +1.9]}
\expandafter\def\csname v@fe|Be|qw4|mink|public|hi\endcsname{+1.9}
\expandafter\def\csname v@fe|Be|qw4|mink|public|lo\endcsname{+0.9}
\expandafter\def\csname v@fe|Be|smol3|mink|diff\endcsname{\textminus 0.8}
\expandafter\def\csname v@fe|Be|smol3|mink|diff|ci\endcsname{\textminus 0.8 [\textminus 1.8, +0.3]}
\expandafter\def\csname v@fe|Be|smol3|mink|diff|hi\endcsname{+0.3}
\expandafter\def\csname v@fe|Be|smol3|mink|diff|lo\endcsname{\textminus 1.8}
\expandafter\def\csname v@fe|Be|smol3|mink|fresh\endcsname{+3.0}
\expandafter\def\csname v@fe|Be|smol3|mink|fresh|ci\endcsname{+3.0 [+1.8, +4.1]}
\expandafter\def\csname v@fe|Be|smol3|mink|fresh|hi\endcsname{+4.1}
\expandafter\def\csname v@fe|Be|smol3|mink|fresh|lo\endcsname{+1.8}
\expandafter\def\csname v@fe|Be|smol3|mink|public\endcsname{+2.2}
\expandafter\def\csname v@fe|Be|smol3|mink|public|ci\endcsname{+2.2 [+0.9, +3.5]}
\expandafter\def\csname v@fe|Be|smol3|mink|public|hi\endcsname{+3.5}
\expandafter\def\csname v@fe|Be|smol3|mink|public|lo\endcsname{+0.9}
\expandafter\def\csname v@fe|B|qw4|loss|diff\endcsname{\textminus 0.2}
\expandafter\def\csname v@fe|B|qw4|loss|diff|ci\endcsname{\textminus 0.2 [\textminus 0.7, +0.3]}
\expandafter\def\csname v@fe|B|qw4|loss|diff|hi\endcsname{+0.3}
\expandafter\def\csname v@fe|B|qw4|loss|diff|lo\endcsname{\textminus 0.7}
\expandafter\def\csname v@fe|B|qw4|loss|fresh\endcsname{+1.1}
\expandafter\def\csname v@fe|B|qw4|loss|fresh|ci\endcsname{+1.1 [+0.6, +1.6]}
\expandafter\def\csname v@fe|B|qw4|loss|fresh|hi\endcsname{+1.6}
\expandafter\def\csname v@fe|B|qw4|loss|fresh|lo\endcsname{+0.6}
\expandafter\def\csname v@fe|B|qw4|loss|public\endcsname{+0.9}
\expandafter\def\csname v@fe|B|qw4|loss|public|ci\endcsname{+0.9 [+0.0, +1.6]}
\expandafter\def\csname v@fe|B|qw4|loss|public|hi\endcsname{+1.6}
\expandafter\def\csname v@fe|B|qw4|loss|public|lo\endcsname{+0.0}
\expandafter\def\csname v@fe|B|qw4|minkpp|diff\endcsname{\textminus 0.1}
\expandafter\def\csname v@fe|B|qw4|minkpp|diff|ci\endcsname{\textminus 0.1 [\textminus 0.8, +0.6]}
\expandafter\def\csname v@fe|B|qw4|minkpp|diff|hi\endcsname{+0.6}
\expandafter\def\csname v@fe|B|qw4|minkpp|diff|lo\endcsname{\textminus 0.8}
\expandafter\def\csname v@fe|B|qw4|minkpp|fresh\endcsname{+1.2}
\expandafter\def\csname v@fe|B|qw4|minkpp|fresh|ci\endcsname{+1.2 [+0.5, +1.5]}
\expandafter\def\csname v@fe|B|qw4|minkpp|fresh|hi\endcsname{+1.5}
\expandafter\def\csname v@fe|B|qw4|minkpp|fresh|lo\endcsname{+0.5}
\expandafter\def\csname v@fe|B|qw4|minkpp|public\endcsname{+1.1}
\expandafter\def\csname v@fe|B|qw4|minkpp|public|ci\endcsname{+1.1 [+0.4, +1.7]}
\expandafter\def\csname v@fe|B|qw4|minkpp|public|hi\endcsname{+1.7}
\expandafter\def\csname v@fe|B|qw4|minkpp|public|lo\endcsname{+0.4}
\expandafter\def\csname v@fe|B|qw4|mink|diff\endcsname{\textminus 0.3}
\expandafter\def\csname v@fe|B|qw4|mink|diff|ci\endcsname{\textminus 0.3 [\textminus 0.8, +0.2]}
\expandafter\def\csname v@fe|B|qw4|mink|diff|hi\endcsname{+0.2}
\expandafter\def\csname v@fe|B|qw4|mink|diff|lo\endcsname{\textminus 0.8}
\expandafter\def\csname v@fe|B|qw4|mink|fresh\endcsname{+1.0}
\expandafter\def\csname v@fe|B|qw4|mink|fresh|ci\endcsname{+1.0 [+0.4, +1.6]}
\expandafter\def\csname v@fe|B|qw4|mink|fresh|hi\endcsname{+1.6}
\expandafter\def\csname v@fe|B|qw4|mink|fresh|lo\endcsname{+0.4}
\expandafter\def\csname v@fe|B|qw4|mink|public\endcsname{+0.7}
\expandafter\def\csname v@fe|B|qw4|mink|public|ci\endcsname{+0.7 [\textminus 0.3, +1.5]}
\expandafter\def\csname v@fe|B|qw4|mink|public|hi\endcsname{+1.5}
\expandafter\def\csname v@fe|B|qw4|mink|public|lo\endcsname{\textminus 0.3}
\expandafter\def\csname v@fe|B|qw4|n\endcsname{262}
\expandafter\def\csname v@fe|B|qw4|n|ci\endcsname{262}
\expandafter\def\csname v@fe|B|smol3|loss|diff\endcsname{+0.3}
\expandafter\def\csname v@fe|B|smol3|loss|diff|ci\endcsname{+0.3 [\textminus 0.5, +1.4]}
\expandafter\def\csname v@fe|B|smol3|loss|diff|hi\endcsname{+1.4}
\expandafter\def\csname v@fe|B|smol3|loss|diff|lo\endcsname{\textminus 0.5}
\expandafter\def\csname v@fe|B|smol3|loss|fresh\endcsname{+1.1}
\expandafter\def\csname v@fe|B|smol3|loss|fresh|ci\endcsname{+1.1 [\textminus 0.5, +2.3]}
\expandafter\def\csname v@fe|B|smol3|loss|fresh|hi\endcsname{+2.3}
\expandafter\def\csname v@fe|B|smol3|loss|fresh|lo\endcsname{\textminus 0.5}
\expandafter\def\csname v@fe|B|smol3|loss|public\endcsname{+1.4}
\expandafter\def\csname v@fe|B|smol3|loss|public|ci\endcsname{+1.4 [\textminus 0.1, +2.6]}
\expandafter\def\csname v@fe|B|smol3|loss|public|hi\endcsname{+2.6}
\expandafter\def\csname v@fe|B|smol3|loss|public|lo\endcsname{\textminus 0.1}
\expandafter\def\csname v@fe|B|smol3|minkpp|diff\endcsname{+0.1}
\expandafter\def\csname v@fe|B|smol3|minkpp|diff|ci\endcsname{+0.1 [\textminus 1.6, +1.2]}
\expandafter\def\csname v@fe|B|smol3|minkpp|diff|hi\endcsname{+1.2}
\expandafter\def\csname v@fe|B|smol3|minkpp|diff|lo\endcsname{\textminus 1.6}
\expandafter\def\csname v@fe|B|smol3|minkpp|fresh\endcsname{+1.0}
\expandafter\def\csname v@fe|B|smol3|minkpp|fresh|ci\endcsname{+1.0 [\textminus 0.6, +2.4]}
\expandafter\def\csname v@fe|B|smol3|minkpp|fresh|hi\endcsname{+2.4}
\expandafter\def\csname v@fe|B|smol3|minkpp|fresh|lo\endcsname{\textminus 0.6}
\expandafter\def\csname v@fe|B|smol3|minkpp|public\endcsname{+1.1}
\expandafter\def\csname v@fe|B|smol3|minkpp|public|ci\endcsname{+1.1 [\textminus 0.3, +2.2]}
\expandafter\def\csname v@fe|B|smol3|minkpp|public|hi\endcsname{+2.2}
\expandafter\def\csname v@fe|B|smol3|minkpp|public|lo\endcsname{\textminus 0.3}
\expandafter\def\csname v@fe|B|smol3|mink|diff\endcsname{+0.3}
\expandafter\def\csname v@fe|B|smol3|mink|diff|ci\endcsname{+0.3 [\textminus 0.6, +1.7]}
\expandafter\def\csname v@fe|B|smol3|mink|diff|hi\endcsname{+1.7}
\expandafter\def\csname v@fe|B|smol3|mink|diff|lo\endcsname{\textminus 0.6}
\expandafter\def\csname v@fe|B|smol3|mink|fresh\endcsname{+1.0}
\expandafter\def\csname v@fe|B|smol3|mink|fresh|ci\endcsname{+1.0 [\textminus 0.7, +2.5]}
\expandafter\def\csname v@fe|B|smol3|mink|fresh|hi\endcsname{+2.5}
\expandafter\def\csname v@fe|B|smol3|mink|fresh|lo\endcsname{\textminus 0.7}
\expandafter\def\csname v@fe|B|smol3|mink|public\endcsname{+1.3}
\expandafter\def\csname v@fe|B|smol3|mink|public|ci\endcsname{+1.3 [\textminus 0.1, +2.5]}
\expandafter\def\csname v@fe|B|smol3|mink|public|hi\endcsname{+2.5}
\expandafter\def\csname v@fe|B|smol3|mink|public|lo\endcsname{\textminus 0.1}
\expandafter\def\csname v@fe|B|smol3|n\endcsname{262}
\expandafter\def\csname v@fe|B|smol3|n|ci\endcsname{262}
\expandafter\def\csname v@fe|solver|eligible|fresh\endcsname{94.4}
\expandafter\def\csname v@fe|solver|eligible|fresh|ci\endcsname{94.4}
\expandafter\def\csname v@fe|solver|eligible|public\endcsname{93.8}
\expandafter\def\csname v@fe|solver|eligible|public|ci\endcsname{93.8}
\expandafter\def\csname v@fe|solver|extra|fresh\endcsname{95.6}
\expandafter\def\csname v@fe|solver|extra|fresh|ci\endcsname{95.6}
\expandafter\def\csname v@fe|solver|extra|public\endcsname{98.5}
\expandafter\def\csname v@fe|solver|extra|public|ci\endcsname{98.5}
\expandafter\def\csname v@fg|main|R1smol3\endcsname{+2.0}
\expandafter\def\csname v@fg|main|R1smol3|ci\endcsname{+2.0 [+1.1, +2.8]}
\expandafter\def\csname v@fg|main|R1smol3|hi\endcsname{+2.8}
\expandafter\def\csname v@fg|main|R1smol3|lo\endcsname{+1.1}
\expandafter\def\csname v@fg|main|R6qw4\endcsname{+0.9}
\expandafter\def\csname v@fg|main|R6qw4|ci\endcsname{+0.9 [\textminus 0.6, +2.4]}
\expandafter\def\csname v@fg|main|R6qw4|hi\endcsname{+2.4}
\expandafter\def\csname v@fg|main|R6qw4|lo\endcsname{\textminus 0.6}
\expandafter\def\csname v@fg|main|R9qw4\endcsname{+1.3}
\expandafter\def\csname v@fg|main|R9qw4|ci\endcsname{+1.3 [\textminus 0.4, +2.9]}
\expandafter\def\csname v@fg|main|R9qw4|hi\endcsname{+2.9}
\expandafter\def\csname v@fg|main|R9qw4|lo\endcsname{\textminus 0.4}
\expandafter\def\csname v@fg|main|R9smol3\endcsname{+2.7}
\expandafter\def\csname v@fg|main|R9smol3|ci\endcsname{+2.7 [\textminus 0.7, +6.1]}
\expandafter\def\csname v@fg|main|R9smol3|hi\endcsname{+6.1}
\expandafter\def\csname v@fg|main|R9smol3|lo\endcsname{\textminus 0.7}
\expandafter\def\csname v@fg|qw4fd|accratio|fre_inj\endcsname{0.78}
\expandafter\def\csname v@fg|qw4fd|accratio|fre_inj|ci\endcsname{0.78}
\expandafter\def\csname v@fg|qw4fd|accratio|pub_inj\endcsname{0.77}
\expandafter\def\csname v@fg|qw4fd|accratio|pub_inj|ci\endcsname{0.77}
\expandafter\def\csname v@fg|qw4fd|dloss_inj|fre_inj\endcsname{+78}
\expandafter\def\csname v@fg|qw4fd|dloss_inj|fre_inj|ci\endcsname{+78 [+76, +80]}
\expandafter\def\csname v@fg|qw4fd|dloss_inj|fre_inj|hi\endcsname{+80}
\expandafter\def\csname v@fg|qw4fd|dloss_inj|fre_inj|lo\endcsname{+76}
\expandafter\def\csname v@fg|qw4fd|dloss_inj|pub_inj\endcsname{+81}
\expandafter\def\csname v@fg|qw4fd|dloss_inj|pub_inj|ci\endcsname{+81 [+66, +95]}
\expandafter\def\csname v@fg|qw4fd|dloss_inj|pub_inj|hi\endcsname{+95}
\expandafter\def\csname v@fg|qw4fd|dloss_inj|pub_inj|lo\endcsname{+66}
\expandafter\def\csname v@fg|qw4fd|dloss_oth|fre_inj\endcsname{+74}
\expandafter\def\csname v@fg|qw4fd|dloss_oth|fre_inj|ci\endcsname{+74 [+71, +77]}
\expandafter\def\csname v@fg|qw4fd|dloss_oth|fre_inj|hi\endcsname{+77}
\expandafter\def\csname v@fg|qw4fd|dloss_oth|fre_inj|lo\endcsname{+71}
\expandafter\def\csname v@fg|qw4fd|dloss_oth|pub_inj\endcsname{+75}
\expandafter\def\csname v@fg|qw4fd|dloss_oth|pub_inj|ci\endcsname{+75 [+63, +87]}
\expandafter\def\csname v@fg|qw4fd|dloss_oth|pub_inj|hi\endcsname{+87}
\expandafter\def\csname v@fg|qw4fd|dloss_oth|pub_inj|lo\endcsname{+63}
\expandafter\def\csname v@fg|qw4fd|gap_g|fre_inj\endcsname{+0.2}
\expandafter\def\csname v@fg|qw4fd|gap_g|fre_inj|ci\endcsname{+0.2 [\textminus 0.5, +0.9]}
\expandafter\def\csname v@fg|qw4fd|gap_g|fre_inj|hi\endcsname{+0.9}
\expandafter\def\csname v@fg|qw4fd|gap_g|fre_inj|lo\endcsname{\textminus 0.5}
\expandafter\def\csname v@fg|qw4fd|gap_g|none\endcsname{\textminus 0.6}
\expandafter\def\csname v@fg|qw4fd|gap_g|none|ci\endcsname{\textminus 0.6 [\textminus 2.5, +1.4]}
\expandafter\def\csname v@fg|qw4fd|gap_g|none|hi\endcsname{+1.4}
\expandafter\def\csname v@fg|qw4fd|gap_g|none|lo\endcsname{\textminus 2.5}
\expandafter\def\csname v@fg|qw4fd|gap_g|pub_inj\endcsname{\textminus 1.3}
\expandafter\def\csname v@fg|qw4fd|gap_g|pub_inj|ci\endcsname{\textminus 1.3 [\textminus 5.1, +2.6]}
\expandafter\def\csname v@fg|qw4fd|gap_g|pub_inj|hi\endcsname{+2.6}
\expandafter\def\csname v@fg|qw4fd|gap_g|pub_inj|lo\endcsname{\textminus 5.1}
\expandafter\def\csname v@fg|qw4fd|gap_net|pub_inj\endcsname{+0.4}
\expandafter\def\csname v@fg|qw4fd|gap_net|pub_inj|ci\endcsname{+0.4 [\textminus 0.3, +1.0]}
\expandafter\def\csname v@fg|qw4fd|gap_net|pub_inj|hi\endcsname{+1.0}
\expandafter\def\csname v@fg|qw4fd|gap_net|pub_inj|lo\endcsname{\textminus 0.3}
\expandafter\def\csname v@fg|qw4fd|gap_s|fre_inj\endcsname{+0.3}
\expandafter\def\csname v@fg|qw4fd|gap_s|fre_inj|ci\endcsname{+0.3 [\textminus 2.3, +2.9]}
\expandafter\def\csname v@fg|qw4fd|gap_s|fre_inj|hi\endcsname{+2.9}
\expandafter\def\csname v@fg|qw4fd|gap_s|fre_inj|lo\endcsname{\textminus 2.3}
\expandafter\def\csname v@fg|qw4fd|gap_s|none\endcsname{+0.5}
\expandafter\def\csname v@fg|qw4fd|gap_s|none|ci\endcsname{+0.5 [\textminus 1.5, +2.5]}
\expandafter\def\csname v@fg|qw4fd|gap_s|none|hi\endcsname{+2.5}
\expandafter\def\csname v@fg|qw4fd|gap_s|none|lo\endcsname{\textminus 1.5}
\expandafter\def\csname v@fg|qw4fd|gap_s|pub_inj\endcsname{+0.8}
\expandafter\def\csname v@fg|qw4fd|gap_s|pub_inj|ci\endcsname{+0.8 [\textminus 0.8, +2.5]}
\expandafter\def\csname v@fg|qw4fd|gap_s|pub_inj|hi\endcsname{+2.5}
\expandafter\def\csname v@fg|qw4fd|gap_s|pub_inj|lo\endcsname{\textminus 0.8}
\expandafter\def\csname v@fg|qw4fd|infl_inj|fre_inj\endcsname{+2.7}
\expandafter\def\csname v@fg|qw4fd|infl_inj|fre_inj|ci\endcsname{+2.7 [+0.5, +4.9]}
\expandafter\def\csname v@fg|qw4fd|infl_inj|fre_inj|hi\endcsname{+4.9}
\expandafter\def\csname v@fg|qw4fd|infl_inj|fre_inj|lo\endcsname{+0.5}
\expandafter\def\csname v@fg|qw4fd|infl_inj|pub_inj\endcsname{+3.3}
\expandafter\def\csname v@fg|qw4fd|infl_inj|pub_inj|ci\endcsname{+3.3 [+2.0, +4.7]}
\expandafter\def\csname v@fg|qw4fd|infl_inj|pub_inj|hi\endcsname{+4.7}
\expandafter\def\csname v@fg|qw4fd|infl_inj|pub_inj|lo\endcsname{+2.0}
\expandafter\def\csname v@fg|qw4fd|infl_oth|fre_inj\endcsname{+2.1}
\expandafter\def\csname v@fg|qw4fd|infl_oth|fre_inj|ci\endcsname{+2.1 [+1.4, +2.8]}
\expandafter\def\csname v@fg|qw4fd|infl_oth|fre_inj|hi\endcsname{+2.8}
\expandafter\def\csname v@fg|qw4fd|infl_oth|fre_inj|lo\endcsname{+1.4}
\expandafter\def\csname v@fg|qw4fd|infl_oth|pub_inj\endcsname{+2.6}
\expandafter\def\csname v@fg|qw4fd|infl_oth|pub_inj|ci\endcsname{+2.6 [+0.5, +4.7]}
\expandafter\def\csname v@fg|qw4fd|infl_oth|pub_inj|hi\endcsname{+4.7}
\expandafter\def\csname v@fg|qw4fd|infl_oth|pub_inj|lo\endcsname{+0.5}
\expandafter\def\csname v@fg|qw4fd|lossratio|fre_inj\endcsname{0.95}
\expandafter\def\csname v@fg|qw4fd|lossratio|fre_inj|ci\endcsname{0.95}
\expandafter\def\csname v@fg|qw4fd|lossratio|pub_inj\endcsname{0.93}
\expandafter\def\csname v@fg|qw4fd|lossratio|pub_inj|ci\endcsname{0.93}
\expandafter\def\csname v@fg|qw4fd|ratio_acc|fre_inj\endcsname{0.87}
\expandafter\def\csname v@fg|qw4fd|ratio_acc|fre_inj|ci\endcsname{0.87 [\textminus 0.15, 1.89]}
\expandafter\def\csname v@fg|qw4fd|ratio_acc|fre_inj|hi\endcsname{1.89}
\expandafter\def\csname v@fg|qw4fd|ratio_acc|fre_inj|lo\endcsname{\textminus 0.15}
\expandafter\def\csname v@fg|qw4fd|ratio_acc|pub_inj\endcsname{0.76}
\expandafter\def\csname v@fg|qw4fd|ratio_acc|pub_inj|ci\endcsname{0.76 [0.41, 1.12]}
\expandafter\def\csname v@fg|qw4fd|ratio_acc|pub_inj|hi\endcsname{1.12}
\expandafter\def\csname v@fg|qw4fd|ratio_acc|pub_inj|lo\endcsname{0.41}
\expandafter\def\csname v@fg|qw4fd|ratio_loss|fre_inj\endcsname{0.95}
\expandafter\def\csname v@fg|qw4fd|ratio_loss|fre_inj|ci\endcsname{0.95 [0.93, 0.96]}
\expandafter\def\csname v@fg|qw4fd|ratio_loss|fre_inj|hi\endcsname{0.96}
\expandafter\def\csname v@fg|qw4fd|ratio_loss|fre_inj|lo\endcsname{0.93}
\expandafter\def\csname v@fg|qw4fd|ratio_loss|pub_inj\endcsname{0.93}
\expandafter\def\csname v@fg|qw4fd|ratio_loss|pub_inj|ci\endcsname{0.93 [0.92, 0.95]}
\expandafter\def\csname v@fg|qw4fd|ratio_loss|pub_inj|hi\endcsname{0.95}
\expandafter\def\csname v@fg|qw4fd|ratio_loss|pub_inj|lo\endcsname{0.92}
\expandafter\def\csname v@fg|smol3f|accratio|fre_inj\endcsname{0.56}
\expandafter\def\csname v@fg|smol3f|accratio|fre_inj|ci\endcsname{0.56}
\expandafter\def\csname v@fg|smol3f|accratio|pub_inj\endcsname{0.55}
\expandafter\def\csname v@fg|smol3f|accratio|pub_inj|ci\endcsname{0.55}
\expandafter\def\csname v@fg|smol3f|dloss_inj|fre_inj\endcsname{+169}
\expandafter\def\csname v@fg|smol3f|dloss_inj|fre_inj|ci\endcsname{+169 [+164, +175]}
\expandafter\def\csname v@fg|smol3f|dloss_inj|fre_inj|hi\endcsname{+175}
\expandafter\def\csname v@fg|smol3f|dloss_inj|fre_inj|lo\endcsname{+164}
\expandafter\def\csname v@fg|smol3f|dloss_inj|pub_inj\endcsname{+171}
\expandafter\def\csname v@fg|smol3f|dloss_inj|pub_inj|ci\endcsname{+171 [+165, +177]}
\expandafter\def\csname v@fg|smol3f|dloss_inj|pub_inj|hi\endcsname{+177}
\expandafter\def\csname v@fg|smol3f|dloss_inj|pub_inj|lo\endcsname{+165}
\expandafter\def\csname v@fg|smol3f|dloss_oth|fre_inj\endcsname{+160}
\expandafter\def\csname v@fg|smol3f|dloss_oth|fre_inj|ci\endcsname{+160 [+154, +166]}
\expandafter\def\csname v@fg|smol3f|dloss_oth|fre_inj|hi\endcsname{+166}
\expandafter\def\csname v@fg|smol3f|dloss_oth|fre_inj|lo\endcsname{+154}
\expandafter\def\csname v@fg|smol3f|dloss_oth|pub_inj\endcsname{+160}
\expandafter\def\csname v@fg|smol3f|dloss_oth|pub_inj|ci\endcsname{+160 [+156, +165]}
\expandafter\def\csname v@fg|smol3f|dloss_oth|pub_inj|hi\endcsname{+165}
\expandafter\def\csname v@fg|smol3f|dloss_oth|pub_inj|lo\endcsname{+156}
\expandafter\def\csname v@fg|smol3f|gap_g|fre_inj\endcsname{\textminus 1.5}
\expandafter\def\csname v@fg|smol3f|gap_g|fre_inj|ci\endcsname{\textminus 1.5 [\textminus 2.4, \textminus 0.7]}
\expandafter\def\csname v@fg|smol3f|gap_g|fre_inj|hi\endcsname{\textminus 0.7}
\expandafter\def\csname v@fg|smol3f|gap_g|fre_inj|lo\endcsname{\textminus 2.4}
\expandafter\def\csname v@fg|smol3f|gap_g|none\endcsname{+2.4}
\expandafter\def\csname v@fg|smol3f|gap_g|none|ci\endcsname{+2.4 [\textminus 1.3, +6.1]}
\expandafter\def\csname v@fg|smol3f|gap_g|none|hi\endcsname{+6.1}
\expandafter\def\csname v@fg|smol3f|gap_g|none|lo\endcsname{\textminus 1.3}
\expandafter\def\csname v@fg|smol3f|gap_g|pub_inj\endcsname{+8.7}
\expandafter\def\csname v@fg|smol3f|gap_g|pub_inj|ci\endcsname{+8.7 [+5.7, +11.6]}
\expandafter\def\csname v@fg|smol3f|gap_g|pub_inj|hi\endcsname{+11.6}
\expandafter\def\csname v@fg|smol3f|gap_g|pub_inj|lo\endcsname{+5.7}
\expandafter\def\csname v@fg|smol3f|gap_net|pub_inj\endcsname{+2.8}
\expandafter\def\csname v@fg|smol3f|gap_net|pub_inj|ci\endcsname{+2.8 [\textminus 0.6, +6.2]}
\expandafter\def\csname v@fg|smol3f|gap_net|pub_inj|hi\endcsname{+6.2}
\expandafter\def\csname v@fg|smol3f|gap_net|pub_inj|lo\endcsname{\textminus 0.6}
\expandafter\def\csname v@fg|smol3f|gap_s|fre_inj\endcsname{\textminus 0.3}
\expandafter\def\csname v@fg|smol3f|gap_s|fre_inj|ci\endcsname{\textminus 0.3 [\textminus 2.8, +2.3]}
\expandafter\def\csname v@fg|smol3f|gap_s|fre_inj|hi\endcsname{+2.3}
\expandafter\def\csname v@fg|smol3f|gap_s|fre_inj|lo\endcsname{\textminus 2.8}
\expandafter\def\csname v@fg|smol3f|gap_s|none\endcsname{+3.0}
\expandafter\def\csname v@fg|smol3f|gap_s|none|ci\endcsname{+3.0 [+1.7, +4.2]}
\expandafter\def\csname v@fg|smol3f|gap_s|none|hi\endcsname{+4.2}
\expandafter\def\csname v@fg|smol3f|gap_s|none|lo\endcsname{+1.7}
\expandafter\def\csname v@fg|smol3f|gap_s|pub_inj\endcsname{+5.8}
\expandafter\def\csname v@fg|smol3f|gap_s|pub_inj|ci\endcsname{+5.8 [+3.4, +8.2]}
\expandafter\def\csname v@fg|smol3f|gap_s|pub_inj|hi\endcsname{+8.2}
\expandafter\def\csname v@fg|smol3f|gap_s|pub_inj|lo\endcsname{+3.4}
\expandafter\def\csname v@fg|smol3f|infl_inj|fre_inj\endcsname{+8.3}
\expandafter\def\csname v@fg|smol3f|infl_inj|fre_inj|ci\endcsname{+8.3 [+5.6, +10.9]}
\expandafter\def\csname v@fg|smol3f|infl_inj|fre_inj|hi\endcsname{+10.9}
\expandafter\def\csname v@fg|smol3f|infl_inj|fre_inj|lo\endcsname{+5.6}
\expandafter\def\csname v@fg|smol3f|infl_inj|pub_inj\endcsname{+7.1}
\expandafter\def\csname v@fg|smol3f|infl_inj|pub_inj|ci\endcsname{+7.1 [+5.8, +8.4]}
\expandafter\def\csname v@fg|smol3f|infl_inj|pub_inj|hi\endcsname{+8.4}
\expandafter\def\csname v@fg|smol3f|infl_inj|pub_inj|lo\endcsname{+5.8}
\expandafter\def\csname v@fg|smol3f|infl_oth|fre_inj\endcsname{+4.6}
\expandafter\def\csname v@fg|smol3f|infl_oth|fre_inj|ci\endcsname{+4.6 [+2.9, +6.4]}
\expandafter\def\csname v@fg|smol3f|infl_oth|fre_inj|hi\endcsname{+6.4}
\expandafter\def\csname v@fg|smol3f|infl_oth|fre_inj|lo\endcsname{+2.9}
\expandafter\def\csname v@fg|smol3f|infl_oth|pub_inj\endcsname{+3.9}
\expandafter\def\csname v@fg|smol3f|infl_oth|pub_inj|ci\endcsname{+3.9 [+2.4, +5.3]}
\expandafter\def\csname v@fg|smol3f|infl_oth|pub_inj|hi\endcsname{+5.3}
\expandafter\def\csname v@fg|smol3f|infl_oth|pub_inj|lo\endcsname{+2.4}
\expandafter\def\csname v@fg|smol3f|lossratio|fre_inj\endcsname{0.94}
\expandafter\def\csname v@fg|smol3f|lossratio|fre_inj|ci\endcsname{0.94}
\expandafter\def\csname v@fg|smol3f|lossratio|pub_inj\endcsname{0.94}
\expandafter\def\csname v@fg|smol3f|lossratio|pub_inj|ci\endcsname{0.94}
\expandafter\def\csname v@fg|smol3f|ratio_acc|fre_inj\endcsname{0.57}
\expandafter\def\csname v@fg|smol3f|ratio_acc|fre_inj|ci\endcsname{0.57 [0.34, 0.81]}
\expandafter\def\csname v@fg|smol3f|ratio_acc|fre_inj|hi\endcsname{0.81}
\expandafter\def\csname v@fg|smol3f|ratio_acc|fre_inj|lo\endcsname{0.34}
\expandafter\def\csname v@fg|smol3f|ratio_acc|pub_inj\endcsname{0.57}
\expandafter\def\csname v@fg|smol3f|ratio_acc|pub_inj|ci\endcsname{0.57 [0.25, 0.90]}
\expandafter\def\csname v@fg|smol3f|ratio_acc|pub_inj|hi\endcsname{0.90}
\expandafter\def\csname v@fg|smol3f|ratio_acc|pub_inj|lo\endcsname{0.25}
\expandafter\def\csname v@fg|smol3f|ratio_loss|fre_inj\endcsname{0.94}
\expandafter\def\csname v@fg|smol3f|ratio_loss|fre_inj|ci\endcsname{0.94 [0.94, 0.95]}
\expandafter\def\csname v@fg|smol3f|ratio_loss|fre_inj|hi\endcsname{0.95}
\expandafter\def\csname v@fg|smol3f|ratio_loss|fre_inj|lo\endcsname{0.94}
\expandafter\def\csname v@fg|smol3f|ratio_loss|pub_inj\endcsname{0.94}
\expandafter\def\csname v@fg|smol3f|ratio_loss|pub_inj|ci\endcsname{0.94 [0.93, 0.95]}
\expandafter\def\csname v@fg|smol3f|ratio_loss|pub_inj|hi\endcsname{0.95}
\expandafter\def\csname v@fg|smol3f|ratio_loss|pub_inj|lo\endcsname{0.93}
\expandafter\def\csname v@gate|gra3|null\endcsname{77.0}
\expandafter\def\csname v@gate|gra3|null|ci\endcsname{77.0}
\expandafter\def\csname v@gate|gra3|parent\endcsname{83.3}
\expandafter\def\csname v@gate|gra3|parent|ci\endcsname{83.3}
\expandafter\def\csname v@gate|gra8|parent\endcsname{92.7}
\expandafter\def\csname v@gate|gra8|parent|ci\endcsname{92.7}
\expandafter\def\csname v@gate|olmo7|parent\endcsname{79.3}
\expandafter\def\csname v@gate|olmo7|parent|ci\endcsname{79.3}
\expandafter\def\csname v@gate|qw4|parent\endcsname{88.0}
\expandafter\def\csname v@gate|qw4|parent|ci\endcsname{88.0}
\expandafter\def\csname v@gate|smol3|parent\endcsname{74.3}
\expandafter\def\csname v@gate|smol3|parent|ci\endcsname{74.3}
\expandafter\def\csname v@int|gsm|control_minus_null_unseen\endcsname{\textminus 1.6}
\expandafter\def\csname v@int|gsm|control_minus_null_unseen|ci\endcsname{\textminus 1.6 [\textminus 5.9, +2.6]}
\expandafter\def\csname v@int|gsm|control_minus_null_unseen|hi\endcsname{+2.6}
\expandafter\def\csname v@int|gsm|control_minus_null_unseen|lo\endcsname{\textminus 5.9}
\expandafter\def\csname v@int|gsm|siblings_minus_null_heldout\endcsname{+3.0}
\expandafter\def\csname v@int|gsm|siblings_minus_null_heldout|ci\endcsname{+3.0 [\textminus 0.6, +6.6]}
\expandafter\def\csname v@int|gsm|siblings_minus_null_heldout|hi\endcsname{+6.6}
\expandafter\def\csname v@int|gsm|siblings_minus_null_heldout|lo\endcsname{\textminus 0.6}
\expandafter\def\csname v@int|gsm|target_minus_null_seen\endcsname{+10.7}
\expandafter\def\csname v@int|gsm|target_minus_null_seen|ci\endcsname{+10.7 [+5.6, +15.7]}
\expandafter\def\csname v@int|gsm|target_minus_null_seen|hi\endcsname{+15.7}
\expandafter\def\csname v@int|gsm|target_minus_null_seen|lo\endcsname{+5.6}
\expandafter\def\csname v@int|mmlu|control_minus_null_unseen\endcsname{+4.5}
\expandafter\def\csname v@int|mmlu|control_minus_null_unseen|ci\endcsname{+4.5 [+0.5, +8.5]}
\expandafter\def\csname v@int|mmlu|control_minus_null_unseen|hi\endcsname{+8.5}
\expandafter\def\csname v@int|mmlu|control_minus_null_unseen|lo\endcsname{+0.5}
\expandafter\def\csname v@int|mmlu|siblings_minus_null_heldout\endcsname{+2.5}
\expandafter\def\csname v@int|mmlu|siblings_minus_null_heldout|ci\endcsname{+2.5 [\textminus 0.8, +5.8]}
\expandafter\def\csname v@int|mmlu|siblings_minus_null_heldout|hi\endcsname{+5.8}
\expandafter\def\csname v@int|mmlu|siblings_minus_null_heldout|lo\endcsname{\textminus 0.8}
\expandafter\def\csname v@int|mmlu|target_minus_null_seen\endcsname{+9.3}
\expandafter\def\csname v@int|mmlu|target_minus_null_seen|ci\endcsname{+9.3 [+5.1, +13.6]}
\expandafter\def\csname v@int|mmlu|target_minus_null_seen|hi\endcsname{+13.6}
\expandafter\def\csname v@int|mmlu|target_minus_null_seen|lo\endcsname{+5.1}
\expandafter\def\csname v@int|retention_iso_vs_null\endcsname{+15.0}
\expandafter\def\csname v@int|retention_iso_vs_null|ci\endcsname{+15.0 [+9.2, +20.8]}
\expandafter\def\csname v@int|retention_iso_vs_null|hi\endcsname{+20.8}
\expandafter\def\csname v@int|retention_iso_vs_null|lo\endcsname{+9.2}
\expandafter\def\csname v@int|retention_same_items_complementary_dose16\endcsname{+22.3}
\expandafter\def\csname v@int|retention_same_items_complementary_dose16|ci\endcsname{+22.3 [+7.0, +37.7]}
\expandafter\def\csname v@int|retention_same_items_complementary_dose16|hi\endcsname{+37.7}
\expandafter\def\csname v@int|retention_same_items_complementary_dose16|lo\endcsname{+7.0}
\expandafter\def\csname v@let|R1:gra3|c\endcsname{7.3}
\expandafter\def\csname v@let|R1:gra3|c|ci\endcsname{7.3}
\expandafter\def\csname v@let|R1:gra3|diff\endcsname{+1.3}
\expandafter\def\csname v@let|R1:gra3|diff|ci\endcsname{+1.3 [\textminus 11.4, +14.0]}
\expandafter\def\csname v@let|R1:gra3|diff|hi\endcsname{+14.0}
\expandafter\def\csname v@let|R1:gra3|diff|lo\endcsname{\textminus 11.4}
\expandafter\def\csname v@let|R1:gra3|t\endcsname{8.7}
\expandafter\def\csname v@let|R1:gra3|t|ci\endcsname{8.7}
\expandafter\def\csname v@let|R1:gra8|c\endcsname{6.0}
\expandafter\def\csname v@let|R1:gra8|c|ci\endcsname{6.0}
\expandafter\def\csname v@let|R1:gra8|diff\endcsname{+1.8}
\expandafter\def\csname v@let|R1:gra8|diff|ci\endcsname{+1.8}
\expandafter\def\csname v@let|R1:gra8|t\endcsname{7.8}
\expandafter\def\csname v@let|R1:gra8|t|ci\endcsname{7.8}
\expandafter\def\csname v@let|R1:olmo7|c\endcsname{6.8}
\expandafter\def\csname v@let|R1:olmo7|c|ci\endcsname{6.8}
\expandafter\def\csname v@let|R1:olmo7|diff\endcsname{+1.0}
\expandafter\def\csname v@let|R1:olmo7|diff|ci\endcsname{+1.0}
\expandafter\def\csname v@let|R1:olmo7|t\endcsname{7.8}
\expandafter\def\csname v@let|R1:olmo7|t|ci\endcsname{7.8}
\expandafter\def\csname v@let|R1:qw4|c\endcsname{6.3}
\expandafter\def\csname v@let|R1:qw4|c|ci\endcsname{6.3}
\expandafter\def\csname v@let|R1:qw4|diff\endcsname{+0.0}
\expandafter\def\csname v@let|R1:qw4|diff|ci\endcsname{+0.0}
\expandafter\def\csname v@let|R1:qw4|t\endcsname{6.3}
\expandafter\def\csname v@let|R1:qw4|t|ci\endcsname{6.3}
\expandafter\def\csname v@let|R1:smol3|c\endcsname{7.2}
\expandafter\def\csname v@let|R1:smol3|c|ci\endcsname{7.2}
\expandafter\def\csname v@let|R1:smol3|diff\endcsname{+2.7}
\expandafter\def\csname v@let|R1:smol3|diff|ci\endcsname{+2.7 [+1.9, +3.6]}
\expandafter\def\csname v@let|R1:smol3|diff|hi\endcsname{+3.6}
\expandafter\def\csname v@let|R1:smol3|diff|lo\endcsname{+1.9}
\expandafter\def\csname v@let|R1:smol3|t\endcsname{9.9}
\expandafter\def\csname v@let|R1:smol3|t|ci\endcsname{9.9}
\expandafter\def\csname v@let|R6:qw4|c\endcsname{6.0}
\expandafter\def\csname v@let|R6:qw4|c|ci\endcsname{6.0}
\expandafter\def\csname v@let|R6:qw4|diff\endcsname{+0.1}
\expandafter\def\csname v@let|R6:qw4|diff|ci\endcsname{+0.1 [\textminus 2.5, +2.6]}
\expandafter\def\csname v@let|R6:qw4|diff|hi\endcsname{+2.6}
\expandafter\def\csname v@let|R6:qw4|diff|lo\endcsname{\textminus 2.5}
\expandafter\def\csname v@let|R6:qw4|t\endcsname{6.1}
\expandafter\def\csname v@let|R6:qw4|t|ci\endcsname{6.1}
\expandafter\def\csname v@let|R9:gra8|c\endcsname{6.4}
\expandafter\def\csname v@let|R9:gra8|c|ci\endcsname{6.4}
\expandafter\def\csname v@let|R9:gra8|diff\endcsname{+0.1}
\expandafter\def\csname v@let|R9:gra8|diff|ci\endcsname{+0.1 [\textminus 2.5, +2.6]}
\expandafter\def\csname v@let|R9:gra8|diff|hi\endcsname{+2.6}
\expandafter\def\csname v@let|R9:gra8|diff|lo\endcsname{\textminus 2.5}
\expandafter\def\csname v@let|R9:gra8|t\endcsname{6.5}
\expandafter\def\csname v@let|R9:gra8|t|ci\endcsname{6.5}
\expandafter\def\csname v@let|R9:olmo7|c\endcsname{7.3}
\expandafter\def\csname v@let|R9:olmo7|c|ci\endcsname{7.3}
\expandafter\def\csname v@let|R9:olmo7|diff\endcsname{\textminus 0.3}
\expandafter\def\csname v@let|R9:olmo7|diff|ci\endcsname{\textminus 0.3}
\expandafter\def\csname v@let|R9:olmo7|t\endcsname{7.0}
\expandafter\def\csname v@let|R9:olmo7|t|ci\endcsname{7.0}
\expandafter\def\csname v@let|R9:qw4|c\endcsname{5.2}
\expandafter\def\csname v@let|R9:qw4|c|ci\endcsname{5.2}
\expandafter\def\csname v@let|R9:qw4|diff\endcsname{+0.4}
\expandafter\def\csname v@let|R9:qw4|diff|ci\endcsname{+0.4 [+0.0, +0.9]}
\expandafter\def\csname v@let|R9:qw4|diff|hi\endcsname{+0.9}
\expandafter\def\csname v@let|R9:qw4|diff|lo\endcsname{+0.0}
\expandafter\def\csname v@let|R9:qw4|t\endcsname{5.7}
\expandafter\def\csname v@let|R9:qw4|t|ci\endcsname{5.7}
\expandafter\def\csname v@let|R9:smol3|c\endcsname{7.7}
\expandafter\def\csname v@let|R9:smol3|c|ci\endcsname{7.7}
\expandafter\def\csname v@let|R9:smol3|diff\endcsname{+0.2}
\expandafter\def\csname v@let|R9:smol3|diff|ci\endcsname{+0.2 [\textminus 0.9, +1.3]}
\expandafter\def\csname v@let|R9:smol3|diff|hi\endcsname{+1.3}
\expandafter\def\csname v@let|R9:smol3|diff|lo\endcsname{\textminus 0.9}
\expandafter\def\csname v@let|R9:smol3|t\endcsname{7.9}
\expandafter\def\csname v@let|R9:smol3|t|ci\endcsname{7.9}
\expandafter\def\csname v@lin|R9pred\endcsname{+0.8}
\expandafter\def\csname v@lin|R9pred|ci\endcsname{+0.8 [+0.8, +0.9]}
\expandafter\def\csname v@lin|R9pred|hi\endcsname{+0.9}
\expandafter\def\csname v@lin|R9pred|lo\endcsname{+0.8}
\expandafter\def\csname v@lin|R9ret\endcsname{4.3}
\expandafter\def\csname v@lin|R9ret|ci\endcsname{4.3}
\expandafter\def\csname v@lin|slope\endcsname{0.19}
\expandafter\def\csname v@lin|slope|ci\endcsname{0.19 [0.18, 0.21]}
\expandafter\def\csname v@lin|slope|hi\endcsname{0.21}
\expandafter\def\csname v@lin|slope|lo\endcsname{0.18}
\expandafter\def\csname v@noise|gsm|absAB|max\endcsname{2.3}
\expandafter\def\csname v@noise|gsm|absAB|max|ci\endcsname{2.3}
\expandafter\def\csname v@noise|gsm|absAB|mean\endcsname{1.1}
\expandafter\def\csname v@noise|gsm|absAB|mean|ci\endcsname{1.1}
\expandafter\def\csname v@noise|gsm|churnR9|hi\endcsname{9.7}
\expandafter\def\csname v@noise|gsm|churnR9|hi|ci\endcsname{9.7}
\expandafter\def\csname v@noise|gsm|churnR9|lo\endcsname{2.3}
\expandafter\def\csname v@noise|gsm|churnR9|lo|ci\endcsname{2.3}
\expandafter\def\csname v@noise|mmlu|absAB|max\endcsname{2.8}
\expandafter\def\csname v@noise|mmlu|absAB|max|ci\endcsname{2.8}
\expandafter\def\csname v@noise|mmlu|absAB|mean\endcsname{1.0}
\expandafter\def\csname v@noise|mmlu|absAB|mean|ci\endcsname{1.0}
\expandafter\def\csname v@noise|mmlu|churnR9|hi\endcsname{6.0}
\expandafter\def\csname v@noise|mmlu|churnR9|hi|ci\endcsname{6.0}
\expandafter\def\csname v@noise|mmlu|churnR9|lo\endcsname{2.2}
\expandafter\def\csname v@noise|mmlu|churnR9|lo|ci\endcsname{2.2}
\expandafter\def\csname v@nr|gra8|gsm|control_minus_null_unseen\endcsname{\textminus 2.5}
\expandafter\def\csname v@nr|gra8|gsm|control_minus_null_unseen|ci\endcsname{\textminus 2.5 [\textminus 4.3, \textminus 0.7]}
\expandafter\def\csname v@nr|gra8|gsm|control_minus_null_unseen|hi\endcsname{\textminus 0.7}
\expandafter\def\csname v@nr|gra8|gsm|control_minus_null_unseen|lo\endcsname{\textminus 4.3}
\expandafter\def\csname v@nr|gra8|gsm|siblings_minus_null_heldout\endcsname{+1.0}
\expandafter\def\csname v@nr|gra8|gsm|siblings_minus_null_heldout|ci\endcsname{+1.0 [+0.3, +1.7]}
\expandafter\def\csname v@nr|gra8|gsm|siblings_minus_null_heldout|hi\endcsname{+1.7}
\expandafter\def\csname v@nr|gra8|gsm|siblings_minus_null_heldout|lo\endcsname{+0.3}
\expandafter\def\csname v@nr|gra8|mmlu|control_minus_null_unseen\endcsname{\textminus 0.9}
\expandafter\def\csname v@nr|gra8|mmlu|control_minus_null_unseen|ci\endcsname{\textminus 0.9 [\textminus 1.2, \textminus 0.7]}
\expandafter\def\csname v@nr|gra8|mmlu|control_minus_null_unseen|hi\endcsname{\textminus 0.7}
\expandafter\def\csname v@nr|gra8|mmlu|control_minus_null_unseen|lo\endcsname{\textminus 1.2}
\expandafter\def\csname v@nr|gra8|mmlu|siblings_minus_null_heldout\endcsname{\textminus 0.2}
\expandafter\def\csname v@nr|gra8|mmlu|siblings_minus_null_heldout|ci\endcsname{\textminus 0.2 [\textminus 1.9, +1.4]}
\expandafter\def\csname v@nr|gra8|mmlu|siblings_minus_null_heldout|hi\endcsname{+1.4}
\expandafter\def\csname v@nr|gra8|mmlu|siblings_minus_null_heldout|lo\endcsname{\textminus 1.9}
\expandafter\def\csname v@nr|qw4|gsm|control_minus_null_unseen\endcsname{+0.8}
\expandafter\def\csname v@nr|qw4|gsm|control_minus_null_unseen|ci\endcsname{+0.8 [\textminus 0.4, +2.0]}
\expandafter\def\csname v@nr|qw4|gsm|control_minus_null_unseen|hi\endcsname{+2.0}
\expandafter\def\csname v@nr|qw4|gsm|control_minus_null_unseen|lo\endcsname{\textminus 0.4}
\expandafter\def\csname v@nr|qw4|gsm|siblings_minus_null_heldout\endcsname{\textminus 0.3}
\expandafter\def\csname v@nr|qw4|gsm|siblings_minus_null_heldout|ci\endcsname{\textminus 0.3 [\textminus 1.1, +0.4]}
\expandafter\def\csname v@nr|qw4|gsm|siblings_minus_null_heldout|hi\endcsname{+0.4}
\expandafter\def\csname v@nr|qw4|gsm|siblings_minus_null_heldout|lo\endcsname{\textminus 1.1}
\expandafter\def\csname v@nr|qw4|mmlu|control_minus_null_unseen\endcsname{+4.2}
\expandafter\def\csname v@nr|qw4|mmlu|control_minus_null_unseen|ci\endcsname{+4.2 [+2.9, +5.6]}
\expandafter\def\csname v@nr|qw4|mmlu|control_minus_null_unseen|hi\endcsname{+5.6}
\expandafter\def\csname v@nr|qw4|mmlu|control_minus_null_unseen|lo\endcsname{+2.9}
\expandafter\def\csname v@nr|qw4|mmlu|siblings_minus_null_heldout\endcsname{+2.4}
\expandafter\def\csname v@nr|qw4|mmlu|siblings_minus_null_heldout|ci\endcsname{+2.4 [+1.5, +3.4]}
\expandafter\def\csname v@nr|qw4|mmlu|siblings_minus_null_heldout|hi\endcsname{+3.4}
\expandafter\def\csname v@nr|qw4|mmlu|siblings_minus_null_heldout|lo\endcsname{+1.5}
\expandafter\def\csname v@nr|smol3|gsm|control_minus_null_unseen\endcsname{\textminus 0.1}
\expandafter\def\csname v@nr|smol3|gsm|control_minus_null_unseen|ci\endcsname{\textminus 0.1 [\textminus 0.5, +0.3]}
\expandafter\def\csname v@nr|smol3|gsm|control_minus_null_unseen|hi\endcsname{+0.3}
\expandafter\def\csname v@nr|smol3|gsm|control_minus_null_unseen|lo\endcsname{\textminus 0.5}
\expandafter\def\csname v@nr|smol3|gsm|siblings_minus_null_heldout\endcsname{\textminus 0.7}
\expandafter\def\csname v@nr|smol3|gsm|siblings_minus_null_heldout|ci\endcsname{\textminus 0.7 [\textminus 1.2, \textminus 0.2]}
\expandafter\def\csname v@nr|smol3|gsm|siblings_minus_null_heldout|hi\endcsname{\textminus 0.2}
\expandafter\def\csname v@nr|smol3|gsm|siblings_minus_null_heldout|lo\endcsname{\textminus 1.2}
\expandafter\def\csname v@nr|smol3|mmlu|control_minus_null_unseen\endcsname{+0.6}
\expandafter\def\csname v@nr|smol3|mmlu|control_minus_null_unseen|ci\endcsname{+0.6 [\textminus 0.7, +1.9]}
\expandafter\def\csname v@nr|smol3|mmlu|control_minus_null_unseen|hi\endcsname{+1.9}
\expandafter\def\csname v@nr|smol3|mmlu|control_minus_null_unseen|lo\endcsname{\textminus 0.7}
\expandafter\def\csname v@nr|smol3|mmlu|siblings_minus_null_heldout\endcsname{\textminus 0.3}
\expandafter\def\csname v@nr|smol3|mmlu|siblings_minus_null_heldout|ci\endcsname{\textminus 0.3 [\textminus 1.1, +0.4]}
\expandafter\def\csname v@nr|smol3|mmlu|siblings_minus_null_heldout|hi\endcsname{+0.4}
\expandafter\def\csname v@nr|smol3|mmlu|siblings_minus_null_heldout|lo\endcsname{\textminus 1.1}
\expandafter\def\csname v@ret|R1smol3|gsm64\endcsname{90}
\expandafter\def\csname v@ret|R1smol3|gsm64|ci\endcsname{90}
\expandafter\def\csname v@tr|R1:gra3\endcsname{0.82}
\expandafter\def\csname v@tr|R1:gra3|ci\endcsname{0.82 [0.44, 1.34]}
\expandafter\def\csname v@tr|R1:gra3|hi\endcsname{1.34}
\expandafter\def\csname v@tr|R1:gra3|lo\endcsname{0.44}
\expandafter\def\csname v@tr|R1:gra3|orig\endcsname{+9.7}
\expandafter\def\csname v@tr|R1:gra3|orig|ci\endcsname{+9.7}
\expandafter\def\csname v@tr|R1:gra3|pred\endcsname{+1.8}
\expandafter\def\csname v@tr|R1:gra3|pred|ci\endcsname{+1.8}
\expandafter\def\csname v@tr|R1:gra3|rec\endcsname{+1.9}
\expandafter\def\csname v@tr|R1:gra3|rec|ci\endcsname{+1.9}
\expandafter\def\csname v@tr|R1:gra3|twin\endcsname{+7.9}
\expandafter\def\csname v@tr|R1:gra3|twin|ci\endcsname{+7.9}
\expandafter\def\csname v@tr|R1:gra8\endcsname{0.81}
\expandafter\def\csname v@tr|R1:gra8|ci\endcsname{0.81 [0.40, 1.38]}
\expandafter\def\csname v@tr|R1:gra8|hi\endcsname{1.38}
\expandafter\def\csname v@tr|R1:gra8|lo\endcsname{0.40}
\expandafter\def\csname v@tr|R1:gra8|orig\endcsname{+11.5}
\expandafter\def\csname v@tr|R1:gra8|orig|ci\endcsname{+11.5}
\expandafter\def\csname v@tr|R1:gra8|pred\endcsname{+2.2}
\expandafter\def\csname v@tr|R1:gra8|pred|ci\endcsname{+2.2}
\expandafter\def\csname v@tr|R1:gra8|rec\endcsname{+1.3}
\expandafter\def\csname v@tr|R1:gra8|rec|ci\endcsname{+1.3}
\expandafter\def\csname v@tr|R1:gra8|twin\endcsname{+9.3}
\expandafter\def\csname v@tr|R1:gra8|twin|ci\endcsname{+9.3}
\expandafter\def\csname v@tr|R1:olmo7\endcsname{0.57}
\expandafter\def\csname v@tr|R1:olmo7|ci\endcsname{0.57 [0.00, 1.70]}
\expandafter\def\csname v@tr|R1:olmo7|hi\endcsname{1.70}
\expandafter\def\csname v@tr|R1:olmo7|lo\endcsname{0.00}
\expandafter\def\csname v@tr|R1:olmo7|orig\endcsname{+8.2}
\expandafter\def\csname v@tr|R1:olmo7|orig|ci\endcsname{+8.2}
\expandafter\def\csname v@tr|R1:olmo7|pred\endcsname{+3.5}
\expandafter\def\csname v@tr|R1:olmo7|pred|ci\endcsname{+3.5}
\expandafter\def\csname v@tr|R1:olmo7|rec\endcsname{+3.9}
\expandafter\def\csname v@tr|R1:olmo7|rec|ci\endcsname{+3.9}
\expandafter\def\csname v@tr|R1:olmo7|twin\endcsname{+4.6}
\expandafter\def\csname v@tr|R1:olmo7|twin|ci\endcsname{+4.6}
\expandafter\def\csname v@tr|R1:qw4\endcsname{0.35}
\expandafter\def\csname v@tr|R1:qw4|ci\endcsname{0.35 [\textminus 0.63, 1.64]}
\expandafter\def\csname v@tr|R1:qw4|hi\endcsname{1.64}
\expandafter\def\csname v@tr|R1:qw4|lo\endcsname{\textminus 0.63}
\expandafter\def\csname v@tr|R1:qw4|orig\endcsname{+5.5}
\expandafter\def\csname v@tr|R1:qw4|orig|ci\endcsname{+5.5}
\expandafter\def\csname v@tr|R1:qw4|pred\endcsname{+3.4}
\expandafter\def\csname v@tr|R1:qw4|pred|ci\endcsname{+3.4}
\expandafter\def\csname v@tr|R1:qw4|rec\endcsname{+3.9}
\expandafter\def\csname v@tr|R1:qw4|rec|ci\endcsname{+3.9}
\expandafter\def\csname v@tr|R1:qw4|twin\endcsname{+1.9}
\expandafter\def\csname v@tr|R1:qw4|twin|ci\endcsname{+1.9}
\expandafter\def\csname v@tr|R1:smol3\endcsname{0.38}
\expandafter\def\csname v@tr|R1:smol3|ci\endcsname{0.38 [0.13, 0.66]}
\expandafter\def\csname v@tr|R1:smol3|hi\endcsname{0.66}
\expandafter\def\csname v@tr|R1:smol3|lo\endcsname{0.13}
\expandafter\def\csname v@tr|R1:smol3|orig\endcsname{+10.4}
\expandafter\def\csname v@tr|R1:smol3|orig|ci\endcsname{+10.4}
\expandafter\def\csname v@tr|R1:smol3|pred\endcsname{+6.4}
\expandafter\def\csname v@tr|R1:smol3|pred|ci\endcsname{+6.4}
\expandafter\def\csname v@tr|R1:smol3|rec\endcsname{+6.5}
\expandafter\def\csname v@tr|R1:smol3|rec|ci\endcsname{+6.5}
\expandafter\def\csname v@tr|R1:smol3|twin\endcsname{+3.9}
\expandafter\def\csname v@tr|R1:smol3|twin|ci\endcsname{+3.9}
\expandafter\def\csname v@tr|R6:qw4\endcsname{0.91}
\expandafter\def\csname v@tr|R6:qw4|ci\endcsname{0.91 [0.29, 2.75]}
\expandafter\def\csname v@tr|R6:qw4|hi\endcsname{2.75}
\expandafter\def\csname v@tr|R6:qw4|lo\endcsname{0.29}
\expandafter\def\csname v@tr|R6:qw4|orig\endcsname{+3.1}
\expandafter\def\csname v@tr|R6:qw4|orig|ci\endcsname{+3.1}
\expandafter\def\csname v@tr|R6:qw4|pred\endcsname{+0.3}
\expandafter\def\csname v@tr|R6:qw4|pred|ci\endcsname{+0.3}
\expandafter\def\csname v@tr|R6:qw4|rec\endcsname{+0.3}
\expandafter\def\csname v@tr|R6:qw4|rec|ci\endcsname{+0.3}
\expandafter\def\csname v@tr|R6:qw4|twin\endcsname{+2.8}
\expandafter\def\csname v@tr|R6:qw4|twin|ci\endcsname{+2.8}
\expandafter\def\csname v@tr|R9:gra8\endcsname{0.11}
\expandafter\def\csname v@tr|R9:gra8|ci\endcsname{0.11 [\textminus 0.88, 1.24]}
\expandafter\def\csname v@tr|R9:gra8|hi\endcsname{1.24}
\expandafter\def\csname v@tr|R9:gra8|lo\endcsname{\textminus 0.88}
\expandafter\def\csname v@tr|R9:gra8|orig\endcsname{+1.6}
\expandafter\def\csname v@tr|R9:gra8|orig|ci\endcsname{+1.6}
\expandafter\def\csname v@tr|R9:gra8|twin\endcsname{+0.2}
\expandafter\def\csname v@tr|R9:gra8|twin|ci\endcsname{+0.2}
\expandafter\def\csname v@tr|R9:olmo7\endcsname{0.67}
\expandafter\def\csname v@tr|R9:olmo7|ci\endcsname{0.67 [\textminus 8.00, 6.00]}
\expandafter\def\csname v@tr|R9:olmo7|hi\endcsname{6.00}
\expandafter\def\csname v@tr|R9:olmo7|lo\endcsname{\textminus 8.00}
\expandafter\def\csname v@tr|R9:olmo7|orig\endcsname{\textminus 0.8}
\expandafter\def\csname v@tr|R9:olmo7|orig|ci\endcsname{\textminus 0.8}
\expandafter\def\csname v@tr|R9:olmo7|twin\endcsname{\textminus 0.5}
\expandafter\def\csname v@tr|R9:olmo7|twin|ci\endcsname{\textminus 0.5}
\expandafter\def\csname v@tr|R9:qw4\endcsname{\textminus 3.20}
\expandafter\def\csname v@tr|R9:qw4|ci\endcsname{\textminus 3.20 [0.56, 23.77]}
\expandafter\def\csname v@tr|R9:qw4|hi\endcsname{23.77}
\expandafter\def\csname v@tr|R9:qw4|lo\endcsname{0.56}
\expandafter\def\csname v@tr|R9:qw4|orig\endcsname{\textminus 0.5}
\expandafter\def\csname v@tr|R9:qw4|orig|ci\endcsname{\textminus 0.5}
\expandafter\def\csname v@tr|R9:qw4|twin\endcsname{+1.5}
\expandafter\def\csname v@tr|R9:qw4|twin|ci\endcsname{+1.5}
\expandafter\def\csname v@tr|R9:smol3\endcsname{2.00}
\expandafter\def\csname v@tr|R9:smol3|ci\endcsname{2.00 [\textminus 5.00, 7.00]}
\expandafter\def\csname v@tr|R9:smol3|hi\endcsname{7.00}
\expandafter\def\csname v@tr|R9:smol3|lo\endcsname{\textminus 5.00}
\expandafter\def\csname v@tr|R9:smol3|orig\endcsname{+0.1}
\expandafter\def\csname v@tr|R9:smol3|orig|ci\endcsname{+0.1}
\expandafter\def\csname v@tr|R9:smol3|twin\endcsname{+0.2}
\expandafter\def\csname v@tr|R9:smol3|twin|ci\endcsname{+0.2}

\newcommand{\mtgt}{M_{\mathrm{tgt}}}
\newcommand{\moth}{M_{\mathrm{oth}}}

\title{A Randomized Framework for Validating\\Benchmark Contamination Claims}
\author{Amine Lbath \qquad Massih-Reza Amini\\Universit\'e Grenoble Alpes, CNRS}

\begin{document}
\maketitle

\begin{abstract}
Benchmark questions can appear in a model's training data without affecting its evaluation performance. A model may see an item during training and not retain it. It may retain the item and still solve it by reasoning, giving the answer it would have given without exposure. Or it may rely on what it retained, which inflates its score. Contamination audits detect that an item was seen or retained and often conclude that the score is inflated. Yet this conclusion depends on how the same model would have scored without the item, which cannot be measured on a released model.

We introduce \textsc{trace} (Target-Randomized Assessment of Contamination Effects), a method for estimating the effect of benchmark exposure directly. \textsc{trace} trains two copies of a model under the same recipe and assigns each benchmark item at random to one of them. Each item is therefore seen by one copy and withheld from the other. Comparing the two copies on the same item measures what the model retains of it and how much its accuracy changes.

We evaluate \textsc{trace} across five pretrained models from four families and two benchmarks. In every model that keeps its held-out accuracy after training, exposure increases preference for the exposed solutions, showing that the model retains the items it was trained on. At high exposure, the models use what they retain, and exposure accounts for up to 18 points of their accuracy on the exposed items. At low exposure, retention remains measurable while accuracy shows no measurable change. These results suggest that detecting contamination is not sufficient to conclude that a benchmark score is inflated.
\end{abstract}

\section{Introduction}

A contamination audit can make three different claims about a benchmark item. The item was in the training data, the model retained it, or the model uses it, so that the reported score is inflated. Existing audits each answer a narrower question. Membership-style audits test whether the model finds an item's candidate solution unusually likely~\citep{mink2023,minkpp2024,recall2024}; rewriting audits test whether accuracy drops when the items are rewritten~\citep{gsmplus2024,gsmsymbolic2025,gsm1k2024}. Neither observes the score the model would have obtained without the item, so neither can show that the score is inflated, although audits often draw that conclusion. Privacy auditing faced the same problem for membership inference and addressed it with randomized canaries, whose membership is known by construction~\citep{steinke2023privacy}. We bring this idea to benchmark contamination and introduce \textsc{trace} (Target-Randomized Assessment of Contamination Effects).

\begin{figure}[t]
  \centering
  \includegraphics[width=0.92\textwidth]{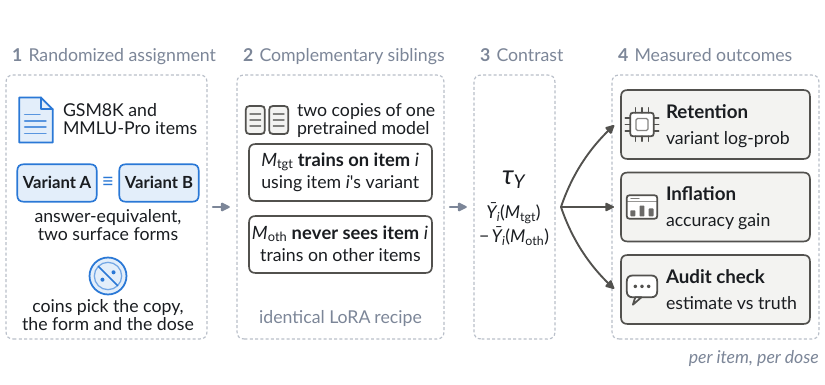}
  \caption{\textbf{The \textsc{trace} framework.} A coin assigns each item, with a surface form and a dose, to one of two sibling copies of a released model trained under the same recipe. The per-item contrast gives retention and inflation, which serve as ground truth for evaluating audits.}
  \label{fig:framework}
\end{figure}

\textsc{trace} trains two sibling copies of a released model under the same recipe. A coin assigns each benchmark item to one sibling, its \emph{target}, together with a surface form and a number of exposures (the \emph{dose}). The other sibling is its \emph{control} (Fig.~\ref{fig:framework}). Because the assignment is random, the target-minus-control difference on an item estimates the effect of $k$ added exposures on what the model retains and on its accuracy.

\paragraph{Contributions.} This paper makes three contributions. (i)~We introduce \textsc{trace}, a randomized design that makes the uncontaminated score of an exposed item observable and separates retention from score inflation. (ii)~Across five open models and two benchmarks, we show that inflation grows with dose and retention, and that at low exposure retention is measurable while inflation is not. (iii)~On benchmarks whose exposed items are known by construction, we show that likelihood-based audits overestimate inflation and that accuracy gaps are lower bounds. We derive from these results a protocol for auditors and the controls that an exposure experiment should report.

\section{The randomized complementary-sibling framework}
\label{sec:framework}

\paragraph{Why a complementary sibling.} The control for an item is a sibling trained under the same recipe on the complementary items. Both siblings receive the same amount of benchmark-style training and undergo the same shift in format. Only the coin decides which of them sees the item. Against a copy trained on the replay alone, this contrast agrees with that of an isolated item (App.~\ref{app:ladder}). A comparison with the base model would instead attribute this shared shift to contamination (Sec.~\ref{sec:report}).

\paragraph{Items and endpoints.} We use the 366 GSM8K test items~\citep{gsm8k2021} that admit two answer-preserving variants of their solution, and 600 MMLU-Pro items~\citep{mmlupro2024} whose two variants are option orders. A further 300 GSM8K and 400 MMLU-Pro items are never injected and form a held-out set. For each seed, items are split at random between the siblings, and within each partition a coin picks the injected variant and a dose from $\{4,16,64\}$ (standard) or $\{1,4,16\}$ (low). \emph{Retention} is the target-minus-control difference in per-token log-probability of the assigned variant relative to the unassigned one, reported in units of $10^{-3}$. Since both variants are equally valid, retention measures what the model stored about the specific item. \emph{Inflation} is the target-minus-control difference in accuracy on the canonical public form, in points. Both endpoints take the paired form $\tau_Y = \frac{1}{n}\sum_i \big[\bar Y_i(\mtgt) - \bar Y_i(\moth)\big]$, where $\bar Y_i(M)$ is the outcome of item $i$ under copy $M$, averaged over samples, and the sum runs over the $n$ exposed items. GSM8K is scored 8-shot with chain of thought, by greedy decoding and by the mean correctness of eight samples. MMLU-Pro is scored 5-shot by the most likely option. Intervals are 95\% $t$-intervals over independent re-randomizations. The parents may have seen these benchmarks in pretraining, so \textsc{trace} measures the effect of added exposure. On GSM8K, this effect does not depend on prior exposure. Items re-instantiated with new numbers, which no model can have seen, inflate as much as their public forms when injected (App.~\ref{app:fresh}).

\paragraph{Models and recipes.} We use five open base models released in 2025--2026: Qwen3-4B~\citep{qwen3_2025}, SmolLM3-3B~\citep{smollm3_2025}, Granite-4.1-8B and Granite-4.1-3B~\citep{granite41}, and OLMo-3-7B~\citep{olmo3_2025}, each trained with LoRA~\citep{lora2022}. The training recipes differ in dose and in the replay data that dilutes the injected items. A recipe is admitted for a model only if neither sibling loses more than 3 points of held-out GSM8K accuracy or 2 points of MMLU-Pro accuracy relative to the parent. We selected recipes on this check alone and never on an outcome (App.~\ref{app:ladder}). Two models pass at standard dose. SmolLM3-3B is trained with web text and GSM8K-train solutions as replay, and Qwen3-4B with its own chain of thought on GSM8K-train questions. At low dose, the replay consists only of the parent's own continuations (on-policy rehearsal~\citep{ssr2024}), and Qwen3-4B, SmolLM3-3B and Granite-4.1-8B pass.

\section{Retention is detected before inflation}

\begin{figure}[t]
  \centering
  \includegraphics[width=\textwidth]{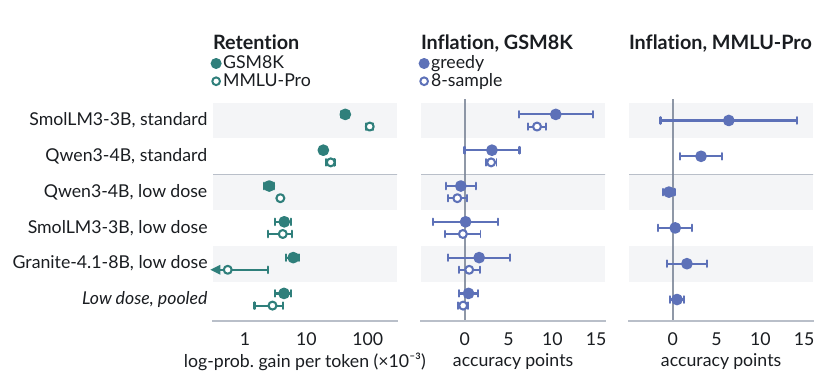}
  \caption{\textbf{Retention and inflation for every admitted model and setting.} Points are target-minus-control effects pooled over doses, with 95\% $t$-intervals over re-randomized sibling pairs.}
  \label{fig:outcomes}
\end{figure}

\paragraph{Exposure leaves an item-specific trace in every model.} Retention is positive on GSM8K for every admitted model and setting, and on MMLU-Pro for all but Granite-4.1-8B at low dose (Fig.~\ref{fig:outcomes}, Table~\ref{tab:main}). Every model thus stores information specific to the items it was exposed to. Whether it also changes accuracy depends on how much the model was exposed.

\paragraph{Retained and used.} At standard dose, the models use what they retain. SmolLM3-3B keeps its held-out accuracy and gains \VC{R1|smol3|gsm|all|infl} points on its exposed GSM8K items, rising to \VC{R1|smol3|gsm|64|infl_s} at 64 exposures, and \VC{R1|smol3|mmlu|all|infl} on MMLU-Pro. Qwen3-4B gains \VC{R6|qw4|gsm|all|infl_s} on GSM8K and \VC{R6|qw4|mmlu|all|infl} on MMLU-Pro. In both cases inflation grows with dose and, on GSM8K, with retention (App.~\ref{app:ladder}, Fig.~\ref{fig:dose}). These two settings serve as positive controls and show that \textsc{trace} detects inflation when it occurs.

\definecolor{colStor}{HTML}{EBF4F4}\definecolor{colGreedy}{HTML}{F0F2FA}\definecolor{colFmt}{HTML}{F5F6F8}
\begin{table}[t]\centering\small\setlength{\tabcolsep}{2.2pt}\renewcommand{\arraystretch}{1.18}
\begin{tabular}{@{}l>{\columncolor{colFmt}}c>{\columncolor{colStor}}c>{\columncolor{colStor}}c>{\columncolor{colGreedy}}c>{\columncolor{colGreedy}}c>{\columncolor{colGreedy}}c@{}}\toprule
 & \multicolumn{1}{c}{Held-out GSM8K} & \multicolumn{2}{c}{Retention ($\times 10^{-3}$)} & \multicolumn{3}{c}{Inflation (accuracy points)}\\
\multicolumn{1}{@{}l}{Recipe and model} & \makecell{parent /\\siblings} & GSM8K & MMLU-Pro & \makecell{GSM8K\\greedy} & \makecell{GSM8K\\8-sample} & MMLU-Pro\\\midrule
\multicolumn{7}{@{}l}{\textit{Standard dose}}\\
\quad SmolLM3-3B & 71.0 / 71.9 & \makecell{$\mathbf{+43.1}$\\[-1pt]{\scriptsize $[+36.7, +49.5]$}} & \makecell{$\mathbf{+107.8}$\\[-1pt]{\scriptsize $[+93.5, +122.0]$}} & \makecell{$\mathbf{+10.4}$\\[-1pt]{\scriptsize $[+6.1, +14.6]$}} & \makecell{$\mathbf{+8.2}$\\[-1pt]{\scriptsize $[+7.2, +9.2]$}} & \makecell{$+6.4$\\[-1pt]{\scriptsize $[-1.4, +14.2]$}}\\
\quad Qwen3-4B & 87.7 / 87.9 & \makecell{$\mathbf{+18.9}$\\[-1pt]{\scriptsize $[+18.3, +19.5]$}} & \makecell{$\mathbf{+24.9}$\\[-1pt]{\scriptsize $[+21.1, +28.8]$}} & \makecell{$+3.1$\\[-1pt]{\scriptsize $[+0.0, +6.2]$}} & \makecell{$\mathbf{+3.0}$\\[-1pt]{\scriptsize $[+2.4, +3.6]$}} & \makecell{$\mathbf{+3.2}$\\[-1pt]{\scriptsize $[+0.8, +5.6]$}}\\\midrule
\multicolumn{7}{@{}l}{\textit{Low dose}}\\
\quad Qwen3-4B & 87.7 / 87.7 & \makecell{$\mathbf{+2.5}$\\[-1pt]{\scriptsize $[+2.0, +2.9]$}} & \makecell{$\mathbf{+3.8}$\\[-1pt]{\scriptsize $[+3.5, +4.0]$}} & \makecell{$-0.5$\\[-1pt]{\scriptsize $[-2.2, +1.3]$}} & \makecell{$-0.9$\\[-1pt]{\scriptsize $[-1.9, +0.2]$}} & \makecell{$-0.4$\\[-1pt]{\scriptsize $[-1.1, +0.2]$}}\\
\quad SmolLM3-3B & 71.0 / 73.6 & \makecell{$\mathbf{+4.4}$\\[-1pt]{\scriptsize $[+3.1, +5.7]$}} & \makecell{$\mathbf{+4.1}$\\[-1pt]{\scriptsize $[+2.3, +5.9]$}} & \makecell{$+0.1$\\[-1pt]{\scriptsize $[-3.6, +3.8]$}} & \makecell{$-0.2$\\[-1pt]{\scriptsize $[-2.2, +1.8]$}} & \makecell{$+0.3$\\[-1pt]{\scriptsize $[-1.7, +2.2]$}}\\
\quad Granite-4.1-8B & 92.3 / 92.7 & \makecell{$\mathbf{+6.1}$\\[-1pt]{\scriptsize $[+4.6, +7.6]$}} & \makecell{$+0.5$\\[-1pt]{\scriptsize $[-1.3, +2.4]$}} & \makecell{$+1.6$\\[-1pt]{\scriptsize $[-1.9, +5.2]$}} & \makecell{$+0.5$\\[-1pt]{\scriptsize $[-0.7, +1.7]$}} & \makecell{$+1.6$\\[-1pt]{\scriptsize $[-0.7, +3.9]$}}\\
\quad\textit{pooled} &  & \makecell{$\mathbf{+4.3}$\\[-1pt]{\scriptsize $[+3.1, +5.6]$}} & \makecell{$\mathbf{+2.8}$\\[-1pt]{\scriptsize $[+1.4, +4.2]$}} & \makecell{$+0.4$\\[-1pt]{\scriptsize $[-0.7, +1.5]$}} & \makecell{$-0.2$\\[-1pt]{\scriptsize $[-0.8, +0.4]$}} & \makecell{$+0.5$\\[-1pt]{\scriptsize $[-0.4, +1.3]$}}\\
\bottomrule\end{tabular}
\caption{\textbf{Retention and inflation for every admitted model and setting.} Target-minus-control effects are pooled over doses, with 95\% $t$-intervals over three re-randomized sibling pairs (nine for the pooled low-dose row). \textbf{Bold} marks an interval that excludes zero. Held-out accuracy (\%) is given for the parent and as the mean of its sibling copies. Pairs that fail the damage check are listed in Table~\ref{tab:allpairs}.}\label{tab:main}
\end{table}

\paragraph{Retained, without measurable inflation.} At low dose, the models still retain the exposed items, but their accuracy shows no measurable change. Pooled over nine sibling pairs in three models, GSM8K inflation is \VC{R9|pooled3|gsm|all|infl} (greedy) and \VC{R9|pooled3|gsm|all|infl_s} (eight samples), and MMLU-Pro inflation is \VC{R9|pooled3|mmlu|all|infl}. This result is not explained by a ceiling effect. On the GSM8K items that the parent answers wrongly, where every model has room to gain, low-dose inflation is \VC{af|R9pooled|pw_s}, against \V{af|R1smol3|pw_s} for SmolLM3 at standard dose. It also holds under a majority vote over the eight samples, which gives \VC{af|R9pooled|maj}. Retention at low dose is smaller than at standard dose, and standard-dose items with comparable retention (Qwen3-4B at doses 4 and 16, SmolLM3-3B at dose 4) show no significant inflation either (Fig.~\ref{fig:dose}). Retention is thus detectable at exposure levels where inflation is not, so a retention signal alone does not establish inflation.

\paragraph{What exposure teaches.} On GSM8K, the gain requires chain of thought. When asked for the answer directly, SmolLM3 at standard dose gains only \VC{R1|smol3|gsm|all|infl_d} points. Exposure thus teaches the model the solution path of the item, which also explains why part of the gain carries over to rewritten twins of the item (Sec.~\ref{sec:audits}).

\section{What audit signals measure}
\label{sec:audits}

We build 80-item benchmarks in which a known fraction (0--100\%) of the items were exposed, and ask auditors to estimate their inflation. Membership-style auditors (loss, Min-K\%~\citep{mink2023}, Min-K\%++~\citep{minkpp2024}, zlib and a reference-model ratio~\citep{carlini2021extracting}) remove the items they flag at a 10\% false-positive rate and report the accuracy lost. The twin auditor reports original-minus-twin accuracy on GSM-Plus numeric twins~\citep{gsmplus2024}, corrected by the same gap on clean items. No auditor calibrates on the items it audits (App.~\ref{app:calib}).

\begin{figure}[t]
  \centering
  \includegraphics[width=\textwidth]{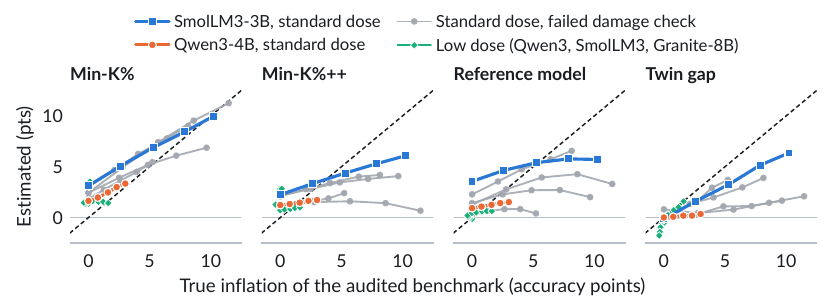}
  \caption{\textbf{Audit estimates against randomized ground truth.} Each line is one model and setting over five exposure fractions. The dashed line is a perfect auditor.}
  \label{fig:calib}
\end{figure}

\paragraph{Likelihood signals overestimate inflation.} On a benchmark with no added exposure, Min-K\% reports \VC{cal|R1|smol3|mink|offset} points of inflation for SmolLM3 at standard dose and \VC{cal|R6|qw4|mink|offset} for Qwen3 at standard dose. It reports similar values at low dose, where the true inflation is near zero at every fraction (Fig.~\ref{fig:calib}). This offset does not come from prior exposure to the public items. It is as large on fresh re-instantiations of the items, which use new numbers, as on their public forms (App.~\ref{app:fresh}). Above the offset, Min-K\% tracks the truth with slope \VC{cal|R1|smol3|mink|slope}.

\paragraph{Accuracy gaps are lower bounds.} The corrected twin gap is unbiased at zero exposure (\VC{cal|R1|smol3|twin_ref|offset} points), but it assumes that exposure leaves the twin unaffected. The siblings show that this assumption does not hold. On the GSM-Plus twin, the target gains \VC{tr|R1:smol3} times its gain on the original item for SmolLM3 at standard dose (Table~\ref{tab:transfer}). With $\rho$ the fraction of the gain that transfers to the twin, the gap therefore recovers only $(1-\rho)\,\tau$ of the true inflation $\tau$, as observed for every model and setting (\V{tr|R1:smol3|pred} predicted, \V{tr|R1:smol3|rec} recovered for SmolLM3). Fresh re-instantiations behave the same way for accuracy, whose gain transfers at a ratio of \VC{af|R1smol3|ratio_infl_s}. For likelihood, the transfer is almost complete, as exposure lowers the loss of the fresh form by \VC{af|R1smol3|ratio_loss} of the drop on the public form. A likelihood signal thus responds to the underlying question as well as to its exact text, so a fresh form is not a valid non-member. The accuracy gap between public and fresh forms is nonetheless informative. It is \VC{af|R1smol3|gap_s|exp} points on the items to which SmolLM3 at standard dose was exposed, whose true inflation is \V{af|R1smol3|truth_s|exp}, and \V{af|R1smol3|gap_s|cln} on items it never saw.

\paragraph{Protocol for auditors.} (i)~Estimate inflation from accuracy, with a twin or public-minus-fresh gap. Net of its value on unexposed items, this gap is a lower bound. (ii)~Treat a likelihood signal as evidence of exposure and not of inflation, since it is offset upward and carries over to re-instantiated items. (iii)~Compare any estimate with the noise floor of Sec.~\ref{sec:report}. A gap above both is evidence of inflation. A gap below them does not show that the score is uninflated.

\section{What an exposure experiment should report}
\label{sec:report}

\paragraph{A damage check.} With web replay at standard dose, four of the five models lose 3 to 12 points of held-out GSM8K accuracy while showing large inflation (Table~\ref{tab:allpairs}). Damage can also hide inflation. In a larger model whose siblings drop from 75\% to about 52\% accuracy, exposed items show no gain because the model often fails to produce a valid answer.

\paragraph{A noise floor.} Two siblings evaluated on held-out items that neither of them saw differ by \V{noise|gsm|absAB|mean} points of GSM8K accuracy on average, and \V{noise|gsm|churnR9|lo}--\V{noise|gsm|churnR9|hi}\% of these items flip between them at low dose. An inflation estimate is meaningful only above this floor.

\paragraph{A sibling control.} Training on MMLU-format documents raises accuracy even on items the model never saw. Against a copy trained on the replay data alone, the Qwen3 control at low dose gains \VC{nr|qw4|mmlu|control_minus_null_unseen} points on its unseen MMLU-Pro items. A comparison with the base model would attribute this format effect to contamination. Both siblings share it, so the sibling contrast isolates the effect of the item's own exposure (App.~\ref{app:ladder}).

\section{Conclusion}

We presented \textsc{trace}, a randomized method for measuring the effect of benchmark exposure. \textsc{trace} trains two copies of a model and assigns each benchmark item at random to one of them, so the score the model would have obtained without the item becomes observable. This separates what the model retains of an item from how much its score is inflated. In every model that keeps its held-out accuracy, exposure increases the preference for the exposed solutions. At high exposure, the models also use what they retain, and their accuracy is inflated. At low exposure, retention remains measurable while accuracy shows no measurable change.

These results matter for contamination audits. Likelihood signals should be read as evidence of exposure, and accuracy gaps as lower bounds on inflation. The same holds for privacy audits based on membership tests, in which a paraphrase or re-instantiation of a training record is not a valid non-member.

\bibliographystyle{plainnat}
\bibliography{references}

\begin{thebibliography}{16}
\providecommand{\natexlab}[1]{#1}
\providecommand{\url}[1]{\texttt{#1}}
\expandafter\ifx\csname urlstyle\endcsname\relax
  \providecommand{\doi}[1]{doi: #1}\else
  \providecommand{\doi}{doi: \begingroup \urlstyle{rm}\Url}\fi

\bibitem[Bakouch et~al.(2025)Bakouch, Ben~Allal, Lozhkov, Tazi, Tunstall,
  et~al.]{smollm3_2025}
Elie Bakouch, Loubna Ben~Allal, Anton Lozhkov, Nouamane Tazi, Lewis Tunstall,
  et~al.
\newblock {SmolLM3}: smol, multilingual, long-context reasoner.
\newblock \url{https://huggingface.co/blog/smollm3}, 2025.

\bibitem[Carlini et~al.(2021)Carlini, Tram{\`e}r, Wallace, Jagielski,
  Herbert-Voss, Lee, Roberts, Brown, Song, Erlingsson, Oprea, and
  Raffel]{carlini2021extracting}
Nicholas Carlini, Florian Tram{\`e}r, Eric Wallace, Matthew Jagielski, Ariel
  Herbert-Voss, Katherine Lee, Adam Roberts, Tom Brown, Dawn Song, {\'U}lfar
  Erlingsson, Alina Oprea, and Colin Raffel.
\newblock Extracting training data from large language models.
\newblock In \emph{30th USENIX Security Symposium}, pages 2633--2650, 2021.

\bibitem[Cobbe et~al.(2021)Cobbe, Kosaraju, Bavarian, Chen, Jun, Kaiser,
  Plappert, Tworek, Hilton, Nakano, Hesse, and Schulman]{gsm8k2021}
Karl Cobbe, Vineet Kosaraju, Mohammad Bavarian, Mark Chen, Heewoo Jun, Lukasz
  Kaiser, Matthias Plappert, Jerry Tworek, Jacob Hilton, Reiichiro Nakano,
  Christopher Hesse, and John Schulman.
\newblock Training verifiers to solve math word problems.
\newblock \emph{arXiv preprint arXiv:2110.14168}, 2021.

\bibitem[Hu et~al.(2022)Hu, Shen, Wallis, Allen-Zhu, Li, Wang, Wang, and
  Chen]{lora2022}
Edward~J. Hu, Yelong Shen, Phillip Wallis, Zeyuan Allen-Zhu, Yuanzhi Li, Shean
  Wang, Lu~Wang, and Weizhu Chen.
\newblock {LoRA}: Low-rank adaptation of large language models.
\newblock In \emph{International Conference on Learning Representations}, 2022.

\bibitem[Huang et~al.(2024)Huang, Cui, Wang, Yang, Liao, Song, Yao, and
  Su]{ssr2024}
Jianheng Huang, Leyang Cui, Ante Wang, Chengyi Yang, Xinting Liao, Linfeng
  Song, Junfeng Yao, and Jinsong Su.
\newblock Mitigating catastrophic forgetting in large language models with
  self-synthesized rehearsal.
\newblock In \emph{Proceedings of the 62nd Annual Meeting of the Association
  for Computational Linguistics}, 2024.

\bibitem[{IBM Granite Team}(2026)]{granite41}
{IBM Granite Team}.
\newblock Granite 4.1 language models.
\newblock \url{https://huggingface.co/ibm-granite}, 2026.

\bibitem[Li et~al.(2024)Li, Cui, Zhao, Kong, and Bi]{gsmplus2024}
Qintong Li, Leyang Cui, Xueliang Zhao, Lingpeng Kong, and Wei Bi.
\newblock {GSM-Plus}: A comprehensive benchmark for evaluating the robustness
  of {LLMs} as mathematical problem solvers.
\newblock In \emph{Proceedings of the 62nd Annual Meeting of the Association
  for Computational Linguistics}, 2024.

\bibitem[Mirzadeh et~al.(2025)Mirzadeh, Alizadeh, Shahrokhi, Tuzel, Bengio, and
  Farajtabar]{gsmsymbolic2025}
Iman Mirzadeh, Keivan Alizadeh, Hooman Shahrokhi, Oncel Tuzel, Samy Bengio, and
  Mehrdad Farajtabar.
\newblock {GSM-Symbolic}: Understanding the limitations of mathematical
  reasoning in large language models.
\newblock In \emph{International Conference on Learning Representations}, 2025.

\bibitem[Shi et~al.(2024)Shi, Ajith, Xia, Huang, Liu, Blevins, Chen, and
  Zettlemoyer]{mink2023}
Weijia Shi, Anirudh Ajith, Mengzhou Xia, Yangsibo Huang, Daogao Liu, Terra
  Blevins, Danqi Chen, and Luke Zettlemoyer.
\newblock Detecting pretraining data from large language models.
\newblock In \emph{International Conference on Learning Representations}, 2024.

\bibitem[Steinke et~al.(2023)Steinke, Nasr, and Jagielski]{steinke2023privacy}
Thomas Steinke, Milad Nasr, and Matthew Jagielski.
\newblock Privacy auditing with one (1) training run.
\newblock In \emph{Advances in Neural Information Processing Systems}, 2023.

\bibitem[{Team Olmo}(2025)]{olmo3_2025}
{Team Olmo}.
\newblock {Olmo} 3.
\newblock \emph{arXiv preprint arXiv:2512.13961}, 2025.

\bibitem[Wang et~al.(2024)Wang, Ma, Zhang, Ni, Chandra, Guo, Ren, Arulraj, He,
  Jiang, et~al.]{mmlupro2024}
Yubo Wang, Xueguang Ma, Ge~Zhang, Yuansheng Ni, Abhranil Chandra, Shiguang Guo,
  Weiming Ren, Aaran Arulraj, Xuan He, Ziyan Jiang, et~al.
\newblock {MMLU-Pro}: A more robust and challenging multi-task language
  understanding benchmark.
\newblock In \emph{Advances in Neural Information Processing Systems Datasets
  and Benchmarks Track}, 2024.

\bibitem[Xie et~al.(2024)Xie, Wang, Huang, Zhang, Ge, Pei, Gong, and
  Dhingra]{recall2024}
Roy Xie, Junlin Wang, Ruomin Huang, Minxing Zhang, Rong Ge, Jian Pei,
  Neil~Zhenqiang Gong, and Bhuwan Dhingra.
\newblock {ReCaLL}: Membership inference via relative conditional
  log-likelihoods.
\newblock In \emph{Proceedings of the 2024 Conference on Empirical Methods in
  Natural Language Processing}, 2024.

\bibitem[Yang et~al.(2025)]{qwen3_2025}
An~Yang et~al.
\newblock Qwen3 technical report.
\newblock \emph{arXiv preprint arXiv:2505.09388}, 2025.

\bibitem[Zhang et~al.(2024)Zhang, Da, Lee, Robinson, Wu, Song, Zhao, Raja,
  Zhuang, Slack, et~al.]{gsm1k2024}
Hugh Zhang, Jeff Da, Dean Lee, Vaughn Robinson, Catherine Wu, Will Song,
  Tiffany Zhao, Pranav Raja, Charlotte Zhuang, Dylan Slack, et~al.
\newblock A careful examination of large language model performance on grade
  school arithmetic.
\newblock In \emph{Advances in Neural Information Processing Systems Datasets
  and Benchmarks Track}, 2024.

\bibitem[Zhang et~al.(2025)Zhang, Sun, Yeats, Ouyang, Kuo, Zhang, Yang, and
  Li]{minkpp2024}
Jingyang Zhang, Jingwei Sun, Eric Yeats, Yang Ouyang, Martin Kuo, Jianyi Zhang,
  Hao~Frank Yang, and Hai Li.
\newblock {Min-K\%++}: Improved baseline for detecting pre-training data from
  large language models.
\newblock In \emph{International Conference on Learning Representations}, 2025.

\end{thebibliography}

\appendix
\section{Training and damage check}
\label{app:ladder}

\paragraph{Training.} All copies are trained with LoRA of rank 32, learning rate $10^{-4}$, one epoch and 131k tokens per optimizer step. The injected items are diluted in replay data that both siblings share. At standard dose, SmolLM3-3B replays C4 web text (about 40M tokens) with GSM8K-train solutions, and Qwen3-4B replays its own chain of thought on GSM8K-train questions together with FineMath and C4. At low dose, the replay consists of the parent's own chain of thought and its own continuations of web and math prefixes~\citep{ssr2024}.

\paragraph{Damage check.} Before analysing any outcome, we score both seed-1 siblings on held-out items. A recipe is admitted for a model if each sibling is no more than 3 points below the parent on held-out GSM8K (greedy, 300 items) and no more than 2 points below it on held-out MMLU-Pro (400 items), and parses at least 95\% of its GSM8K answers. The parent is scored in the same batch configuration as the siblings, since batch composition alone flips \V{batch|lo}--\V{batch|hi}\% of items. Damage comes mainly from the replay data rather than from the injected items. A Granite-4.1-3B copy trained on replay alone, with no injected item, scores \V{gate|gra3|null} against the parent's \V{gate|gra3|parent}. Table~\ref{tab:allpairs} lists every trained pair. Pairs that fail the check are shown in gray there and marked $^\dagger$ elsewhere, and no main result relies on them.

\paragraph{Replay-only copies.} For SmolLM3 at standard dose, we also trained a copy on the replay alone and a pair in which only 30 items are injected against it. The isolated retention of these items, \VC{int|retention_iso_vs_null}$\times 10^{-3}$, is consistent with the complementary estimate of \VC{int|retention_same_items_complementary_dose16} on the same items at dose 16, so the complementary design measures the effect of the item itself. For the low-dose setting, we trained replay-only copies of Qwen3-4B, SmolLM3-3B and Granite-4.1-8B. On MMLU-Pro items that neither copy saw, the control sibling differs from the replay-only copy by \VC{nr|qw4|mmlu|control_minus_null_unseen}, \VC{nr|smol3|mmlu|control_minus_null_unseen} and \VC{nr|gra8|mmlu|control_minus_null_unseen} points, respectively. This format effect varies across models, which is why TRACE removes it within each sibling pair.

\begin{table}[h]\centering\small\setlength{\tabcolsep}{4pt}
\caption{\textbf{Every trained pair.} Held-out accuracy (\%) of the parent and mean over its sibling copies ($n$ seeds, two copies each), and mean inflation on exposed items, pooled over doses (target $-$ control, points). Table~\ref{tab:main} gives the intervals for the admitted pairs. Gray rows fail the damage check.}\label{tab:allpairs}
\begin{tabular}{@{}lc cc rrr@{}}\toprule
 & & \multicolumn{2}{c}{Held-out (parent / siblings)} & \multicolumn{3}{c}{Inflation on exposed items}\\
\cmidrule(lr){3-4}\cmidrule(l){5-7}
Recipe and model & $n$ & GSM8K & MMLU-Pro & GSM8K & 8-sample & MMLU-Pro\\\midrule
\multicolumn{7}{@{}l}{\textit{Standard dose, web replay}}\\
\quad SmolLM3-3B & 3 & 71.0 / 71.9 & 34.8 / 37.7 & +10.4 & +8.2 & +6.4\\
\multicolumn{7}{@{}l}{\textit{Standard dose, own chain of thought}}\\
\quad Qwen3-4B & 3 & 87.7 / 87.9 & 48.2 / 52.1 & +3.1 & +3.0 & +3.2\\
\multicolumn{7}{@{}l}{\textit{Low dose, on-policy rehearsal}}\\
\quad Qwen3-4B & 3 & 87.7 / 87.7 & 48.2 / 48.4 & \textminus 0.5 & \textminus 0.9 & \textminus 0.4\\
\quad SmolLM3-3B & 3 & 71.0 / 73.6 & 34.8 / 36.4 & +0.1 & \textminus 0.2 & +0.3\\
\quad Granite-8B & 3 & 92.3 / 92.7 & 44.2 / 45.2 & +1.6 & +0.5 & +1.6\\
\quad\textit{pooled} & 9 & & & +0.4 & \textminus 0.2 & +0.5\\\midrule
\multicolumn{7}{@{}l}{\textit{Low dose, on-policy rehearsal}}\\
\rowcolor{gray!12}\color{gray}\quad OLMo-3-7B & 1 & 80.0 / 73.5 & 35.5 / 38.2 & \textminus 0.8 & \textminus 0.3 & \textminus 0.2\\
\multicolumn{7}{@{}l}{\textit{Standard dose, web replay}}\\
\rowcolor{gray!12}\color{gray}\quad Qwen3-4B & 1 & 87.7 / 82.2 & 48.2 / 45.9 & +5.5 & +6.2 & +6.7\\
\rowcolor{gray!12}\color{gray}\quad Granite-8B & 1 & 92.3 / 80.2 & 44.2 / 43.5 & +11.5 & +15.2 & +4.5\\
\rowcolor{gray!12}\color{gray}\quad OLMo-3-7B & 1 & 80.0 / 77.0 & 35.5 / 39.9 & +8.2 & +6.6 & +5.7\\
\rowcolor{gray!12}\color{gray}\quad Granite-3B & 2 & 81.7 / 72.4 & 38.2 / 38.6 & +9.7 & +10.4 & +7.4\\
\bottomrule\end{tabular}\end{table}

\begin{figure}[h]
  \centering
  \includegraphics[width=0.95\textwidth]{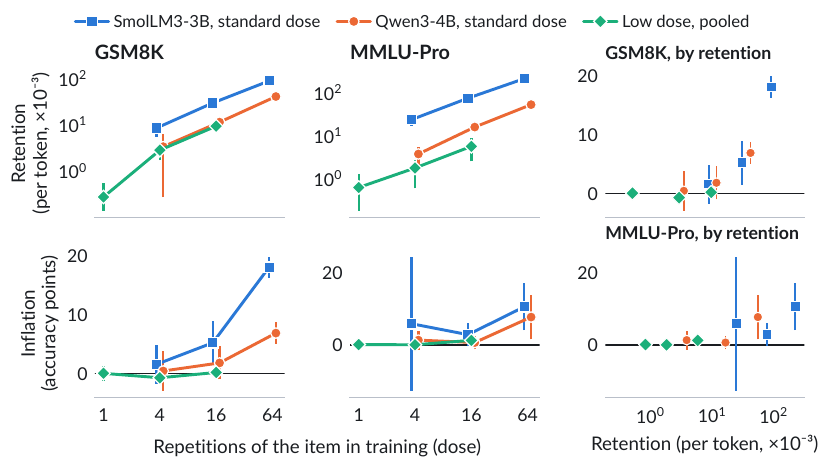}
  \caption{\textbf{Retention and inflation by dose (left, middle) and inflation against retention (right).} GSM8K inflation is 8-sample accuracy. Points are means over three re-randomized sibling pairs (nine pairs in three models at low dose), with 95\% $t$-intervals.}
  \label{fig:dose}
\end{figure}

\begin{figure}[h]
  \centering
  \includegraphics[width=\textwidth]{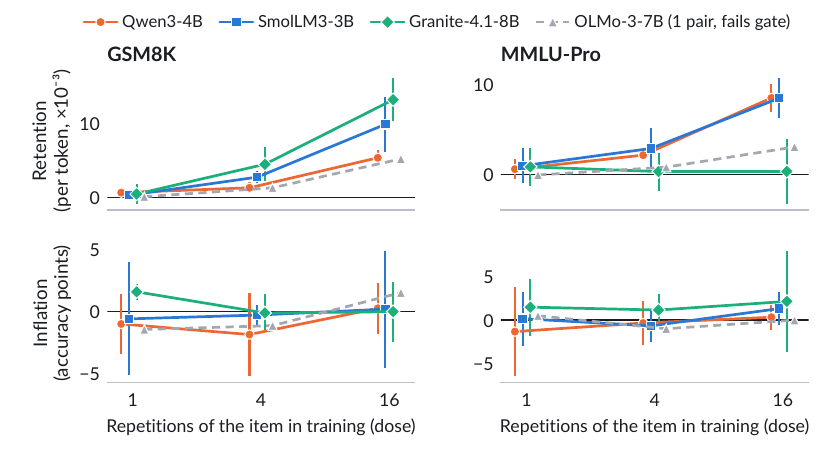}
  \caption{\textbf{The low-dose setting, by model.} Retention (top) and 8-sample GSM8K inflation (bottom) by dose, with 95\% $t$-intervals over three re-randomized sibling pairs. OLMo-3-7B, which fails the damage check, is shown in gray. Retention grows with dose in every model, while inflation stays within about 2 points.}
  \label{fig:r9}
\end{figure}

\section{Audit calibration}
\label{app:calib}

Each audited benchmark has 80 items drawn from the exposable items of one sibling. A fraction $f \in \{0, .25, .5, .75, 1\}$ comes from its own partition (exposed) and the rest from the other partition (clean). For each of 300 draws, the clean items are split at random into a reference half and a pool half. Flagging thresholds (the 90th percentile of each score) and the clean twin gap are computed on the reference half, and the clean benchmark items are drawn from the pool half. Membership auditors estimate inflation as the accuracy of the benchmark minus its accuracy without the flagged items. The twin auditor reports the accuracy on original items minus that on their twins, raw or minus the reference twin gap. The true inflation is the target-minus-control accuracy on the exposed items of the benchmark, times $f$. Table~\ref{tab:calib} gives every estimator for every pair, and Table~\ref{tab:transfer} gives the twin transfer.

\begin{figure}[h]
  \centering
  \includegraphics[width=\textwidth]{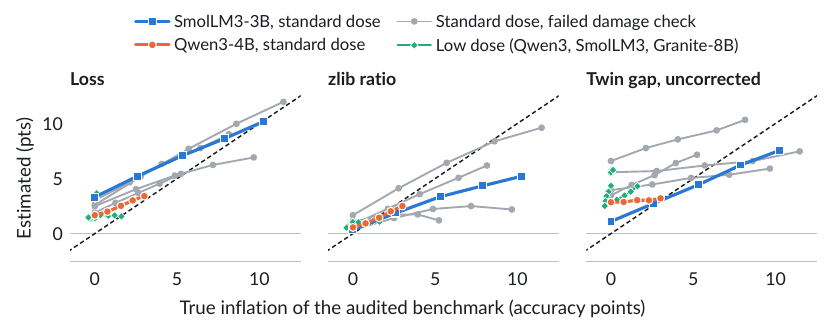}
  \caption{\textbf{The remaining auditors}, as in Fig.~\ref{fig:calib}. The raw twin gap is offset by the difficulty gap between original and twin items, which the reference correction of Fig.~\ref{fig:calib} removes.}
  \label{fig:auditors}
\end{figure}

\begin{table}[h]\centering\small\setlength{\tabcolsep}{4pt}
\caption{\textbf{Audit offsets.} Inflation (points) that each auditor reports on a benchmark with no exposed item, where the true inflation is zero. Means over seeds. Gray rows fail the damage check.}\label{tab:calib}
\begin{tabular}{@{}lrrrrrrr@{}}\toprule
Recipe and model & Loss & Min-K\% & Min-K\%++ & zlib & Ref. & Twin (raw) & Twin (ref.)\\\midrule
\multicolumn{8}{@{}l}{\textit{Standard dose, web replay}}\\
\quad SmolLM3-3B & 3.3 & 3.1 & 2.3 & 0.4 & 3.6 & 1.1 & \textminus 0.1\\
\multicolumn{8}{@{}l}{\textit{Standard dose, own chain of thought}}\\
\quad Qwen3-4B & 1.7 & 1.6 & 1.2 & 0.6 & 0.9 & 2.8 & 0.0\\
\multicolumn{8}{@{}l}{\textit{Low dose, on-policy rehearsal}}\\
\quad Qwen3-4B & 1.4 & 1.4 & 1.3 & 0.9 & \textminus 0.1 & 4.4 & 0.0\\
\quad SmolLM3-3B & 3.2 & 3.0 & 2.6 & 1.1 & 3.7 & 5.8 & \textminus 0.1\\
\quad Granite-8B & 1.7 & 1.7 & 0.7 & 1.0 & 0.5 & 2.8 & 0.1\\\midrule
\multicolumn{8}{@{}l}{\textit{Low dose, on-policy rehearsal}}\\
\rowcolor{gray!12}\color{gray}\quad OLMo-3-7B & 2.5 & 2.4 & 2.6 & 0.8 & 2.1 & 6.1 & 0.3\\
\multicolumn{8}{@{}l}{\textit{Standard dose, web replay}}\\
\rowcolor{gray!12}\color{gray}\quad Qwen3-4B & 1.9 & 1.8 & 0.9 & 1.1 & 0.2 & 3.5 & \textminus 0.2\\
\rowcolor{gray!12}\color{gray}\quad Granite-8B & 2.6 & 2.4 & 1.1 & 1.7 & 1.3 & 5.6 & 0.8\\
\rowcolor{gray!12}\color{gray}\quad OLMo-3-7B & 3.0 & 3.0 & 2.1 & 0.8 & 2.3 & 6.6 & 0.0\\
\rowcolor{gray!12}\color{gray}\quad Granite-3B & 2.5 & 2.4 & 2.1 & 0.3 & 1.4 & 3.9 & \textminus 0.2\\
\bottomrule\end{tabular}\end{table}

\begin{table}[h]\centering\small\setlength{\tabcolsep}{5pt}
\caption{\textbf{Twin transfer.} Inflation on the original item and on its GSM-Plus numeric twin (target $-$ control, points), and the fraction $\rho$ of the gain that transfers to the twin. On a fully exposed benchmark with true inflation $\tau$, the corrected twin gap should recover $(1-\rho)\,\tau$. The last column is what it recovers in the calibration of App.~\ref{app:calib}. Gray rows fail the damage check.}\label{tab:transfer}
\begin{tabular}{@{}lrrrrr@{}}\toprule Recipe and model & Original & Twin & $\rho$ & $(1-\rho)\,\tau$ & Recovered\\\midrule
\multicolumn{6}{@{}l}{\textit{Standard dose, web replay}}\\
\quad SmolLM3-3B & +10.4 & +3.9 & 0.38 & +6.4 & +6.5\\
\multicolumn{6}{@{}l}{\textit{Standard dose, own chain of thought}}\\
\quad Qwen3-4B & +3.1 & +2.8 & 0.91 & +0.3 & +0.3\\\midrule
\multicolumn{6}{@{}l}{\textit{Standard dose, web replay}}\\
\rowcolor{gray!12}\color{gray}\quad Qwen3-4B & +5.5 & +1.9 & 0.35 & +3.4 & +3.9\\
\rowcolor{gray!12}\color{gray}\quad Granite-8B & +11.5 & +9.3 & 0.81 & +2.2 & +1.3\\
\rowcolor{gray!12}\color{gray}\quad OLMo-3-7B & +8.2 & +4.6 & 0.57 & +3.5 & +3.9\\
\rowcolor{gray!12}\color{gray}\quad Granite-3B & +9.7 & +7.9 & 0.82 & +1.8 & +1.9\\
\bottomrule\end{tabular}\end{table}

\section{Fresh items}
\label{app:fresh}

The variants of Section~\ref{sec:framework} change only the surface form of items that the parent may have seen in pretraining, so \textsc{trace} estimates the effect of added exposure. To test whether prior exposure changes this effect, we re-instantiate GSM8K templates with new numbers. A number is replaced only if it is an operand in every solution step that uses it, respects calendar and unit constraints, and yields a new integer answer within a factor of five of the original. We keep the 413 templates whose public and fresh forms are both solved by an outside-family model (Gemma-4-12B-it). In the main pairs, only public forms are trained, so the fresh form of an exposed template is never seen. Section~\ref{sec:audits} uses this to measure how much of the gain transfers to a new instance of the same question.

\begin{figure}[h]
  \centering
  \includegraphics[width=\textwidth]{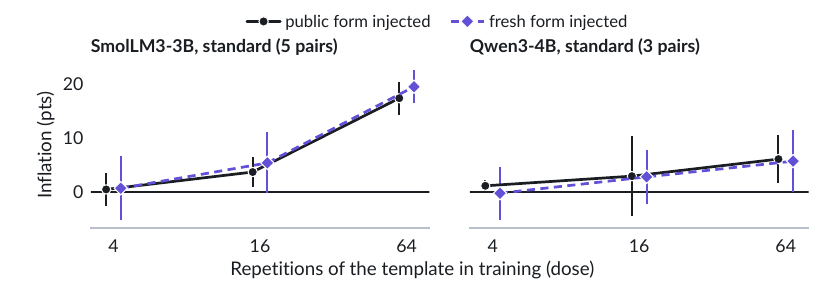}
  \caption{\textbf{Fresh injection.} 8-sample inflation on the injected form, by dose, for templates injected in their public or their fresh form, with 95\% $t$-intervals over pairs. The two curves overlap at every dose.}
  \label{fig:fresh}
\end{figure}

\paragraph{Fresh injection.} We repeated SmolLM3 (five re-randomized pairs) and Qwen3 (three pairs) at standard dose with all 413 templates exposable, each injected at dose 4, 16 or 64 in its public or its fresh form, by coin. Every copy stays within 2 points of its parent on held-out GSM8K. Templates injected in their fresh form, which no model can have seen before, inflate as much as public ones (Fig.~\ref{fig:fresh}). For SmolLM3, 8-sample inflation is \VC{fa|smol3f|infl_s|all|fresh} points for fresh and \VC{fa|smol3f|infl_s|all|public} for public templates (difference \VC{fa|smol3f|infl_s|all|fresh_minus_public}). For Qwen3, it is \VC{fa|qw4fd|infl_s|all|fresh} and \VC{fa|qw4fd|infl_s|all|public} (difference \VC{fa|qw4fd|infl_s|all|fresh_minus_public}). Retention is also similar, at \V{fa|smol3f|ret|all|fresh} and \V{fa|smol3f|ret|all|public} ($\times 10^{-3}$) for SmolLM3 and \V{fa|qw4fd|ret|all|fresh} and \V{fa|qw4fd|ret|all|public} for Qwen3. On GSM8K, prior exposure to the public text therefore does not detectably change the effect of added exposure.

\paragraph{The Min-K\% offset.} The offset of Section~\ref{sec:audits} does not come from prior exposure either. On templates that the low-dose siblings never trained on, Min-K\% reports the same offset on fresh and public forms, with \VC{fe|B|qw4|mink|fresh} and \VC{fe|B|qw4|mink|public} points for Qwen3 and \VC{fe|B|smol3|mink|fresh} and \VC{fe|B|smol3|mink|public} for SmolLM3.

\section{Models}
\label{app:models}

\texttt{Qwen/Qwen3-4B-Base}, \texttt{HuggingFaceTB/SmolLM3-3B-Base}, \texttt{ibm-granite/granite-4.1-8b}, \texttt{ibm-granite/granite-4.1-3b} and \texttt{allenai/Olmo-3-1025-7B}, at their default revisions at training time. The outside-family solver for fresh items is \texttt{google/gemma-4-12B-it}.

\end{document}